%% file: main.tex
\documentclass[11pt]{article}
\input{style}
\hypersetup{
 pdfauthor={Zhongpai Gao},
 pdftitle={Tensor Geometry of Shared Representations: Information, Realizability, and Learning},
 pdfsubject={Optimal risk under shared output layouts, observation limits and learning budgets},
 pdfkeywords={shared representations, multitask learning, tensor approximation, joint realizability, information theory}}
\begin{document}
\begingroup
\fontsize{11.5}{14.3}\selectfont
\input{opening}
\clearpage
\endgroup
\pdfbookmark[0]{Appendices A--J. Statements, proofs and extensions}{proofbook}
\appendix
\renewcommand{\sectionmark}[1]{\markboth{Appendix \thesection\enspace #1}{}}
\renewcommand{\theHsection}{proof.\Alph{section}}
\renewcommand{\theHsubsection}{\theHsection.\arabic{subsection}}
\input{framework}
\input{layouts}
\input{learning}
\input{capacity}
\input{finite_proofs}
\input{stability}
\input{overlap}
\input{horizon}
\clearpage
\pdfbookmark[0]{Checks and references}{endbook}
\input{discussion}
\input{references}
\end{document}


\fancypagestyle{seriesfirst}{\fancyhf{}
\fancyhead[L]{\footnotesize\sffamily\bfseries\color{sea}TG\quad / \quad APPLICATIONS}
\fancyhead[R]{\footnotesize\sffamily\bfseries\color{sea}SUPPLEMENT}
\fancyfoot[R]{\small\sffamily\bfseries\color{ink}\thepage}
\renewcommand{\headrulewidth}{.35pt}}
\thispagestyle{seriesfirst}
\bookmark[page=1,level=0,view=Fit]{Shared Decisions in Prediction}
{\fontsize{21}{25}\selectfont\bfseries\color{ink}Shared Decisions in Prediction\par}
{\fontsize{17}{21}\selectfont\color{ink}Applications and Proofs\par}
\medskip
\noindent{\large\color{ink}Zhongpai Gao\hfill\small\sffamily\href{https://gaozhongpai.github.io/TensorGeometry/}{gaozhongpai.github.io/TensorGeometry/}\par}
\bigskip

An image encoder sees two features, each bright or dark. One prediction head reconstructs two pixels. A second
estimates the probability that the features have the same brightness. Both read one number from the encoder.
\par With two possible values, the encoder can report whether the features agree. This answers the question
perfectly but leaves the image head unable to tell two bright features from two dark ones. With three values
it can count the bright features. The count serves both heads. In the example on the next page this extra
choice cuts the price of sharing from $0.30$ to zero.
\lead{The common question.}
For each shared decision $a$, let $L_j(a)$ be task $j$'s loss
after its own allowed adjustments. Write $w_j$ for nonnegative
weights summing to one. In the mean-loss setting define
\begin{equation*}\tag{A}\label{eq:price}
 E^*=\inf_a\sum_jw_jL_j(a),\qquad I^*=\sum_jw_j\inf_a L_j(a),
 \qquad \Gamma=E^*-I^* .
\end{equation*}
The gap is nonnegative since each task can still choose its part
of a common solution when allowed to decide privately. Each section says what is shared, what may be
adjusted and what the loss measures. Only the first example needs
both an image and a question.

\begin{center}
\begin{tabularx}{\linewidth}{@{}lYl@{}}
\toprule
Shared choice & Question & Page\\
\midrule
Message & Can lower total error coincide with a larger gap? & \pageref{sec:signs}\\
Scene description & Can one moving spot produce a full-rank matrix? & \pageref{sec:apps}\\
Video frames & Can a pair of frames answer a question that either alone misses? & \pageref{sec:masks}\\
Distribution & How much task information can matching a distribution remove? & \pageref{sec:law}\\
Budget & Which measurements justify buying one resource over another? & \pageref{sec:unified}\\
\bottomrule
\end{tabularx}
\end{center}

\lead{How to read this supplement.}
The sections can be read separately. They retain the numbering
of Sections 9--13, results 17--25 and Figures 5--8 of the original
manuscript. All definitions needed for the examples and their
proofs appear here. The product-table width theorem in the main
paper is not an assumption about any of these models.

\input{cases}
\input{distribution}
\input{matching}
\input{unified}
\stephead{Finite checks}
The file \texttt{anc/check\_law.py} tests the distribution
examples with Python 3.10 or later. The calculations illustrate the claims under their stated
hypotheses. They do not certify performance on trained networks.
OpenAI Codex assisted with derivations, writing and checks.
\input{apprefs}

%% file: style.tex
\usepackage[letterpaper,margin=1in,headheight=15pt,headsep=19pt,footskip=30pt]{geometry}
\usepackage{amsmath,amssymb,booktabs,array,tabularx,microtype,fancyhdr,xcolor,tikz}
\usepackage{unicode-math}
\usetikzlibrary{arrows.meta,calc}
\definecolor{ink}{HTML}{122F41}
\definecolor{sea}{HTML}{006B63}
\definecolor{rust}{HTML}{A1421B}
\definecolor{slate}{HTML}{465D6C}
\definecolor{line}{HTML}{BBCFD0}
\definecolor{wash}{HTML}{E2F1EC}
\usepackage[unicode,colorlinks,linkcolor=sea,citecolor=sea,urlcolor=sea,bookmarksopen=true,
 bookmarksopenlevel=2,bookmarksnumbered=true]{hyperref}
\usepackage{bookmark}
\newcommand{\runningtitle}{Tensor Geometry of Shared Representations}
\bookmarksetup{open,openlevel=1,numbered}
\renewcommand{\sectionmark}[1]{\markboth{\thesection\enspace #1}{}}
\renewcommand{\headrulewidth}{.35pt}
\fancypagestyle{opening}{\fancyhead{}\fancyfoot[L]{}\renewcommand{\headrulewidth}{0pt}}
\newcommand{\partpage}[2]{\ifnum\value{section}>0\clearpage\fi\section[#1]{\color{ink}#2}}
\newcommand{\room}[1]{\par\begingroup
 \vskip0pt plus #1\penalty-100\vskip0pt plus -#1%
 \vskip#1\penalty9999\vskip-#1\vskip0pt\endgroup}
\newcommand{\topic}[2]{\room{9\baselineskip}\subsection[#1]{\color{ink}#2}}
\newcommand{\stephead}[1]{\room{5\baselineskip}\par\smallskip
 {\bfseries\color{ink}#1\par}\nobreak}

\newcommand{\lead}[1]{\par\smallskip{\color{sea}\bfseries #1}\enspace}
\newcommand{\captionline}[2]{\par\nobreak{\small\color{slate}\textbf{\color{ink}#1.} #2\par}}

\newcommand{\R}{\mathbb R}
\newcommand{\E}{\mathbb E}
\newcommand{\Prob}{\mathbb P}
\newcommand{\A}{\mathcal A}
\newcommand{\B}{\mathbf b}
\newcommand{\ind}{\mathbf 1}
\newcommand{\eps}{\varepsilon}
\newcommand{\diag}{\operatorname{diag}}
\newcommand{\tr}{\operatorname{tr}}
\newcommand{\conv}{\operatorname{conv}}
\newcommand{\norm}[1]{\lVert #1\rVert}
\newcommand{\abs}[1]{\lvert #1\rvert}
\newcommand{\ip}[2]{\langle #1,#2\rangle}
\newcolumntype{Y}{>{\raggedright\arraybackslash}X}

\newcommand{\Gain}{\mathcal G}
\newcommand{\proofdone}{\unskip\nobreak\hfill$\square$\par}
\newcounter{claim}
\newcommand{\result}[3]{\room{8\baselineskip}\par\smallskip
 \refstepcounter{claim}\label{#1}%
 \ifnum\value{subsection}>0
  \bookmark[level=3,dest=\HyperDestNameFilter{claim.\arabic{claim}}]{#2 \theclaim. #3}%
 \else
  \bookmark[level=2,dest=\HyperDestNameFilter{claim.\arabic{claim}}]{#2 \theclaim. #3}%
 \fi
 {\bfseries\color{sea}#2 \theclaim.\enspace\color{ink}#3\par}\nobreak}
\newcommand{\sourcelemma}[3]{\room{6\baselineskip}\par
 \phantomsection\label{src:#1}%
 \pdfbookmark[3]{Imported Lemma #2. #3}{source.#1}%
 {\color{sea}\bfseries Imported Lemma #2.\enspace\color{ink}#3\par}\nobreak}
\newcommand{\pos}[1]{\left[#1\right]_+}

\makeatletter
\newcommand{\pricebookmark}[1]{\bookmark[level=2,dest=\@currentHref]{#1}}
\makeatother

%% file: opening.tex
\fancypagestyle{seriesfirst}{\fancyhf{}
\fancyhead[L]{\footnotesize\sffamily\bfseries\color{sea}TG\quad / \quad SHARED REPRESENTATIONS}
\fancyhead[R]{\footnotesize\sffamily\bfseries\color{sea}FRAMEWORK}
\fancyfoot[R]{\small\sffamily\bfseries\color{ink}\thepage}
\renewcommand{\headrulewidth}{.35pt}}
\thispagestyle{seriesfirst}
\pdfbookmark[0]{Tensor Geometry of Shared Representations}{cover}
{\fontsize{21}{26}\selectfont\bfseries\color{ink}Tensor Geometry of Shared Representations:\par}
{\fontsize{19}{24}\selectfont\bfseries\color{ink}Information, Realizability, and Learning\par}
\vspace{4pt}
\noindent{\large\color{ink}Zhongpai Gao\hfill\small\sffamily\href{https://gaozhongpai.github.io/TensorGeometry/}{gaozhongpai.github.io/TensorGeometry/}\par}
\medskip
\textbf{Abstract.}
Two tasks ask for a table of products and its transpose. Either task
alone needs just one channel. How many channels does it take to
answer both when they must use the same arrangement of the inputs?

For independent isotropic vectors in dimension $d$, each reader
uses up to $d^{\alpha+o(1)}$ weighted output patterns and
$d^{\omega+o(1)}$ row-column products. If
$(\alpha-1)_+^2+\omega^2<1$, the best equal-weight squared loss,
normalized by the loss of predicting zero, tends to $1/2$.
Serving just one task is asymptotically optimal. On or above the
boundary suitable widths give exact recovery. For $\alpha+\omega\ge2$
the asymptotic boundary uses external tensor geometry lemmas.
At $(\alpha,\omega)=(1.5,0.7)$, explicit real readers achieve zero
loss at $d=64,256$ and loss below $1/50\,000$ at $d=128$.

What changes when the learner must infer the signs of the answers?
For scalable real predictions, a training message weights each task
by its squared posterior confidence. With independent fair signs
on the two orders, the optimal training losses recover the gain
curve at fixed widths. A separate one-step example shows how
identical feature tests can lead to opposite training decisions.
\medskip

\section[The question]{What does sharing cost?}\label{sec:intro}
A video model can keep just one of two frames. Each frame shows a card,
independently red or blue with equal probability. One classifier must name
the first color and another the second. The model must select a frame
\emph{before} seeing the video.
\par If each classifier gets its own choice, both are always right. The best
mean error is $I^*=0$. With a shared choice, one classifier sees its answer
and the other can only guess. Even the best model has mean error
$E^*=(0+1/2)/2=1/4$. Sharing costs $\Gamma=E^*-I^*=1/4$.
\par We now let two prediction heads see \emph{all} the features. At address
$(i,j)$ one must predict $x_i y_j$ and the other $x_j y_i$. The heads can
learn different coefficients but must place each address in the same output
cell. With limited connections, how much can this shared layout cost?
\lead{Two steps.}
\hyperref[th:pair]{\textbf{Theorem 10}} tells us which tasks a
single arrangement can serve, for any given task weights.
\hyperref[th:profile]{\textbf{Theorem 15}} tells us which weights
to use after each training message. On page~\pageref{sec:conclusion}
we use both to decide when extra width is worth buying.

\smallskip
{\small\bfseries\hyperref[sec:map]{Contents and proofs}\hfill
\hyperref[sec:toy]{Four cells}\hfill
\hyperref[sec:threeintro]{Three tasks}\hfill
\hyperref[sec:training]{Learning}}
\clearpage
\phantomsection\label{sec:map}
\pdfbookmark[1]{Contents and proof guide}{readerindex}
\stephead{Contents and proof guide}
Read the left column for the argument and the right for proofs.
A and B are the main theorems. For a numerical example of the gap
between a finite table and the limit, start with Section 3A.
Results 17--25 are in the supplement.
\begin{center}\small
\begin{tabularx}{\linewidth}{@{}YrYr@{}}
\toprule
Main argument & p. & Proofs and extensions & p.\\
\midrule
\hyperref[sec:intro]{1. The question}&\pageref{sec:intro}&
\hyperref[sec:risk]{A. Risk and information}&\pageref{sec:risk}\\
\hyperref[sec:toy]{2. Two kinds of predictor}&\pageref{sec:toy}&
\hyperref[sec:route]{B. Products alone, 1--4}&\pageref{sec:route}\\
\hyperref[sec:overview]{3. Two orders, one layout}&\pageref{sec:overview}&
\hyperref[sec:learn]{C. Sign budgets, 5--8}&\pageref{sec:learn}\\
\hyperref[sec:finitegeometry]{3A. Finite recovery}&\pageref{sec:finitegeometry}&
\hyperref[sec:finitewalsh]{H.4--H.10. Finite recovery proofs}&\pageref{sec:finitewalsh}\\
\hyperref[sec:threeintro]{4. A conflict among three}&\pageref{sec:threeintro}&
\hyperref[sec:bridge]{D. Two routes, 9}&\pageref{sec:bridge}\\
\hyperref[sec:fair]{5. Sharing the loss}&\pageref{sec:fair}&
\hyperref[sec:jointfit]{E. Widths, M and 10}&\pageref{sec:jointfit}\\
\hyperref[sec:training]{6. Learning a sign}&\pageref{sec:training}&
\hyperref[sec:pricefields]{F. Joint gains, 10A--G}&\pageref{sec:pricefields}\\
\hyperref[sec:profileintro]{7. What a curve tells us}&\pageref{sec:profileintro}&
\hyperref[sec:transferlaw]{G. Learning, 11--15}&\pageref{sec:transferlaw}\\
\hyperref[sec:conclusion]{8. A budget decision}&\pageref{sec:conclusion}&
\hyperref[sec:thin]{H. Exact width, 16}&\pageref{sec:thin}\\
\hyperref[sec:angleintro]{How much can the targets change?}&\pageref{sec:angleintro}&
\hyperref[sec:stable]{I. Stability and capacity}&\pageref{sec:stable}\\
\hyperref[sec:horizonloss]{Which features should we buy?}&\pageref{sec:horizonloss}&
\hyperref[sec:horizon]{J. Finite training}&\pageref{sec:horizon}\\
\midrule
\hyperref[sec:end]{Reproducing the checks}&\pageref{sec:end}&
\hyperref[sec:refs]{References}&\pageref{sec:refs}\\
\bottomrule
\end{tabularx}
\end{center}
\lead{Two main theorems.}
\begin{center}\small
\begin{tabularx}{\linewidth}{@{}lYlr@{}}
\toprule
& Read first & Full statement & Page\\
\midrule
A & \hyperref[sec:overview]{One layout for two orders} &
\hyperref[th:pair]{Theorem 10} & \pageref{th:pair}\\
B & \hyperref[sec:training]{Choosing after training} &
\hyperref[th:profile]{Theorem 15} & \pageref{th:profile}\\
\bottomrule
\end{tabularx}
\end{center}
\begin{center}\small
\begin{tabularx}{\linewidth}{@{}>{\raggedright\arraybackslash}p{.22\linewidth}Y@{}}
\toprule
Question & Argument\\
\midrule
Which tasks fit? &
\hyperref[sec:reader]{Counting cells} and
\hyperref[sec:elementary]{matrix rank} give Theorem M.
The \hyperref[th:pair]{interval test} turns a pairwise bound into a
weighted bound for two orders. With more fields use
\hyperref[sec:entropysplit]{one entropy allocation} and
\hyperref[eq:allocation]{the field bound (A)}.\\
Who loses? &
(A) bounds weighted averages.
\hyperref[price:A]{10A} constructs a single table and
\hyperref[price:B]{10B} minimizes the worst loss.
\hyperref[price:C]{10C} gives short witnesses,
\hyperref[price:D]{10D} counts them and
\hyperref[price:E]{10E} studies the search.
\hyperref[price:F]{10F} bounds finite costs.
\hyperref[price:G]{10G} keeps the original widths in one family.\\
What changes with training? &
\hyperref[th:profile]{15} values an uncertain sign.
Combine \hyperref[th:jointlaw]{11} with (A) to obtain
\hyperref[eq:signsplit]{the weighted rule (S)}.
\hyperref[sec:recover]{Recovery (R)} is a separate argument at fixed real widths.\\
\bottomrule
\end{tabularx}
\end{center}
\lead{Which conclusions require the external lemmas?}
When every $\alpha_i+\omega_i<2$, the width and allocation results
need no external geometry. Beyond that range the upper bounds on
gain use \hyperref[src:cost]{I}, \hyperref[src:move]{II} and
\hyperref[src:flux]{III} for real predictions or I, II and
\hyperref[src:parity]{IV} for integer predictions. The construction
uses \hyperref[src:crossing]{V}. The $n$-task examples, the
learning identity and the recovery formula stand on their own.

\lead{Two directions.}
Theorem 15 sends task weights to Theorem 10. Section 7 recovers
the gain curve from training losses at fixed widths.
\clearpage
\section[The model]{Two ways to compute four cells}\label{sec:toy}
Let $x,y$ be independent standard Gaussian vectors in $\mathbb R^d$.
At address $(i,j)$ the first task asks for $x_i y_j$ and the second
asks for $x_j y_i$. For $d=2$ the two requests, in one ordering, are
\[
 \begin{pmatrix}x_1y_1 & x_2y_1\\x_1y_2 & x_2y_2\end{pmatrix}
 \qquad\text{and}\qquad
 \begin{pmatrix}x_1y_1 & x_1y_2\\x_2y_1 & x_2y_2\end{pmatrix}.
\]
A layout assigns each address to one cell $(k,l)$. Both tasks use
the same bijection. An address names the requested output. A
cell is where the layout puts it. Within that layout each task chooses its own
coefficients and adds terms of two kinds.

\lead{A row and column product.}
Assign a linear function of $y$ to each row and a linear function
of $x$ to each column. Multiply them where they meet. One such
term produces the left table exactly. With $x$ fixed, a row must
vary along a single line as $y$ varies. The first row on the right
can fill the plane if $x_1\ne0$.

No permutation fixes this for both tasks at once. With one term
of this kind, the two entries in a row must share their $y$ index.
For the other task they must also share their original $x$ index.
That would put the same address in two cells.

\lead{A weighted pattern.}
Form a weighted sum of all input products. Multiply this number
by a fixed table of output weights. Such a term can write a single
product into any chosen cell, or contribute to all cells at once.

Allow $U_0$ weighted patterns and $W$ row and column products,
both positive. The prediction at cell $(k,l)$ has the form
\[
 \widehat z_{kl}=\sum_{ij}X_{ij,kl}x_i y_j,\qquad
 X_{ij,kl}=\sum_{u=1}^{U_0} A^u_{ij}B^u_{kl}
               +\sum_{v=1}^{W} C^v_{il}D^v_{jk}.
\]
This four-index array is the tensor in the title. The first sum
has low matrix rank when we group $ij$ against $kl$. The second
has low rank when we group $il$ against $jk$. Neither rank bound
need hold for the sum. The two parts can even cancel large errors
in one another.

In the four-cell example a weighted pattern can repair the
transpose exactly. Start from the left table and add
$(x_1y_2-x_2y_1)\left(\begin{smallmatrix}0&1\\-1&0\end{smallmatrix}\right)$.
The same layout now serves both tasks. In dimension $d$ there
are $\binom d2$ such exchanges.

The loss is the expected sum of squared errors over the cells, divided
by $d^2$. Predicting zero costs one. In the example, a weighted
pattern repairs the mismatch. How many such repairs will a large
table need, even if we choose the best possible arrangement?

\clearpage
\topic{Notation and decisions}{What is shared, and what can change?}\label{sec:notation}
A task specifies a desired product at each address. A layout $\pi$
sends addresses to cells. A reader is the formula a task uses to
predict the outputs in those cells. Each of the two sums on the previous page is a route.
The layout is shared. The coefficients are private. We compare readers with the same budgets
whether they act alone or together.

\begin{center}\small
\begin{tabularx}{\linewidth}{@{}lY@{}}
\toprule
Symbol & Meaning throughout the main argument\\
\midrule
$i,j$ and $k,l$ & Input indices and output row and column, respectively.\\
$P,SP$ & Coefficient arrays of the table and its transpose at the same $\pi$. The swap $S$ exchanges $i,j$.\\
$U_0,W$ & Numbers of weighted patterns and row and column products per task. Both are positive unless stated otherwise.\\
$\alpha,\omega$ & Growth exponents for $U_0,W$ as $d$ increases.\\
$g_t(\pi),w_t$ & Gain of task $t$ with known answer sign and full inputs, and its probability in a weighted mean.\\
$E^*,I^*,\Gamma$ & Best shared loss, private baseline and their difference.\\
$r_t,S(u)$ & Minimum fraction required by task $t$ and tasks served by split $u$. For many fields a vector $z$ replaces $u$.\\
$T,B,K$ & Sign queries, retained bits and visible input coordinates.\\
$U,\mu_t,b_t$ & Stored message, posterior mean of sign $S_t$ and confidence $b_t=|\mu_t|$.\\
$H_{\rm gain}$ & Weighted gain at fixed real widths (Section 7). Appendix G abbreviates this curve to $h$.\\
\bottomrule
\end{tabularx}
\end{center}

\lead{The cost of one decision.}
Let $R_t(a)$ be task $t$'s loss under shared choice $a$, after
optimizing its private coefficients. For a mean or a maximum $\rho$,
\[
 E_\rho^*=\inf_a\rho((R_t(a))_t),\qquad
 I_\rho^*=\rho((\inf_a R_t(a))_t),\qquad
 \Gamma_\rho=E_\rho^*-I_\rho^*\ge0 .
\]
The private comparison gives every task its own choice at the
same budget. For a known table this gives zero loss. When learning
is allowed, even a private reader may have uncertainty left.

\lead{How to measure gain.}
We need only independent $x,y$ with $\E xx^\top=\E yy^\top=I_d$.
Then $\E[x_i y_j x_{i'} y_{j'}]=\ind_{i=i'}\ind_{j=j'}$.
For target array $Q$ the fraction of loss saved is therefore
\[
 g_Q=1-\inf_A\|Q-A\|_F^2/d^2.
\]
A real reader delivers $A=X$. In the integer model $X$ must have
integer entries. The architecture fixes an integer $q\ge1$.
A reader may deliver $A=X+2^qG$ for any integer array $G$.
The bounds hold uniformly over these moduli. Factors of $X$ may be real.
\clearpage
\section[Two orders]{Can a rearrangement make both tasks easy?}\label{sec:overview}
A reader can always give up and predict zero. One layout lets the
first reader predict perfectly with a single row and column product.
The mean loss for equally likely tasks is therefore at most $1/2$.
The surprise is how long this simple strategy remains nearly optimal
as we add channels to both readers.

\pdfbookmark[2]{Main Theorem A. Shared layouts (10)}{mainresultA}
\lead{\hyperref[th:pair]{Main Theorem A} (equal widths, Theorem 10).}
Take fixed $\alpha,\omega\ge0$ and positive widths
$U_0\le d^{\alpha+o(1)}$, $W\le d^{\omega+o(1)}$. Use the following hypothesis when the exponents sum to at least two.

\lead{Geometric hypothesis (G).}
For the lower bound on loss assume imported Lemmas
\hyperref[src:cost]{I}, \hyperref[src:move]{II} and
\hyperref[src:flux]{III} for real predictions, or I, II and
\hyperref[src:parity]{IV} for integer predictions.
For the general exact construction assume \hyperref[src:crossing]{V}.
\[
 \boxed{\begin{gathered}
 \text{If }\alpha+\omega<2\text{ or (G) holds, then}\\
 (\alpha-1)_+^2+\omega^2<1\quad\Longrightarrow\quad
        \tfrac12-O(d^{-\eta})\le E^*=\Gamma\le\tfrac12 .
 \end{gathered}}
\]
Here $x_+=\max(x,0)$ and $\eta>0$ depends on the exponents.
This holds for \emph{every} choice of widths under these caps.
Under the same hypotheses, on or above the boundary \emph{some} widths within the caps give
exact recovery. At equality the widths may need extra factors $d^{o(1)}$, which
grow more slowly than any positive power of $d$.

\lead{How large is large?}
At $(1.5,0.7)$ the squared terms sum to $0.74$. This case needs (G).
For $U_0\le d^{1.5}$ and $W\le d^{0.7}$, the
\hyperref[sec:certificate]{explicit estimate} gives
$E^*\ge (1-100d^{-\eta})_+/2$ with $\eta=1/1650$ (real)
or $1/1069200$ (integer). Even a guarantee of $1/4$ by this
estimate takes $\log_2 d\ge8/\eta$ as a sufficient condition.
See \hyperref[sec:finitegeometry]{Section 3A} for the same widths at ordinary sizes.

\lead{At fixed widths.}
An exponent leaves room to change the number of channels by a
constant factor. If $W=1$, \hyperref[th:thin]{Theorem 16} gives
the exact minimum common pattern budget $\lceil d(d-1)/4\rceil$.
For a general test see \hyperref[sec:actualwidths]{Appendix E}. At finite sizes \hyperref[th:direct]{Theorem 9} gives, in particular,
\[
 g_P+g_{SP}\le 1+
 \begin{cases}
 (2U_0+8W)/d &\text{for real readers},\\
 2(U_0s^2+Wr^2)/d^2 &\text{for integer readers},
 \end{cases}
\]
where $r,s$ are positive integers with $rs\ge d$ and
$(r-1)^2\ge3d/2$. Take $d=256$, $U_0=16$, $W=4$,
$r=21$, $s=13$. The possible improvement over loss $1/2$
is at most $1/8$ in the real model and $1117/16384$ in the
integer model. The bounds use different arguments.

\clearpage
\topic{Interval test}{Which tasks can use the same layout?}\label{sec:together}
Suppose the programs have different widths. Write the address in
binary for intuition. A split $u$ assigns a fraction $u$ of the
digits of the first input to the column, where the product reader
can check them locally. The transpose gets the complementary
fraction. The least fraction a task needs is
\[
 r_t=\min\{u\in[0,1]:2(1-u)\le
                 \sqrt{(\alpha_t-2u)_+^2+\omega_t^2}\}.
\]
The two sides decrease at rates two and at most two, respectively.
Thus a task accepts an interval, $[r_t,1]$ in the first order
and $[0,1-r_t]$ in the second. Let $S(u)$ contain the tasks that
accept $u$.

\begin{center}
\begin{tikzpicture}[x=7.15cm,y=.82cm,font=\small]
\foreach \t/\pos/\a/\b/\col in {A/2/.63/1/sea,B/1/0/.60/rust,C/0/.25/1/sea}{
  \draw[line,thick] (0,\pos)--(1,\pos);
  \draw[\col,line width=2.7pt] (\a,\pos)--(\b,\pos);
  \fill[\col] (\a,\pos) circle (2.5pt);
  \fill[\col] (\b,\pos) circle (2.5pt);
  \node[anchor=east,ink] at (-.03,\pos) {\textbf{\t}};}
\node[anchor=west,slate] at (1.04,2) {$(1.50,0.70)$};
\node[anchor=west,slate] at (1.04,1) {$(0,1.20)$};
\node[anchor=west,slate] at (1.04,0) {$(0,1.50)$};
\node[above,sea] at (.63,2) {$0.63$};
\node[above,rust] at (.60,1) {$0.60$};
\node[above,sea] at (.25,0) {$0.25$};
\node[below,ink] at (0,-.06) {$0$};
\node[below,ink] at (1,-.06) {$1$};
\node[below,slate] at (.5,-.06) {Fraction $u$};
\end{tikzpicture}
\end{center}
\captionline{Diagram A}{A and C read $P$ and accept splits to the right.
B reads $SP$ and accepts splits to the left. The pairs are width exponents.}
C can join A or B.
A and B miss by $0.03$. Raising B's second exponent to $1.26$
makes all three intervals meet. To check A, for $u\le0.75$ square
both sides of the test. Cancelling $4u^2$ leaves $1.26\le2u$.
For B the test in its own order reads $2(1-u)\le1.20$.
Reversing that interval gives the endpoint $0.60$. The example uses (G).

\lead{\hyperref[th:pair]{Theorem 10, weighted form}.}
Fix a finite list of types (order, exponents and rule), with
arbitrary repetitions. For every $w_t\ge0$ put
$\mathcal W(w)=\max_u\sum_{t\in S(u)}w_t$. For some
$\delta_d=O(d^{-\eta})$, $\eta>0$,
\[
 \mathcal W(w)\le\max_\pi\sum_t w_t g_t(\pi)
                      \le(1+\delta_d)\mathcal W(w).
\]
The upper bound covers every permutation and all admissible
widths. One choice of widths within the exponents lets every
$S(u)$ fit exactly on a layout of its own, giving the lower bound.
If each $\alpha_t+\omega_t<2$, both sides are elementary.
Otherwise assume (G) for the respective bounds.

\lead{How the circle appears.}
For two opposite tasks with the same widths, the intervals meet
exactly when $u=1/2$ passes the test. Substituting that value gives
$1\le(\alpha-1)_+^2+\omega^2$, the boundary on the preceding page.

\lead{Why pairs suffice here.}
The hard estimate bounds the sum of gains for any disjoint pair
of intervals by $1+\delta_d$. For a fixed layout put
$p_t=g_t/(1+\delta_d)$. Draw $v$ uniformly on $[0,1]$.
Keep first-order tasks when $v\le p_t$ and reversed tasks when
$1-v<p_t$. No conflicting pair survives. Intervals that meet
pairwise have a common point. Taking expected weight proves
the upper bound. This draw proves an inequality about a fixed layout.

\clearpage
\topic{A rank proof}{How the same permutation constrains two readers}\label{sec:matrixintro}
The interval picture explains how to build a layout. Why should it
limit a designer who is free to scramble every bit? The key is to
look at both readers at the \emph{same cell} before averaging.

\phantomsection\label{th:matrix}
\pdfbookmark[3]{Theorem M. A finite bound from matrix rank}{theoremM}
\lead{Theorem M.}
For any two opposite requests with positive channel counts
$(U_1,W_1),(U_2,W_2)$, real or integer independently, every
layout satisfies
\[
 g_1+g_2\le 1+12\left(\frac{\max\{U_1W_1,U_2W_2,W_1W_2\}}{d^2}\right)^{1/4}.
\]
No external geometry is used. If $\alpha_t+\omega_t<2$ for each
reader then $r_t=1-\omega_t/2$. Disjoint intervals mean
$\omega_1+\omega_2<2$. These are exactly the three strict exponent
conditions that make this error decay as a power of $d$.

\lead{Count the cells that can collide.}
For a cell with address $(i,j)$ and position $(k,l)$, write
$\deg(i,l)$ for the number of cells with those two labels. Put
\[
 a=\deg(i,l),\quad b=\deg(j,k),\qquad
 a'=\deg(j,l),\quad b'=\deg(i,k).
\]
Fix $l$. Its $d$ addresses occupy distinct places in an $i$ by $j$
grid. Sum the product of row and column degrees over these places.
Extending the sum to the full grid bounds it by $d^2$. Summing over
$l$ gives $\sum aa'\le d^3$. Fixing $i,j,k$ in turn gives the same
bound for $ab',ba',bb'$. Thus the average of $(a+b)(a'+b')$
over all cells is at most $4d$.

\lead{Why the product matters.}
The \hyperref[sec:elementary]{rank proof} maps each reader's
coefficient array into a random matrix. An isolated target entry
costs a unit of squared error unless the matrix has enough rank.
For positive integer parameters $r_t',s_t'$ the rank is at most
$U_t(s_t')^2+W_t(r_t')^2$. The layout-dependent collision terms
are bounded by $x=\min(1,(a+b)/r_1')$ and
$y=\min(1,(a'+b')/r_2')$. Only the excess over one matters.
Since $x+y-1\le xy$, its average is at most $4d/(r_1'r_2')$.
The remaining collision terms are $2d/(r_t's_t')$ per reader.
Balancing these costs against rank gives Theorem M.
The proof uses no independence between the two collision events.

\clearpage
\input{finite_recovery}
\clearpage
\section[Many tasks]{Every pair fits. Can all three fit?}\label{sec:threeintro}
Imagine an address with four fields $a,b,c,e$ of the same length.
A task forms its first input index by joining two fields. Its second
index uses the other two. Each task still uses every product once.
The output cell is $(k,l)$. The product route can compare the
first index with $l$ and the second with $k$ inside its two factors.

\begin{center}
\begin{tabular}{@{}ccccl@{}}
\toprule
Task & First index & Second index & Bits wanted at $l$ & Bits wanted at $k$\\
\midrule
1 & $ab$ & $ce$ & $a,b$ & $c,e$\\
2 & $ac$ & $be$ & $a,c$ & $b,e$\\
3 & $ae$ & $bc$ & $a,e$ & $b,c$\\
\bottomrule
\end{tabular}
\end{center}

Let $d=2^m$ with $m$ a multiple of four. Each field has $m/2$
bits. Allow one weighted pattern and $\sqrt d$ products.

\lead{Serve tasks 1 and 2.}
Put $a$ and the first halves of $b,c$ into $l$. Put $e$ and
the other halves into $k$. For task 1, half of $b$ is on the
wrong side, as is half of $c$. Guess those two half-fields and
check each guess at both ends. This takes $2^{m/4+m/4}=\sqrt d$
products. Task 2 has exactly the same cost. Renaming $b,c,e$
works for any other pair.

\lead{Why can a third task break the agreement?}
Write $z_b$ for the number of bits of $b$ put into $k$, divided
by $m$, and likewise for the other fields. To use the same
construction for all three we would need
\[
    z_a+z_b\le\tfrac14,\qquad z_a+z_c\le\tfrac14,\qquad
    z_a+z_e\le\tfrac14 .
\]
The left sides sum to $1+2z_a$ since $k$ holds $m$ bits.
The right sides sum to $3/4$. This rules out a division of bits.
But a permutation could mix all four fields, and approximate
predictions could still be useful.
\lead{Why the question is still open at this point.}
The counting argument rules out one construction. We have yet to
exclude a permutation that mixes all the bits and answers each task
approximately. The next result closes that gap. With equal weights
the best mean loss tends to $1/3$, even though every pair fits
exactly. This example uses only rank and entropy.

\clearpage
\topic{Allocation}{How to test an arbitrary permutation}\label{sec:allocationintro}
Let $d=2^m$. Divide the $2m$ bits into a fixed set $D$ of fields
of sizes $h_j$, with $h_j/m\to\lambda_j$. Task $t$ uses a set
$A_t$ of fields totaling exactly $m$ bits as its first input index,
and the complement as its second. Write $z_j$ for the fraction
of a row word occupied by field $j$. In the limit the feasible
splits and the tasks served at a split are
\[
 \mathcal Z=\{z:0\le z_j\le\lambda_j,\ \sum_j z_j=1\},\qquad
 S(z)=\{t:\sum_{j\in A_t}z_j\le1-r_t\}.
\]
Each first-index bit in the row must cross from one factor to
the other. The number of second-index bits in the column is the same.
Enumerating the two strings costs a product for each pair of guesses.

\lead{\hyperref[th:many]{Theorem 10, field form (A)}.}
Fix finitely many types $(A_t,\alpha_t,\omega_t,\text{rule})$.
For all nonnegative weights and some $\nu>0$, writing
$\mathcal W_D(w)=\max_z\sum_{t\in S(z)}w_t$, we have
\[
 \mathcal W_D(w)\le\max_\pi\sum_t w_tg_t(\pi)
                       \le(1+O(d^{-\nu}))\mathcal W_D(w).
\]
As before the left side uses a common choice of sufficient widths
and the right side holds for all admissible widths. If any type has $\alpha_t+\omega_t\ge2$, assume (G) for the respective bounds.
For the three tasks above $\mathcal W_D=2/3$ with equal weights.

\lead{The step that makes this a converse.}
A general permutation need not assign bits to rows one by one.
Nevertheless, sample a cell $(K_0,L_0)$ by any law and let $X_J$
be its address fields in $J$. Put $\Delta=2m-H(K_0,L_0)$ in bits.
The \hyperref[sec:entropysplit]{entropy allocation lemma} gives
one vector $0\le y_j\le h_j$ summing to $m$ such that for every $J$,
\[
 y(J)\le H(X_J\mid L_0)+\Delta,\qquad
 h(J)-y(J)\le H(X_J\mid K_0)+\Delta .
\]
Here $y(J),h(J)$ denote sums over $J$. For instance, if at most
four first indices occur in each column of a set containing half
the cells, sample uniformly there. The allowance is one bit,
so $y(A_t)\le 2+1=3$. Crucially the other tasks must use the
\emph{same} vector. The \hyperref[sec:manyproof]{proof of (A)}
applies this estimate on selected sets of cells and bounds the
loss from discarding small sets.

\lead{Why optimizing the layout matters.}
A bound for a prescribed wiring, such as the modular crossing
bound of Feng~\cite[Theorem~14.3]{feng}, leaves room to choose a
different permutation. Our \hyperref[sec:comparison]{argument}
must cover every common permutation. Maaz~\cite{maaz} motivates
the optimization viewpoint. Here \hyperref[price:C]{10C} uses
dual weights to identify a small group of incompatible requests.
The next question is how to distribute the loss among them.

\clearpage
\section[Sharing the loss]{Who bears the loss?}\label{sec:fair}
Return to the three tasks. A table that always serves the first
two gives losses $(0,0,1)$. A lottery over the three pairs gives
each task expected loss $1/3$. But our designer must commit to one
table. The weighted optimum alone cannot tell us whether that
table exists. Adding the midpoint of a segment to its two endpoints
leaves every linear maximum unchanged.

\lead{From a lottery to a table (\hyperref[price:A]{10A}).}
Fix $s$ tasks in the field model. Call $I$ feasible if some $S(z)$
contains it. Let $\mathcal P$ be the convex hull of their indicator
vectors $\ind_I$ and let $G_d(\mathbf c)$ collect the nonnegative vectors
dominated by the gains of a single layout at channel counts $\mathbf c$. For any integer prefix
length ${L_{\rm pre}}\to\infty$ with ${L_{\rm pre}}=o(m)$, one choice $\mathbf c^+$ within the exponents works for every $x\in\mathcal P$:
\[
 \{(x-(s+1)2^{-{L_{\rm pre}}}\ind)_+:x\in\mathcal P\}
       \subseteq G_d(\mathbf c^+),\qquad G_d(\mathbf c)\subseteq (1+O(d^{-\nu}))\mathcal P .
\]
The outer bound applies to every admissible width vector.
As in (A), assume (G) outside the rank range.

\lead{Outer bound.}
Dropping tasks independently makes $\mathcal P$ downward closed
among nonnegative vectors. If a gain vector lay outside the
enlarged polytope, a separating linear functional could be taken
nonnegative by dropping its negative coefficients. This would
contradict (A).

\lead{Construction.}
Write $x$ as a mixture of at most $s+1$ feasible groups by
Carath\'eodory's theorem. For each group choose an exact bit
layout from (A). Make all layouts put the same ${L_{\rm pre}}$ address
bits first in the row by exchanging at most ${L_{\rm pre}}$ pairs of
bits. This changes crossing lengths by $o(m)$, so the exact
constructions still use the allowed exponents.

The $2^{L_{\rm pre}}$ row prefixes now identify the same addresses in
every layout. Give a group of mass $p$ exactly $\lfloor2^{L_{\rm pre}}
p\rfloor$ prefixes. Assign spare rows any compatible prefix layout. Each piece is a bijection onto its rows.
A factor seeing the row can test its prefix in either type of
product. Use zero for unserved tasks and on unused rows.
Rounding loses at most $(s+1)2^{-{L_{\rm pre}}}$ per task.
The general construction allows subpolynomial overhead.
With bit enumeration the \hyperref[sec:rowtags]{extra factor} is at most $2^{2{L_{\rm pre}}}$.

\begin{center}
\begin{tikzpicture}[x=1cm,y=1cm,font=\small]

\foreach \idx/\pfx/\task/\shade in {0/00/1/sea,1/01/1/sea,2/10/1/sea,3/11/2/rust}{
\fill[\shade!12] (2.65*\idx,0) rectangle +(2.57,1.04);
\node[\shade] at (2.65*\idx+1.285,.72) {\texttt{\pfx}};
\node[ink] at (2.65*\idx+1.285,.31) {Task \task};
}
\end{tikzpicture}
\end{center}
\captionline{Diagram B}{With two incompatible tasks, the first two row bits can give one
task three quarters of the table and the other the remaining quarter.
All four pieces belong to the same permutation.}

\phantomsection\label{sec:angleintro}
\lead{How much can the targets change?}
For the two conflicting orders, split the table in half. Each task
has half its squared energy on the part it can read. Let each unit
target turn by up to $15^\circ$ toward its own half. The best
limiting mean error falls from $1/2$ to $1/4$. Even if we choose
both new targets and the layout together, we cannot do better.
See \hyperref[sec:stable]{Appendix I} for the real, full-information
model and the width assumptions.

\clearpage
\topic{Fairness}{When can we keep the original widths?}\label{sec:fairwidth}
\lead{Worst loss (\hyperref[price:B]{10B}).}
If $x_t$ is the probability of serving task $t$, then
$\min_t x_t$ is the service we can promise everyone. The best
worst-task loss at the widths $\mathbf c^+$ of 10A, as $m,{L_{\rm pre}}\to\infty$, tends to
\[
 1-\max_{x\in\mathcal P}\min_t x_t
 =1-\min_{w\in\Delta_s}\mathcal W_D(w)=1-1/\chi_f .
\]
Here $\Delta_s$ is the probability simplex. The first equality is finite minimax. For the second, $\chi_f$ is the least total weight
of feasible groups covering each task with weight at least one.
Normalize such a cover to obtain a mixture, or divide a mixture by
its minimum positive service when all tasks are served.

\lead{A finite schedule.}
At $d=16$ the three tasks in Section~\ref{sec:threeintro} each
have four products. Assign the task to omit using the first three
row bits. The construction in \hyperref[price:G]{10G} makes this
schedule work with exactly that budget.
\begin{center}\small
\setlength{\tabcolsep}{5.8pt}
\begin{tabular}{@{}l*{8}{c}@{}}
\toprule
Row prefix & 000 & 001 & 010 & 011 & 100 & 101 & 110 & 111\\
Task given zero & 3 & 3 & 1 & 2 & 1 & 2 & 1 & 2\\
\bottomrule
\end{tabular}
\end{center}
The losses are $(3/8,3/8,1/4)$. The mean remains $1/3$ and the
worst loss falls from one to $3/8$. Counting rows alone would
leave open whether each reader has enough products to do this.

\lead{A conflict of any size.}
Fix $n\ge3$ and $m$ divisible by $(n-1)^2$. Give each task one
common field of length $m(n-2)/(n-1)$ and its own private field
of length $m/(n-1)$ as first index. Put
$Q=2^{m(n-2)/(n-1)^2}$. With one pattern and $Q^2$ products,
every proper subset fits. The \hyperref[sec:allproper]{sum of the
$n$ allocation inequalities} rules out fitting everyone and gives
limiting mean loss $1/n$ for equal weights.

For the worst loss, 10G splits each private field into a prefix
and a tail. The row carries all prefixes and the omitted task's tail.
Another task can use the vacated column position. Both factors
can locate that position from information they already check.
Distributing omissions over the $Q^n$ prefix tuples gives
\[
   E^*_{\max}\le \lceil Q^n/n\rceil/Q^n\longrightarrow 1/n.
\]
The mean supplies the matching lower limit. This example needs no
extra width and no imported geometry. The general finite bounds
in \hyperref[price:F]{10F} can still be far apart.

\clearpage
\section[Learning a sign]{Which answers are worth learning?}\label{sec:training}
A shared layout determines which tables we can compute. Suppose
the desired answer is now a table or its negative. A task whose
sign is completely unknown gains nothing from a perfect layout.
This changes how we should weight the tasks.

\lead{Order of decisions.}
Draw independent fair signs $S_t$. Before knowing the test task,
a learner queries at most $T$ signs, choosing each query from previous
answers. It stores only a message $U$ of at most $B$ bits. The
message determines one layout. Each reader can use the message
and its own task identity to set coefficients. These are fixed before the input mask is drawn. Its input is a fresh
pair of vectors, independent of training.

The learner may observe $K\le2d$ input coordinates. It fixes the
split before training and samples uniformly without replacement
within each list, independently between lists. Other entries are
zeroed. A balanced split maximizes the probability that a given
product is visible:
\[
 \eta_K=\lfloor K/2\rfloor\lceil K/2\rceil/d^2 .
\]
Averaging the square over the masks multiplies both the mixed
term and the prediction energy by $\eta_K$, since distinct input
products are orthogonal. See \hyperref[eq:identity]{the mask calculation}.

\pdfbookmark[2]{Main Theorem B. Training (15)}{mainresultB}
\lead{\hyperref[th:profile]{Main Theorem B} (Theorem 15). Choosing after training.}
More generally let $Y_t$ be a target of unit mean squared norm,
$Z$ the observed input, and $(Y_t,Z)$ independent of the signs
and training. A decision $p$ permits a class of square-integrable
predictions $v(Z)$ for each task, containing zero and closed under
negation. For confidence $b_t=|\E[S_t\mid U]|$, define
\[
 f_{pt}(b)=\sup_v\{2b\,|\E\ip{Y_t}{v(Z)}|-\E\|v(Z)\|^2\}.
\]
For task probabilities $w_t$ and any allowed family of training
rules $a$ with finite messages, the optimal mean gain is
\[
 \boxed{\quad 1-E^*=\sup_a\E\left[\sup_p\sum_t w_t f_{pt}(b_t)\right].\quad}
\]
Indeed, condition on the message and expand the square. Negating
$v$ lets us use the magnitude of the posterior mean. Each task can
then optimize separately at the chosen $p$. Finitely many messages
allow arbitrarily close choices at every message. The inner
supremum belongs inside the expectation because $p$ can depend on
what was learned.

\clearpage
\topic{The value of confidence}{One message, two different gains}\label{sec:posterior}
Return to the three intervals in Section~\ref{sec:together}.
After a message the learner knows A's sign. For B and C it assigns
probability $3/4$ to the more likely sign. How should it spend its
channels? To answer, consider what a reader can do with half
confidence.

\lead{Real outputs.}
With free rescaling substitute $v=bv'$ in the formula for
$f_{pt}$. For $b>0$ the objective becomes $b^2$ times its value
at confidence one, and at zero the best choice is zero.
Thus a reader with known-sign gain $g_t(\pi)$ saves exactly
$\eta_K b_t^2 g_t(\pi)$.

\lead{Integer outputs.}
For a perfectly served cell the reader may choose zero or the
more likely sign. Its best gain before masking is
$(2b_t-1)_+$. A half-confident sign is a tie. At an arbitrary
layout \hyperref[th:jointlaw]{Theorem 11} bounds the gain by
$\eta_K(2b_t-1)_+g_t(\pi)$, and equality need not hold.

\begin{center}
\begin{tabular}{@{}lccc@{}}
\toprule
Task & Confidence & Real value & Integer value\\
\midrule
A & $1$ & $1$ & $1$\\
B & $1/2$ & $1/4$ & $0$\\
C & $1/2$ & $1/4$ & $0$\\
\bottomrule
\end{tabular}
\end{center}
A and B conflict, but C can join either. Serve A and C. With full
inputs and equal weights the guaranteed mean gain at the constructed
widths is $5/12$ for real outputs and $1/3$ for integer outputs.
These are conditional gains given the message.
For example, query all three signs. Send a particular message
when A is positive and a fair coin selects a positive sign among
B and C (choose B or C first, then test it). Given this message,
the pairs $++,+-,-+$ have probabilities $1/2,1/4,1/4$.

\lead{The bridge from 10 to 15.}
Let $\xi_t=b_t^2$ for real readers and $\xi_t=(2b_t-1)_+$ for integer readers,
and let $V=\sup_a\E\max_u\sum_{t\in S(u)}w_t \xi_t$. Applying
Theorem 10 at these random weights gives \hyperref[eq:signsplit]{(S)}:
\[
 \eta_K V\le1-E^*\le\eta_K(1+\delta_d)V.
\]
Only the lower gain bound requires the constructed widths.
Both sides inherit the geometric conditions of Theorem 10.
The private baseline is $1-\eta_K\sum_t w_t\sup_a\E \xi_t$ when
each task has the same admissible experiments privately.
Holding one experiment fixed answers a different question.

\clearpage
\section[Fixed widths]{One curve for every training budget}\label{sec:profileintro}
Give both orders the same fixed real widths. Take $n$ equally likely tasks in two nonempty groups,
one for each order, with independent fair signs. Write $H_{\rm gain}$ (called $h$ in Appendix G) for the best
weighted gain when signs are known:
\[
 H_{\rm gain}(\theta)=\max_\pi\{g_P+\theta g_{SP}\},\qquad 0\le\theta\le1 .
\]
After each message sum squared confidences within each group.
Call the larger sum $a_+$ and the smaller $a_-$. Exchanging the
orders and applying \hyperref[th:profile]{Theorem 15} gives
\[
 1-E^*=\frac{\eta_K}{n}\max_{\text{query tree, encoder}}
            \E[a_+ H_{\rm gain}(a_-/a_+)] .
\]
Use zero when $a_+=0$. The value of a second group depends on
how much the first group already asks of the layout.

\phantomsection\label{sec:recoverintro}
\lead{Reading the curve backwards.}
With all inputs visible, take $L$ tasks per group and query and
store $L+j$ signs, $0\le j\le L$. If $R_L(j)$ is the optimal mean
loss, \hyperref[eq:backwards]{formula (R)} gives $H_{\rm gain}(j/L)=2(1-R_L(j))$.
Learn one whole group first. The \hyperref[sec:recover]{proof}
shows why no adaptive choice does better.
\begin{center}
\begin{tikzpicture}[x=4.75cm,y=2.65cm,font=\small]
 \foreach \y/\val in {0/0,.5/{1/2},1/1}{
  \draw[line] (0,\y)--(2,\y);
  \node[slate,left] at (0,\y) {$\val$};}
 \draw[ink] (0,1.05)--(0,0)--(2.04,0);
 \foreach \x/\val in {0/0,1/L,2/{2L}}{
  \draw[ink] (\x,0)--(\x,-.025);
  \node[slate,below] at (\x,-.025) {$\val$};}
 \draw[slate,densely dotted] (1,0)--(1,1);
 \draw[ink,very thick] (0,1)--(1,.5);
 \draw[sea,very thick] (1,.5)--(2,0);
 \draw[rust,very thick,dashed] (1,.5)--(2,.5);
 \node[ink] at (.39,.51) {All widths};
 \node[rust] at (1.50,.65) {Below the boundary};
 \node[sea,anchor=west] at (1.53,.30) {Exact layout};
 \fill[ink] (1,.5) circle (2pt);
 \node[slate] at (1,-.28) {Signs queried and stored};
 \node[slate,rotate=90] at (-.25,.52) {Optimal loss};
\end{tikzpicture}
\end{center}
\captionline{Figure 1}{Mean loss against budget. The first $L$ signs
are equally valuable at all widths. The dashed line is the limiting
loss below the boundary. The solid segments are exact.}
A grid of optimal losses accurate to $\epsilon$ gives $H_{\rm gain}$ within
$2\epsilon+1/(4L)$ by \hyperref[sec:grid]{interpolation}.
For just $H_{\rm gain}(1)$ use \eqref{eq:onepoint}. The
\hyperref[sec:separation]{restricted integer example} has identical
curves but trained losses $7/8$ and $79/90$.

\lead{Why choose after the message?}
Take $T=3$ queries and $B=2$ bits. With two signs per group,
query one from each. On agreement store
the second sign of group one, otherwise that of group two. Store
also the group index. Only the stored sign is known. Switching earns
one unit before scaling, versus $H_{\rm gain}(1)/2$ in advance. Optimizing the
\hyperref[sec:slots]{training rule itself} can remove this advantage.

\clearpage
\section[One more channel or one more bit?]{When is extra width worth buying?}\label{sec:conclusion}
Return to the three equally weighted tasks on
page~\pageref{sec:together}. Task C fits with A or B. Tasks A and B
cannot both fit. This is the interval example, distinct from the
three-field example on page~\pageref{sec:threeintro}.
All three can do so if we raise the second width exponent of task B
from $1.20$ to $1.26$. Should we pay for that increase?

\lead{The answer depends on training.}
Give the tasks independent fair signs and show each reader every
input coordinate. Each query reveals one sign. Each stored bit
can preserve a queried sign. Use the widths supplied by Theorem 10 and assume (G).
The table gives the limiting optimal loss as $d$ grows.
\begin{center}
\begin{tikzpicture}[x=9cm,y=.63cm,font=\small]
\foreach \j/\l/\a/\b/\col in {3/A/.63/1/sea,2/B/0/.60/rust,1/{Wider B}/0/.63/sea,0/C/.25/1/sea}{
 \draw[line] (0,\j)--(1,\j);
 \node[left,ink] at (0,\j) {\l};
 \draw[\col,line width=2.5pt] (\a,\j)--(\b,\j);
 \fill[\col] (\a,\j) circle (2pt);
 \fill[\col] (\b,\j) circle (2pt);}
\draw[slate,dashed] (.63,-.35)--(.63,3.28);
\node[above,sea] at (.63,3.25) {$u=0.63$};
\node[left,rust] at (.59,2.41) {$0.60$};
\node[below,slate] at (0,-.12) {$0$};
\node[below,slate] at (1,-.12) {$1$};
\end{tikzpicture}
\end{center}
\captionline{A change of three hundredths}{A and C already accept the
marked split. Only the wider version of B reaches it.}
\begin{center}
\begin{tabular}{@{}lccc@{}}
\toprule
Queries and bits & Original widths & Wider B & Saving\\
\midrule
Two of each & $1/3$ & $1/3$ & $0$\\
Three of each & $1/3$ & $0$ & $1/3$\\
\bottomrule
\end{tabular}
\end{center}
With two queries, learn A and C. Both tasks fit, and the unqueried
sign has conditional mean zero even if the queries are adaptive.
The \hyperref[sec:recover]{query bound} limits the sum of squared confidences to two. Each known-sign gain is at most one. By Theorem 15
the mean gain is therefore at most $2/3$ at either width. With three
queries and three bits, all weights return to their original
values. Theorem 10 then makes the conflict among the three tasks
decisive. The table compares optimal training policies in each cell.

\lead{What should we measure?}
The shared loss alone can hide a change in the cost. For example,
let one slot serve either of two equally weighted tasks. An unserved
task loses one. If both served losses are zero, $E^*=1/2$ and
$I^*=0$. Raise the first served loss to $1/2$. The shared optimum
still serves the second task at loss $1/2$ overall. The private
loss rises to $1/4$, so $\Gamma$ falls from $1/2$ to $1/4$.
Measuring the cost requires a private comparison in the same
experiment.

\clearpage
\topic{Scope and limits}{Which parts of the argument transfer?}
The table above uses three facts. A layout fixes the set of tasks
that can be served together. A message changes how much serving
each task is worth. Finally the learner can choose the layout
after seeing the message. Changing any one of these rules can
change the budget decision.

\lead{Why arbitrary weights matter.}
Suppose two incompatible tasks have equal prior weights. A message
that settles the first sign and leaves the second fair makes the
first task the only one worth serving. Interchanging the biases
makes the second task the better choice. An equal-weight bound alone does
not price either message. The weighted form of Theorem 10 applies
to each, including messages with a zero weight.

\lead{What survives beyond the product table?}
The conditional decision in Theorem 15 needs a specified family
of permitted predictions and a training experiment independent
of the fresh test pair. Its square law uses free rescaling.
For integer outputs the entire response to confidence may matter.
The example on page~\pageref{sec:separation} isolates this effect
for two permitted layouts. It leaves open the unrestricted case.

\lead{How to use a certificate of conflict.}
If the intervals have no common point, the largest left endpoint
and the smallest right endpoint identify a conflicting pair.
In several fields even a triple may be necessary. The prices in
\hyperref[price:C]{10C} certify which requests to inspect.
Finding the best group to keep can still be computationally hard,
as \hyperref[price:E]{10E} shows for the field allocation problem.

\lead{Can short tests predict a long run?}
Suppose we can test individual features before choosing between
two feature sets. After one gradient step, identical tests can hide
a loss difference of $1/4$. The best randomized rule limits regret
to $1/8$. It uses equal probabilities only in the symmetric case.
\hyperref[sec:horizon]{Appendix J} proves both bounds. For longer
runs the questions separate. How uncertain is the value of sharing
(T7)? Which run should we buy anyway (T6)? These questions use
fixed features, outside the product-table model.
\lead{Open questions.}
When can a layout share the loss without extra channels outside
the family of 10G? Which fixed widths suffice on the exponent
boundary? Do the integer readers still need more than the
known-sign curve when all layouts and both routes are available?
For many fields, can a learner with limited memory always pick
a largest compatible group before training?

%% file: finite_recovery.tex
\phantomsection\label{sec:finitegeometry}
\pdfbookmark[1]{3A. Finite-Dimensional Recovery and the Geometry of Cancellation}{finitegeometry}
\markboth{3A\enspace Finite recovery}{}
{\Large\bfseries\color{ink}3A\quad Finite-Dimensional Recovery and the\\[2pt]
\hspace*{2.55em}Geometry of Cancellation\par}
\medskip
At $d=256$, each task asks for $65\,536$ products. Computing one
table perfectly and predicting zeros for the other gives a mean loss
of $1/2$. Can we do better? At the exponents on
page~\pageref{sec:overview}, we can recover both tables exactly.

\lead{The experiment.}
Give both readers the full inputs and the signs. Use real coefficients,
equal weights and the same rule at every dimension,
\[
       U_0=\lfloor d^{3/2}\rfloor,\qquad W=\lfloor d^{7/10}\rfloor .
\]
A private reader can recover its table with one product. Thus $I^*=0$
and the entire shared loss is the price of sharing.

\begin{center}
\begin{tabular}{@{}rccr@{}}
\toprule
$d$ & Patterns allowed & Products allowed & Certified $E^*=\Gamma$\\
\midrule
64  & 512  & 18 & $0$\\
128 & 1448 & 29 & $<1/50\,000$\\
256 & 4096 & 48 & $0$\\
\bottomrule
\end{tabular}
\end{center}
\captionline{One layout for both readers}{The outer rows give exact
solutions. The middle row is an upper bound. It leaves open whether
the optimum there is also zero. All three rows are independent of (G).}

\lead{Why square dimensions help.}
Write each label as two digits from an alphabet of size $q$,
so $d=q^2$. A cell has two labels $(h,a)$ and $(k,b)$. To decide which
address belongs there, keep the high digits $h,k$ and exchange the low
digits $a,b$. Reading the same address in reverse has a useful effect.
\begin{center}
\begin{tikzpicture}[x=1cm,y=.66cm,font=\small]
\node[slate] at (0,1.2) {Cell labels};
\node[slate] at (4,1.2) {First order};
\node[slate] at (8,1.2) {Reversed order};
\foreach \x/\a/\b/\c/\d in {0/h/a/k/b,4/h/b/k/a,8/k/a/h/b}{
\foreach \off/\v/\col in {-.99/\a/sea,-.44/\b/rust,.44/\c/sea,.99/\d/rust}{
\node[draw=\col,fill=\col!6,rounded corners=1.3pt,minimum width=.49cm,
minimum height=.52cm,text=\col] at (\x+\off,0) {$\v$};}}
\draw[-{Stealth},slate] (1.43,0)--(2.57,0);
\draw[-{Stealth},slate] (5.43,0)--(6.57,0);
\node[rust] at (4,-1.1) {Low digits exchanged};
\node[sea] at (8,-1.1) {High digits exchanged};
\end{tikzpicture}
\end{center}
Compare each answer with the cell labels on the left. The first
reader must exchange $a$ and $b$. The second must exchange $h$ and
$k$. Each can leave the other two digits alone. Throughout this
section we name the two cell coordinates in reverse order so that a
product can simply copy a digit along each wire
(\hyperref[sec:finitewalsh]{Appendix~\ref*{sec:finitewalsh}}).

\lead{Pay for a small swap once.}
Suppose exchanging two $q$-valued digits takes $r$ patterns and $w$
products. There are $q^2$ settings of the untouched digits. A pattern
can be copied separately for each setting. A product can carry both
untouched digits through unchanged, so the same $w$ products work
across all settings. The bill per reader is $(q^2r,w)$.
\hyperref[sec:finitepolys]{Appendix~\ref*{sec:finitepolys}} gives
$(r,w)=(8,8)$ for $q=8$ and $(10,46)$ for $q=16$.

\clearpage
\phantomsection\label{sec:finite128}
\pdfbookmark[2]{The 128-label construction}{finite128}
\stephead{What should we exchange when the digits have different sizes?}
At $128=8\cdot16$ the two tasks would inherit different swaps. The
16-label swap above would cost 46 products. We have only 29. To help
the reader with the larger swap, we let the other reader take on
18 small corrections.

Write a label as $(h,a)$, where $h$ has eight values and $a$ runs
from 0 to 15. Keep the high digits fixed. For the low digits use the
following rule on both labels at once.

\begin{center}
\begin{tikzpicture}[x=.232cm,y=.232cm,font=\small]
\fill[sea!12] (0,0) rectangle (16,16);
\fill[rust!25] (0,0) rectangle (1,16);
\fill[rust!25] (0,15) rectangle (16,16);
\fill[rust!25] (1,12) rectangle (4,15);
\foreach \i in {0,...,15}{\fill[slate!26] (\i,15-\i) rectangle ++(1,1);}
\foreach \i in {1,...,15}{\draw[white,line width=.34pt]
  (\i,0)--(\i,16) (0,\i)--(16,\i);}
\draw[line] (0,0) rectangle (16,16);
\foreach \i in {0,3,7,11,15}{
\node[above,slate,font=\scriptsize] at (\i+.5,16) {\i};
\node[left,slate,font=\scriptsize] at (0,15.5-\i) {\i};}
\node[slate] at (8,19) {$b$};
\node[slate] at (-3,8) {$a$};
\foreach \y/\col in {14/rust!25,8/sea!12,2/slate!26}{
\fill[\col] (19,\y) rectangle ++(1.55,1.55);}
\node[anchor=west,align=left] at (21.3,14.6) {\textbf{Keep} if either digit is zero\\or both belong to $\{1,2,3\}$.};
\node[anchor=west,align=left] at (21.3,8.6) {\textbf{Exchange} the remaining\\unequal digits.};
\node[anchor=west,align=left] at (21.3,2.6) {\textbf{Equal digits} stay in place\\under either rule.};
\end{tikzpicture}
\end{center}
\captionline{The common layout}{Each orange pair of mirror cells
removes one exchange. There are 15 pairs involving zero and three more
inside the small square. Applying the rule twice restores every address.}

\lead{What the second reader pays.}
Reversing the first answer swaps the high digits. Among the low digits
it swaps just the 18 orange pairs. What does one such swap cost?
If two cells contain $u$ and $v$, exchanging them preserves $u+v$
and negates $u-v$. So only 18 independent differences change sign.
On each of the other $256-18=238$ directions the high swap needs
one pattern. Allow 64 patterns per changed difference and use
the same 28 products throughout.

\lead{What the first reader saves.}
One set of 29 products handles all 64 high-digit pairs. Give each
pair 22 patterns, then spend the remaining 40 patterns on 40 pairs.
The total is $64\cdot22+40=1448$. Evaluating the resulting rational
coefficients gives a mean loss of $0.000019480916\ldots$.
\begin{center}\small
\begin{tabular}{@{}lrrl@{}}
\toprule
Reader & Patterns & Products & Fit\\
\midrule
First & $64\cdot22+40=1448$ & 29 & Approximate\\
Second & $238+18\cdot64=1390$ & 28 & Exact\\
\bottomrule
\end{tabular}
\end{center}
\hyperref[sec:finiteverify]{Appendix~\ref*{sec:finiteverify}}
gives the exact numerators and two ways to check the calculation.

\clearpage
\phantomsection\label{sec:finitecancel}
\pdfbookmark[2]{How much cancellation is necessary?}{finitecancel}
\stephead{Why changing the layout matters}
One natural rule reads the binary difference of the two labels, then
adds the same binary shift to each. In this rule addition is bitwise
exclusive-or, written $\oplus$. The pairs $(0,5)$ and $(1,4)$ have the
same difference, 5. The new layout keeps the first pair and exchanges
the second. Even a nonlinear shift determined by the difference alone
cannot do both.

The product formula has changed too. In the square examples, a
product term can only send a pair of labels to another pair with
the same binary difference. In the new construction, the pair
$(13,1)$ contributes to $(13,8)$ even though their differences
are 12 and 5. How much can we lose by insisting on the simpler choices?

\lead{A strict comparison.}
Require the common shift to be affine in the difference (a binary
matrix times the difference plus a constant) and each
product sum to be diagonal in the joint basis of differences and
binary frequencies defined in \hyperref[sec:finitewalsh]{Appendix~\ref*{sec:finitewalsh}}.
Leave the patterns unrestricted. At $d=128$ the
\hyperref[sec:finiteseparation]{restricted lower bound} and the
unrestricted construction give
\[
   \underbrace{E^*}_{\text{free layout and products}}
   <\frac1{50\,000}<\frac{11}{16\,384}
   \le\underbrace{E^*_{\rm restricted}}_{\text{both restrictions}} .
\]
Even the best pair under both restrictions loses more than
33 times as much as our example. This comparison does not isolate
the contribution of each change.

\lead{Why a tiny loss still leaves a question.}
The local target is a permutation of 256 coordinates, of Frobenius
norm 16. One fitted route has norm above 750,000. The other must
cancel nearly all of it. We checked their sum with integers before
dividing by the common denominator. Ordinary floating-point
subtraction alone would give little assurance about the residual.

Two different phenomena could give zero infimum. A fixed pair of
formulas might recover every entry. Alternatively, a sequence of
formulas might approach the target while both routes grow without
bound. \hyperref[sec:finitejets]{Appendix~\ref*{sec:finitejets}}
gives an exact test at each proposed order of growth and an example
where only a limit succeeds. Neither possibility is settled at 128.
A strictly positive optimum also remains possible.

\lead{Returning to Theorem 10.}
At these exponents, (G) implies that the optimal loss tends to $1/2$.
The examples show how misleading that limit can be at a particular
width. They also illustrate a constraint that will matter for three
tasks. Once we choose a layout, every reader must live with the
same exchanges.

%% file: framework.tex
\partpage{The cost of sharing}{Shared risk and the private comparison}\label{sec:risk}
A video system can save the same frames for every question or
share a rule that selects different frames for different questions.
The two systems face different constraints. To compare them we
must say what each task can still choose on its own.

Fix a data distribution, $m$ tasks and a budget $\B$. Let
$\A(\B)$ be a nonempty set of allowed decisions, called actions.
An action $a$ specifies everything shared, including any training
rule and randomness. Write $R_v(a)$ for task $v$'s expected loss
(its \emph{risk}) and $R(a)=(R_1(a),\ldots,R_m(a))$. All losses
are finite and nonnegative. We can optimize a task's remaining
choices inside $R_v$ only if they can be made independently. A
limit on the total memory for all tasks belongs in $\A(\B)$.

Give each task the full budget separately. Its best risk is
$r_v=\inf_{a\in\A(\B)}R_v(a)$. Different entries of $r$ can
come from different actions. Let $\rho$ combine the losses into a
real number, such as their mean or maximum. We require that raising
one loss cannot lower $\rho$. Define
\begin{equation}\label{eq:price}
 \boxed{\quad E_\rho^*=\inf_{a\in\A(\B)}\rho(R(a)),\qquad
 I_\rho^*=\rho(r),\qquad \Gamma_\rho=E_\rho^*-I_\rho^*.\quad}
\end{equation}
In $E_\rho^*$ the tasks choose together. In $I_\rho^*$ each task
chooses separately. Since $R(a)\ge r$ entry by entry, the cost
$\Gamma_\rho$ is nonnegative. The infima allow improving sequences
when no best action exists. We call $I_\rho^*$ the \emph{private
baseline} and drop $\rho$ when the choice is clear.

We say that tolerances $\tau_1,\ldots,\tau_m$ are \emph{jointly
realizable} if one action meets all of them, that is,
\[
 \bigcap_{v=1}^m\{a\in\A(\B):R_v(a)\le\tau_v\}\ne\varnothing.
\]
Each set can be nonempty while their intersection is empty,
as for the two tables in Section~\ref{sec:toy} at zero error when
only a single row and column product is allowed.

For a weighted mean $\rho(x)=w^\top x$ with all $w_v>0$
and $\sum_v w_v=1$, every action satisfies
\[
 (\min_v w_v)\max_v(R_v(a)-r_v)
 \ \le\ \sum_v w_v(R_v(a)-r_v)
 \ \le\ \max_v(R_v(a)-r_v).
\]
The middle expression has infimum $\Gamma_w$. Hence $\Gamma_w=0$
exactly when a single sequence of actions approaches every
individual optimum. A task with zero weight escapes this test.

The maximum can also hide a conflict. Suppose the only available
loss vectors are $(1,1)$ and $(2,0)$. The separate optima are
$(1,0)$. Both the joint and private worst losses are one, so the
gap is zero. With equal weights the joint risk is one and the
private baseline is $1/2$, giving a gap of $1/2$.

\topic{Comparing models}{What weighted averages can tell us}\label{sec:support}
Weighted objectives are standard in multitask learning
\cite{multiobjective,scalarization}. We hold the data distribution
and individual budgets fixed. This isolates a different effect
from gaining samples through sharing \cite{benefit,transfer} or
dividing a fixed total storage budget \cite{orthogonal}.

To compare two models over all weights, express each loss as an
excess over that task's private optimum. For model $A$ form the set
\[
 \mathcal U_A=\operatorname{cl}\bigl(
 \conv\{R_A(a)-r_A:a\in\A_A\}+\R_+^m\bigr).
\]
The convex hull permits mixtures of loss vectors. Adding $\R_+^m$
includes all looser tolerances. Closure includes limits. None of
these operations lowers the infimum of a nonnegative linear
functional. Thus $\inf_{z\in\mathcal U_A}w^\top z=\Gamma_{A,w}$.
This is the upper image used in vector optimization \cite{upper}.
With $\ind$ the vector of ones, for $\delta\ge0$,
\begin{equation}\label{eq:upper}
 \Gamma_{A,w}\le\Gamma_{B,w}+\delta\ \text{for all weights }w
 \quad\Longleftrightarrow\quad
 \mathcal U_B+\delta\ind\subseteq\mathcal U_A .
\end{equation}
Inclusion implies the inequality by taking infima on the two sets
and using $w^\top\ind=1$. Conversely, suppose a point $b+\delta\ind$
of the left-hand set in the inclusion lies outside $\mathcal U_A$.
Strict separation of a point from a closed convex set supplies a
nonzero vector $v$ such that
\[
 v^\top(b+\delta\ind)<\inf_{z\in\mathcal U_A}v^\top z.
\]
A negative coordinate of $v$ would make the right side $-\infty$
along a positive coordinate ray. Divide $v$ by the sum of its entries
to get a probability vector $w$. Since $w^\top b\ge\Gamma_{B,w}$,
this contradicts the inequality. Thus weights determine the
tradeoffs after allowing mixtures. For instance, consider the losses
$(0,1),(1,0)$ and $(2/3,2/3)$. No single choice dominates the third,
but the equal mixture of the first two does. The third choice is
therefore missed by every optimum with nonnegative weights summing
to one.

\lead{Two-sided comparison.}\label{sec:transfer}
A simpler model may be easier to evaluate. Suppose every action
in the original model has a substitute with loss vector
$q\le R+\ell$, and conversely every substitute has an action with
$R\le q+u$. The allowances $\ell,u\ge0$ are fixed vectors.
Assume also that $\rho(0)=0$ and $\rho(x+y)\le\rho(x)+\rho(y)$.
Then
\[
 -\rho(\ell)\le E_\rho^*-E_{q,\rho}^*\le\rho(u),\qquad
 |\Gamma_\rho-\Gamma_{q,\rho}|\le\rho(\ell)+\rho(u).
\]
Indeed $\rho(q)\le\rho(R)+\rho(\ell)$ for the same substitute
across all tasks. Taking infima in each direction gives the first
interval. The coordinate inequalities give $r_q\le r+\ell$ and
$r\le r_q+u$, so the private difference lies in the same interval.
Subtracting gives the second bound. Choosing a different
substitute for each task would invalidate the first comparison.

Both terms matter. For losses $(2,2),(1,5),(5,1)$ raise each
entry of the first pair by $s$ and lower both ones by $t$, where
$0\le s,t\le1/2$. For either the mean or maximum, $E^*$ rises by
$s$ and $I^*$ falls by $t$. Thus the gap grows by $s+t$.
In general $E^*\in[L,U]$ and $I^*\in[l,u_0]$ imply
\[
 \max(0,L-u_0)\le \Gamma\le U-l.
\]

\topic{A common sensor}{One sensor can be optimal for every task}\label{sec:obs}
In the product example, sharing the input measurements can be
free even when sharing the output layout is costly. Let $x,y\in\R^d$
be independent standard Gaussian vectors. A sensor records $k$
linear measurements of $(x,y)$. Each task predicts all $N=d^2$
products in its own order and may use any measurable function of
the readings. We call this function the \emph{reader}.

\lead{An exact benchmark.}
The table has expected squared norm $N$. For $0\le k\le2d$
the greatest fraction of squared error saved over predicting zero is
\begin{equation}\label{eq:obs}
 H(k)=\frac{k^2+\min\{k,2d-k\}}{4d^2}.
\end{equation}
The same sensor works for every permutation. Consequently the cost
of sharing this sensor is zero. The risk is $1-H(k)$, which can be
close to one. At $k=1$ the mixed reading $(x_1+y_1)/\sqrt2$ already
helps, while a single coordinate conveys no product in conditional mean.

\lead{Proof.}
If the sensor returns $L(x,y)$, the reader can reconstruct every
linear functional in the row space of $L$, including the projection
onto that space. Conversely the projection determines the readings.
Dependent rows cannot help, and extra measurements can be ignored.
We can therefore take a $k$-dimensional row space and write its
orthogonal projector in blocks as
$P=\left(\begin{smallmatrix}A&C\\ C^\top&D\end{smallmatrix}\right)$.
The observed component $(\hat x,\hat y)=P(x,y)$ and hidden component
are jointly Gaussian with covariances $P$ and $I-P$. Their cross
covariance is $P(I-P)=0$, so the two components are independent.
The hidden pair has mean zero and cross covariance $-C$. Expanding
the product of observed and hidden parts therefore gives
\[
 \E[x_i y_j\mid P(x,y)]=\hat x_i\hat y_j-C_{ij}.
\]
Subtracting $C_{ij}$ matters. For $k=1$ and a measured sum
$s=(x_1+y_1)/\sqrt2$, the best estimate of $x_1y_1$ is $(s^2-1)/2$.
Its mean is zero, as it must be. Squared error is minimized by the
conditional mean because its residual is orthogonal to every
square-integrable function of the observations.

The energy captured by a prediction is its second moment. Here it
equals its variance, $A_{ii}D_{jj}+C_{ij}^2$.
Indeed for standard normals with correlation $\rho$, writing the second
as $\rho$ times the first plus independent noise gives product variance
$1+\rho^2$. Scaling proves the formula, including zero variance by
continuity.

Summing gives $a(k-a)+\norm C_F^2$, with $a=\tr A$. The first term
is at most $k^2/4$. Since $CC^\top=A-A^2$, all squared singular values
of $C$ are at most $1/4$. As a block of both $P$ and $-(I-P)$,
$C$ has rank at most $\min(k,2d-k)$. For $k\le d$ measure the first
$k$ pairwise sums divided by $\sqrt 2$. For $k>d$ measure the
orthogonal complement of the corresponding $2d-k$ sums. In the first
construction each observed pair contributes $1/2$ to $\tr A$ and
$1/4$ to $\norm C_F^2$. Taking the complement replaces $A$ by $I-A$
and $C$ by $-C$. Thus both constructions have $\tr A=k/2$ and
$\norm C_F^2=\min(k,2d-k)/4$. Dividing by $N$ proves~\eqref{eq:obs}.\proofdone

\room{8\baselineskip}
\lead{Measuring individual coordinates.}
For $d=2$, equation~\eqref{eq:obs} gives $0,1/8,3/8,5/8,1$
at successive budgets. If instead we see $k_x$ coordinates of
$x$ and $k_y$ of $y$, the fraction is only $k_x k_y/d^2$.
Independence sets the conditional mean of every other product to
zero. Section~\ref{sec:learn} uses this second observation model.
In either case the sensor reduces dimension \cite{dimension}
and an unrestricted reader can reorder the outputs freely.

\topic{Information and fitting}{Information loss and prediction error}\label{sec:fit}
Let $H$ denote the evidence visible to a reader and $Y$ its target.
For a predictor $g$ and $\mu=\E[Y\mid H]$, expand
$Y-g=(Y-\mu)+(\mu-g)$. The cross term vanishes after conditioning
on $H$. Thus, for square-integrable predictions \cite{predictor},
\[
 \E\norm{Y-g(H)}^2=\underbrace{\E\norm{Y-\mu}^2}_{D}+
                    \underbrace{\E\norm{\mu-g(H)}^2}_{F}.
\]
The first term measures uncertainty left by the observations.
The second measures how well the predictor uses them. With a
discrete answer and logarithmic loss, adding and subtracting the
logarithm of the true conditional probability instead gives
conditional entropy and the expected Kullback--Leibler (KL)
divergence \cite{log}. The latter is the extra loss from reporting
a different probability distribution.

Both terms can depend on the same choice. Write
$e_w(L)=\inf_a\sum_v w_v L_v(a)$ and $e_v(L)=\inf_a L_v(a)$.
For $j=w$ or a task $v$ put
\[
 g_j=e_j(D+F)-e_j(D)-e_j(F)\ge0.
\]
The inequality holds because optimizing the two terms separately
relaxes the requirement of a common action. Substituting the three
optima into~\eqref{eq:price} and collecting gives
\begin{equation}\label{eq:ledger}
 \Gamma_w(D+F)=\Gamma_w(D)+\Gamma_w(F)+g_w-\sum_v w_vg_v .
\end{equation}
The last two terms have no fixed ordering. For equal weights and two actions take $D$ with rows $(0,0),(1,0)$
and $F$ with $(0,1),(0,0)$. Each task can minimize both losses
together, so $g_1=g_2=0$. The two weighted terms prefer opposite
actions, so $g_w=1/2$. If $D$ has rows $(0,1),(1,0)$ and $F$ reverses
them, both weighted sums are constant and $g_w=0$. Each private task
must now pay one, giving $g_1=g_2=1$. The correction in the two
examples is $1/2$ and $-1$, respectively.

A feature that reveals more information may be harder to use.
We now give every task the full input and isolate the restriction
on how it can compute the output.

%% file: layouts.tex
\partpage{Shared output layouts}{What the product route can do alone}\label{sec:route}
Each product has two labels. Its \emph{address} says where a task
requests it in the answer. Its \emph{cell} says where the model
computes it in a square grid. The layout assigns addresses to cells.
Changing the layout moves the same address for every task, even
if the tasks request different products there.

Write $[d]=\{1,\ldots,d\}$. A task assigns the $N=d^2$ products
to addresses by a bijection $\lambda:[d]^2\to\mathcal D$. The
shared layout is a bijection $\pi:\mathcal D\to[d]^2$. At cell
$(k,l)$ the target and prediction are respectively
\begin{equation}\label{eq:target}
 \sum_{ij} P_{ij,kl} x_i y_j,\qquad \sum_{ij} X_{ij,kl}x_i y_j,
 \qquad P_{ij,kl}=\ind_{\pi(\lambda(i,j))=(k,l)} .
\end{equation}
Throughout the product experiment, $\norm A_F^2$ is the sum of
squares of all entries, regardless of grouping. Independence of
the two lists and identity second moments give
\[
 \E[(x_i y_j)(x_{i'}y_{j'})]
 =\E[x_ix_{i'}]\E[y_jy_{j'}]=\ind_{i=i'}\ind_{j=j'}.
\]
All cross terms between distinct products vanish. Squaring the
difference in~\eqref{eq:target}, summing over cells and dividing
by $N$ gives loss $\norm{P-X}_F^2/N$. This step needs only the
stated second moments and independence.

\lead{Two types of channel.}
The first route computes a single weighted sum of products
$\sum_{ij} A_{ij}x_i y_j$ and multiplies it by an output pattern
$B_{kl}$. The second forms one linear function of $x$ per column
and one of $y$ per row, then multiplies the two numbers in each cell.
With $W$ copies the respective coefficient arrays are
\begin{equation}\label{eq:route}
 \text{first}\quad X_{ij,kl}=\sum_{\nu=1}^W A^\nu_{ij}B^\nu_{kl},
 \qquad
 \text{second}\quad X_{ij,kl}=\sum_{\nu=1}^W C^\nu_{il}D^\nu_{jk}.
\end{equation}
\begin{center}
\begin{tikzpicture}[x=1cm,y=1cm,font=\small,
 terminal/.style={circle,draw=ink,fill=white,inner sep=2pt,minimum size=16pt}]
 \foreach \shift/\name in {0/First route,4.3/Second route,8.6/Identity target}{
  \begin{scope}[xshift=\shift cm]
  \node[ink,font=\footnotesize\sffamily\bfseries] at (1.04,1.97) {\name};
  \ifdim\shift pt=0pt
    \draw[sea,very thick] (0,1.24)--(2.08,1.24) (0,0)--(2.08,0);
  \else
    \ifdim\shift pt<8pt
     \draw[sea,very thick] (0,1.24)--(2.08,0);
     \draw[sea,very thick,preaction={draw=white,line width=4pt}] (2.08,1.24)--(0,0);
    \else
     \draw[rust,very thick,dashed] (0,1.24)--(0,0) (2.08,1.24)--(2.08,0);
    \fi
  \fi
  \foreach \x/\y/\z in {0/1.24/i,2.08/1.24/j,0/0/k,2.08/0/l}{
    \node[terminal] at (\x,\y) {$\z$};}
  \end{scope}}
\end{tikzpicture}
\end{center}
\captionline{Figure 2}{A solid line joins indices used in the same
factor. The identity arrangement (right) requires $i=k$ and $j=l$.
Neither channel pairs those indices directly.}

A \emph{cut} is a choice of row and column indices for viewing
the array as a matrix. On the cut $il\mid jk$, list $C_{il}$ as a
column and $D_{jk}$ as a row. Their product has rank at most one.
Rank counts independent columns. Adding $W$ such products
gives rank at most $W$. Conversely, every
matrix of rank at most $W$ gives $W$ channels by reshaping its
factors. The first route has the same property on $ij\mid kl$.

\room{10\baselineskip}
\lead{The gain from a fixed layout.}
Start with the row and column products alone (the second route).
Write $A_{il,jk}=P_{ij,kl}$. The \emph{gain} is the fraction of
squared error saved over predicting zero, or one minus the best
normalized loss. The singular value decomposition (SVD) gives
\begin{equation}\label{eq:gain}
 g(\pi,W)=N^{-1}\sum_{\nu\le W}\sigma_\nu(A)^2 .
\end{equation}
Here $\sigma_j(A)$ is the square root of the $j$th largest
eigenvalue of $A^\top A$, with zeros added as necessary. Its
square measures how much of the table lies along a corresponding
unit eigenvector. The top singular value is the operator norm.

To prove the formula, fix a candidate row space with orthogonal
projector $Q$ of rank at most $W$. The best fit to each row is
its projection. In an orthonormal basis $v_j$ of right singular
vectors, the sum of squares captured by this fit is
\[
 \norm{AQ}_F^2=\tr(QA^\top A)=\sum_j \sigma_j(A)^2
                     \underbrace{v_j^\top Qv_j}_{\in[0,1]}.
\]
Here $\tr$ adds the diagonal entries. The weights sum to
$\tr Q\le W$. Moving weight to a larger singular
value can only increase this sum. The leading right singular vectors
achieve the bound \cite{eckart}. Finally $\norm A_F^2=N$ because the
permutation has one unit entry for each target product. This explains
the normalization in~\eqref{eq:gain}.

In the example in Section~\ref{sec:toy}, the left request has one nonzero
singular value $2$ on the second cut. The right request has four
singular values $1$. With one channel their errors on the displayed
layout are $0$ and $3/4$, respectively. The challenge is to bound
what happens after \emph{any} rearrangement.

The cut is part of the architecture \cite{pooling}. Allowing a sum
of the two routes gives a different rank problem \cite[Lemma~3.5]{rossman}.
We start with the second route. We will indicate when both are allowed.

\topic{One layout for many tasks}{When tasks group products differently}\label{sec:layout}
Each task $t$ has its own order $\lambda_t$ and its own $W\ge1$
channels of the second type. The layout $\pi$ is common to all.
All inputs are visible, and the channel sum is the final output.
If task $t$ could choose its layout, it would place $x_i y_j$ at
$(j,i)$ and solve the task with one channel. Hence $I^*=0$.

We measure how often two tasks place products with the same
first index at overlapping addresses.

Write $L_{ti}=\{\lambda_t(i,j):1\le j\le d\}$. Suppose any two rows
from different tasks meet in at most $h$ addresses. Use normalized
squared error as in~\eqref{eq:target}. Let $w_t$ be probability weights,
$w_*=\max_t w_t$ and $q=W\sqrt{h/d}$.

\result{th:layout}{Theorem}{The cost of a common layout}
For any finite family of at least two tasks,
\begin{equation}\label{eq:many}
 \boxed{(1-w_*)(1-q)_+\ \le\ \Gamma_w=E_w^*\ \le\ 1-w_* .}
\end{equation}
Here $(a)_+=\max(0,a)$. Thus $W^2 h=o(d)$ forces the gap to
approach $1-w_*$ uniformly. With at least two positive weights, exact joint
recovery requires $W^2h\ge d$.

\lead{Proof.}
The key step is to replace a matrix approximation by a count.
Fix the layout. Denote by $C_l$ the $d$ addresses with second
coordinate $l$. In the target matrix of task $t$, the rows $(i,l)$
at fixed $l$ have disjoint supports in $(j,k)$, since output $(k,l)$
calls for only one product. Their squared norms are the counts
$\abs{C_l\cap L_{ti}}$. Any fit restricted to this block still has
rank at most $W$. Its reduction in squared error from zero is at
most the sum of the $W$ largest counts \cite{eckart}, or all if fewer.

Mark the addresses from these rows inside each $C_l$. The optimal
retained fraction $g_t$ cannot exceed the marked proportion $p_t$.
We have actually allowed a more flexible model in this step.
Each block can use a different row space. A genuine width-$W$
matrix must use one row space across all blocks, so it cannot
capture more energy than this calculation allows.

Within one block a task marks pieces of at most $W$ rows. Two
tasks thus have at most $W^2$ pairs of marked rows to compare.
Each pair shares at most $h$ addresses. Across the $d$ blocks the
fraction marked by both tasks is at most
$dW^2h/d^2=q^2$.

\lead{From sets to weights.}
We use the second moment argument behind Johnson's bound
\cite[Theorem~5.3]{indexability}. Assume $q<1$. For any $r\ge1$
tasks let $X$ count how many mark a uniform address. If
$y=\E X=\sum p_t$ over these tasks, then
\[
 y(y-1)\le\E[X(X-1)]\le r(r-1)q^2,
 \qquad y\le 1+(r-1)q .
\]
Indeed, at $y=1+(r-1)q$ the left side exceeds the right side by
$(r-1)q(1-q)\ge0$ and increases thereafter.
Apply this inequality just to the $r$ tasks with $p_t>q$ and
subtract $rq$. We obtain $\sum_t(p_t-q)_+\le1-q$, which also holds
if no task qualifies. Therefore
\[
 \sum_t w_tg_t\le \sum_t w_tp_t
 \le q+\sum_t w_t(p_t-q)_+\le q+w_*(1-q).
\]
The lower bound follows, trivially for $q\ge1$. For the upper bound
fit a task of greatest weight exactly and output zero for the rest. \proofdone

\topic{The width threshold}{A family with matching bounds}\label{sec:many}
\result{th:family}{Theorem}{A matching family at every width}
For any prime $m$ and integer $h\ge1$, set $d=m^2h$. There exist $m+1$
equally weighted tasks with maximum row intersection $h$ and
\begin{equation}\label{eq:family}
 \frac{m}{m+1}(1-W/m)_+\le \Gamma=E^*\le(1-W/m)_+ .
\end{equation}
Their minimum width for zero error is $m=\sqrt{d/h}$. For $W<m$ the ratio of the upper and lower bounds is $1+1/m$.
The error at and above the threshold is exactly zero.

\lead{Proof.}
We want many tasks that rarely share an address between rows,
yet each repeats only $m$ column patterns. The two-dimensional grid
over the integers modulo $m$ gives both properties.

Label each index by $(u,a)\in\mathbb F_m^2\times\{1,\ldots,h\}$.
Since $m$ is prime, arithmetic modulo $m$ forms a field. Choose the
$m+1$ directions represented by $v_t=(1,t)^\top$ for $t\in\mathbb F_m$
and $v_\infty=(0,1)^\top$. They give exactly one representative per
line through zero. Here all operations on these labels are in the
field. The matrix of target indicators will still have real entries.
The matrices $D_t=v_tv_t^\top$ have rank one and pairwise differences
of rank two, an instance of a constant-rank code \cite{crc}.
Indeed $\det(D_t-D_s)=-\det[v_t,v_s]^2\ne0$ for $t\ne s$.

Use addresses $(k,l)=((u,a),(z,b))$. At this address task $t$ asks for
\[
             i=(z+D_tu,b),\qquad j=k .
\]
Knowing $j$ recovers $k=(u,a)$, and subtracting $D_tu$ from the
first component of $i$ recovers $z$. The second component gives $b$,
so the rule is bijective. Fix rows $(p,b)$ and $(p',b')$ for two
tasks. An intersection requires $b=b'$ and
\[
               (D_t-D_s)u=p-p',\qquad z=p-D_tu.
\]
The determinant computation gives a unique $u$ and hence $z$.
The $h$ choices of $a$ are free. In Theorem~\ref{th:layout} we
therefore have $q=W/m$ and $1-w_*=m/(m+1)$, as needed.

In this displayed layout only columns with $j=k$ are nonzero on
the cut $il\mid jk$. They depend only on $D_tu$. Each value in the image of $D_t$ has
$m$ preimages $u$ and $h$ choices for $a$. There are $m$ distinct
columns, each repeated $d/m$ times. Each has $d$ ones and their
supports are disjoint. Thus the $m$ nonzero squared singular values
all equal $d^2/m$. Truncating to at most $W$ directions gives the
stated loss for every task. \proofdone

\lead{Twelve tasks.}
At $m=11$, $h=1$ we have $d=121$. With five channels the
optimal loss lies in $[1/2,6/11]$. Searching all $(121^2)!$ layouts
could improve the construction by at most $1/22$. Ten channels
still cannot give zero loss, while eleven suffice.

\lead{Example with four inputs per list.}
For $m=2$, $h=1$, the three directions are $(1,0)$, $(0,1)$
and $(1,1)$. The first shifts by $(u_1,0)$ and the last by
$(u_1+u_2,u_1+u_2)$ modulo two. Each task has two orthogonal
column types. Keeping one loses half the energy in this layout.
Over all layouts the loss is at least $1/3$.

\room{13\baselineskip}
\lead{Adding the first route.}\phantomsection\label{sec:block}
Allow both sums in~\eqref{eq:route}, each of width $W$. Even with
arbitrary cancellation the retained fraction is at most $p_t+W/d$,
using the marks in Section~\ref{sec:layout}. Indeed, at fixed $l$
the $d$ output columns of the second route lie in
$U_l\otimes\R^d$, where $U_l$ spans the $C^\nu_{:l}$. Projection
of the target columns onto this space captures at most the sum of
the $W$ largest counts. In fact the energy is
$\sum_i\abs{C_l\cap L_{ti}}\ip{e_i}{P_{U_l}e_i}$, where $e_i$ are
coordinate vectors. These projector weights lie in $[0,1]$ and sum
to at most $W$.

Project the first-route span away from $U_l\otimes\R^d$. It adds
at most $W$ orthogonal directions, regardless of cancellation between
the two routes. Each unit direction captures at most one unit of
energy across the block because the $d$ target columns are distinct
coordinate vectors. Summing the possible extra $W$ over all $d$
blocks and dividing by $d^2$ gives the allowance $W/d$.

In particular two tasks fitting exactly must have
$d\le hW^2+2W$. Within any block each must mark at least $d-W$
addresses. Their intersection has size at least $d-2W$ and at most
$hW^2$. For $W=m-1$ the deficit is
\[
 d-h(m-1)^2-2(m-1)=h(2m-1)-2(m-1)\ge1.
\] The minimum width for zero error remains $m$ even with both routes.

\topic{Opposite orders}{Two tasks that reverse the input indices}\label{sec:swap}
We can improve the bound when we know how \emph{both} indices
are paired. At address $(i,j)$ the tasks request $x_i y_j$ and
$x_j y_i$. With $P_{ij,kl}=\ind_{\pi(i,j)=(k,l)}$ the matrices are
\[
 A_{il,jk}=P_{ij,kl},\qquad B_{ik,jl}=P_{ij,kl}.
\]
The second task exchanges $i$ and $j$, so its matrix has rows
$jl$ and columns $ik$. Transposing gives $B$ above and preserves
the singular values. Let $e_A,e_B$ be the minimum squared errors
at ranks $a,b$, each divided by the target energy. Each task may
choose its own approximation. Only $P$ has to agree.

\result{th:swap}{Theorem}{The error when the tasks reverse the indices}
Put $z=\sqrt{ab}/d$. Then
\begin{equation}\label{eq:robust}
 e_A+e_B\ge\psi(z),\qquad
 \psi(z)=\tfrac12\big(3-\sqrt{1+8z}\big)_+ .
\end{equation}
In particular exact recovery requires $ab\ge d^2$. The bound holds
for every orthogonal $P$. More generally, for any nonzero real tensor
normalize its Frobenius norm to one and let $\alpha_i,\alpha_j$ be
the squared operator norms on $i\mid jkl$ and $j\mid ikl$. Use
$z=\sqrt{ab\alpha_i\alpha_j}$. For orthogonal tables both are $1/d$,
by summing the row orthogonality identities over the other input.

\lead{Proof.}
If both tasks save most of the error, their two approximations
must be close to the same target. We first show how the different
pairings limit their overlap. Normalize the tensor $T$ to norm
one and write the best rank truncations in the original order as
\[
 F_{ij,kl}=\sum_{p\le a}s_p U^p_{il}V^p_{jk},\qquad
 G_{ij,kl}=\sum_{q\le b}t_q X^q_{ik}Y^q_{jl}.
\]
Within each family, the matrices are orthonormal when treated
as vectors of entries. In a $(p,q)$ term of their inner product, summing over $i$ leaves a matrix on
$(l,k)$ and summing over $j$ leaves a matrix on $(k,l)$. In detail,
\[
 \ip F G=\sum_{p,q,k,l}
   s_p\big((U^p)^\top X^q\big)_{lk}\,
   t_q\big((V^p)^\top Y^q\big)_{kl}.
\]
Apply Cauchy--Schwarz once over \emph{all four} remaining indices.
This places $s_p^2$ in the first sum and $t_q^2$ in the second,
\[
 |\ip F G|^2\le
 \left(\sum_{p,q}s_p^2\norm{(U^p)^\top X^q}_F^2\right)
 \left(\sum_{p,q}t_q^2\norm{(V^p)^\top Y^q}_F^2\right)
 \le b\alpha_i\, a\alpha_j .
\]
Here is the second inequality in detail. Define
$(G_i)_{ii'}=\sum_{jkl}T_{ij,kl}T_{i'j,kl}$. Restore all the singular
vectors in the first expansion. Orthogonality of the $V^p$ eliminates
cross terms and gives
\[
 \sum_{p\le a}s_p^2U^p(U^p)^\top\preceq
 \sum_{p\ {\rm all}}s_p^2U^p(U^p)^\top=G_i\preceq\alpha_i I.
\]
Here $M\preceq H$ means $H-M$ is positive semidefinite. Testing
against the columns of $X^q$ bounds the sum for this $q$ by
$\alpha_i\norm{X^q}_F^2=\alpha_i$. There are at most $b$ choices.
For the other factor restore the $j$-Gram using $Y^q$ and test
against each $V^p$. Hence $\abs{\ip F G}\le z$.

Set $x=\norm F_F^2+\norm G_F^2=2-e_A-e_B$. Each truncation is an
orthogonal projection of $T$. Hence
\[
 x^2=\ip T{F+G}^2\le\norm{F+G}_F^2\le x+2z .
\]
In other words, if both approximations capture much of the target,
they must overlap. The previous calculation limits that overlap.
The positive root gives $x\le(1+\sqrt{1+8z})/2$. Subtract from two
and use nonnegativity to obtain~\eqref{eq:robust}.\proofdone

\room{14\baselineskip}
\topic{Identical row groups}{The first index alone does not determine the width}\label{sec:pair}
\result{th:separation}{Corollary}{Two pairs of tasks with the same row groups}
For every prime $m$ and $d=m^2$, there are two pairs of tasks
with identical first-input rows, including the address labels.
Their minimum common exact widths are $m$ and $d$, respectively.
At width $m$ the first pair has zero error. The second pair has
optimal equally weighted error tending to $1/2$ as $m$ grows.

\lead{Proof.}
Take two tasks in Theorem~\ref{th:family} at $h=1$. Every row pair
intersects once. Name each address by its two row indices $(i,j)$.
This one relabeling has no effect on the best common layout.
Theorem~\ref{th:layout} and the construction give exact width $m$.

Keep those two row partitions. Assign second inputs as in
Theorem~\ref{th:swap}. This forces width at least $d$ and gives
an average error of at least $\psi(1/m)/2$ at width $m$. Serving
one task exactly and ignoring the other costs $1/2$. As
$\psi(1/m)\to1$, the two bounds meet in the limit.

To attain width $d$, split $i=(i_1,i_2)$ and $j=(j_1,j_2)$ into
pairs of $m$-valued digits and set
$k=(i_1,j_1)$, $l=(i_2,j_2)$. On cut $il\mid jk$ only $i_1$ and
$j_2$ must agree across the cut. The other equalities are local.
Summing over these two digits gives $m^2$ products of row and column
indicators. On cut $ik\mid jl$ the crossing digits are $i_2,j_1$.
For example on the first cut, fixing $i_1=p$ and $j_2=q$ leaves
the factor on $(i,l)$ checking $i_1=p$, $l_1=i_2$, $l_2=q$, while
the factor on $(j,k)$ checks $j_2=q$, $k_1=p$, $k_2=j_1$. Exactly
one product survives at each correct entry. This gives a simultaneous
exact fit.\proofdone

\lead{One cell in the construction.}
For $m=2$, take $i=(1,0)$ and $j=(1,1)$. The assigned cell is
$k=(1,1)$, $l=(0,1)$. The table separates the equalities an
individual factor can check from those requiring both factors.
\begin{center}
\begin{tabular}{@{}llll@{}}
\toprule
Cut & Left check & Right check & Digits shared across the cut\\
\midrule
$il\mid jk$ & $l_1=i_2$ & $k_2=j_1$ & $i_1=k_1$, $l_2=j_2$\\
$ik\mid jl$ & $k_1=i_1$ & $l_2=j_2$ & $i_2=l_1$, $k_2=j_1$\\
\bottomrule
\end{tabular}
\end{center}
Each row has two equalities the factors can check on their own and
two requiring a shared choice. For two-valued digits the latter give
four possibilities. This is why the opposite pair needs four channels
here even though the pair with the same first-input rows in
Theorem~\ref{th:family} needs only two.

\room{26\baselineskip}
\topic{Relation to earlier bounds}{Exact and approximate recovery}\label{sec:prior}
The zero-error product constraint also follows from the rank
inequality studied by Cadney et al. and proved by Song et al.
\cite{cadney,rankproduct}. To see the correspondence, normalize
$P$ as a four-index unit vector. The rank of a reduced matrix equals
the rank of the associated cut because it is the cut times its
transpose. For the three indices $i,k,l$ the $kl$ reduction has
rank $d^2$. Our direct calculation also controls two approximate
fits, which need not be cuts of any one approximating tensor.

Entangling power uses related rearrangements and traces of squared
reduced matrices \cite{entangle,realignment}. Rank costs for
decompositions of a single tensor swap \cite{swap} are another
related optimization. Our decision variable is a common permutation,
followed by separate real fits to two requests. Letting the tasks
relabel their outputs independently eliminates the separation.

\lead{The four-product example revisited.}
For these two tasks the intersection argument gives $g_A+g_B\le1+1/d$.
The identity layout has total gain $1+1/d^2$.
For $d=2,3$, enumeration gives optimal equal-weight errors $3/8,4/9$.
One integer procedure loops over all $24$ and $362{,}880$ layouts.
For each Gram $G=AA^\top,BB^\top$ take the smaller of
$\max_i(Gv)_i/v_i$ for $v=\ind$ and $v=(I+G)\ind$.
Both bound its top eigenvalue by the row-sum norm after diagonal
similarity. The sum of the bounds never exceeds $d^2+1$.
See \texttt{layouts()} in \texttt{anc/verify.py} for the full enumeration.

\lead{What the comparison holds fixed.}
The shifted crossing decomposition \cite[Theorem~4.1]{euclidean}
splits one target across two cuts. Pei \cite{pei} varies the rank
allowed for the residual of a swap. We measure squared error under
one permutation shared across separately fitted tables.
Gokden \cite[Corollary~6.5 and Theorem~C.1]{gokden} recovers a
matrix product from a polarized Gram map with a shared index at
two sites, also using integer maps on rational coefficients. Here we
measure width per task and require one layout across tasks.

So far the tasks have known exactly which products to return.
We now keep the layout constraint and remove one piece of
information from each task. Its table may have to be multiplied
by $-1$. Learning which sign to use and remembering it will
introduce two distinct limits on accuracy.

%% file: learning.tex
\partpage{Learning under four budgets}{Learning signs with the product route alone}\label{sec:learn}
Knowing how to compute a table does not tell us whether to return
it or its negative. We use this simple uncertainty to separate
what the learner can discover in training from what it can use
at prediction time.

For each of $n$ tasks, multiply the target in~\eqref{eq:target}
by a sign $S_t$. Draw the signs independently with equal chances
of $+1$ and $-1$ before training. They stay fixed and are
independent of test inputs and of which coordinates are visible.
The learner knows the requested tables and the data distribution.

\begin{center}\small
\begin{tabularx}{\linewidth}{@{}lY@{}}
\toprule
Budget & Allowed decisions\\
\midrule
$T$ queries & Read up to $T$ signs exactly, choosing the next index
from previous answers. The test task is still unknown.\\[3pt]
$B$ bits & Retain a single state $U$ with at most $2^B$ values.
Only $U$ can communicate the training history to the predictor.\\[3pt]
$K$ inputs & Fix $k_x+k_y\le K$ before training. At prediction time,
sample $k_x$ coordinates of $x$ and $k_y$ of $y$ uniformly without
replacement, independently between lists. Set missing entries to zero.\\[3pt]
$W$ channels & Use $U$ to choose the common layout. Each task adds up
to $W$ row and column products. Coefficients may depend on the task
and $U$ only.\\
\bottomrule
\end{tabularx}
\end{center}
All budgets are integers with $0\le K\le2d$, $B,T\ge0$, $W\ge1$.
We count only what is learned and stored. The rule for interpreting
a message is fixed before training and costs no bits. Computation
is unrestricted. The limits hold on every run. Independent
randomness cannot convey extra information, and fixing the seeds
at a best realization suffices for a weighted mean loss.

Given message $u$, the best squared-error estimate of the sign
is its conditional mean $\mu_t(u)=\E[S_t\mid U=u]$. If $+1$
has probability $3/4$, the estimate is $1/2$. With all products
available, returning half the table saves a quarter of the error
of predicting zero. This explains why the mean is squared below.

\lead{Three factors in the gain.}
For a fixed training and storage rule and layout $\pi(U)$, the best
prediction satisfies
\begin{equation}\label{eq:identity}
 1-E=\eta_K\,\E\sum_t w_t \mu_t(U)^2 g_t(\pi(U),W),
 \qquad
 \eta_K=\frac{\lfloor K/2\rfloor\lceil K/2\rceil}{d^2}.
\end{equation}
Here $E$ includes the best split. To derive it, let $M_{ij}$ be
the indicator that both coordinates of $x_i y_j$ are shown.
For a fixed split, $\E M_{ij}=\E M_{ij}^2=\eta=k_x k_y/d^2$.
Different mask entries may be dependent. The cross terms still vanish
because the masks are independent of the inputs, and distinct products
are orthogonal in expectation.

Fix a state and task, and let $P$ be its unsigned target. Expanding
the square for a coefficient table $X$ and completing the square gives
\[
 \begin{aligned}
 E_{t,u}(X)&=1-\frac{2\eta \mu_t}{N}\ip{X}{P}
                    +\frac{\eta}{N}\norm X_F^2\\
           &=1+\frac{\eta}{N}\bigl(\norm{X-\mu_tP}_F^2-\mu_t^2 N\bigr).
 \end{aligned}
\]
Multiplying a best fit to $P$ by $\mu_t$ preserves the rank limit.
The gain therefore factors into the probability of seeing both
coordinates, the squared conditional mean and the layout gain.
Balancing $k_x,k_y$ maximizes the first factor, proving
\eqref{eq:identity}. If $B,T\ge1$, each task alone can learn its
sign and use its own layout, so $I_w^*=1-\eta_K$. If $BT=0$,
all conditional means vanish and $E_w^*=I_w^*=1$.

\topic{Adaptive queries}{How much information fits in memory}\label{sec:adapt}
Let $\tau=\min(T,n)$. Repeating an exact query reveals nothing
new. For $B<\tau$ the message must omit information. A fair sign
with conditional mean $b$ after observing a message has probability
$(1+b)/2$ of being positive. Define binary entropy in bits by
$h_2(p)=-p\log_2p-(1-p)\log_2(1-p)$, with $0\log_2 0=0$.
It is symmetric about $1/2$. Its decrease from one bit depends
only on the squared mean, also called the squared bias, through
\begin{equation}\label{eq:F}
 D(x)=1-h_2\!\left(\frac{1+\sqrt x}{2}\right),\qquad
 F=D^{-1},\qquad 0\le x\le1 .
\end{equation}
For $0<x<1$, differentiation and the power series for the inverse
hyperbolic tangent give
\[
 D'(x)=\frac{\operatorname{arctanh}\sqrt x}{2\sqrt x\ln 2}
      =\frac1{2\ln 2}\sum_{r\ge0}\frac{x^r}{2r+1}.
\]
Thus $D$ is increasing and convex. Its inverse $F$ is increasing,
concave and $2\ln 2$-Lipschitz. A sign with conditional mean $b$
has entropy $1-D(b^2)$ bits.

\result{th:adapt}{Lemma}{Information retained after adaptive queries}
For $\tau>0$ and $R=\min(1,B/\tau)$ every learning rule satisfies
\begin{equation}\label{eq:beta}
                   \sum_{t=1}^n \E \mu_t(U)^2\le \tau F(R).
\end{equation}
When $B\ge\tau$, storing $\tau$ signs attains equality.

\lead{Proof.}
Skip redundant queries and pad with new ones to depth $\tau$.
Let $Y_s$ be the response at step $s$, $H_s=Y_{<s}$ the history,
and $J_s=J_s(H_s)$ the index read at that history. Each new sign is
fair given the history. Write $c_s=\E[Y_s\mid H_s,U]$. The chain
rule gives
\[
 \sum_{s=1}^\tau \E D(c_s^2)
 =\sum_s I_2(Y_s;U\mid H_s)
 = I_2(Y_1,\ldots,Y_\tau;U)\le\min(\tau,B).
\]
Here $I_2$ denotes mutual information in bits, the reduction in
conditional entropy upon learning the second argument. At each step
the entropy before seeing $U$ is one. With $U$ it is
$\E[1-D(c_s^2)]$. The whole response string has $\tau$ bits of
entropy, while the stored message has at most $B$. The index choices
are determined by the previous responses because the tree is fixed.

At a leaf where task $t$ was never queried, $S_t$ is still fair.
The leaf fixes only the signs on its path. Since storage depends
only on that path, the contribution of unread signs to the posterior
mean vanishes. In the contribution from step $s$, the event $J_s=t$
is determined by $H_s$. We can therefore average in two stages,
first given $(H_s,U)$ and then given $U$. This yields
\[
 \mu_t(U)=\E\!\left[\sum_s\ind_{\{J_s=t\}}c_s\,\middle|\,U\right].
\]
On each path at most one summand for a given task is nonzero.
Squaring the conditional expectation can only decrease the average
square, by Jensen's inequality. Thus
\[
 \sum_t\E \mu_t^2
 \le\sum_{t,s}\E[\ind_{\{J_s=t\}}c_s^2]
 =\sum_s\E c_s^2,\qquad
 D\left(\frac1\tau\sum_s\E c_s^2\right)
 \le \frac1\tau\sum_s\E D(c_s^2)\le R.
\]
Apply $F$ to the second inequality and multiply by $\tau$.\proofdone

Only queried signs enter this bound. Storage entropy
alone allows information to be spread over all $n$ signs.

\lead{Prediction under log loss.}
For the signs alone the gain in bits obeys
$\sum_i I_2(S_i;U)\le I_2((S_i)_i;U)\le\min(B,\tau)$
by independence, entropy subadditivity and the query bound.
Each term is at most one. Copying the signs with the highest
weights is therefore optimal.

\topic{Compressing the answers}{Partial information about many signs}\label{sec:code}
Under squared loss a different strategy can help. Query $\tau$
fixed tasks and approximate the whole list of answers using one
of $2^B$ stored patterns. The next bound compares this strategy
with copying $B$ answers exactly.

\result{th:code}{Lemma}{Accuracy of a finite set of stored patterns}
For $\tau>0$ define $L_{\tau,B}=1$ when $B\ge\tau$. Otherwise put
\begin{align}
 V_\tau(r)&=\sum_{j=0}^r\binom{\tau}{j},\qquad
 \delta_{\tau,B}=\frac1\tau\sum_{r=0}^{\tau-1}
          \left(1-\frac{V_\tau(r)}{2^\tau}\right)^{2^B},
 \nonumber\\
 L_{\tau,B}&=\max\{B/\tau,(1-2\delta_{\tau,B})^2\} .\label{eq:code}
\end{align}
There is a deterministic memory encoder with
$\sum_t \E \mu_t(U)^2\ge\tau L_{\tau,B}$. Uniformly in $B$,
\begin{equation}\label{eq:finite}
 0\le F(R)-L_{\tau,B}
 \le \frac{4\ln(\tau+1)+4}{\tau}+4e^{-(\tau+1)} .
\end{equation}

\lead{Proof.}
For $B<\tau$, sample $2^B$ independent words uniformly from the
sign cube. For every input word store the index of a nearest word
in this list, breaking ties in a fixed order. Distance means the
number of entries at which the two words disagree. There are
$V_\tau(r)$ words within distance $r$. The chance that \emph{all}
sampled words miss this ball is the power in~\eqref{eq:code}
\cite[Corollary~17]{finite}. Summing these tail probabilities and
dividing by $\tau$ gives mean fractional distance $\delta_{\tau,B}$.
It is at most $1/2$, since even the first sampled word has that
expected distance. Some fixed list does at least as well.

Let $Y$ be the queried word, $\widehat Y$ the selected word and
$\beta=1-2\delta_{\tau,B}$. Each disagreement contributes $-1$
to their inner product instead of $1$. Hence
$\E\ip{Y}{\widehat Y}/\tau\ge\beta\ge0$, and
\[
 \frac1\tau\E\norm{Y-\beta\widehat Y}^2
 =1+\beta^2-2\beta\,\E\ip{Y}{\widehat Y}/\tau\le1-\beta^2 .
\] The conditional mean
can only improve this predictor. Alternatively copy $B$ signs, giving
gain $B/\tau$ per query. Use the better construction. Lemma~\ref{th:adapt} gives $L_{\tau,B}\le F(R)$.

\lead{A bound for every memory size.}
Reduce the rate slightly by setting $R'=\max(0,R-2\log_2(\tau+1)/\tau)$.
The Lipschitz bound gives $F(R)-F(R')\le4\ln(\tau+1)/\tau$,
which suffices if $R'=0$. Choose $p\in[0,1/2]$ with $h_2(p)=1-R'$
and set $r=\lceil\tau p\rceil$. If $r\le\tau/2$, the binomial law
with parameter $r/\tau$ has a mode at $r$. Its mass there is at
least $1/(\tau+1)$, so
\[
 2^B V_\tau(r)2^{-\tau}
 \ge\frac{2^{B+\tau h_2(r/\tau)-\tau}}{\tau+1}\ge\tau+1 .
\]
The chance of missing this ball is at most $e^{-(\tau+1)}$.
Thus $\delta_{\tau,B}\le p+1/\tau+e^{-(\tau+1)}$, also immediate if
$r>\tau/2$. On $[0,1/2]$ the function $(1-2p)^2$ is $4$-Lipschitz
and equals $F(R')$ at the chosen $p$. This proves~\eqref{eq:finite}.
For $B\ge\tau$ store all responses.\proofdone

\lead{Very few bits.}\phantomsection\label{sec:odd}
All sign lists stored as the same message form a \emph{cell}.
For a nonempty cell let $p$ be its probability, $f$ its indicator
and $\mu_i$ the conditional means of the signs within that cell. Symmetry under global
negation gives $\E[\sigma_i(f(\sigma)-f(-\sigma))/2]=p \mu_i$.
Bessel's inequality for the orthonormal coordinate signs yields
\[
 p^2\sum_i \mu_i^2\le\E[(f(\sigma)-f(-\sigma))^2]/4\le p/2 .
\]
The last bound uses $f^2=f$ and $f(\sigma)f(-\sigma)\ge0$. This gives the Fu--Wei--Yeung bound
\cite[Eq.~(1)]{yutan} for these means. Divide by $p$ and sum.
Thus $\sum_i\E \mu_i^2\le2^{B-1}=B$ at one or two bits, attained
by copying $B$ signs when $\tau\ge B$.

\topic{Joint error bounds}{The four budgets in one estimate}\label{sec:joint}
Return to the family of Theorem~\ref{th:family},
with $n=m+1$ tasks, $d=m^2h$ and equal weights. Put
$c=\min(1,W/m)$ and $\Gain=1-E^*(K,W,B,T)$. The stored message
may determine the layout. As before $R=\min(1,B/\tau)$ for $\tau>0$.

\result{th:budget}{Theorem}{Error under all four limits}
For all allowed budgets with $\tau>0$,
\begin{equation}\label{eq:joint}
 \frac{\eta_K}{n} c\tau L_{\tau,B}
 \le\Gain\le
 \frac{\eta_K}{n}
 \min\{\tau F(R),\,c\tau F(R)+1-c\}.
\end{equation}
In particular,
\begin{equation}\label{eq:rate}
 \boxed{\left| E^*-\left(1-\eta_K\,c\,\frac{\tau}{n}F(R)\right)\right|
       \le\eta_K\frac{6+4\ln(n+1)}{n}.}
\end{equation}
Use $\tau F(R)=0$ at $\tau=0$, where $\Gain=0$. When $B,T\ge1$
these bounds also control $\Gamma=\eta_K-\Gain$.

\lead{Proof.}
Choose the layout constructed in Theorem~\ref{th:family}. Every task has the same gain $c$, so it
can be taken outside the sum in~\eqref{eq:identity}. Use the fixed
codebook from Lemma~\ref{th:code}. This proves the lower bound on gain.

For the upper bound we must allow the layout to change with the
stored state. In particular, the state might favor a task whose
sign is especially well known. The key is that
$\sum_t(g_t-c)_+\le1-c$ at every state $u$ by the proof of
Theorem~\ref{th:layout}, including $c=1$. Thus
\[
 \sum_t \mu_t(u)^2g_t
 \le c\sum_t \mu_t(u)^2+(1-c)\max_t \mu_t(u)^2 .
\]
Bound the maximum by one and average. Lemma~\ref{th:adapt} proves the
second upper bound. Using $g_t\le1$ instead proves the first.
The two ends in~\eqref{eq:joint} deviate from $\eta_K c\tau F(R)/n$
by at most $\eta_K/n$ above and
$\eta_K[4\ln(\tau+1)+4+4\tau e^{-(\tau+1)}]/n$ below.
This gives~\eqref{eq:rate} since $4\tau e^{-(\tau+1)}<1$.\proofdone

In~\eqref{eq:rate} the four factors have distinct meanings.
The inputs reveal a fraction $\eta_K$ of the products, the layout
recovers a fraction $c$, queries cover a fraction $\tau/n$ of the
tasks and $F(R)$ measures how much sign information remains.
They multiply because the construction treats all queried tasks
alike. The upper bound limits how much joint optimization could
improve this strategy. If $W\ge m$ and $B\ge\tau$, the gain is
exactly $\eta_K\tau/n$. With one query and one bit we can instead
specialize to one task and attain $\eta_K/n$ at any width.

For $n=12$, $d=121$, $K=242$, equation~\eqref{eq:joint} gives
these bounds, rounded outwards.
\begin{center}\small
\begin{tabular}{@{}rrrrr@{}}
\toprule
$W$ & $T$ & $B$ & Lower risk bound & Upper risk bound\\
\midrule
5 & 6 & 3 & .8162 & .8864\\
5 & 12 & 6 & .6780 & .7728\\
5 & 12 & 12 & .5000 & .5455\\
11 & 6 & 6 & .5000 & .5000\\
\bottomrule
\end{tabular}
\end{center}

\lead{Two refinements.}
For $0<B<\tau$ and $\eta_K>0$, $n\Gain/\eta_K$ is at most
$\max_{x\in[0,1]}\{F(x)+c(\tau-1) F((B-x)/(\tau-1))\}$.
Use conditional Jensen as in Lemma~\ref{th:adapt} with weights $g_t(U)$.
Along each path $\sum(g_t-c)_+\le1-c$, so give the largest $c_s^2$
weight one and the rest weight $c$. Its expected $D$-cost $x$ leaves
at most $B-x$ for the others. Apply concavity separately. On each of
64 equal intervals use the right endpoint in the first term and the
left in the second. The first lower risk bound becomes $.8208$.
Section~\ref{sec:memory} improves it to $.8409$ by bounding
$\sum_i\E \mu_i^2$ by three. The latter bound is $37/44$. Both values are rounded down. See \texttt{anc/verify\_capacity.py} for the grid and the exact fraction.

Fang and Huang \cite{fang} treat cells of density $1/8$. On a fixed
sign cube, Mergen \cite[Corollary~2]{mergen} gives $\sum_i\E \mu_i^2\le3$
for three bits without balance. We use neither result.

\topic{Unequal task weights}{Allocating memory when tasks have different weights}\label{sec:unequal}
Order the weights $w_1\ge\cdots\ge w_n$ and put $w_*=w_1$.
For $\tau>0$ let $r_i$ represent bits assigned to task $i$.
Allowing fractional bits gives the simpler problem
\begin{equation}\label{eq:water}
 H_w=\max_{0\le r_i\le1,\ \sum_{i\le\tau}r_i\le B}
               \sum_{i=1}^{\tau} w_i F(r_i).
\end{equation}
For an integer $M\ge1$, restrict each rate to multiples of $1/M$.
Take the largest $\min(B,\tau)M$ marginal gains
$w_i[F(j/M)-F((j-1)/M)]$, $1\le j\le M$, preferring smaller $j$
at ties. Concavity makes each selected list a prefix. This attains
the grid maximum. Rounding each optimal continuous rate down
loses at most $2\ln(2)/M$ in total by the Lipschitz bound and
$\sum_i w_i=1$. Thus the grid maximum brackets $H_w$ to this precision.

\result{th:weighted}{Theorem}{Error bounds for unequal task weights}
For any integer $s\ge1$, let
$\gamma_s=(4\ln(s+1)+4+2\ln 2)/s+4e^{-(s+1)}$. Then
\begin{equation}\label{eq:weighted}
 \eta_K c(H_w-2s w_*-\gamma_s)_+
 \le 1-E_w^*
 \le \eta_K\min\{H_w,\,c H_w+(1-c)w_*\}.
\end{equation}
In particular the absolute error of the approximation
$\eta_K c H_w$ to the gain vanishes as $w_*\to0$, by taking
$s=\lceil w_*^{-1/2}\rceil$.

\lead{Proof.}
In Lemma~\ref{th:adapt} put $p_i=\Prob(i\text{ queried})$ and
$r_i=\sum_j\E[\ind_{J_j=i}D(c_j^2)]$. Here $c_j$ denotes the bias at
query $j$. Then $0\le r_i\le p_i\le1$, $\sum p_i=\tau$ and $\sum r_i\le B$.
Conditional Jensen as in that proof, followed by concavity of $F$
on visits to $i$, gives $\E \mu_i^2\le p_i F(r_i/p_i)$, zero if $p_i=0$.

Move a portion of query mass from a lighter index to a heavier one
with spare capacity, carrying along its proportional rate. Its
contribution cannot decrease, since the weight increases and merging
rates on the receiving index improves the bound by concavity.
Filling in order leaves precisely the first $\tau$ indices full.
This bounds $\sum_i w_i\E \mu_i^2$ by $H_w$. The previous proof now
applies with $\max_i w_i \mu_i^2\le w_*$.

For the lower bound group the first $\tau$ indices in consecutive
blocks of length $s$. Ignore a final incomplete block, losing at
most $sw_*$. In each full block round its total assigned rate down
to integer bits and apply Lemma~\ref{th:code}. With the minimum
weight $w'$ of that block, concavity, rounding and~\eqref{eq:finite}
cost at most $sw'\gamma_s$ relative to its allocated value at
constant weight $w'$. Replacing its weights by $w'$ costs at most
$s$ times the weight range. More explicitly, if a block has total
rate $r$ and integer allocation $b=\lfloor r\rfloor$, then at the
constant weight $w'$ its target and attainable gains differ by at most
\[
 s w'\left(F(r/s)-L_{s,b}\right)
 \le s w'\left(2\ln(2)/s+F(b/s)-L_{s,b}\right)
 \le s w'\gamma_s .
\]
Here concavity bounded the sum of the individual target gains by
$s w'F(r/s)$. Rounding down respects the total bit budget. The
weight ranges of disjoint consecutive blocks sum to at most $w_*$
by sorting, while the sum of $s w'$ is at most one. Adding the
incomplete block gives the claimed $2s w_*+\gamma_s$ loss before
the common layout and visibility factors.\proofdone

\lead{An explicit rate.}
Taking $s=\lceil\sqrt{\ln(e/w_*)/w_*}\rceil$ gives error
$O(\eta_K\sqrt{w_*\ln(e/w_*)})$ since $\ln(s+1)=O(\ln(e/w_*))$.
For uniform weights $H_w=\tau F(R)/n$ by Jensen.

\lead{Allowing both types of channel.}
For real sums with $W$ channels of each type, the constructions
in Theorems~\ref{th:budget}--\ref{th:weighted} still work.
Their upper bounds on gain remain valid after
adding $\eta_K(W/d)H_w$ by the block estimate in
Section~\ref{sec:many}. Replace $g_t$ by
$p_t$ and use $\sum w_t\E \mu_t^2\le H_w$ on the excess. The bound ignoring layout is unchanged.
At $W\ge m$ the layout already fits all tasks. Thus the uniform
rate in~\eqref{eq:rate} persists, with at most $\eta_K/m$ extra
error below the threshold.

\topic{Short messages}{When copying signs is optimal}\label{sec:memory}
With $B\le\tau$, copying $B$ answers preserves $B$ units of
squared bias. It is optimal if memory falls short by at most three
bits. With four missing bits, compression can do better. The proof
must allow the learner to choose each query using earlier answers.

\lead{The geometry of a query tree.}
A branch records one answer and a leaf records a complete training
history. Extend each path to $\tau$ distinct queries. Represent a leaf by the
vector $x$ that records its observed signs and puts zero on unread
coordinates. This vector is the conditional mean given the whole
path. Leaves are equally likely. Two distinct leaves disagree on
the sign at their first branch, so $\norm{x-y}^2\ge4$.
Each message groups several leaves. Their mean, or centroid, is
the best estimate given that message. The sum of squared distances
to the centroid measures the loss from merging them. For $k$ leaves
at depth $h$, put $\bar x=k^{-1}\sum_x x$ and
\[
 L=\sum_x\norm{x-\bar x}^2=k^{-1}\sum_{\{x,y\}}\norm{x-y}^2,
 \qquad D_k=kL-4k(k-2).
\]
The second sum is over unordered pairs. The equality follows by
expanding the squares. The term subtracted in $D_k$ is chosen so
that cutting the tree at one query produces a simple recurrence.

We claim $D_k\ge4$ with two exceptions. At $k=4,8$ we can have $D_k=0$,
in which case the centroid fixes $h-\log_2 k$ signs and is zero elsewhere.
For fixed coordinates see Jaeger, Khelladi and Mollard
\cite[Theorem~1]{mounits}. A center and $k-1$ neighbors attain four
when $h\ge k-1$. Subcubes give the exceptions.

\lead{Proof for adaptive queries.}
We have $D_1=4$. Split at the first query with two possible answers.
Remove this query and the common prefix. Let $A,B'$ be the two
remaining groups, of sizes $a\le b$ and common squared norm $m$.
The sums of squares within groups are unchanged. Put
$R=\sum_{x\in A,y\in B'}\norm{x-y}^2$. Then
\[
 D_k=D_a+D_b+R-4ab,\qquad
 L=L_A+L_B+(ab/k)(4+\norm{\bar A-\bar B'}^2).
\]
The first identity counts the squared distance four across the
branch and then subtracts the quadratic term in $D_k$. The second
separates variation within the groups from variation between them.

\lead{A group with four or eight exceptional leaves.}
If the second group is exceptional by induction, its mean fixes $m-t$
signs with $t=\log_2 b\in\{2,3\}$. For each $x$ we have
$\ip{x}{\bar B'}\le m-t$, so $R=2ab(m-\ip{\bar A}{\bar B'})\ge2tab$.
The same argument applies to the first group. This offsets $4ab$
in the recurrence and leaves at least four units if $t=3$ or
the other group is ordinary. If both are exceptional groups of
four, both means have squared norm $m-2$. Then
$R=4ab+ab\norm{\bar A-\bar B'}^2$. Unequal means differ by an
integer vector and suffice. Equal means cancel the branching sign
in the full centroid and give the stated exceptional eight, after
restoring the common prefix.

\lead{Two ordinary groups.}
Now both $D_a,D_b\ge4$. For $a=1$, condition independent fair signs
on the fixed entries of the single vector $x$ after removing the
branch. The events specified by the $y$ in the other group are disjoint.
An inconsistent $y$ has conditional probability zero and costs at
least four in squared distance. Otherwise $j$ new signs give probability
$p_y=2^{-j}$. Since the support sizes agree, $j$ old signs are absent,
so the cost is $2j\ge4(1-p_y)$. Summing uses $\sum_y p_y\le1$ and
gives $R\ge4(b-1)$. The first recurrence gives $D_k\ge4$.

For $a\ge2$, the induction hypothesis gives
$L_A\ge4(a-2)+4/a$ and the corresponding bound for $B'$.
Drop the squared mean difference in the second recurrence to get
\[
 D_k\ge4\left[ab-2k+\frac{k^2}{ab}\right]
     =4\left[(a-2)(b-2)+\frac{(a-b)^2}{ab}\right].
\]
This suffices for $a\ge3$. Each two-leaf scatter is integral and at
least two by the branching signs. If larger, add at least $k$ above.
Two pairs of scatter two have means fixing $m-1$ signs, so equal
means give the exceptional four and unequal means suffice.

Finally let $a=2$, $L_A=2$, $b\ge3$. The two vectors in $A$ differ
in a single sign, so $u=\bar A$ fixes $m-1$ signs. Squared distances
to $y$ are odd since $\norm u^2+\norm y^2=2m-1$ and $\ip u y$ is
integral. Distance squared one means that $y$ extends $u$ by a single
sign. Each such $y$ takes half the completions of $u$. There are at
most two. If there is at most one, the sum of squared distances is
at least $1+3(b-1)$. With two, all remaining $y$ conflict with $u$
and cost at least five, giving $2+5(b-2)\ge3b-2$. Thus
\[
 R=2\sum_y\norm{y-u}^2+b L_A\ge2(3b-2)+2b=8b-4.
\]
This closes the induction.\proofdone

\lead{When copying wins.}
Group the $2^\tau$ equiprobable leaves by stored state, so conditional
means are centroids. Also $L\ge2(k-1)$ by pairwise separation.
Sum these bounds over at most $2^B$ cells. For $z=2^{B-\tau}$,
\[
 \tau-\sum_i\E \mu_i^2=2^{-\tau}\sum L\ge\max(0,2-2z,4-8z).
\]
For $\tau-B=1,2,3$ copying $B$ signs is optimal. Ties use cells
of size $2,4,8$ respectively. Indeed $L=2(k-1)$ requires $k\le2$
(no triangle of single flips), $L=4k-8$ requires fours or eights.
Equality also requires using every available state. The average
cell size is $2^{\tau-B}$. For a one-bit deficit the sizes are at
most two, with mean two. With a deficit of two or three they must
be fours or eights with mean four or eight, respectively. In each
case every cell fixes $B$ signs and has probability $2^{-B}$. This
is the full mass of that subcube. Conversely any feasible partition
of this form ties.

\lead{Four missing bits.}
Read fifteen signs and store eleven bits. Use the binary Hamming
code \cite{hamming} whose check matrix has all fifteen nonzero
four-bit columns. It has rank four, so there are $2^{11}$ codewords.
The check matrix times the observed word gives four check bits,
its syndrome. If these are nonzero, they identify exactly one column.
Flip the bit at that column to reach a codeword. Store its index.

Each state now represents a center and its fifteen equiprobable
one-bit neighbors. Each sign differs from the center with probability
$1/16$, so its posterior mean has magnitude $1-2/16=7/8$. Hence
$\sum_i\E \mu_i^2=15(7/8)^2=735/64>11$. If predictions must be integers,
output the center signs. The expected number of errors is $15/16$,
each contributing four to squared error. The gain is
$15-4(15/16)=11.25$. Copying $B-11$ more signs still improves
on simply saving $B$ signs for
$B\ge11$, $\tau\ge B+4$, using one group of size at least $B+4$.

\lead{The same messages under log loss.}
In the fifteen-sign example each reconstructed bit has
conditional entropy $h_2(1/16)$. The improvements in individual
log losses sum to $15[1-h_2(1/16)]$. Copying eleven signs
instead makes eleven predictions certain and leaves four fair.
Its total improvement is eleven under either loss.

\begin{center}
\small
\begin{tabular}{@{}lrr@{}}
\toprule
Total gain on fifteen signs & Direct copy & Hamming code\\
\midrule
Squared loss with real outputs & $11$ & $735/64\approx11.48$\\
Squared loss with integer outputs & $11$ & $11.25$\\
Marginal log loss in bits & $11$ & $15[1-h_2(1/16)]\approx9.94$\\
\bottomrule
\end{tabular}
\end{center}
The two strategies have exactly the same information and memory
budgets. Squared loss rewards moderate confidence on many signs
enough to favor compression here. Log loss favors exact information
about a subset. To use either advantage for prediction we still
need a layout that can produce the corresponding tables. We next
allow the model to combine the two types of channel in Figure~2.

%% file: capacity.tex
\partpage{Two routes and one layout}{Combining both types of channel}\label{sec:bridge}
A row and column product may put the wrong value in some cells.
A weighted output pattern can correct those cells while introducing
errors elsewhere. When we add the two types of channels, errors
can cancel. A rank bound on either term in~\eqref{eq:route} alone
therefore tells us little about their sum. We need a test of both
terms together.

\lead{Two orders of the same products.}
Keep the training and observation rules of Section~\ref{sec:learn}.
There are $n=M+J$ equally likely tasks with $M\ge J\ge1$.
At address $(i,j)$ the first $M$ tasks request $x_i y_j$ and
the other $J$ request $x_j y_i$, each up to its own sign. The
stored message determines a common layout. If cell $o=(k,l)$
holds address $f(o)=(i_o,j_o)$, the two unsigned target tables
have columns
\[
                P_{:,o}=e_{f(o)},\qquad (SP)_{:,o}=e_{Sf(o)}.
\]
Here $e_{ij}$ is the coordinate vector for product $x_i y_j$,
and $S$ exchanges the two input indices. Each table on the ordinary
cut $ij\mid kl$ is an $N$ by $N$ permutation, $N=d^2$.

\lead{Real and integer predictions.}
Let $U_0$ count the weighted patterns (first route) and $W$ the row
and column products (second route). Both widths are positive.
When there is only one width budget it applies to each route.
Write their sum as $X=X_1+X_2$. We study two rules for the
delivered coefficient table $A$.
\begin{itemize}
\item A real reader returns $A=X$ with arbitrary real factors.
\item An integer reader requires $X$ to have integer entries.
It may return $A=X+2^qG$ for any integer table $G$ and fixed
integer $q\ge1$. The factors in the sum may still be real.
No final rescaling is allowed.
\end{itemize}
For example, with modulus four an entry $3$ can become $-1$
but cannot become $1$. The integer rule concerns the coefficients
of the prediction. It is independent of the memory limit $B$ and
makes no assumption about floating-point computation.
\lead{The quantity to bound.}
First assume all inputs and signs are known. For each layout and
$Q=P,SP$ define $g_Q=1-\inf_A\norm{Q-A}_F^2/N$. Predicting
zero is allowed, so $0\le g_Q\le1$. Each task chooses its own
coefficients. For equal groups their average loss is
$1-(g_P+g_{SP})/2$. We can always arrange the cells to solve
one group exactly and predict zero for the other. Improving on
the resulting loss of $1/2$ requires $g_P+g_{SP}>1$.

With limited observations, each task alone can still store its
sign when $BT>0$ and use integer unit entries. Thus $I^*=1-\eta_K$.
If $BT=0$, both optima equal one. Section~\ref{sec:transferlaw}
uses the gain bound to compute the effect of learning.

\result{th:direct}{Theorem}{Joint gains at sublinear width}
Every layout satisfies $g_P+g_{SP}\le1+\delta$. For positive integers
$r,s$ with $rs\ge d$ and $(r-1)^2\ge3d/2$ take
\begin{equation}\label{eq:direct}
 \delta_{\rm real}=\frac{2U_0+8W}{d},\qquad
 \delta_{\rm int}=\frac{2(U_0s^2+Wr^2)}{d^2}.
\end{equation}
Take $r=1+\lceil\sqrt{3d/2}\rceil$, $s=\lceil d/r\rceil$.
When both widths have the same limit, the smallest limit for
exact recovery is $\Theta(d)$ in either model. In particular
$d+O(d^{3/4})$ suffices.
For equal groups and full information the risk is in
$[(1-\delta)/2,1/2]$.

If $U_0=W$, the real bound gives $\delta=10W/d$. Both $r^2$
and $s^2$ have order $d$, so the integer bound is also $O(W/d)$
for every allowed modulus. Exact recovery requires both gains to
equal one, hence $\delta\ge1$. This proves the required linear
growth once we establish the gain bounds. If $W=o(d)$, the best
average loss tends to $1/2$.

We give the construction first. For the converse we test the real
model by projection and the integer model by counting independent
columns after reducing entries modulo two.

\topic{A common construction}{A layout that exchanges remainders}\label{sec:tiles}
Split the grid into rectangles. On an $a$ by $b$ rectangle use local
coordinates starting at zero. Choose a common divisor $p$ of the
two sides. With $0\le u,v<p$, send
\[
       (i,j)=(pI+u,pJ+v)\quad\longmapsto\quad
       (k,l)=(pI+v,pJ+u).
\]
Only the remainders change places. Applying the same rule twice
restores the original cell.

On cut $il\mid jk$, the remainders can be checked within each side.
The quotient of $i$ must match that of $k$, and the quotient of $j$
must match that of $l$. Summing over the two quotient values costs
$(a/p)(b/p)$ indicator products. On the other cut $ik\mid jl$ the
quotients are local and the remainders cross, costing $p^2$ products.
These are disjoint indicator terms for each task. Restrict each
factor to its own rectangle by padding by zeros. Their sum is an
integral representation of the desired permutation.

\lead{Extending the construction to every size.}
When $d$ is a square, take $p=\sqrt d$ on the entire grid.
For other $d$ set
\[
 \begin{aligned}
 m&=\lceil\sqrt d\rceil,\qquad
 z=\left\lceil\sqrt{m^2-d+\lceil\sqrt m\rceil}\right\rceil,\\
 A_0&=m^2-z^2,\qquad R_0=d-A_0 .
 \end{aligned}
\]
Here $z=O(\sqrt m)$ since $m^2-d<2m$. Rounding the square root
increases its square by at most twice the root plus one. Hence
$\lceil\sqrt m\rceil\le R_0\le\lceil\sqrt m\rceil+O(\sqrt m)$.
For large $d$, divide each axis into lengths $A_0$ and $R_0$.

The large square has side $(m-z)(m+z)$. Taking $p=m+z$ costs
$(m-z)^2$ and $(m+z)^2$, each $d+O(d^{3/4})$. On either long strip
take the largest multiple of $R_0$ along its long side and exchange
modulo $R_0$. The costs are at most $d/R_0$ and $R_0^2$. Leftovers
and the small corner contain $O(R_0^2)$ cells, each affordable with
a single indicator. Adding all pieces gives the stated width. A
finite number of smaller dimensions can simply use individual cells.

\lead{Approximations below the threshold.}
Keep the $W$ largest disjoint products per task and fill $U_0$ more
cells individually on the first route. Let $\theta$ be the smaller
fraction covered. A square of side $m_0^2$, $m_0=\lfloor\sqrt d\rfloor$,
guarantees $\theta\ge\min(1,(\min(W,m_0^2)m_0^2+U_0)/N)$.
Indeed each of the $m_0^2$ disjoint terms of that square covers
$m_0^2$ cells. We may use the first route on any remaining cells.
For $d=64$ and $U_0=W=63$, this covers $63\cdot64+63=4095$ of
the $4096$ cells for each group. The error is at most $1/4096$.

Serve one task fully and fraction $\kappa$ of the other. Individual terms
give $\kappa=\min(1,(U_0+W)/N)$. Improve it by exchanging modulo
$p$ on a square of side $pq$ with $q=\lfloor d/p\rfloor$. Here $q$ is a local quotient, unrelated to the modulus. Leave the
two complementary rectangles unchanged. On each the task with local
quotients needs just one second-route product, by the identity
assignment for that orientation. If $p^2+2\ind_{pq<d}\le W$,
this gives $\kappa=\min(1,(p^2\min(W,q^2)+U_0)/N)$.
For $W/d\to x\in(0,1)$ take $p=\lfloor\sqrt{W-2}\rfloor$,
then $p^2/d\to x$ and $q^2/d\to1/x$. Thus $\liminf\kappa\ge x^2$.
These are two distinct partial strategies. The first treats the groups
alike, whereas the second fits a preferred group before helping the
other.

\lead{A more general target.}
The same orthogonal change of output coordinates preserves both
losses. For arbitrary nonzero $P$ and $SP$,
normalize by $\norm P_F^2$ and replace
$\delta_{\rm real}$ by $(2U_0+8W)d/r_*$ where
$r_*=\norm P_F^2/\norm P_{\rm op}^2$ is the stable rank on $ij\mid kl$.

\topic{Real readers}{A projection bound for real predictions}\label{sec:amplify}
\lead{Proof of the real bound in Theorem~\ref{th:direct}.}
Replace the last index $l$ by an auxiliary matrix for each of its
possible values. The new matrix preserves squared errors up to
a common factor. In it the first route has small rank and the
second lies in a controlled subspace. Theorem~\ref{th:swap}
will then limit their combined gain.

For one unsigned target $Q$ let $A_l$ be the $d$ by $d^2$ matrix
with $(i,jk)$ entry $Q_{ij,kl}$. The Gram matrix
$G=\sum_l A_l^\top A_l$ is that of the cut $il\mid jk$. Write
$\lambda_s$ for its eigenvalues. They are the squared singular
values of that cut. For orthogonal $Q$ on $ij\mid kl$,
$\sum_l A_l A_l^\top=dI$ by summing row orthogonality over $j$.
We will prove
\begin{equation}\label{eq:oneside}
 Ng_Q\le U_0d+4Wd+\sum_s(\lambda_s-d)_+ .
\end{equation}
Only eigenvalues larger than $d$ contribute to the last term.
We must control their total excess across the two targets.

Indeed let $a,b$ count eigenvalues above $d$ for the two targets.
In the notation of Theorem~\ref{th:swap}, their combined top sums
divided by $N$ equal $x=2-e_A-e_B$. The proof there gives
$x^2\le x+2\sqrt{ab}/d$. If $x\ge1$, then
$x-1\le x(x-1)\le2\sqrt{ab}/d$, and for $x<1$ the upper bound
is automatic. Thus the combined top sums are at most
$N+2d\sqrt{ab}\le N+d(a+b)$. Subtract $d(a+b)$ for the two excess
sums in~\eqref{eq:oneside}. Adding the two one-sided bounds and
dividing by $N$ will now give~\eqref{eq:direct}.

\stephead{Step 1. Test the two routes in the same matrix.}
For an auxiliary size $m$, choose real orthogonal $m$ by $m$ matrices
$V_l$ with $\tr(V_l^\top V_{l'})=m\ind_{l=l'}$. We specify them below.
For any table $X$ form the matrix
\[
 \mathcal A(X)_{ija,kb}=\sum_l X_{ij,kl}(V_l)_{ab}.
\]
Orthogonality in the Frobenius inner product gives
$\norm{\mathcal A(X)}_F^2=m\norm X_F^2$, also for error tables.
Moreover
\[
 \bigl[\mathcal A(Q)^\top\mathcal A(Q)\bigr]_{kb,k'b'}
 =\sum_{l,l'}\ind_{k=k'}\ind_{l=l'}(V_l^\top V_{l'})_{bb'}
 =d\ind_{k=k'}\ind_{b=b'} .
\]
In particular, any unit direction in the column space can capture
at most $d$ units of target energy.

A first-route term $A_{ij}B_{kl}$ contributes columns in the span of
$A\otimes e_a$, for the $m$ choices of $a$. All first-route terms
together have rank at most $mU_0$. A second-route term $C^\nu_{il}
D^\nu_{jk}$ contributes, for each $b$, a vector on $ia$ given by
$\sum_l C^\nu_{il}(V_l)_{ab}$, times a vector on $j$. Let $L$ be
the span of the $ia$ vectors over $\nu,b$. Its dimension is at most
$mW$, and all second-route columns belong to $L\otimes\R^d_j$.

Enlarge this last space by the first-route columns after projecting
out what is already in it. The enlargement adds at most $mU_0$
orthogonal directions, hence captures at most $dmU_0$ more energy.
This argument allows arbitrary cancellation between the two parts.

\stephead{Step 2. Bound the energy captured on the second route.}
Let $\Pi$ be the orthogonal projector onto $L$. To measure projection
on $ia$, move $j$ next to $kb$ in the target and write the resulting
matrix as $A_*=\sum_l A_l\otimes V_l$. For an orthonormal eigenbasis
$v_s$ of $G$, define
\[
 e_s=m^{-1}\norm{\Pi A_*(v_s\otimes I_m)}_F^2 .
\]
Without $\Pi$ the expression equals $\sum_l\norm{A_lv_s}^2=\lambda_s$
by trace orthogonality. Hence $0\le e_s\le\lambda_s$, and $\sum_s e_s$
is the captured energy after dividing out the $m$ copies.

In the eigenbasis of $G$, replace every eigenvalue less than $d$ by
$d$ to form $G\vee dI$. Put $B_l=A_l(G\vee dI)^{-1/2}$ and
$F=\sum_l B_l\otimes V_l$. For each positive integer $p$ we will
choose the auxiliary matrices so that
\begin{equation}\label{eq:moment}
 \sum_s\frac{e_s}{\max(\lambda_s,d)}
 =\frac1m\norm{\Pi F}_F^2
 \le4W(d/W)^{1/p}.
\end{equation}
This suffices. If $\lambda_s\le d$, multiplying that summand by
$d$ gives $e_s$. Otherwise the omitted amount is
$e_s(1-d/\lambda_s)\le\lambda_s-d$. Thus
\[
 Ng_Q\le dU_0+4dW(d/W)^{1/p}+\sum_s(\lambda_s-d)_+ .
\]
The bound is uniform over fits. The auxiliary size may change with
$p$ since the quantity on the left does not. Taking $p\to\infty$
proves~\eqref{eq:oneside} once we have~\eqref{eq:moment}.

\stephead{Step 3. Construct finite matrices for the moment bound.}
The scaling above gives two operator bounds,
\[
 \sum_l B_l^\top B_l\preceq I,\qquad
 \sum_l B_l B_l^\top\preceq d^{-1}\sum_l A_l A_l^\top=I .
\]
To exploit both, first use the space with orthonormal basis indexed
by reduced words in $d$ letters and their inverses. Adjacent inverse
pairs cancel, and the empty word is allowed. Let $S_l$ prepend
letter $l$ and reduce. Split this shift into a part that adds a
letter and one that cancels a leading inverse. The adding parts for
different $l$ have orthogonal ranges. For a vector $\xi$, the sum
of the squared norms of their actions with coefficients $B_l$ is
at most $\ip{\xi}{(\sum_l B_l^\top B_l\otimes I)\xi}$.
For the cancelling parts apply the same argument to their adjoints,
whose ranges start with distinct inverses, and use the other operator
bound. By the triangle inequality $\norm{\sum_l B_l\otimes S_l}_{\rm op}
\le2$. This is the length-one free-group estimate \cite{free}.

To realize the required moments in finite dimension, take the finite
set of words of length at most $2p$. Each shift restricts to a partial
bijection where both words stay in the set. Complete it arbitrarily
to a permutation by matching the unused domain and range. Its inverse
then agrees with the inverse shift wherever both words stay in the
set. A nonempty reduced word of length at most $2p$ moves the empty
word, so it represents a nonidentity element of the finite group
generated by the completed shifts.

Take $V_l$ to be the matrices of left multiplication by these generators
on the group itself, of order $m$. A nonidentity element has no fixed
points under left multiplication. The normalized trace of every
word through length $2p$ is therefore one for a word reducing to the
identity and zero otherwise. This gives trace orthogonality and
matches the empty-word matrix coefficients of the infinite shifts.
Expanding the moment into such words gives
$\tr((FF^\top)^p)/m\le d\,4^p$, since there are $d$ output coordinates
and the infinite operator norm is at most two. Finally H\"older's
inequality on the largest at most $mW$ eigenvalues yields
\[
 \frac{\norm{\Pi F}_F^2}{m}
 \le \frac{(mW)^{1-1/p}}{m}\bigl(md\,4^p\bigr)^{1/p}
 =4W(d/W)^{1/p}.
\]
This proves~\eqref{eq:moment} and the real bound.\proofdone

\lead{Unequal widths.}
Split the $l$'s into $b$ nearly equal classes. Replace $V_l$ by
$V_l\otimes e_{\rm class(l)}^\top$. Target columns remain orthogonal
with squared norms at most $\lceil d/b\rceil$. The first rank stays
$mU_0$ and the second space now uses $mbW$ dimensions on $ia$.
The proof uses slices $A_l$ padded into separate column blocks by class.
Their joint Gram eigenvalues have top sums at most those of $G$.
Indeed write $G_c=\sum_{l\text{ in class }c}A_l^\top A_l$, so
the new Gram is a direct sum of $G_c$ while $\sum_c G_c=G$.
Take any $k$ leading eigenvectors from the blocks. Within each class
let $P_c$ project onto the selected vectors, and let $P_*$ project
onto their combined span in the original space. Its dimension is
at most $k$. Then
\[
 \sum_c\tr(P_c G_c)\le\sum_c\tr(P_* G_c)
 =\tr(P_*G)\le\sum_{j\le k}\lambda_j(G).
\]
In particular the excess sums above $d$ cannot increase. Repeating
the moment argument with $bW$ instead of $W$ gives
$\delta\le2U_0\lceil d/b\rceil/N+8bW/d$ for $1\le b\le d$.

\lead{Stable rank.}
Normalize a nonzero real table by $\norm P_{\rm op}=1$, so that
$\norm P_F^2=r_*$. The amplified target equals the amplified identity
followed by $P\otimes I_m$ on the row side, hence its squared operator
norm is still at most $d$. Summing diagonal blocks of
$PP^\top\preceq I$ gives $\sum_l A_l A_l^\top\preceq d I$.
The same argument for the exchanged input gives
$\alpha_i,\alpha_j\le d/r_*$ after normalization to unit energy.
Thus the two leading sums are at most $r_*+2d\sqrt{ab}$ together.
The proof of~\eqref{eq:oneside} goes through with $r_*$ in place of
$N$ on the left, and the sum of the two excesses is at most $r_*$.
Division by $r_*$ gives the claimed stable-rank extension.

\lead{An example showing the scale of the bound.}
In the notation of Theorem~\ref{th:swap}, take $T$ proportional to $I+S$, with $S$ swapping the inputs. Both
one-input Gram matrices equal $I_d/d$. Each cut before normalization is an
orthogonal permutation plus a rank-one matrix of norm $d$ on its
fixed identity vector. The top singular value is $d+1$ and total
squared energy $2d(d+1)$. Thus $x-1=1/d$ at $a=b=1$.
The table is singular. Tensor it with the digit permutation on $m^2$
letters in Corollary~\ref{th:separation} of Section~\ref{sec:pair}, whose two cuts have $m^2$ equal nonzero
singular values by disjoint indicator supports. In dimension $D=dm^2$
both width-$m^2$ gains are unchanged. The stable rank is the squared Frobenius norm divided by the squared
operator norm. On $ij\mid kl$, $I+S$ has operator norm two and the
digit permutation has stable rank $m^4$. Singular values multiply
under tensor products, giving stable rank $m^4d(d+1)/2$. Thus the
$W/D$ order in the stable-rank extension of Theorem~\ref{th:direct}
is necessary for this larger class of targets.

\topic{Integer readers}{A rank bound from the parity of the entries}\label{sec:ranktest}
\lead{Proof of the integer bound in Theorem~\ref{th:direct}.}
Every allowed correction preserves parity. We turn each table
into a matrix over a field where $1+1=0$. Each erroneous entry
can lower its rank by at most one. It will suffice to show that
the two targets have combined rank at least $N$. We must handle
the fact that the sum is integral even if its factors are real.

\stephead{Step 1. Bound the rank in terms of width and error.}
Let $u_j,q_l$ have length $r$ and $v_j,p_l$ have length $s$.
Use a separate indeterminate for every entry in these four families.
Form a matrix with $drs$ rows and columns by replacing each table
entry by a rank-one matrix \cite{blowup,feng},
\[
 \mathcal F(X)=\sum_{ij kl} X_{ij,kl}\,
 (e_i\otimes u_j\otimes p_l)(e_k\otimes v_j\otimes q_l)^\top .
\]
For a term $A_{ij}B_{kl}$ fix the coordinates of $v_j$ and $p_l$.
The sum over $i,j$ then appears on the row side alone and the sum
over $k,l$ on the column side alone. This gives one outer product
per coordinate pair, at most $s^2$. For $C_{il}D_{jk}$ fix the
coordinates of $q_l$ and $u_j$ instead, at cost $r^2$.

Every minor of $\mathcal F(X)$ of order above $U_0s^2+Wr^2$ thus
vanishes as a polynomial over the reals. Its coefficients are integers
because $X$ is integral. They are all zero as integers and remain
zero after reduction modulo two. We reduce only these identities.
This avoids trying to reduce real factors individually.

Work now over the field of rational functions in the indeterminates
over $\mathbb F_2$. The delivery rule gives $\mathcal F(A)=\mathcal F(X)$
there. Each entry where $A$ and $Q$ differ contributes at most
one rank to $\mathcal F(Q-A)$ and at least one unit of squared error
over the integers. Hence
\begin{equation}\label{eq:ranklift}
 \operatorname{rank}\mathcal F(Q)\le U_0s^2+Wr^2+\norm{A-Q}_F^2 .
\end{equation}
It remains to show that the two ranks on the left sum to at
least $N$. It suffices to find one independent contribution per
cell in at least one of the two matrices.

\stephead{Step 2. Separate columns and rows using two graphs.}
Each requested product corresponds to an edge in each of two
graphs. In the graph of $P$, entry $(i,j,k,l)$ joins vertex
$(i,l)$ on the left to $(j,k)$ on the right. In the graph of $SP$
it joins $(j,l)$ to $(i,k)$. Write $a,b,c,f$ for the numbers of
edges incident to these four vertices, respectively. These numbers
are their \emph{degrees}. There are no repeated edges since the
endpoints determine the request. Call a vertex \emph{low} if its
degree is at most $r$ and \emph{high} otherwise.

The point of the graphs is to identify requests that give
independent contributions to rank immediately. An edge joining
two low vertices will have a row and a column of its own after
a change of basis. We will treat the remaining edges together.
At fixed $i$ the row-side vectors $u_j\otimes p_l$ can be put into
independent blocks indexed by $l$. Here are the details. In each
block of degree $a$ keep $\min(a,r)$ ends. There are at most $d$
ends altogether, because each $j$ appears once for that $i$. List
the retained ends consecutively by block and assign them to $r$
bins cyclically. No bin sees the same block twice, and each bin has
at most $\lceil d/r\rceil\le s$ ends. Specialize the distinct $u_j$
to the corresponding bin vectors and take $p_l=(1,t_l,\ldots,
t_l^{s-1})^\top$ for distinct indeterminates $t_l$. Within each
bin independence follows from the Vandermonde determinant. Across
bins it follows from disjoint coordinates.

This specialization witnesses a nonzero minor and therefore proves
the same independence for generic vectors. A block of higher degree
has dimension at most $r$ anyway. The argument applies at every $i$
simultaneously, since a finite product of nonzero polynomials is
nonzero. On the column side fix $k$, group by $j$ and use distinct
$l$ in the same argument for $v_j\otimes q_l$.

Change bases in these independent blocks. In a low block send every
incident end to a separate unit vector. In a high block keep the
$r$ coordinates of the original $u_j$ or $q_l$. This represents the
matrix as a block array with one outer product per edge. Though the
basis changes used a field, the resulting entries are polynomials.
Any subsequent substitution can only lower their generic rank.

Every edge with two low endpoints now supplies a unit pivot in
a row and column used by no other edge. Remove those pivots. Let
$H$ consist of the requests for which \emph{neither} graph has
two low endpoints, using the original degrees. We have proved
a rank sum of at least $N-|H|$. We still need $|H|$ more.

\stephead{Step 3. Divide the remaining requests between the graphs.}
For a request $e\in H$ write $m_e=a+b$ and $n_e=c+f$. Mark it in
the first graph with probability $p_e=\min(1,n_e/m_e)$ and in the
second using the swapped ratio. Set $p_e=0$ off $H$. Take marks
independently within each graph. Define
\[
 S_0=\sum_{e\in H}\min(n_e/m_e,m_e/n_e).
\]
The expected total number of marks is $|H|+S_0$. The surplus $S_0$
bounds the losses from collisions and dependent columns. For a vertex $v$ let $d_v$
be its degree and $w_v=\sum_{e\ni v}p_e$ its expected mark count.

At a fixed left vertex $(i,l)$ the labels $j$ of its incident edges
are distinct, as are their labels $k$. Thus the sum of opposite
degrees at $(j,l)$ is at most the total degree for fixed $l$, namely
$d$. The degrees at $(i,k)$ similarly sum to at most $d$.
At a right vertex the same reasoning fixes $j,k$ and varies $i,l$.
Consequently $\sum_{e\ni v} n_e\le2d$ in the first graph, and
Cauchy--Schwarz gives
\[
 \begin{aligned}
 \sum_v d_v w_v^2
 &\le 2d\sum_v d_v\sum_{e\ni v}p_e^2/n_e\\
 &=2d\sum_{e\in H} m_ep_e^2/n_e=2d S_0 .
 \end{aligned}
\]
The identical bound holds for the other graph. We kept the original
degrees so all these upper bounds still apply after removing pivots.

\stephead{Step 4. Extract independent columns from the marks.}
In the high right blocks, specialize each $q_l$ to a uniformly
chosen coordinate vector, independently by label $l$ and independently
of the marks. Keep left vectors generic. Call a column active if
it receives a mark. At a high right vertex the labels $l$ are
distinct. Each pair of marks collides with probability $1/r$.
The number lost by counting an active column only once is at most
the number of colliding pairs. Its expectation is bounded by
\[
                         \sum_{v\ {\rm high\ right}}\frac{w_v^2}{2r}.
\]

Order the active columns uniformly. Edges in one column at
$(j,k)$ have distinct $l$, hence distinct left vertices $(i,l)$.
Projection onto a left block therefore sees at most one edge
of that column. Conversely, edges at one left vertex have
different right neighbors, hence different columns.
At a low left vertex all incident vectors are distinct unit
vectors and $d_v\le r$, so no mark can fail. At a high vertex
the first $r$ active ends, or all if fewer, have independent
vectors $u_j$ by genericity and distinctness of $j$.
Each of their columns thus enlarges the span even after projection
onto this block. One witness per column suffices. Charging all
failed marks can only overestimate the loss.

Write $b_0=r-1$, $x_v=d_v/b_0$ and
\[
 F(x)=\max_{0<t\le x}(t-1)_+/t^2\le1/4.
\]
Condition on the active columns and on a mark at $v$. If $j$ ends
there are active, this mark fails the order test with probability
$(j-r)_+/j$. It is at most $(j-1)F(x_v)/b_0$, by substituting
$t=(j-1)/b_0$ when $j>r$. Only a high vertex can fail.

Given a particular mark, the expected number of other active ends
at its left vertex $v$ is at most
\[
              w_v+\frac1r\sum_{w\sim v,\ w\ {\rm high}}w_w.
\]
Indeed a different end may itself be marked, or its column may
contain a mark at the same high right neighbor. A different incident
edge at $v$ has a different neighbor, so the conditioned mark cannot
cause this latter collision. For each other mark at that neighbor
the collision probability is $1/r$. Summing the probability bounds
over the other ends gives the display. No independence between
collisions at different vertices is needed.

\stephead{Step 5. Bound the number of dependent columns.}
Let $L_+,R_+$ be the high vertices on the left and right.
Write $F_v=F(x_v)$. At $w\in R_+$ the expected number of
colliding pairs is exactly
\[
 \frac1r\sum_{\substack{e<f\\e,f\ni w}}p_ep_f
   =\frac{w_w^2-\sum_{e\ni w}p_e^2}{2r}.
\]
Here we used independence of the two marks and the distinct
bin labels at that vertex. On the left, multiply the conditional
failure bound in Step 4 by $p_e$ and sum over $e\ni v$.
The expected mark count minus the generic rank of the remaining
matrix is therefore at most
\[
 \sum_{w\in R_+}\frac{w_w^2}{2r}
 +\sum_{v\in L_+}\frac{F_v w_v^2}{b_0}
 +\frac{1}{rb_0}
    \sum_{\substack{v\in L_+,\,w\in R_+\\v\sim w}}F_v w_vw_w .
\]
Apply the same argument to the transpose. Now the high left
blocks use random coordinate vectors and the high right blocks
stay generic. The first two sums exchange sides and the edge
sum uses $F_w$ instead of $F_v$. The two specializations need
not agree. Each bounds the same deficit because transposition
preserves generic rank and the expected mark count. Averaging
gives a bound for this graph of
\[
 \sum_{v\ {\rm high}}\left(\frac{w_v^2}{4r}
                  +\frac{F_v w_v^2}{2b_0}\right)
 +\frac{1}{2rb_0}\sum_{\{v,w\}\ {\rm high\text{-}high}}
                       (F_v+F_w)w_vw_w.
\]
In the edge sum use $2w_vw_w\le w_v^2+w_w^2$. The coefficient at
$v$ is then at most $d_v(F_v+1/4)/(4rb_0)$. Using $r\ge b_0$ gives
the upper bound
\[
 \sum_{v\ {\rm high}}\frac{w_v^2}{4b_0}
 \left[1+(2+x_v)F_v+x_v/4\right]
 \le \frac{3}{8b_0^2}\sum_v d_v w_v^2 .
\]
To check the last inequality, the bracket is at most $3x/2$ for
$x\ge1$. For $x\ge2$ use $F(x)=1/4$. For $1\le x\le2$ use
$F(x)=(x-1)/x^2$ and multiply through by $4x^2$. The difference is
$5x^3-8x^2-4x+8$. With $t=x-4/3$ this equals
$(12+5t)t^2+4t/3+8/27$, positive since $12+5t\ge31/3$ and the
resulting quadratic lower bound has negative discriminant.

By Step 3 the two graphs together lose at most
$3dS_0/(2b_0^2)\le S_0$ in expectation. Thus their deterministic
remaining rank sum is at least the expected number of marks minus
this loss, or $|H|+S_0-S_0=|H|$. The low--low pivots bring the
sum to at least $N$. Add~\eqref{eq:ranklift} for the two delivered tables,
rearrange and optimize them separately to obtain the integer bound
in~\eqref{eq:direct}.\proofdone

This direct test also works for any integer moduli at least two,
even different ones per task. Reduce each table at a prime dividing
its modulus. The integer proof in Section~\ref{sec:jointfit}
uses parity.

For a sense of scale, let $d=2^{100}$ and $U_0=W=2^{90}$.
For equal groups and full information, equation~\eqref{eq:direct}
gives lower bounds of $.4951$ and $.4978$ in the two models
(rounded down). Solving one group gives $.5$. The estimate is
less useful if one width is much larger than $d$. We next derive
the full tradeoff between the two widths.

\input{frontier}
\input{prices}

\partpage{Learning with two routes}{How training changes the choice of layout}\label{sec:transferlaw}
A learner who knows the signs of only one group should favor
that group when arranging the table. For partial knowledge of
both groups we first use a bound that holds for every layout,
including one chosen from a stored message. Take
$g_P+g_{SP}\le1+\delta$ with the smallest applicable $\delta$
from Theorems~\ref{th:direct} and~\ref{th:pair}, capped at one.

\lead{The value of an uncertain sign.}
If the conditional mean of a sign is $b$, a real reader can scale
the table by $b$ and gain $b^2$. For an integer prediction the
best options for a single sign are zero, with loss one, and the more
likely sign, with loss $4(1-|b|)/2$. Thus a squared mean $z$
gives gain $\phi(z)=z$ for real values or
$\phi(z)=(2\sqrt z-1)_+$ for integers. For $y\ge0$ define
\[
 V(y)=\max_{0\le x\le y}x\phi\big(F(\min\{1,B/x\})\big),\qquad
 A(y)=\max_{j\in\{0,\ldots,\lfloor y\rfloor\}} j\phi(L_{j,B})
\]
with zero terms at $x,j=0$. In these formulas $F$ and $L$ come from~\eqref{eq:F}
and~\eqref{eq:code}. The continuous maximum $V$ bounds the
information any storage rule can keep. The integer maximum $A$
uses the explicit compression scheme of Lemma~\ref{th:code}.
\result{th:jointlaw}{Theorem}{Four budgets with a common permutation}
Let $r=\min(T,M)$ and $s=\min(T,M+J\delta)$. Then
\begin{equation}\label{eq:bridge}
 \boxed{\quad
 1-\frac{\eta_K}{n}V(s)\ \le\ E^*(K,W,B,T)\
 \le\ 1-\frac{\eta_K}{n}A(r).\quad}
\end{equation}

\lead{Proof.}
At state $U$ write $g_i$ for the capacity of task $i$'s
orientation. There are $J$ pairs of opposite tasks and $M-J$
additional tasks with gain at most one. Thus
$\sum_i g_i\le J(1+\delta)+(M-J)=M+J\delta$ even if the layout
depends on $U$. Given signed posterior mean $\mu_i$,
the conditional gain before the mask factor is at most
$g_i\phi(\mu_i^2)$. Over the reals optimize the scale on each line.
For a delivered integer table $D$ put $t=|\langle D,Q\rangle_F|$
and $e=\norm D_F^2$. Since $Q$ has entries zero and one, every
absolute entry contributing to $t$ is bounded by its square.
Thus $t\le e$. The unnormalized gain is at most $2bt-e$, with
$b=|\mu_i|$. This is nonpositive for $b\le1/2$. Otherwise
\[
 (2b-1)(2t-e)-(2bt-e)=2(1-b)(e-t)\ge0 .
\]
Either sign of the table is feasible, so $2t-e\le Ng_i$ by the
known-sign optimum. This proves the conditional bound. Independent
masks contribute $\eta_K$ by the expansion in~\eqref{eq:identity}.

With $c_j$ from Lemma~\ref{th:adapt}, convexity of $b\mapsto\phi(b^2)$,
its zero at zero and conditional Jensen give
\[
 \sum_i\E[g_i\phi(\mu_i^2)]
 \le \E\sum_{j\le\tau} g_{J_j}\phi(c_j^2).
\]
Keep weights $a_j=g_{J_j}$ only at positive payoffs, zero elsewhere.
Their expected total $x$ is at most $s$. Also
$\E\sum a_jD(c_j^2)\le B$ by the transcript bound and $a_j\le1$.
For $x>0$, Jensen with weights $a_j/x$ on the joint space of paths
and steps gives the claimed $V(s)$ bound. Indeed $F$ and
$2\sqrt F-1$ are increasing concave on $[0,1]$, and the latter
agrees with $\phi\circ F$ on the retained terms. In particular,
we must omit the zero gains before applying Jensen's inequality. The clipped
integer function need not be concave at its threshold. The result
is $\E\sum_j a_j\phi(c_j^2)\le x\phi(F(\min(1,B/x)))\le V(s)$.
For $x=0$ the gain is zero.

Conversely, query $j\le r$ signs with a layout serving the larger
group. For reals use Lemma~\ref{th:code} and posterior means.
For integers copy $\min(j,B)$ signs, gaining $\min(1,B/j)$ per query
for $j>0$. At $B<j$ we can instead use its nearest codeword.
A wrong sign costs four, so the gain is at least $1-4\delta_{j,B}$.
The better choice gives at least $\phi(L_{j,B})$ since
$z\ge2\sqrt z-1$. Return zero on all other tasks.\proofdone

\phantomsection\label{sec:phase}
\result{th:rate}{Corollary}{How close the error bounds are}
The width of~\eqref{eq:bridge} is at most
\[
   \frac{\eta_K}{n}\big[J\delta+11+8\ln(n+1)\big].
\]
Indeed enlarging the budget in $V$ by $z$ adds at most $z$ since
the gain per unit decreases and is at most one. Round a maximizer at $r$
down, losing at most one. At the resulting $j\ge1$, apply the
$2$-Lipschitz bound for $\phi$ to~\eqref{eq:finite} and use
$4j\mathrm e^{-(j+1)}<1$. At $j=0$ the bounds for the signs agree.\proofdone

The partial layout in Section~\ref{sec:tiles} also gives gain
$\eta_K\theta A(\min(T,n))/n$ by applying the code to both groups.
Use $r=s=\min(T,n)$ if both fit. Subtract $I^*$ for $\Gamma$.

\topic{A finite reduction}{An exact calculation for a small number of signs}\label{sec:finite}
With few tasks the approximation error in Corollary~\ref{th:rate}
can exceed the entire loss. We can compute the contribution from
the signs exactly, leaving only the uncertainty about the layout.

For a fixed message $U$, sum $\phi(\mu_i(U)^2)$ within each group.
Call the larger sum $a$ and the smaller $b$. They measure the gains
if the layout could serve the two groups separately. The smaller
group can have the larger gain. For $0\le t\le1$ define
\[
 C(t)=\max_{\text{query tree, memory encoder}}\E[a+t b].
\]
At $t=0$ we can concentrate on the better-known group after seeing
the state. At $t=1$ we value both groups fully. Here is a finite,
though potentially slow, procedure to compute this function. Enumerate depth-$\tau$ trees without repeats and
partitions of their leaves into at most $2^B$ cells. Each leaf has
mass $2^{-\tau}$. Average the signs within a cell, assigning zero
at leaves where a sign was not read. The cost can be exponential or
worse in $n$ but is independent of $d$ for a given $t$.

\result{th:finitebridge}{Theorem}{From learning signs to predicting products}
In Theorem~\ref{th:jointlaw}, using $\theta,\kappa$ from
Section~\ref{sec:tiles},
\begin{equation}\label{eq:signcap}
 \frac{\eta_K}{n}\max\{C(\kappa),\theta C(1)\}\le1-E^*
 \le\frac{\eta_K}{n}\min\{V(s),C(\delta)\}.
\end{equation}
The gap is at most $\eta_K\min\{(\delta-\kappa)J,(1-\theta)C(1)\}/n$.
For $T\ge M$, $C(0)$ equals the best total gain from encoding the
$M$ signs of the larger group into $B$ bits.

\lead{Proof.}
Take the code optimal for $C(\kappa)$. Once the state is known,
choose the partial layout serving the better-known group fully and
a fraction $\kappa$ of the other. On every covered coordinate use
the posterior mean in the real model. In the integer model round it
to the nearest of $-1,0,1$. The resulting expected gain per covered
coordinate is exactly $\phi(\mu_i^2)$ in either case. Uncovered
coordinates give zero gain. Alternatively take the code for $C(1)$
and serve a fraction $\theta$ of both groups. Conversely both capacities
are at most one and sum to at most $1+\delta$, giving $a+\delta b$
by the conditional argument in Theorem~\ref{th:jointlaw}. In detail,
assigning capacities $g_1,g_2$ to the two sums gives
$ag_1+bg_2=(a-b)g_1+b(g_1+g_2)\le a+\delta b$.
Since the smaller utility $b$ cannot exceed $J$, every code has
slope at most $J$ as a function of $t$. The maximum $C$ is likewise
$J$-Lipschitz and increasing. The first construction implies
$\kappa\le\delta$, so one gap bound follows by subtracting
$C(\kappa)$ from $C(\delta)$. The other follows from
$C(\delta)\le C(1)$.
In particular the gap is bounded by
$\eta_K\min\{\delta/2,(1-W/d)_++4/\sqrt d\}$, using $C(1)\le n$
and $m_0^2\ge d-2\sqrt d$. Thus the interval shrinks uniformly in
$K,B,T,M,J$ at both $W=o(d)$ and $W/d\to1$ for equal widths.
Inside the linear regime it need not be narrow.

\lead{Using only one group when $t=0$.}
In fact at every $T$, $C(0)$ is the optimal total gain from the
larger group alone at the same $B,T$. Pair the smaller group's
tasks with distinct members of the larger group. A state contributing
to $C(0)$ predicts at most one member of each pair. The argument
in the \hyperref[sec:slots]{one-layout proof} then reduces the problem to $M$
signs, with no increase in queries. The reverse bound uses the
larger group itself. When $T\ge M$ every one of its signs can be
read.\proofdone

\result{th:few}{Corollary}{Exact risk with few bits}
Put $u=\min(B,\tau)$. If $B\ge\tau-3$, $B\le2$, or $B\le8$
with integer predictions, then $C(t)=\min(M,u)+t(u-M)_+$.
Thus $1-E^*=\eta_K u/n$ at every width if $u\le M$.

\lead{Proof.} Copy in the larger group first. Since $a\le M$,
we have $a+tb=(1-t)a+t(a+b)$. Thus bounding $\E(a+b)$ by $u$
also bounds $\E a$ by $\min(M,u)$ and gives the stated upper bound.
Copying uses the larger group first and attains it.
Sections~\ref{sec:code} and~\ref{sec:memory} cover the first two
cases since $\phi(x)\le x$. For integers it remains to consider
$3\le B\le8$ with $B<\tau$. Drop the layout restriction. Each state has a ternary
prediction $v\in\{-1,0,1\}^n$ by rounding posterior means. For fixed $v$ on the full sign cube,
$Y_v=2\ip v\sigma-\norm v^2$ has law $k-4Z$ with
$k=\norm v^2$ and $Z\sim\mathrm{Bin}(k,1/2)$. Indeed each nonzero
prediction contributes one if correct and $-3$ if wrong. The stored
state can choose at most the largest score among the fixed vectors,
even if it is selected adaptively. Put $a=B-2$ locally in this proof.
It suffices to show $\E(Y_v-a)_+\le2^{1-B}$,
since the maximum score is at most $a$ plus the sum of positive
excesses over at most $2^B$ states. This gives the total upper bound
$a+2^B2^{1-B}=B$.

Put $m=k-a$. For $m\le0$ the excess vanishes. Otherwise we need
$\sum_{i\ge0}\binom{k}{i}(m-4i)_+\le2^{m-1}$.
At fixed $m$ the worst case is $k=m+6$ because $a\le6$ and each
binomial coefficient increases weakly with $k$. For $m=1,\ldots,15$
the respective left sides are
\[
  1,2,3,4,16,30,46,64,189,346,538,768,2008,3634,5706 .
\]
For $m\ge16$ take this worst case ($B=8$, $k\ge22$).
Using $z_+\le(8/9)(3/2)^z$ for integer $z$ (maximum ratio at
$2,3$), the expected excess is at most
$(8/9)(2/3)^6(97/108)^k<1/128$, since
$\E(3/2)^{Y_v}=[(3/2+(2/3)^3)/2]^k$.\proofdone

\clearpage
\stephead{Can we reuse the result of one training experiment?}
So far we have optimized the bits for a given width bound. Suppose
instead that we have already measured how well two systems do
when the signs are known. Can this tell us which system to use
when memory is scarce?

Consider a message under which a task's sign is positive with
probability $3/4$. Even a perfectly placed table has different
values under our two rules. A real predictor returns half the
table. Its expected squared error is
$(3/4)(1/2)^2+(1/4)(3/2)^2=3/4$. An integer predictor can return
zero or the whole table, each at cost one. Neither gains anything
over zero in the integer case. What distinguishes the rules is
the ability to adjust the size of a prediction to the information
that survives compression.

The next theorem uses this observation in three ways.
\begin{center}\small
\begin{tabularx}{\linewidth}{@{}p{.28\linewidth}Yl@{}}
\toprule
Given & What to compute & Page\\
\midrule
Width exponents & The largest compatible set of signs
for equal weights and a common rule. & \pageref{sec:slots}\\
Fixed real widths & One curve obtained from known-sign
fits at different relative weights. & \pageref{sec:fixedreal}\\
Fixed integer widths & A finite table of gains at different
levels of confidence, for each layout. & \pageref{sec:intgrid}\\
\bottomrule
\end{tabularx}
\end{center}
The distinction between a known sign and a partially learned sign
also matters when comparing two systems that use \emph{the same}
integer rule. The example on page~\pageref{sec:separation} shows
how this can affect the best training strategy.

\clearpage
\topic{The value of a message}{What a learner needs to know about the model}\label{sec:oracle}
We first state the rule for an arbitrary shared decision. A layout
is one example. A set of sensors or a choice of features can play
the same role if each task then fits its own predictor.

\lead{The experiment.}
Let $j=1,\ldots,r$ index groups of tasks. A task in group $j$
has target $S_iY_j$, where $\E\|Y_j\|^2=1$. Its prediction is
a function of test data $Z$. The joint test law is independent
of the signs and training record. A training rule $a$ produces a
finite message $U$ before an independent test task is drawn. Allow any
family of such rules, and even correlated signs. Given the message,
the learner makes one shared choice $p$. Each task then chooses
its own prediction in a class $\mathcal F_{pj}$ containing zero
and closed under negation. Predictions have finite second moments.

\result{th:profile}{Theorem}{Main Theorem B. Learning with a shared decision}
Call the absolute conditional mean of a sign its bias. At bias
$b\in[0,1]$, define the best gain
\[
 f_{pj}(b)=\sup_{v\in\mathcal F_{pj}}
     \{2b\,|\E\ip{Y_j}{v(Z)}|-\E\|v(Z)\|^2\}.
\]
Use task probabilities $w_i$ and $b_i=|\E[S_i\mid U]|$. Then
\[
 \boxed{\quad 1-E^*=\sup_a \E\!\left[\sup_p
               \sum_i w_i f_{p,j(i)}(b_i)\right].\quad}
\]
The following three conclusions describe how much of these
functions one needs.
\begin{enumerate}
\item For the widths constructed in Theorem~\ref{th:pair}, one
may replace the inner optimization by choosing an interval point
$u$ and predicting only the signs in $S(u)$, up to the same factor
$1+\delta_d$. For several fields the same statement uses $S(z)$
from~\eqref{eq:allocation} and its error allowance. For the two
orders with equal weights, independent fair signs, a common
prediction rule and exact queries, it suffices to choose one
largest such set \emph{before} training.
\item With free real rescaling, $f_{pj}(b)=b^2 f_{pj}(1)$. For two
orders at common fixed real widths this gives the curve $h$ of
Section~\ref{sec:profileintro}. The curve and all optimal risks
determine one another by~\eqref{eq:backwards}.
\item For general classes, the largest normalized change in risk
over all sign experiments equals a distance between families of
gain functions. Equation~\eqref{eq:confidence} gives the distance.
It can be tested without training using $m$ prescribed sign biases
in each of $r$ groups, with worst-case error of order $r/m$.
For integer product tables, a common \emph{finite}
grid of biases determines all the functions. The value at one
alone can miss a strict difference in optimal risk.
\end{enumerate}

\lead{Proof guide.}
After the formula, the \hyperref[sec:jointdecision]{layout argument}
proves part 1. For part 2 see \hyperref[sec:recover]{recovery}.
The \hyperref[sec:payoffs]{comparison of bias profiles} proves part 3.

\lead{Proof of the formula.}
Expand the conditional squared loss. The mixed term factors by
independence. Negation lets the predictor choose the better sign.
A separate approximation to the supremum works at each of the
finitely many tasks and messages. Average and optimize over
training. With real rescaling, completing the square gives
$1-b^2+\E\|bY_j-v(Z)\|^2$ for positive mean $b$. Divide by $b$
inside the norm for $b>0$, and use zero at $b=0$. This proves the
rescaling assertion as well.

\stephead{Choosing a layout by sorting endpoints}\phantomsection\label{sec:jointdecision}
Return to the two routes and the independent test masks of
Section~\ref{sec:learn}. Write $p_i=b_i^2$ for a real task and
$p_i=(2b_i-1)_+$ for an integer task. The latter is the gain from
rounding the posterior mean to the nearest of $-1,0,1$. Put
\[
     V_{\rm signs}=\sup_a \E\max_{0\le u\le1}
                          \sum_{i\in S(u)}w_i p_i .
\]
For every sign law and training family as above,
\begin{equation*}\tag{S}\label{eq:signsplit}
 \eta_K V_{\rm signs}\le 1-E^*
       \le \eta_K(1+\delta_d)V_{\rm signs}.
\end{equation*}
As in Theorem~\ref{th:pair}, only the first inequality needs the
constructed widths. Indeed, at each message the calculation in
Theorem~\ref{th:jointlaw} bounds the gain by
$\eta_K\sum_i w_i p_i g_i(\pi)$. Theorem~\ref{th:pair} applies with
these very weights. For the reverse bound use its exact layout on
a maximizing set and predict each sign by its optimal scalar.
When each task can run any of the same training rules privately,
$I^*=1-\eta_K\sum_i w_i\sup_a\E p_i$ by the one-task calculation.
Subtract this from the loss bounds for $\Gamma$.

\lead{A three-task example.}
Suppose only A and B conflict, as in Section~\ref{sec:together}.
For equal weights and real outputs, a message with biases
$(1,1/2,1/2)$ gives scores $(1,1/4,1/4)$ before weighting.
Choose A and C. With all inputs visible the gain guaranteed by
this message at the constructed widths is $(1+1/4)/3=5/12$.
If the rule is integer, a bias of $1/2$ is a tie between zero
and one, so only A contributes. The guaranteed gain drops to
$1/3$. The same interval test applies in both cases.

\lead{What changes if the widths are already fixed?}
If the list of different widths grows with $d$, optimize the two
interval tests on page~\pageref{sec:actualwidths} at weights $w_i p_i$
for each message. Taking the same expectations and suprema gives
the corresponding two bounds in~\eqref{eq:signsplit}. Neither
error allowance depends on the number of possible messages.

\clearpage
\phantomsection\label{sec:manylearn}
\stephead{More than two requests}
For the field model on page~\pageref{sec:fieldrequests}, use
\[
   V_D=\sup_a\E\,\mathcal W_D((w_i p_i)_i).
\]
Then~\eqref{eq:signsplit} holds with $V_D$ in place of
$V_{\rm signs}$ and the allowance of~\eqref{eq:allocation}.
The coefficients may depend on the message and the test task,
but are fixed before the observation mask is drawn.
Each requested table is a permutation of all products,
so averaging over the mask and using the posterior sign give
the same upper bound as before, entry by entry.
The multiplicative error in~\eqref{eq:allocation} is uniform
in the weights. It therefore holds at the random weights
$w_i p_i$ for every message, even if their sum is tiny. At the constructed widths the
chosen subset fits exactly and the scalar predictions attain the
lower bound. This proves the claim for correlated signs as well.

For the $n$ requests on page~\pageref{sec:allproper}, this says
\[
             V_D=\sup_a \E\left[\sum_i w_i p_i-\min_i w_i p_i\right].
\]
Suppose the weights are equal, the signs independent and fair,
the queries exact and $B\ge\min(T,n-1)$. The bracket is at most
$(n-1)/n$. It is also at most $T/n$ by the query calculation on
page~\pageref{sec:recover}, since $(2b-1)_+\le b^2$.
Querying and storing any $\min(T,n-1)$ signs attains the smaller bound. Consequently
\[
             1-E^*=\eta_K\,\frac{\min(T,n-1)}{n}
                   \big(1+O(d^{-\nu})\big).
\]
With $T\le n-1$ the query bound applies to the full gain itself,
so equality holds without the error term. Indeed every known-sign
gain is at most one. Even perfect observation of one more sign
when $T=n-1$ can therefore save only a vanishing amount of loss.

\lead{Which conclusion needs two orders?}
For arbitrary $B$ the formula for $V_D$ still optimizes over
messages. To replace the message-dependent subset by a fixed
one, the next proof pairs incompatible requests. The example
above has no incompatible pairs, so that proof would supply one
slot too many. We make no general fixed-subset assertion here.

\clearpage
\stephead{When one layout can be fixed before training}\phantomsection\label{sec:slots}
Let $s_*=\max_u|S(u)|$. Suppose the $n$ tasks have equal weights,
all signs are independent and fair, queries reveal signs exactly
and all predictions use the same rule, real or integer.
Write $C_m(B,T)$ for the best total gain on $m$ independent signs
with the same storage and query limits and no layout restriction.
Then
\[
                n V_{\rm signs}=C_{s_*}(B,T).
\]
In particular the gain achievable using one fixed largest set
is within a factor $1+\delta_d$ of the optimum. This compares
\emph{optimized} training procedures. Changing the layout can
still help a particular procedure, as in Section~\ref{sec:profileintro}.

\lead{Proof.}
Join conflicting tasks by an edge. This graph is bipartite. Its
largest independent set has size $s_*$ by the interval argument
in Theorem~\ref{th:pair}. It has a matching of size $n-s_*$
by K\H{o}nig's theorem \cite{goemans}. To see this, take a maximum
matching and start at unmatched left vertices. Traverse unmatched
edges from left to right and matched ones back. No unmatched right
vertex is reached, since that would give an augmenting path.
The unreached left and reached right vertices cover all edges,
with exactly one vertex from each matched pair and no others.
Every cover needs that many vertices and its complement is
independent. This proves the count.

Put the two ends of each matched edge into one slot. Give each
remaining task its own slot, making $s_*$ slots in all. Fix the
original tree, its message encoder, a best set for each message
and the associated sign predictions $v_i$, zero off the set. Each
slot has at most one active prediction. The realized score is
$\sum_i(2v_i S_i-v_i^2)$.

Assign an independent fair sign $Z_j$ to each slot and an independent
fair flip $e_i$ to each task. Feed the original tree the signs
$S_i=e_i Z_{{\rm slot}(i)}$. Averaged over the flips, these are
independent fair signs. Fix a flip pattern giving at least the
original expected score. Simulate each query by reading its slot,
reusing an earlier reply if available. Keep the original message.
For a slot with an active prediction use $e_i v_i$, and otherwise
use zero. The score is identical on each path, including the
squared costs. The simulation uses at most $T$ queries and $B$
bits. This proves the upper bound. Conversely use a best code
on one largest set. The argument also proves the reduction for
$C(0)$ in Theorem~\ref{th:finitebridge}, by pairing the groups
directly.\proofdone

For the three tasks on page~\pageref{sec:intervalexample}, two
queries and two bits suffice for gain $2/3$ with all inputs visible
at the constructed widths. When the third task becomes compatible,
its availability changes nothing at that training budget. A third
query and bit make the change visible.

\clearpage
\topic{Recovering the curve}{Reading the learning curve backwards}\label{sec:recover}
Here $a,b$ denote the larger and smaller totals $a_+,a_-$ of Section~\ref{sec:profileintro}.
It suffices to know the optimal losses of balanced groups in which
the learner can store every answer. The following consequence of
Theorem~\ref{th:profile} makes the converse precise.

\lead{Recovery from balanced groups.}
Use identical real widths for the two orders, full inputs, $M=J=L$ and $T=B=L+j$ for $0\le j\le L$.
Write $R_L(j)$ for the optimal loss. Then
\begin{equation}\tag{R}\label{eq:backwards}
                 \boxed{\quad h(j/L)=2(1-R_L(j)).\quad}
\end{equation}
The quantities on the right are optimal risks in the sign model.
Estimating these optima from the performance of a particular
training algorithm would require a separate guarantee.

\lead{Proof.}
Put $\tau=\min(T,n)$ and let $D_i$ indicate that sign $i$ is queried.
On paths avoiding $i$, flipping its sign preserves every reply,
the path and the message. Hence
\[
 \mathbb E[S_i\mid U]=\mathbb E[D_i S_i\mid U],\qquad
 \mathbb E[S_i\mid U]^2\le\mathbb E[D_i\mid U].
\]
Consequently $a+b\le\tau$ for each message, even for adaptive
queries. Also $a\le M$. Write $r=\min(M,\tau)$, $s=\tau-r$.
For any layout sort its two gains as $g_+\ge g_-$. Then
\[
  a g_+ + b g_-
   = a(g_+-g_-)+(a+b)g_-
   \le r(g_+-g_-)+\tau g_-=r g_++s g_- .
\]
When $B\ge\tau$, query $r$ signs in the larger group and $s$ in
the other and store all replies. This attains the bound after
maximizing over layouts, since either orientation is allowed.
Thus $1-E^*=\eta_K r h(s/r)/n$ for $r>0$. Setting $r=L$, $s=j$,
$\eta_K=1$ proves~\eqref{eq:backwards}.\proofdone

\lead{Two different limits on learning.}
At $j=0$ the error is exactly $1/2$ at every width. At $j=L$
it is the optimal error of the original two unsigned requests.
Below the width boundary, $1\le h(t)\le1+t\,O(d^{-\eta})$
by convexity and Theorem~\ref{th:pair}. Even learning the
remaining $L$ signs then buys at most $O(d^{-\eta})$ in loss.
With an exact layout, $h(t)=1+t$ and each extra sign saves $1/(2L)$.

\clearpage
\topic{Finite resolution}{From a finite grid to all budgets}\label{sec:grid}
\lead{Finite grid guarantee.}
Suppose each $R_L(j)$ is known within $\epsilon$. Interpolate the
values in~\eqref{eq:backwards} linearly. The resulting curve
$\widetilde h$ satisfies
\[
 \|\widetilde h-h\|_\infty\le 2\epsilon+\frac1{4L},\qquad
 |\widetilde E^*-E^*|\le
 \frac{\eta_K M}{n}\left(2\epsilon+\frac1{4L}\right)
\]
for \emph{any} groups and budgets at these widths, using the
formula of Theorem~\ref{th:profile}. The same bound holds for
$\Gamma$ because its private baseline is known.

Indeed, at fraction $u$ along a grid interval $[l,r]$, convexity
places the true curve below its chord. The chord exceeds the value
at $t=l+u/L$ by at most $u(h(r)-h(t))\le u(1-u)/L$ by monotonicity
and the slope bound. Perturbing the endpoints adds at most
$2\epsilon$. Finally $a\le M$, and averaging and maximizing do
not increase a uniform bound.\proofdone

There is no loss in this comparison with all budgets available.
For two real architectures of the stated form, let $E^*_i$ denote
the risks for the same sign experiment. Over $M,J,B,T,K$ with
$\eta_K>0$ and the same input dimension,
\[
 \sup\frac{n\,|E^*_1-E^*_2|}{\eta_K M}
       =\|h_1-h_2\|_\infty .
\]
The preceding argument bounds the left side from above.
Equation~\eqref{eq:backwards} attains the difference at every
rational weight. Continuity gives equality.\proofdone

\topic{Fixed real widths}{Computing with one curve at fixed widths}\label{sec:fixedreal}
Now use the two groups of $M,J$ tasks from Theorem~\ref{th:jointlaw},
with a common pair of real widths at any fixed $d$. Put
\[
 H(x,y)=\max_\pi(xg_P+yg_{SP}),\qquad h(t)=H(1,t),\quad 0\le t\le1.
\]
Swapping addresses interchanges the gains. Thus for $x\ge y\ge0$,
$H(x,y)=x h(y/x)$ with zero at the origin. Each layout gives a
line. Its slope lies in $[0,1]$. A corner of their maximum marks
a change in preferred layout. For $d=3$, Theorem~\ref{th:thin}
gives $h(1)\le17/9$ at $(U_0,W)=(1,1)$ and $h(1)=2$ at $(2,1)$.

Use $a,b$ from Section~\ref{sec:finite}. By the rescaling identity
and the mask calculation~\eqref{eq:identity},
\[
      1-E^*=\frac{\eta_K}{n}\max_{\rm tree,encoder}\E H(a,b).
\]
Sections~\ref{sec:recover}--\ref{sec:grid} proved the converse and
the finite-grid guarantee using this identity. Here is a way
to avoid enumerating trees, with a finite error allowance.
Put $r=\min(M,\tau)$, $s=\tau-r$, $u=\min(B,\tau)$ and
\[
 V_*=\max_{\substack{i+j=u,\ 0\le i\le r,\ 0\le j\le s\\i,j\ {\rm integers}}}
 H\big(rF(i/r),sF(j/s)\big)
\]
with zero for empty groups. At every width,
\[
 \frac{\eta_K}{n}[V_*-10-8\ln(n+1)]
 \le 1-E^*\le\frac{\eta_K}{n}[V_*+\ln2+2/\mathrm e].
\]
Uniform error $\eps$ on $h$ costs at most $\eta_K M\eps/n$ in
either formula because neither coordinate exceeds $M$ and the
maxima preserve uniform bounds. One can enclose $h$ to this
precision with $O(\eps^{-1/2}\log(2/\eps))$ real polynomial
feasibility tests, $0<\eps<1$. The tests can be expensive.

\stephead{A storage rule using whole bits.}
Query $r$ signs from the larger group and $s$ from the smaller.
Choose a split $i,j$ and one layout attaining the displayed maximum
for $V_*$. Use the two separate codebooks of Lemma~\ref{th:code}.
For a nonempty group of size $r$ the loss relative to $r F(i/r)$
before the gain multiplier is at most
\[
 r\,[F(i/r)-L_{r,i}]
 \le 4\ln(r+1)+4+4r\,\mathrm e^{-(r+1)}
 \le 5+4\ln(n+1).
\]
The gain multipliers are at most one. Sum the two allowances to
obtain the lower bound on achievable gain.

\stephead{An upper bound conditional on one message.}
Fix a nonempty state of probability $p$. Conditional on this state,
the response transcript is uniform on $p2^\tau$ leaves. Its entropy
is $\tau+\log_2 p$. Apply the chain rule within this conditional
law. For the posterior biases $c_k$ of Lemma~\ref{th:adapt} this gives
\[
 \sum_{k=1}^\tau \E[D(c_k^2)\mid U]=-\log_2 p .
\]
This identity is state-specific. A rare state can reveal more than
$B$ bits on that event, so a per-state cap of $B$ would be unjustified.

Conditional Jensen as in Lemma~\ref{th:adapt} bounds the gain by the
conditional mean of the weighted $c_k^2$. For a fixed state the
layout assigns one gain to each group. On every path at most $M$
of the distinct queries can have the larger gain. As a relaxation,
sort the squared biases against $r$ copies of the larger gain and
$s$ of the smaller. This only increases their weighted sum. Call the
conditional mean total $D$-cost assigned to the first block $i'$,
and that of the second $j'$. Sorting preserves their sum, so
$i'+j'=-\log_2p$. Applying concavity of $F$ over both positions and
paths bounds the two mean bias sums by $r F(i'/r)$ and $s F(j'/s)$.
Zero-size blocks contribute zero.

Let $V_{\rm cont}(b)$ denote $V_*$ allowing real allocations and a
total of at most $b$. Maximizing over layouts, we have bounded the
conditional utility by $V_{\rm cont}(-\log_2 p)$.

\stephead{Return to an integer budget.}
Reducing an allocation by a total of $z$ can lower its value by
at most $2\ln(2)z$ since the slopes of $F$ are bounded by $2\ln2$
and the two gains are at most one. There are at most $2^B$ states.
Writing $p_u$ for the mass of state $u$,
\[
 \sum_{u:p_u>0}p_u(-\log_2p_u-B)_+
 \le 2^B\frac{2^{-B}}{\mathrm e\ln2}
 =\frac1{\mathrm e\ln2}.
\]
For the inequality maximize $x\log_2(1/x)$ on $[0,1]$, with
$x=2^B p_u$ when the term is positive. Thus replacing the
state-dependent budgets by $B$ costs at most $2/\mathrm e$ in
expected utility.

No more than $\tau$ bits help. At integer total $u=\min(B,\tau)$
the first allocation lies in
$[\max(0,u-s),\min(r,u)]$, an interval with integer endpoints.
Round to the nearest integer there and adjust the other allocation
to keep the sum fixed. Only one argument of $H$ decreases and by
at most $2\ln(2)/2=\ln2$. This yields the upper bound.

\stephead{Computing upper and lower bounds on the curve.}
Test $h(t)>z$ for rational $t,z$ by imposing a matrix $P$ with
zero-one entries and unit row and column sums. For two reader sums
$X,Y$ as in~\eqref{eq:route}, the remaining inequality is
\[
             \norm{P-X}_F^2+t\norm{SP-Y}_F^2<N(1+t-z).
\]
The variables are the entries of $P$ and the factors of the readers.
The conditions are polynomial, so real quantifier elimination
\cite{basu} decides the strict test. Strictness allows arbitrarily
close fits when the infimum is unattained. Serving the first group
gives $h(t)\ge1$ and $h(t)\le1+t\le2$. Bisect this range to
interval width $\eps/16$ at any requested weight.

The maximum of the layout lines is convex with slopes in $[0,1]$.
Start with $[0,1]$ and inspect its midpoint. Draw the chord through
the two upper endpoint estimates. If it exceeds the midpoint lower
estimate by more than $\eps/2$, split the interval and repeat.
Otherwise this chord and its downward shift by $\eps$ enclose $h$.
Indeed the gap between the chord and $h$ is nonnegative and concave.
Joining a maximizing point to the farther endpoint shows that its
midpoint value is at least half its maximum \cite[Lemma~2.1]{secant}.

For an interval of length $l$ that is split, the true midpoint gap
exceeds $3\eps/8$ after the two $\eps/16$ allowances. It equals
$l/4$ times the increase of the secant slopes from the left half to
the right half. Over disjoint intervals the increases sum to at most
one by convexity. At that level at most $\min(1/l,2l/(3\eps))$
intervals split. Sum over dyadic $l$ on either side of $\sqrt\eps$.
Both geometric sums are $O(\eps^{-1/2})$. Each new evaluation costs
$O(\log(2/\eps))$ decisions. This proves the claimed count.\proofdone

The count measures tests of whether polynomial inequalities have
a solution. Each test may be expensive as $d$ grows. Enumerating
the sign strategies may also be costly. This argument applies to
the real model. It leaves open how to optimize over unrestricted
integer corrections.

\clearpage
\topic{Comparing systems}{What can sign experiments distinguish?}\label{sec:manyprofiles}
In Blackwell's comparison of experiments \cite{blackwell}, one
varies the information available to a decision maker and asks
which risks can be achieved. Here two systems see the same
training information. We vary which predictions they can make
with it. The loss stays fixed at squared error.

Start with the scalable predictors of Theorem~\ref{th:profile}.
Suppose the $r$ groups have $n_j\ge1$ equally weighted tasks each,
$n=\sum_j n_j$. Keep the same shared choices and classes as the
group sizes vary. Use the independent signs, queries and bit
budget of Section~\ref{sec:learn}. The test data may be arbitrary
as in the theorem. Set $g_j(p)=f_{pj}(1)$ and put
\[
 D=\{u\in[0,1]^r:u\le v\text{ coordinatewise for some }
           v\in\operatorname{cl}\conv\{g(p)\}\}.
\]
In words, take the closed convex hull of the gain vectors and
include all smaller nonnegative vectors. This operation preserves
the maximum of every nonnegative linear objective. It does not
require randomized predictions. Put $s_D(z)=\max_{v\in D}z\cdot v$.
By Theorem~\ref{th:profile}, with $z_j(U)=\sum_{i\ {\rm in}\ j} b_i^2$,
\[
       n(1-E^*)=\max_{\text{tree, encoder}}\E s_D(z(U)).
\]

\lead{Exact comparison.}
For two such systems $A,B$ on the same groups, put $m=\max_j n_j$.
The Hausdorff distance $d_{H,1}$ is the smallest $t$ for which
every point of either set is within $\ell_1$ distance $t$ of some
point of the other. Then
\begin{equation*}\tag{H}\label{eq:transferdistance}
 \boxed{\quad d_{H,1}(D_A,D_B)=
    \sup_{\mathbf n,B_{\rm mem},T}\frac n m |E_A^*-E_B^*|
    =\sup_{\mathbf n}\frac n m |E_A^*(n,n)-E_B^*(n,n)| .\quad}
\end{equation*}
Both systems face the same numbers of tasks, bits $B_{\rm mem}$
and queries $T$. The last expression sets both budgets to $n$.
Thus observing how the optimum changes with the group sizes
and full training already detects the largest normalized
discrepancy, even among memory-limited experiments.

\lead{Proof.}
For compact convex sets, the Hausdorff distance is the maximum
difference in absolute value of the support functions over
$\|z\|_\infty\le1$ \cite[Lemma~2.4]{koenig}. Indeed, inclusion
of one set in the other plus the radius-$t$ ball in $\ell_1$
is equivalent by separation to a one-sided support inequality
with allowance $t\|z\|_\infty$. Reverse the roles as well.
For our sets $s_D(z)=s_D(z_+)$, since any coordinate with
negative weight can be set to zero.

Every message has $0\le z_j(U)\le n_j\le m$. Hence its two
support values differ by at most $m\,d_{H,1}$. The learners
maximize over the same trees and encoders, so the same bound
holds after taking expectations and maxima. With full storage
and all signs queried, $z=\mathbf n$ is feasible and dominates
every other weight. Thus the last supremum tests the difference
at $\mathbf n/m$. Such directions are dense on the nonnegative
part of the unit cube's outer faces $\max_j z_j=1$. Homogeneity
and continuity give the opposite inequality.\proofdone

When each group's best private gain is the same in both systems,
their private risks agree at every budget. Equation~\eqref{eq:transferdistance}
then holds with $\Gamma$ in place of $E^*$. In the two-table model
the observation probability multiplies the gains and exchanging
the groups preserves the set. Restricting to $(1,t)$ therefore
recovers the formula of Section~\ref{sec:grid}.

\lead{Sharp accuracy with bounded group sizes.}
Let $\mathcal R_m$ be the last supremum in~\eqref{eq:transferdistance}
restricted to $1\le n_j\le m$, $\max n_j=m$. Then
\[
          0\le d_{H,1}(D_A,D_B)-\mathcal R_m\le(r-1)/m .
\]
Indeed if one weight increases by $t\ge0$, either support value
increases by between zero and $t$. Their difference therefore
changes by at most $t$ in absolute value. Keep one largest weight
at one and round the others up to positive multiples of $1/m$,
using $1/m$ for zero. This costs at most $(r-1)/m$ in total.

For $r\ge2$ and $m\ge r-1$ this allowance is exact. Put
$\delta=(r-1)/m$ and $u=(1-\delta,1,\ldots,1)$. Give system $B$
only the gain vector $u$ and system $A$ both $u$ and the first
coordinate vector $e_1$. At every tested weight $z$,
$\sum_{j>1}z_j\ge\delta\ge\delta z_1$, so $u$ is optimal for both.
At $z=e_1$ the difference is $\delta$. These menus are realizable.
For a desired coordinate gain $v$, take constant target $(1,0)$
and allow its prediction on the line spanned by
$(\sqrt v,\sqrt{1-v})$. Orthogonal projection saves exactly $v$.
This example singles out the first group. The two tables in
Section~\ref{sec:grid} have the additional symmetry of exchanging
the groups, and their experiment includes the endpoints.

\lead{Which distinctions disappear?}
A system with gains $(1,0)$ and $(0,1)$ has the same support
values as one also offering $(1/2,1/2)$. For every weight the
additional value is the average of the first two. No sign
experiment here can detect that extra choice. A requirement of
simultaneous deterministic gains of at least $1/2$ on both tasks
does distinguish them.

Identical full-training risks at all group sizes therefore force
identical optimal losses at every smaller training budget.
The key assumption here is free rescaling. If a message leaves a
sign uncertain, a real predictor can simply shrink its answer.
What must replace the known-sign gains when that option is missing?

\clearpage
\topic{Uncertain signs}{A comparison that also works without rescaling}\label{sec:payoffs}
A single number per group is no longer enough. Keep the whole
function $b\mapsto f_{pj}(b)$ from Theorem~\ref{th:profile}, with
the \emph{same} decision $p$ in all groups and at all biases.
This matters even within one group. Two tasks may have different
biases after the same message, but must still agree on a layout.

\lead{A distance with a prediction meaning.}
Let $\mathcal D_A$ be the closed convex hull of system A's tuples
$(f_{p1},\ldots,f_{pr})$, in the uniform norm. Define
\[
 \begin{aligned}
 d(A\mid B)&=\max_{f\in\mathcal D_A}\min_{g\in\mathcal D_B}
                 \sum_{j=1}^r \max_{0\le b\le1}\big(f_j(b)-g_j(b)\big),\\
 d_*(A,B)&=\max\{d(A\mid B),d(B\mid A)\}.
 \end{aligned}
\]
Each summand is nonnegative since both functions vanish at zero.
System B tries to match one tuple of A with one of its own.
We charge only for the shortfall, at the worst bias in each group.
The convex hull expresses what linear tests see.

Use $n_j$ tasks per group, $m=\max_j n_j$ and equal task weights.
Now vary the law of the signs and the allowed training rules,
always using the same experiment in both systems. Let $\mathcal R_m^0$
be the largest $(n/m)|E_A^*-E_B^*|$ for exactly $m$ tasks per group,
independent signs with arbitrary prescribed means and a constant
message. Then
\begin{equation*}\tag{C}\label{eq:confidence}
 \boxed{\quad d_*(A,B)=\sup_{\rm experiments}\frac n m |E_A^*-E_B^*|,
       \qquad 0\le d_*(A,B)-\mathcal R_m^0\le r/m .\quad}
\end{equation*}
Thus the most revealing experiments can omit training altogether
if we are free to prescribe biases. This freedom enlarges the
tests in~\eqref{eq:transferdistance}. It is not assumed in the
fair-sign example below.

\lead{Proof.}
Every function is increasing in the weak sense, convex, between
zero and $b^2$, and $4$-Lipschitz. Indeed, a prediction with
root mean square above two never improves on zero, by
Cauchy--Schwarz. All remaining lines have slopes in $[0,4]$.
Completing the square gives the upper bound $b^2$. These properties
pass to the closed convex hull, which is compact by uniform
boundedness and equicontinuity. At any message, sum the excess
of A over a matching B tuple at the actual biases. The result
is at most $m\,d(A\mid B)$. Linear optimization over the hull gives
the original supremum. Average and optimize, then interchange A
and B. This proves the upper bound for every experiment.

\stephead{Finding a test that witnesses the distance}
Take the direction $A\mid B$ giving $d_*$ and a maximizing $f$.
On a finite mesh $G$ of $[0,1]$ including both endpoints, the
shortfall with maxima restricted to $G$ differs by at most
$8r$ times the mesh size. Write its minimum over $g$ as $v_G$.
There are probability vectors $\mu_j$ on $G$ such that
\[
  \sum_{j=1}^r\sum_{b\in G}\mu_j(b) f_j(b)
       -\max_{g\in\mathcal D_B}\sum_{j=1}^r\sum_{b\in G}\mu_j(b)g_j(b)=v_G ,
\]
where the sums run over all groups and all mesh points.
Indeed take coordinates indexed by tuples $(b_1,\ldots,b_r)\in G^r$.
The compact convex set of vectors with coordinates
$\sum_j(f_j(b_j)-g_j(b_j))$ as $g$ varies misses the open set
where all coordinates are below $v_G$. A separating functional
has nonnegative coefficients since the open set is unbounded
downwards. Normalize their sum to one and take its marginals
$\mu_j$. This gives at least $v_G$, and testing a minimizing $g$
gives the reverse bound.

\lead{Replacing weights by actual tasks.}
For each $\mu_j$ take its $m$ quantiles at the midpoints
$(k-1/2)/m$, $1\le k\le m$. Their empirical distribution differs
from $\mu_j$ on every upper interval by at most $1/(2m)$.
Consequently every increasing function into $[0,1]$ changes in
mean by at most $1/(2m)$, by integrating its upper level sets.
Give independent signs those quantiles as their means and retain
no training record. The normalized gain difference is at least
$v_G-r/m$, paying for both systems. Let the mesh size tend to zero
and then $m$ tend to infinity. This proves~\eqref{eq:confidence}.
For scalable classes the functions are $b^2$ times constants, so
the distance reduces to that in~\eqref{eq:transferdistance}.\proofdone

\stephead{Why $r/m$ is the right order}\phantomsection\label{sec:sharpbias}
Even with two-dimensional predictions the gap between $d_*$ and
$\mathcal R_m^0$ can be $r/(128m)$. To see the idea, suppose a
system gains most over its competitor when the tasks divide
between two distinct biases in a particular proportion. With $m$
tasks that proportion may fall halfway between two possible counts.

Here is an explicit one-group example. On the grid $0,1/4,1/2,3/4,1$,
let $L,R$ be the continuous linear interpolants of $(0,0,1,0,0)$
and $(0,0,0,0,1)$. They are nonnegative, take values at most one
and have disjoint positive sets. Put
\[
 h_0(b)=\tfrac18\sum_{j=1}^3(b-j/4)_+,\quad
 \epsilon=1/64,\qquad p=1/(2m).
\]
System B can choose either of the two functions $g_\pm$ below.
System A has the additional choice $f$,
\[
   g_\pm=h_0\pm\epsilon\big((1-p)L-pR\big),\qquad
   f=h_0+\epsilon(L+R).
\]
These are genuine sign payoffs. Each is zero up to $1/4$, with
slopes in $[0,1]$ and nonnegative slope jumps at the three
interior knots, since $1/8-8\epsilon=0$. It is therefore the
maximum of its supporting lines. For any such segment $sb-c$,
$c\ge s/4\ge s^2/4$ by testing the line at $1/4$. Use constant
target $(1,0)$, zero and both signs of $(s/2,\sqrt{c-s^2/4})$
for each segment in the chosen function. The resulting optimal
gain is exactly that function.

Write $x,y$ for the averages of $L,R$ over the biases. The gain
advantage is
\[
         \epsilon\big(x+y-|(1-p)x-py|\big).
\]
It is at most $\epsilon$, attained by putting proportions $p,1-p$
at $1/2,1$. It is nondecreasing in both $x$ and $y$, so moving
each bias to the peak of its active function can only help.
With $m$ equally weighted tasks the best value is therefore
$\epsilon(1-\min_{0\le k\le m}|k/m-p|)=\epsilon(1-1/(2m))$,
where $k$ is integral. Take independent choices of functions in
each of $r$ groups. The normalized gaps add, proving the claim.
This is a worst-case bound over systems, which may depend on $m$.
\proofdone

\stephead{A finite list for integer coefficients}\phantomsection\label{sec:intgrid}
For product tables with full inputs, set
$t=|\langle A,Q\rangle_F|$ and $l=\norm A_F^2$ for a feasible delivered
integer table $A$ and target $Q$. Here the subscript $F$ on the
inner product denotes entrywise summation. For each layout take the maximum of zero and the following
lines, using only attainable pairs $(t,l)$,
\[
          (2bt-l)/N,\qquad 0<t\le l<2t,\qquad t^2\le Nl .
\]
Indeed $t\le l$ by integrality, $l\ge2t$ cannot give a positive
gain, and Cauchy--Schwarz gives the last condition. Thus $t<2N$
and $l<4N$ are integers. All intersections with different slopes
in $[0,1]$ belong to
\[
         \Xi_N=\{a/h:0\le a\le h\le4N,\quad a,h\text{ integers},\ h>0\}.
\]
For each layout, store just its values there. Interpolate \emph{before}
summing the tasks and choosing a layout. This recovers every risk
exactly. In~\eqref{eq:confidence} even the maximum shortfall
between mixtures occurs on this grid, since both mixtures are
linear on each interval. Independent masks multiply all gains by
$\eta_K$.

The list is finite even with unrestricted integer corrections.
Membership of a pair $(t,l)$ still requires an attainable table.
For bounded corrections, enumerate the bounded delivered entries
and corrections, and test feasibility of the real factor equations
as in Section~\ref{sec:fixedreal}. No bound on the necessary
corrections is used or obtained here.

\topic{A finite separation}{Identical known-sign risks, different learning costs}\label{sec:separation}
Here is a case where replacing the functions by their values at
one gives the wrong answer. It uses only independent fair signs,
exact queries and the original memory rule. Take $d=3$, full inputs,
modulus two and one row and column product. In this example only,
disable the weighted pattern route and restrict the choice of layout.
Each system permits its displayed layout and the layout obtained
by interchanging the two address indices. Entries are addresses
$3i+j$ in cell $(k,l)$, with indices starting at zero.
\[
 P_A=\begin{pmatrix}1&5&8\\2&3&4\\0&7&6\end{pmatrix},
 \qquad
 P_B=\begin{pmatrix}4&8&5\\1&7&6\\0&2&3\end{pmatrix}.
\]
These displays encode permutations, not coefficient values.
For $\phi=(2b-1)_+$, the gains before averaging over nine cells are
\[
\begin{array}{c|cc}
 & 9f_{P}(b) &9f_{SP}(b)\\ \hline
 A &3\phi &2\phi\\
 B &\max\{2\phi,3(4b-3)_+\} &2\phi .
\end{array}
\]
Thus for every weighting both systems give the same known-sign
optimum, with $h(t)=(3+2t)/9$ on $[0,1]$. For example, at bias
$3/4$ their best gains on the normal request before normalization are
$3/2$ and $1$. We will see the difference even after optimizing
the queries and storage.

\lead{Checking the table.}
Flatten on the cut $il\mid jk$, numbering the rows $3i+l$ and
columns $3j+k$. The parity support of an integral rank-one matrix
is a rectangle, since every two-by-two minor vanishes modulo two.
Every rectangle occurs. On its support the best delivery is a
unit entry with the preferred sign at each target hit and either
unit sign elsewhere. Off the rectangle deliver zero. All changes
are even, so a rectangle with $h$ hits and area $a$ earns
$2bh-a$.

Choose $s$ rows. Each column with $c$ hits in those rows contributes
$(2bc-s)_+$ after optimizing the column set. In the four target
tables each column has degree at most two, so $s\ge4$ never helps.
The following data come from the nine addresses in each display.
\begin{center}\small
\begin{tabular}{@{}lcccc@{}}
\toprule
&$P_A$&$SP_A$&$P_B$&$SP_B$\\
\midrule
Largest row degree &3&1&2&2\\
Most common neighbors of two rows &1&1&1&1\\
Most double hits using three rows &2&1&3&1\\
\bottomrule
\end{tabular}
\end{center}
Multiply these three rows respectively by $\phi$, $2\phi$ and
$(4b-3)_+$, then take the largest entry in each column. This
proves the four formulas.

\stephead{Exact optimization with fifteen queries and eleven bits}
Take fifteen signs of each order, $n=30$, $T=15$ and $B=11$.
In the displayed layout the first order is always at least as
profitable. For an upper bound let every task use that better
order. Measure total score in units such that a known sign earns
one. Thus $1-E^*$ is the optimal total score divided by $3n$.
A decoder state selects for each task a direction $e_i\in\{\pm1\}$
and a score, possibly zero. The nonzero choices are
\[
\begin{array}{c|c|cc}
 &\text{score}& e_i S_i=1 & e_i S_i=-1\\ \hline
 A&2e_i S_i-1&1&-3\\
 B\text{, full}&4e_i S_i-3&1&-7\\
 B\text{, partial}&(4e_i S_i-2)/3&2/3&-2 .
\end{array}
\]
Taking the best conditional expectation gives exactly the stronger
column of the preceding gain table divided by three.

\lead{Bounding every adaptive tree.}
Fix the tree and decoder. For each possible decoder state $z$ let
$X_z$ be its score averaged conditionally on the full query transcript,
whether or not the encoder uses $z$ there. Unread signs have mean
zero given this transcript. The expected selected score is at most
\[
              10+\sum_{z=1}^{2^{11}}\E(X_z-10)_+ .
\]
For each $z$ the constant penalties are fixed. The random part
is a sum of selected coefficients times fresh fair signs. For
any convex function of this sum the expectation is at most that
obtained by reading the fifteen largest absolute coefficients.
Indeed pad the tree with unused queries. Given a first choice and
reply, induction gives the largest remaining coefficients regardless
of the reply, since translating a convex function preserves convexity.
Among fixed lists, increasing a magnitude increases the two-point
average by convexity. This proves the assertion, starting with the
empty list. Drop the costs of all unread tasks for an upper bound.

\room{24\baselineskip}\lead{Two small tail calculations.}
Multiply the expected excess over ten by $2^{15}$. For A with $k$
active predictions a mistake costs four, so the numerator is
\[
      2^{15-k}\big[(k-10)_++k(k-14)_+\big]\le20 .
\]
Only $k=11,\ldots,15$ contribute, giving $16,16,12,8,20$.
For B let $k,l$ denote the full and partial counts, $z=15-k-l$
and $a=k+2l/3$. No full mistake or two partial mistakes can leave
a positive excess. The numerator is
\[
        2^z\big[(a-10)_++l(a-10-8/3)_+\big]\le16 .
\]
Indeed $a=15-z-l/3$. For $0\le z\le4$ the bracket is at most
$5-z+\lfloor(7-3z)_+^2/4\rfloor/3$, using
$l(7-3z-l)_+\le\lfloor(7-3z)_+^2/4\rfloor$. For $z\ge5$ it is zero.
The total upper bounds are therefore $10+20/16=45/4$ and
$10+16/16=11$.

\lead{Attainment.}
Query only the first order. System B can copy eleven signs.
System A encodes fifteen signs with the binary Hamming code
\cite{hamming}. Its parity check matrix has the fifteen distinct
nonzero four-bit columns. The kernel has $2^{11}$ elements.
The syndrome is uniform and every nonzero syndrome identifies
one bit whose flip gives a codeword. Store the codeword and
predict its signs. With probability $15/16$ one prediction is
wrong, giving expected score $15-4(15/16)=45/4$. Thus
\[
       E_A^*=\frac78,\qquad E_B^*=\frac{79}{90},\qquad
       E_B^*-E_A^*=\frac1{360}.
\]
The private risk is $2/3$ for both, so the same separation holds
for $\Gamma$. The example establishes the need for information
about uncertain signs in restricted integer systems. Whether the same failure occurs with unrestricted layouts
and both widths positive remains open.\proofdone

\partpage{An exact width threshold}{The exact width with one row and column product}\label{sec:thin}
Theorem~\ref{th:pair} gives an exponent of two for the number of
output patterns when $W=1$. We can now find the exact number.
Swapping the inputs exchanges disjoint pairs of cells. A single
output pattern can undo one exchange. To exclude a more efficient
layout we adapt the rank calculation of \cite[Lemma~3.2]{swap}
to bound the two errors together.

\result{th:thin}{Theorem}{Minimum number of output patterns}
For $d\ge2$ and $W=1$ put $m=\binom d2$ and $z=(m-2U_0)_+$. Then
\[
 g_P+g_{SP}\le 2-z/N,\qquad
 \frac Jn\,\frac zN\le E^*(2d,1,n,n)\le\frac Jn\min(1,4z/N).
\]
Here $E^*$ keeps the first width fixed at $U_0$. In both models
the smallest $U_0$ allowing exact recovery is
$\lceil d(d-1)/4\rceil$. Only this zero-loss threshold is exact.
Below it, the two bounds on the loss can differ by a factor of four.

\lead{Construction.}
On the $N$ coordinate vectors the matrix $S$ interchanges $e_{ij}$
with $e_{ji}$ for every $i<j$ and fixes $e_{ii}$. Thus it has $m$
disjoint transpositions. It is itself a second-route product, obtained
by taking both factors to be identities. Adding
$(e_a-e_b)(e_a-e_b)^\top$ on a swapped pair $a,b$ changes the block
by
\[
 \begin{pmatrix}0&1\\1&0\end{pmatrix}
 +\begin{pmatrix}1&-1\\-1&1\end{pmatrix}
 =\begin{pmatrix}1&0\\0&1\end{pmatrix}.
\]
The added matrix has rank one on the first cut.

Starting with $S$, undo $\min(m,U_0)$ swaps to define the layout $P$.
The opposite target $SP$ contains just the swaps we undid, because
the transpositions commute and square to the identity. The first
group is fitted exactly. For the second group start again at $S$ and
undo up to $U_0$ swaps among the remaining ones. At most $z$ unwanted
swaps remain, each costing four in squared error. Zero is also a
legal prediction. This gives the upper bound since only the group
of mass $J/n$ can lose anything. These fits have integer entries.

\topic{A triangle of directions}{A lower bound for every real layout}\label{sec:realtri}
Write $X=X_1+X_2$ and $Y=Y_1+Y_2$ for arbitrary fits to $P,SP$,
with subscripts denoting the routes. The first terms have rank
at most $U_0$. The second terms are
$X_2=(C\otimes D)S$, $Y_2=(C'\otimes D')S$. Because conjugation
by $S$ exchanges the tensor factors,
\begin{equation}\label{eq:swapproduct}
 X_2^\top S Y_2=(A\otimes B)S,\qquad
 A=D^\top C',\quad B=C^\top D'.
\end{equation}

\lead{Find a subspace disjoint from its image.}
Use the complex generalized Schur decomposition on the pair $A,B^*$
\cite{schur}. There are unitary matrices $U,V$ such that $U^*AV$
and $U^*B^*V$ are both upper triangular. Here $*$ denotes conjugate
transpose. Thus $V^*BU$ is lower triangular. Changing basis by
$U\otimes V$ transforms~\eqref{eq:swapproduct} into
\[
                 (U^*AV\otimes V^*BU)S .
\]
In these coordinates take $L_0=\operatorname{span}
\{e_i\otimes e_j:i>j\}$, of dimension $m$. After the swap the first
index is $j$ and the second is $i$. Upper and lower triangularity
force all output indices to obey $i'\le j<i\le j'$. The image lies
in the strictly opposite triangle, orthogonal to $L_0$.

\lead{Remove what the first route can change.}
Return to the original basis with $L=(U\otimes V)L_0$.
Intersecting $L$ with $\ker X_1$ and $\ker Y_1$ removes at most
$2U_0$ dimensions. On the remaining space, of dimension at least
$z$, every $v$ satisfies
\[
 \ip{Xv}{SYv}=\ip{X_2v}{SY_2v}=v^*X_2^\top S Y_2v=0 .
\]
Expanding both squared errors and using $\norm{Pv}=\norm v$ gives
\[
 \norm{Pv-Xv}^2+\norm{Pv-SYv}^2
 =\norm v^2+\norm{Pv-Xv-SYv}^2\ge\norm v^2.
\]
Sum over an orthonormal basis of this space. Extending to a full
basis only adds nonnegative errors, and the full sums are the squared
Frobenius norms, unchanged by the complex unitary change of basis.
Hence $\norm{P-X}_F^2+\norm{SP-Y}_F^2\ge z$ for every layout.
Weighting both losses by at least $J/n$ and dividing by $N$ proves
the real lower bound.

\topic{The integer case}{Preserving the triangle in the integer model}\label{sec:inttri}
A complex change of basis need not preserve modular information.
Also the factors in~\eqref{eq:swapproduct} can be real even when
the sums before correction are integral. The following argument constructs bases
whose inverses can be reduced and applies reduction only to the
total product.

\lead{A ring in which parity is well defined.}
Let $\mathbb Z_{(2)}$ consist of rational numbers with odd
denominator. By \cite[Lemma~10.50.2]{valuation} there is a valuation
ring $\mathcal O$ of $\R$ dominating this local ring. We use three
properties. Among finitely many nonzero real numbers there is one
by which we can divide all the others to get elements of $\mathcal O$.
An element of $\mathcal O$ is a unit if it has a multiplicative
inverse there. Reduction modulo the maximal ideal sends units to
nonzero elements of a field of characteristic two. In particular,
an integer reduces to its parity. The first property follows from
the defining comparison of any ratio and its reciprocal.

Call a vector or matrix primitive if its entries are in the ring and
at least one is a unit. Every nonzero array can be made primitive
by dividing by a suitable entry. We need bases $U,V$ invertible
over $\mathcal O$ such that $U^{-1}AV$ is upper triangular and
$V^{-1}BU$ lower triangular over $\R$. The triangular matrices
themselves need not have entries in $\mathcal O$.

\stephead{Build the two bases by induction.}
For $B\ne0$ first rescale it to be primitive. This is only for
choosing bases and does not change which entries vanish. Pick a
coordinate vector $u$ whose column $Bu$ is primitive. Choose a
primitive $v$ with $Av$ proportional to $u$. Normalize $A^{-1}u$
if $A$ is invertible, and normalize a nonzero kernel vector otherwise.

There is a row $f$ over the ring for which $f(v)$ and $f(Bu)$ are
both units. In the residue field the two vectors are nonzero. A row
nonzero on the first and a row nonzero on the second either already
work individually or their sum works, including in characteristic
two. Lift a working row. Start $U$ with $u$ and complete it by a
basis of $\ker(fB)$. Start $V$ with $v$ and complete it by a basis
of $\ker f$. A row with a unit value has a unit coordinate, so
ordinary elimination at that pivot gives these bases over the ring.
The unit value on the initial vector gives a direct complement.

The first column of $U^{-1}AV$ is zero below the diagonal since
$Av$ lies on the line of $u$. The first coordinate in the $V$ basis
is measured by $f/f(v)$, so the first row of $V^{-1}BU$ vanishes
to the right of the diagonal. If $B=0$ choose any coordinate $u$,
choose $v$ as above and complete both primitive vectors using unit
pivots. In either case recurse on the two trailing blocks. Changes
within those blocks preserve the zeros already obtained. This proves
the required triangular forms, including singular matrices.

\stephead{Reduce only a block of the integral product.}
Set $Z=X^\top S Y$ for the tables before correction. It is integral and
\[
 Z-(A\otimes B)S=X_1^\top S Y+X_2^\top S Y_1
\]
has rank at most $2U_0$. Conjugate by $U\otimes V$, using the
inverse on the left. The same index inequalities as in the real
case make the $L_0,L_0$ block of the transformed $(A\otimes B)S$
zero. Thus the corresponding block of transformed $Z$ has rank at
most $2U_0$ over $\R$. This block has entries in $\mathcal O$.
All minors of order $2U_0+1$ vanish there, hence still vanish in the
residue field. This reasoning requires no reduction of either
individual route.

Subtract the block from the $m$ by $m$ identity. Its residue rank
is at least $m-2U_0$, so the residue rank of $I-Z$ is at least $z$.
Conjugation has preserved this rank because the bases are invertible
over the ring. Now
\[
 I-Z=(P-X)^\top P+X^\top S(SP-Y).
\]
After reduction its rank is at most the sum of the ranks of the
two errors. Adding any permitted multiple of $2^q$ to either
table leaves the errors unchanged modulo two. Each rank is bounded by the number
of nonzero residue entries and therefore by the delivered squared
error. This proves the integer bound.

In either case exact recovery requires $2U_0\ge m$, and the
construction attains it. This proves Theorem~\ref{th:thin}.\proofdone

\room{18\baselineskip}
\topic{A finite example}{Exact integer loss for three inputs per list}\label{sec:tiny}
For $d=3$ and $U_0=W=1$, enumeration sharpens the bound to
$1-E^*=\eta_K C(5/9)/n$ in the integer model. Only this special
case requires a computation.

\lead{An attainable layout.}
Swap the two indices only on the square $\{1,2\}^2$. The opposite
target is the full swap with one transposition undone, hence is
exactly representable. The other target can be served on the four
cells of the square with a restricted swap, plus one more cell with
a first-route indicator. This gives $\kappa=5/9$.

\lead{Two rejection tests.}
There are $3^4=81$ possible entries of a parity table. Start from
the target and toggle a subset of these entries. Each toggle costs
at least one unit of delivered squared error. A candidate support
can be ruled out by either of the following tests.
\begin{enumerate}
\item Contract $j,l$ against two independent lists of formal
variables, leaving a $3$ by $3$ matrix on $i,k$. Each route becomes
one outer product, so the determinant must vanish. Reject if one
monomial in its expansion occurs just once. Such a coefficient cannot
vanish modulo two. Repeat with the roles of $i,k$ and $j,l$ reversed.
\item Restrict $i,k$ to arbitrary nonempty subsets of sizes $a,b$.
The first-route rank on $ij\mid kl$ is at most one. In the second
term the factor on $il$ has rank at most $a$ and that on $jk$ at
most $b$, so its ordinary rank is at most $ab$. Untouched target
rows with their unique one still in the submatrix are independent.
Reject if there are more than $1+ab$. Repeat restricting $j,l$.
\end{enumerate}
Both tests first use minors in characteristic zero and reduce their
integral coefficients as in~\eqref{eq:ranklift}. Passing these tests
is only a necessary condition.

\lead{Counting distinct cases.}
Enumerate the $9!$ permutations of the nine address labels. For
each new layout discard all its images under independent permutations
of each of $i,j,k,l$ and exchange of the input indices. These maps
preserve the two tests and the unordered pair of costs. In particular,
renaming the inputs also renames them in reversed order for the
opposite target. Keep one representative in each of the 166 orbits.

For a target $Q$ let $\operatorname{test}(Q,t)$ return the first
size $j<t$ for which some $j$-element toggle set passes both tests,
or $t$ if none does. Try sizes in increasing order. At $t=2$ sort
the returned values for the two targets in each orbit.
\begin{center}
\begin{tabular}{@{}crl@{}}
\toprule
Returned pair & Orbits & Next check\\
\midrule
$(2,2)$ & 160 & Each target already costs at least two.\\
$(0,2)$ & 6 & Retest the second at $t=4$. All six return four.\\
\bottomrule
\end{tabular}
\end{center}
The combined error is at least four in every orbit. Thus
$g_P+g_{SP}\le 2-4/9=1+5/9$. Using $\delta=\kappa=5/9$
in~\eqref{eq:signcap} gives the asserted equality. Only this small
case uses the enumeration. Run
\texttt{python3 anc/check\_d3.py} from the unpacked source archive
to reproduce the two counts and the attaining layout.

\clearpage

%% file: frontier.tex
\partpage{Which tasks fit together?}{Which tasks can share a layout?}\label{sec:jointfit}
Two readers use the same table. One wants $x_i y_j$ at address
$(i,j)$, the other $x_j y_i$. If we give one reader more channels,
how many can we take from the other? We will give each reader
a number in $[0,1]$. Both requests fit precisely when the two
numbers add to at most one, at the level of width exponents.

\lead{One number for each reader.}
As in Section~\ref{sec:bridge}, a task has positive widths $U_0,W$
and either real or integer predictions. Write $\alpha,\omega$ for
upper bounds on its exponents, so $U_0\le d^{\alpha+o(1)}$ and
$W\le d^{\omega+o(1)}$. Define
\[
 \psi_{\alpha,\omega}(u)=2(1-u)-\sqrt{(\alpha-2u)_+^2+\omega^2},
 \qquad r=\min\{u\in[0,1]:\psi_{\alpha,\omega}(u)\le0\}.
\]
The first term falls at speed two. The square root falls no faster
and $\psi_{\alpha,\omega}(1)\le0$. Thus the test holds on $[r,1]$.
In the construction, $u$ is the fraction of address bits that the
first order can check locally on the second route. The reverse
order gets $1-u$. The lower bound must work even for layouts
that have no such bit structure.

\result{th:pair}{Theorem}{Main Theorem A. The cost of sharing a layout}
Assume (G) of Section~\ref{sec:overview} outside the rank range, as specified below.
Consider any finite list of task types. A type specifies an order
($P$ or $SP$), two exponents and a prediction rule. Allow arbitrary
multiplicities and moduli $2^q$, $q\ge1$. Let
\[
 S(u)=\{i\text{ in order }P:r_i\le u\}
 \ \cup\ \{i\text{ in order }SP:r_i\le1-u\}.
\]
For a layout $\pi$, write $g_i(\pi)$ for task $i$'s known-sign gain.
\begin{enumerate}
\item For opposite orders with $r_i+r_j>1$, every common layout
satisfies $g_i(\pi)+g_j(\pi)\le1+\delta_d$, with
$\delta_d=O(d^{-\eta})$ for some $\eta>0$. The exponent depends
only on the list. Page~\pageref{sec:margin} gives a finite bound.
\item There is a choice of widths within the stated exponents for
which every $S(u)$ fits exactly, with integral factors. The layout
may depend on $S(u)$. This holds in every sufficiently large dimension.
\item For nonnegative weights let $\mathcal W(w)=\max_{0\le u\le1}\sum_{i\in S(u)}w_i$.
Then
\[
 \boxed{\quad \mathcal W(w)\le\max_\pi\sum_i w_i g_i(\pi)
                  \le(1+\delta_d)\mathcal W(w).\quad}
\]
The upper bound holds for all admissible widths. The lower bound
uses the widths in part 2. Both are uniform in the weights.
\end{enumerate}
\lead{Hypotheses for the three parts.}
All three hold by elementary arguments if $\alpha_i+\omega_i<2$
for every type. In general, part 1 assumes Lemmas I--III for real
readers and I, II, IV for integer readers. Part 2 uses Lemma V.
Part 3 inherits the corresponding hypotheses on each side.

\clearpage
\phantomsection\label{sec:intervalexample}\lead{How to use the test.}
A normal task accepts an interval $[r_i,1]$. A reversed task
accepts $[0,1-r_j]$. We want a point covered by the largest total
weight. Scanning the endpoints suffices. Here are three tasks.
\begin{center}
\begin{tabular}{cclcc}
\toprule
Task&Order&$(\alpha,\omega)$&$r$&Allowed split $u$\\
\midrule
A&$P$ &$(1.5,0.7)$&$0.63$&$[0.63,1]$\\
B&$SP$&$(0,1.2)$&$0.40$&$[0,0.60]$\\
C&$P$ &$(0,1.5)$&$0.25$&$[0.25,1]$\\
\bottomrule
\end{tabular}
\end{center}
For A, squaring at $u=0.63$ gives
$0.24^2+0.7^2=0.74^2$. For B and C the first exponent is zero.
Only A and B conflict. With equal weights the best limiting loss
is $1/3$ at full information. Raising B's second exponent to
$1.26$ moves its right endpoint to $0.63$, and all three fit.
These are statements about available exponents. At equality,
the construction can use factors $d^{o(1)}$ in the widths.

\lead{Why pairwise bounds suffice.}
A family fits into some $S(u)$ exactly when it contains no opposite
pair with $r_i+r_j>1$. Indeed take the largest required lower
endpoint and the smallest upper one, using $0,1$ for empty sides.
For a fixed layout put $p_i=g_i(\pi)/(1+\delta_d)$. Choose $z$
uniformly on $[0,1]$. Retain a normal task if $z\le p_i$ and a
reversed task if $1-z<p_i$. Each survives with probability $p_i$.
An incompatible pair cannot survive together by part 1. Hence the
expected retained weight is at most $\mathcal W(w)$. Multiply by
$1+\delta_d$ to get the upper bound in part 3. For the lower bound
use part 2 and return zero outside a maximizing set. In particular,
the error allowance does not grow with the number of tasks.

\lead{Two identical budgets.}
If the exponents coincide, both readers need more than half exactly
when $\psi_{\alpha,\omega}(1/2)>0$, or
\begin{equation}\label{eq:frontier}
             \boxed{\quad(\alpha-1)_+^2+\omega^2<1.\quad}
\end{equation}
With equal weights and complete information, this gives
$0\le1/2-E^*=1/2-\Gamma\le\delta_d/2$ at \emph{all} such
widths. A task alone needs just one second-route channel at its own
layout. On and above the curve part 2 gives exact recovery at
suitable widths. Theorem~\ref{th:thin} resolves a fixed-width case.

\clearpage
\stephead{Which version applies to my widths?}
If each task has an exponent budget, the theorem tells us what
we can achieve by choosing widths within those budgets. Its upper
bound tests any proposed widths. If the widths have already been
fixed, page~\pageref{sec:actualwidths} gives a two-sided test that
allows the number of different budgets to grow with $d$.

\stephead{How the two halves of the proof meet}
For an opposite pair with $r_1+r_2>1$, choose $u_1+u_2=1$ with
$u_i<r_i$, for example $u_i=r_i-(r_1+r_2-1)/2$.
Both gaps $\psi_{\alpha_i,\omega_i}(u_i)$ are then positive.
We will show that the errors add to at least one up to a
vanishing term. For the converse we use a split where both gaps
are nonpositive and build a common layout.

\lead{Proof strategy.}
At each cell we choose one task whose error will enter the lower
bound. The common layout guarantees that almost every cell has
a suitable task. We then split the four indices into digits and
select cells whose digits determine one another in several ways.
This lets us apply the geometric inequalities of \cite{atg} to
\emph{either} channel type without multiplying their widths.

For real coefficients we bound how closely the prediction aligns
with the selected target entries. For integers we count how often
their parity can be correct. The proof can test a real reader and an integer reader together. A construction based on \cite{euclidean} gives the
opposite inequality. Section~\ref{sec:twoprofiles} relates the
result to learning under limited memory.

\phantomsection\label{sec:imports}\lead{External inputs.}
We use five facts in the forms stated below. The real lower bound
uses \hyperref[src:cost]{I}--\hyperref[src:flux]{III}, the integer
lower bound uses \hyperref[src:cost]{I}, \hyperref[src:move]{II}
and \hyperref[src:parity]{IV}, and the construction uses
\hyperref[src:crossing]{V}. These are results from the cited
sources. The selection of entries and the reductions to those
facts are proved here.
\clearpage
\topic{The width boundary}{Interpreting the exponents}\label{sec:shifted}
For equal budgets and $0\le\omega<1$ the least first exponent for exact recovery is
$1+\sqrt{1-\omega^2}$. At $\omega=1$ the second route can already
serve both groups with $d^{1+o(1)}$ channels. The first route may
then be unused. For the gain bound we need strict inequality.

\begin{center}
\begin{tikzpicture}[x=5.20cm,y=5.6cm,font=\small]
\fill[wash] (0,0)--(2,0) arc[start angle=0,end angle=90,radius=1]--(0,1)--cycle;
\foreach \x in {0.5,1,1.5,2}
  \draw[line] (\x,0)--(\x,1);
\foreach \y in {.25,.5,.75,1}
  \draw[line] (0,\y)--(2,\y);
\draw[ink,->] (0,0)--(2.13,0) node[right] {$\alpha$};
\draw[ink,->] (0,0)--(0,1.16) node[above] {$\omega$};
\foreach \x/\t in {0/0,0.5/{.5},1/1,1.5/{1.5},2/2}
 \node[below] at (\x,0) {$\t$};
\foreach \y/\t in {.5/{.5},.7/{.7},1/1}
 \node[left] at (0,\y) {$\t$};
\draw[rust,thick,dashed,domain=0:90,samples=65,variable=\t]
 plot ({2*cos(\t)},{sin(\t)});
\draw[sea,very thick] (0,1)--(1,1) arc[start angle=90,end angle=0,radius=1];
\draw[ink,densely dotted] (0,.7)--(1.7141428,.7);
\fill[ink] (1.5,.7) circle (1.9pt);
\draw[ink] (1.5,.7)--(1.38,.61)--(1.24,.61);
\node[anchor=east,ink] at (1.24,.61) {$(1.5,.7)$};
\node[sea] at (.59,.46) {Loss $\to 1/2$};
\node[slate,align=center] at (1.84,.872) {Exact\\fits};
\draw[rust,thick,dashed] (.16,.18)--(.36,.18);
\node[rust,anchor=west] at (.38,.18) {Composition test};
\end{tikzpicture}
\end{center}
\captionline{Figure 3}{The solid curve marks the first exponents
that allow exact recovery. In the shaded region the best average
loss tends to $1/2$. At $\omega=0.7$ the dashed test stops near
$\alpha=1.428$, while the solid boundary is near $1.714$.}

One way to remove the unknown permutation is to combine the two
predictions across matching output cells. This \emph{composition
test} multiplies two sums of $W$ terms, producing $W^2$ pairs of
channels. Applying the four-corner comparison to that product
uses exponents $\alpha$ and $2\omega$. It requires
$\alpha^2+4\omega^2<4$. At the marked point this sum is $4.21$,
so the test gives no conclusion.

We keep the two predictions separate. At each cell we will need
only one of them. By splitting each index into two digits we can
place some of the digits on a horizontal line and the others
at four corners, as in Figure~4. The two horizontal positions
are responsible for subtracting one from the first exponent.
At the same point our test gives $0.25+0.49=0.74<1$.
Even with complete information, the best strategy can improve
on solving one task and ignoring the other by only a vanishing
amount.
\clearpage
\topic{Local degrees}{Choosing which task to test at each cell}\label{sec:reader}
Cell $o=(k,l)$ requests $(i,j)$ under $P$ and $(j,i)$ under
$SP$. For two indices, define their \emph{degree} at $o$ as the
number of cells sharing their values. Use the four degrees
\[
 a=\deg(i,l),\quad b=\deg(j,k),\quad
 a'=\deg(j,l),\quad b'=\deg(i,k).
\]
The first two test $P$ and the last two test $SP$. They depend only on
the layout. For example, in the identity layout $(k,l)=(i,j)$,
the pairs $(i,l)$ and $(j,k)$ each identify one cell, so
$a=b=1$. In the other order $(j,l)$ and $(i,k)$ each occur $d$
times, so $a'=b'=d$. This example illustrates why we choose the
task separately at each cell.

\lead{Counting exceptional cells (degree lemma).}
Use the complementary fractions $u_1,u_2$ above and $R\ge1$.
Reader $t$ is eligible if both its degrees are at most
$R\lceil d^{u_t}\rceil$. Apart from at most
$4N/R^2$ cells, at least one reader is eligible.

Indeed, fix $l$ and tabulate the $d$ distinct pairs $(i,j)$ in
this column. The sum of row degrees times column degrees on the
occupied positions is at most the sum on the whole table, namely
$d^2$. Hence $\sum_o aa'\le d^3$. The other products
$ab',ba',bb'$ obey the same bound by fixing $i,j,k$ respectively.
At a fixed $i$, for instance, the $d$ different output cells are
the occupied positions in a $k$ by $l$ table. Therefore
\[
  \sum_o \max(a,b)\max(a',b')\le\sum_o(a+b)(a'+b')\le4d^3 .
\]
Two failures at one cell contribute more than
$R^2\lceil d^{u_1}\rceil\lceil d^{u_2}\rceil\ge R^2d$.
Divide by this threshold. Assign every remaining cell to one
eligible reader, resolving ties arbitrarily. Denote the resulting
two disjoint sets by $\mathcal G_P,\mathcal G_{SP}$.

\lead{From one coefficient to the combined loss.}
Let $A$ be the chosen task's prediction. Order its inputs so that
the desired product is $x_i y_j$, and let $t=A_{ij,kl}$ be the
coefficient of that product. Its target value is one. Both tasks'
errors are sums of squares, so their total at this cell is at least
\[
 (1-t)^2\ \ge\
 \begin{cases}
  1-2|t| &\text{for real coefficients},\\
  1-\ind_{\{t\ {\rm odd}\}} &\text{for integer coefficients}.
 \end{cases}
\]
An even integer differs from one by at least one. We therefore
need only bound the sum of the absolute coefficients in the
first model, or count the odd ones in the second. Since the
sets of assigned cells are disjoint, we can add the bounds
without counting any cell twice.

\clearpage
\topic{Proof of Theorem M}{A boundary proof using only matrix rank}\label{sec:elementary}
We prove Theorem M from page~\pageref{sec:matrixintro} without
using the geometric lemmas. In this subsection write $U_i,W_i$ for the
two widths of reader $i=1,2$. The readers may use different rules.
For positive widths put
\[
 \zeta=\max\left\{
      \left(\frac{U_1 W_1}{d^2}\right)^{1/4},
      \left(\frac{U_2 W_2}{d^2}\right)^{1/4},
      \left(\frac{W_1 W_2}{d^2}\right)^{1/4}\right\}.
\]
Then every layout satisfies
\begin{equation*}\tag{M}\label{eq:matrixbudget}
             \boxed{\quad g_1+g_2\le1+12\zeta.\quad}
\end{equation*}
In particular a vanishing upper bound on the excess needs only that
all three numerators be $o(d^2)$. No fixed exponent gap is needed.
The first two products measure the interaction within each reader.
The last measures competition across the two readers.

\lead{Proof.}
Fix both fits before drawing any random variables. We describe a
random matrix whose rank is small for either route.
It sends most target entries to distinct rows and columns, counting
each cell for whichever reader is more likely to keep it separate.
For one reader, in its own order, choose positive integers $r,s$.
Independently assign each $j$ a uniform pair $(u_j,v_j)$ in
$[r]\times[s]$ and each $l$ a uniform pair $(p_l,q_l)$ in
$[s]\times[r]$. Also draw independent fair signs $\epsilon_j,\xi_l$,
independent of all pairs. Map every entry $X_{ij,kl}$ into
\[
  \text{row }(i,u_j,p_l),\qquad
  \text{column }(k,v_j,q_l),\qquad
  \text{value }\epsilon_j\xi_l X_{ij,kl}.
\]
Add values that land together, obtaining the matrix $H(X)$.
Fixing $v_j,p_l$ separates a first-route term into a column
times a row, after summing over labels with those two coordinates.
For the second route fix $q_l,u_j$ instead. Thus
$\operatorname{rank}H(X)\le U s^2+W r^2$. This also follows
from the outer products in Section~\ref{sec:ranktest} by using
signed coordinate vectors.

\lead{The price of losing an isolated entry.}
Call a target entry isolated if no other target entry has its
row or its column in $H(Q)$. With $k_0$ isolated entries the
corresponding submatrix is a signed permutation.
For real fits, any rank-$R$ approximation to it costs at least
$k_0-R$ in squared error by orthogonal projection. For each fixed
error table $D$,
\[
      \E\|H(D)\|_F^2=\|D\|_F^2 .
\]
Indeed a collision fixes $i,k$ and two distinct entries differ
in $j$ or $l$, so averaging their signs kills the cross term.
For integer fits the integral matrix $H(X)$ before correction
has rank at most $U s^2+W r^2$ also modulo two, by its minors.
Correction leaves the parity unchanged. Changing one original
entry can repair at most one rank, at cost at least one in squared
error. Either way, the original loss times $N$ is at least
$\E k_0-U s^2-W r^2$.

\lead{Counting survivors.}
For an entry of the normal reader, a competitor for its row must
share $i$, hence have different $j$. At most $a-1$ share $l$
too, with row collision probability $1/r$. At most $d$ others
have probability $1/(rs)$. A column competitor shares $k$, hence
has different $l$. At most $b-1$ share $j$. Thus failure has
probability at most $(a+b)/r+2d/(rs)$. The reversed reader uses
$a',b'$ instead.

Write $p_i(o)$ for the probability of failure at cell $o$ for
reader $i$. Denote the average over the $N$ cells by a bar.
The preceding estimate for one reader gives
\[
 g_i\le\overline{p_i}+(U_i s_i^2+W_i r_i^2)/d^2.
\]
We will also use this inequality for more than two requests.

\lead{Charge only failures common to both readers.}
At one cell put $x=\min(1,(a+b)/r_1)$ and
$y=\min(1,(a'+b')/r_2)$. The identity
$x+y-1=xy-(1-x)(1-y)$ allows us to use the \emph{product}
of the two bounds. No independence between failures is needed.
By Section~\ref{sec:reader}, $\overline{xy}\le4d/(r_1r_2)$.
Hence
\[
 g_1+g_2-1\le\frac{4d}{r_1r_2}+
  \sum_{i=1}^2\left(\frac{2d}{r_i s_i}
            +\frac{U_i s_i^2+W_i r_i^2}{d^2}\right).
\]
Assume $\zeta<1/12$, since otherwise $g_i\le1$ suffices. Set
$r_i=\lceil(6/5)d\sqrt{\zeta/W_i}\rceil$ and
$s_i=\lceil(6/5)d\sqrt{\zeta/U_i}\rceil$. As the widths are
positive integers, each is bounded by $d^2\zeta^4$. Thus rounding
can increase the multiplier $6/5$ by at most $\zeta^{3/2}<1/40$.
The first term is at most $4(5/6)^2\zeta$ by $W_1W_2\le d^2\zeta^4$.
The two collision terms together have that same bound by
$U_iW_i\le d^2\zeta^4$. The four rank terms sum to at most
$4(6/5+1/40)^2\zeta$. The coefficients add to less than $12$.
This proves~\eqref{eq:matrixbudget}.\proofdone

\lead{Exactly when this suffices.}
If $\alpha_i+\omega_i<2$ for each type, its threshold is
$r_i=1-\omega_i/2$ in the notation of Theorem~\ref{th:pair}.
Indeed $\psi_i$ vanishes there and is positive to its left.
Two opposite types therefore conflict exactly when
$\omega_1+\omega_2<2$. Equation~\eqref{eq:matrixbudget} handles
all such conflicts. For compatible types the bit exchange in
Section~\ref{sec:frontupper} needs only the second route, as
shown there. Together with the interval argument this proves
the whole theorem in this range without any geometric inputs.
At $(1.5,0.7)$ the first product already exceeds $d^2$ at the
stated powers. To get beyond this test we keep more of each
entry's address.

\clearpage
\topic{Several requests}{When the tasks read different parts of an address}
\label{sec:fieldrequests}
In the two orders, the tasks disagree about \emph{all} the address
bits. In a table with many uses, two tasks may agree on some fields
and disagree on the rest. Then even checking every pair can miss
an obstruction. We first state the result for this model, then
show how to extract a division of the bits from any permutation.

\lead{Addresses.}
Take $d=2^m$. Group the $2m$ address bits into a fixed finite set
$D$ of fields. Field $j$ contains $h_j$ bits, with $h_j/m\to\lambda_j$.
A task chooses a set $A\subset D$ containing $m$ bits and asks for
$x_{i}y_{j}$ with $i$ the word on $A$ and $j$ the word on $A^c$.
Fix the order of bits in each word. As before, all tasks use the
same bijection from addresses to cells $(k,l)$. The second route
pairs $i$ with $l$, and $j$ with $k$. A field assigned to the
wrong side costs one crossing per misplaced bit.

\lead{The allocation problem.}
Let $z_j$ measure how much of field $j$ goes to $k$, in units of
$m$ bits. From now on the subscript $i$ indexes a task. Use $A_i$ for
its chosen fields and $r_i$ for the threshold on page~\pageref{th:pair}. Put
\[
 \mathcal Z=\{z:0\le z_j\le\lambda_j,\ \sum_j z_j=1\},\qquad
 S(z)=\{i:z(A_i)\le1-r_i\},\qquad z(A)=\sum_{j\in A}z_j.
\]
The same amount $z(A_i)$ crosses in either direction since
$\sum_{j\in A_i}\lambda_j=1$. For the original two orders the
constraints are just the intervals of Theorem~\ref{th:pair}.

\phantomsection\label{th:many}
\pdfbookmark[3]{Theorem 10, general form. Dividing the address bits}{manytheorem}
\lead{Theorem~\ref{th:pair} (general form).}
Fix finitely many types $(A_i,\alpha_i,\omega_i,\text{rule})$,
allowing arbitrary repetitions. Write
$\mathcal W_D(w)=\max_{z\in\mathcal Z}\sum_{i\in S(z)}w_i$.
For some $\nu>0$ and all nonnegative weights,
\begin{equation*}\tag{A}\label{eq:allocation}
 \boxed{\quad\mathcal W_D(w)\le\max_\pi\sum_i w_i g_i(\pi)
       \le(1+O(d^{-\nu}))\mathcal W_D(w).\quad}
\end{equation*}
The right inequality holds for all admissible widths. For the left
one, a single choice of widths within the exponents permits exact
fits on every $S(z)$, with the layout chosen for that set. One can
test each subset of types by a linear feasibility problem. This
test can be shortened using the field count (page~\pageref{sec:fieldwork}).

For $\alpha_i+\omega_i<2$ throughout, $1-r_i=\omega_i/2$.
The next three steps give the full proof in this range.
Outside this range the two bounds assume the same external
lemmas as in Theorem~\ref{th:pair}, as detailed on
page~\pageref{sec:manygeometry}. The entropy argument is common to both proofs.

\clearpage
\phantomsection\label{sec:entropysplit}
\stephead{How to read a bit allocation from an arbitrary permutation}
An arbitrary layout may mix every bit with every other bit. We do
not decode this map. We ask how many different input words can
occur in one row or column of a large set of cells.

\lead{Entropy allocation lemma.}
Fix any deterministic bijection between cells and addresses.
Draw a cell $(K_0,L_0)$ from any distribution. Let $X$ be its
address and write $X_J$ for the fields in $J\subseteq D$.
Set $\Delta=2m-H(K_0,L_0)$ in bits. There exist real numbers
$0\le b_j\le h_j$ with $\sum_j b_j=m$ such that, simultaneously
for every $J$,
\[
 \begin{aligned}
 b(J)&\le H(X_J\mid L_0)+\Delta,\\
 h(J)-b(J)&\le H(X_J\mid K_0)+\Delta .
 \end{aligned}
\]
Here $h(J)=\sum_{j\in J}h_j$. If the cell is uniform on $C$,
then $\Delta=\log_2(d^2/|C|)$. Thus a field that takes at most $q$
values per column of $C$ can put at most $\log_2 q+\Delta$ bits
in the row under this allocation. One allocation meets all limits.

\lead{Proof.}
How much of the row is left to specify after seeing the column
and a few fields? For nonempty $J$ put
\[
 F(J)=m-H(K_0\mid L_0,X_J),\qquad
 G(J)=m-H(L_0\mid K_0,X_J).
\]
Set both functions to zero at the empty set. Their totals are $m$.
By the chain rule $F(J)=H(X_J\mid L_0)+m-H(K_0\mid L_0)$ for
nonempty $J$, since the cell determines the address. The last two
terms add to a number between zero and $\Delta$. Each increment
from adding a field is its conditional entropy, with that bonus
only for the first field. The increments are nonnegative and
decrease as more fields are given. The same holds for $G$.

The two residual entropies sum to at most
$H(K_0,L_0\mid X_J)$. This is at most $2m-h(J)$ because specifying
the remaining fields fixes the cell. Thus
$F(J)+G(J)\ge h(J)$ on every set, with equality at $D$.

For completeness, let $P(F)$ contain the nonnegative vectors $v$
with $v(J)\le F(J)$ for all $J$ and $v(D)=m$. Define $P(G)$ likewise.
In any ordering the successive increments of $F$ on prefixes give a
vector in $P(F)$, since skipping earlier elements only increases
the increments for any subset. Order the fields by decreasing
coefficient of a linear functional. The resulting vector maximizes
it, by writing it as a sum of prefix totals with nonnegative
coefficients plus a multiple of the fixed total \cite[Section~3]{bach}.
For both functions together the maximum is at least the value at
$h$, by the prefix inequalities above. Hence $h\in P(F)+P(G)$.
Otherwise the vector from the nearest point in this compact convex
sum to $h$ would strictly separate them. Taking $b$ from the first
summand proves both claims.\proofdone

\clearpage
\phantomsection\label{sec:manyproof}
\stephead{A finite test for any list of widths}
First count bits, without dividing by $m$. Let $\Phi(t)$ be the
largest total weight covered by $b(A_i)\le t_i$ with
$0\le b_j\le h_j$ and $\sum b_j=m$. Use $\Phi_{\rm int}$ if the
$b_j$ must be integers. We may sum weights for identical types.
For $s$ types choose $0\le t_i\le m$, positive integer hash sizes
$R_i,S_i$ and an allowance $u\ge0$ in bits. Put
\[
 e_i=\frac{2^{1+m-t_i}}{R_i}+\frac{2d}{R_i S_i}
                 +\frac{U_i S_i^2+W_i R_i^2}{d^2},\qquad
 \ell_i=\tfrac12\log_2 W_i.
\]
Here $U_i$ is the first width and $W_i$ the second. With $u$
added to every threshold, the finite bounds are
\[
 \boxed{\quad \Phi_{\rm int}(\ell)
 \le \max_\pi\sum_i w_i g_i(\pi)
 \le \Phi(t+u)+\sum_i w_i(e_i+3^s 2^{-u}).\quad}
\]
They hold for both prediction rules. At small sizes the upper
bound can exceed $\sum_i w_i$, so one can always cap it there.

\lead{One reader.}
For type $i$ write $a,b'$ for its two input words. At each cell
mark the type on the left if $\deg(a,l)\ge2^{m-t_i}$. Otherwise
mark it on the right if $\deg(b',k)\ge2^{m-t_i}$. Leave it
unmarked if neither test succeeds. If $p_i$ is the marked fraction,
the proof of Theorem M gives $g_i(\pi)\le p_i+e_i$.
Use the trivial failure bound one on marked cells. On unmarked
cells the first two terms of $e_i$ bound failure, and the final
term pays for the matrix rank on the whole table.

\lead{One class of cells.}
Partition by the marks of all types. Discard classes with fewer
than $d^2\,2^{-u}$ cells, at most a fraction $3^s 2^{-u}$.
Use the uniform law on each remaining class. The lemma gives an
allocation with $\Delta\le u$. For a left mark each fixed $l$ has at most $2^{t_i}$
possible first words, since each appears at least $2^{m-t_i}$
times in the full column. Hence $b(A_i)\le t_i+u$. A right mark
gives the same inequality from $h(A_i^c)-b(A_i^c)=b(A_i)$.
Average the marked weights over cells for the upper bound.

\lead{Constructing the layout.}
An integer allocation sends $b_j$ bits of field $j$ to $k$
and the rest to $l$. For task $i$ there are $b(A_i)$ crossing
bits each way. Enumerating both crossing words and checking
the rest locally costs $2^{2b(A_i)}$ products. This proves the
lower bound.\proofdone

\clearpage
\stephead{Proof of the general form in the rank range}
Suppose $\alpha_i+\omega_i<2$ for all types. Take
$\epsilon>0$ so small that $4\epsilon<2-\alpha_i-\omega_i$
for each type. Use the preceding test with
\[
 t_i=(1-r_i+\epsilon)m,\quad u=\epsilon m,\quad
 R_i=\lceil d^{r_i-\epsilon/2}\rceil,\quad
 S_i=\lceil d^{1-r_i+\epsilon}\rceil.
\]
Since $r_i=1-\omega_i/2$, the first two terms of $e_i$ sum to
at most $4 d^{-\epsilon/2}$. The two rank terms are at most
$d^{-2\epsilon+o(1)}$ and $d^{-\epsilon+o(1)}$ respectively.

\lead{How the distance to feasibility sets the rate.}
For each subset $I$ of types which fits no allocation, compute
the smallest relaxation of its constraints. Put
\[
 \gamma=\min_{I\ \mathrm{infeasible}}\
  \min_{z\in\mathcal Z}\ \max_{i\in I}\{z(A_i)-(1-r_i)\}.
\]
Use $\gamma=+\infty$ if every subset fits. Otherwise $\gamma>0$
by compactness and finiteness. Each inner minimum is a linear
program. Require $2\epsilon<\gamma$. Then for all large $m$,
any types covered with the allowances above fit in one $S(z)$.
Otherwise a fixed infeasible subset occurs infinitely often.
A subsequential limit of $b/m$ would relax that subset by at
most $2\epsilon$, contradicting the choice of $\gamma$.

Thus $\Phi(t+u)\le\mathcal W_D(w)$. Each type fits by itself,
so $\sum_i w_i\le s\mathcal W_D(w)$ even with repetitions.
The right side of~\eqref{eq:allocation} follows with
$\nu=\epsilon/2$. In particular any exponent satisfying
\[
      0<\nu<\min\left\{\frac{\gamma}{4},
                        \min_i\frac{2-\alpha_i-\omega_i}{8}\right\}
\]
works in this range. For the example on the next page,
$\gamma=1/n-\beta$ by summing the $n$ constraints and then
taking $z_0=0$, $z_i=1/n$.

For the left side take any feasible $z$. Put $mz_j+o(m)$ bits
of each field into $k$ by rounding down, capping at $h_j$ and
filling the $o(m)$ remaining places arbitrarily. By the integer
construction, each covered type needs only
$d^{2z(A_i)+o(1)}\le d^{\omega_i+o(1)}$ products. Choose one
allocation per feasible subset of types and take the largest
width per type over this finite list.\proofdone

\lead{Where the geometry enters.}
Beyond this range, only the estimate on unmarked cells and
the construction change. A left or right mark still gives
the same entropy bound.

\clearpage
\phantomsection\label{sec:allproper}
\stephead{A conflict that first appears at any prescribed number of tasks}
Fix $n\ge3$. The address has one common field and $n$ private
fields. Task $i$ uses the common field and private field $i$ as
its first word. All other fields make up its second word. Set
\[
 \lambda_0=\frac{n-2}{n-1},\qquad
 \lambda_i=\frac1{n-1}\ (1\le i\le n),\qquad
 \beta=\frac{n-2}{(n-1)^2}.
\]
Use $m$ divisible by $(n-1)^2$, $h_j=m\lambda_j$, one pattern
and $W=d^{2\beta}$ products per task. These are integer widths.

\lead{Every proper subset has zero loss.}
If task $j$ is omitted, send all of its private field to $k$.
Send a fraction $\beta$ of the $m$ bits from each other private
field and none from the common one. This fills $k$ since
$1/(n-1)+(n-1)\beta=1$. The crossing words of every remaining
task have exactly $m\beta$ bits each. Enumeration fits the
given width with no rounding.

\lead{All tasks together.}
Task $i$ requires $z_0+z_i\le\beta$. But
\[
 \sum_{i=1}^n(z_0+z_i)=1+(n-1)z_0\ge1
 \quad\text{and}\quad n\beta=1-\frac1{(n-1)^2}<1.
\]
Thus with equal weights and full information,
\[
                 \frac1n-O(d^{-\nu})\le E^*=\Gamma\le\frac1n .
\]
More generally, for task probabilities $w_i$ the limit is
$\min_i w_i$. The conclusion holds for arbitrary common
permutations and arbitrary mixtures of the two prediction rules.

\lead{What pair tests would say.}
All pairs fit even at the specified finite widths. A rule based
only on pairwise conflicts would certify every subset. In fact
even the list of all feasible proper subsets fails to detect the
loss. The obstruction is the one common capacity constraint on
$k$. This is why the lemma uses one allocation for all projections.

\lead{After training.}
At any given message, weight each task by what its sign is worth
at that message. Discard a task of smallest resulting weight.
Page~\pageref{sec:manylearn} proves that this is asymptotically
optimal for every training budget. The discarded task can change
with the message.

\clearpage
\topic{Three pairs of sites}{Selecting cells that can be identified from three labels}
\label{sec:digits}
Fix one of the two sets and use its task's order of inputs.
Write $u$ for this reader's fraction and set
$m_0=\lceil d^u\rceil$, $m_1=\lceil d^{1-u}\rceil$. Both degrees
are at most $Rm_0$. Split each index by an injection
$[d]\to[m_0]\times[m_1]$.
Choose the four injections independently and uniformly, using
the same injection at every occurrence of an index. Regroup the
eight digits into six labels arranged in three pairs.
\[
 \begin{array}{c|cc|c}
  \text{pair}&+\text{ label}&-\text{ label}&\text{number of values}\\ \hline
 0 &(i_0,j_0)&(k_0,l_0)&m_0^2\\
 1 &i_1&k_1&m_1\\
 2 &j_1&l_1&m_1
 \end{array}
\]
A \emph{word} is the list of all six labels for one cell.
A \emph{transversal} chooses one label from each pair. There are
$2^3=8$ ways to do this. We call a set of cells a \emph{packing}
if the three chosen labels identify a unique cell in the set
whenever they occur, for every one of the eight choices.

For example, the three plus labels recover $(i,j)$ and the
three minus labels recover $(k,l)$. These choices distinguish
all cells automatically. A mixed choice such as
$((i_0,j_0),i_1,l_1)$ determines $i$ but leaves digits of $j,k,l$
unknown. Two different cells may give the same triple.
In a packing, even these missing digits must follow from the
triple. The next step shows how much weight we can keep while
eliminating such coincidences for all eight choices.

\lead{Selection lemma.}
For any nonnegative cell weights there are injections and a packing
in the assigned set retaining at least $1/(15+4R)$ of its weight.

\lead{Proof.}
For $d=1$ take the sole cell if present. Otherwise two distinct
values agree in digit $e$ with probability
$(m_{1-e}-1)/(m_0m_1-1)\le1/m_e$. Count competitors for a fixed cell.

Four choices keep a whole index. For $(i,j_0,l_1)$, at most $Rm_0$
competitors share $i,l$ and must match digit zero in $j$.
At most $d$ others share $i$ and must match one digit of each size
independently. The expected count is at most $R+1$. The choices
$(j,i_0,k_1)$, $(k,l_0,j_1)$ and $(l,k_0,i_1)$ work identically.

Each remaining choice takes one digit size on $i,j$ and the other
on $k,l$. A competitor differs on at least one input \emph{and}
one output. At most $4(d-1)$ share any whole index. The others
differ on all four. The expectation is at most
$4d/(m_0m_1)+d^2/(m_0m_1)^2\le5$.
The total expected count is at most $4(R+1)+2\cdot5=14+4R$.
In a uniformly random order keep a cell if it precedes all its
competitors. A cell with $b$ conflicts survives with probability
$1/(1+b)$. Jensen's inequality gives survival probability at least
$1/(15+4R)$. Sum with the prescribed weights and choose a
realization at least as good as its mean.\proofdone

\topic{The geometry of the three pairs}{A geometric bound for each type of channel}
\label{sec:sixsites}
Place the plus labels at $v_0=(-1,0)$, $v_1=(-c,s)$,
$v_2=(-c,-s)$ and their partners at the opposite points, where
$c,s>0$ and $c^2+s^2=1$. Each transversal has
$Q=(m_0m_1)^2$ values. Put $L_j=\log_2 m_j$ and $L=(L_0+L_1)/2$.
The two horizontal endpoints carry $2L_0$ bits each. The four
other positions carry $L_1$ bits each. Sending every label from
the center would cost $4L_0+4L_1=8L$.
We will show how to reduce this cost.

\begin{center}
\begin{tikzpicture}[x=1.69cm,y=1.57cm,font=\small]
\foreach \z in {0,4.1}{
 \draw[line] (\z,0) circle[x radius=1,y radius=1];
 \foreach \a/\b/\lab/\pos in {-1/0/{i_0,j_0}/left,1/0/{k_0,l_0}/right,
 -.6/.8/{i_1}/above,.6/.8/{l_1}/above,
 -.6/-.8/{j_1}/below,.6/-.8/{k_1}/below}{
 \fill[ink] ({\z+\a},\b) circle (1.8pt);
 \node[\pos,ink] at ({\z+\a},\b) {$\lab$};}}
\foreach \x in {-1,1}{
  \draw[sea,thick] ({.6*\x},.8)--({.31*\x},0)--({.6*\x},-.8);
  \draw[sea,very thick,double] (\x,0)--({.31*\x},0);
  \draw[rust,thick] (3.5,{.8*\x})--(4.1,{.30*\x})--(4.7,{.8*\x});
  \draw[rust,thick] (3.1,0)--(4.1,{.30*\x})--(5.1,0);}
\draw[ink,ultra thick] (-.31,0)--(.31,0) node[midway,above] {$U_0$};
\draw[ink,ultra thick] (4.1,-.30)--(4.1,.30) node[midway,right] {$W$};
\node[sea] at (0,-1.47) {First route $ij\mid kl$};
\node[rust] at (4.1,-1.47) {Second route $il\mid jk$};
\end{tikzpicture}
\end{center}
\captionline{Figure 4}{Both channel types use the same six positions.
On the left, the two digits at each horizontal endpoint stay together.
On the right, one goes up and the other goes down.}

\lead{What the geometric cost measures.}
A wire of size $a$ means that two factors use the same index
with $a$ possible values. Its cost is the distance between them
times $\log_2 a$. We use this accounting for two different lower
bounds. One needs control even when the points move closer
together. The other compares the final tensor on the whole plane.
The distinction matters when we add the two routes.

\sourcelemma{cost}{I}{Geometric cost of a finite diagram}
We use the real ordinary spectral values $H$ of
\cite[Sections 3--4 and p.~22]{atg}, in bits. A \emph{uniform
bound} holds at the image of every distance-nonincreasing map
from the output sites into a complete ordinary spectral space.
For a finite Euclidean diagram of shared indices the sum of wire
costs is a uniform bound. Bounds add on tensor products and
cannot increase under linear maps at one site, including summing
over repeated indices. At the original planar positions, a label
of size $a$ shared on a nonempty set $D$ has value
$\Delta(D)\log_2 a$ in every ordinary system on the whole plane
\cite[Theorem~4.2]{atg}. Here $\Delta$ is half the convex hull
perimeter, with the length for a segment and zero for a point.

Here is why internal vertices may be added. Embed the target
in a complete geodesic spectral extension. This space is
$\mathrm{CAT}(0)$, so the Kirszbraun extension theorem of Lang and
Schroeder extends the output map to all Euclidean vertices
without increasing distances \cite[Proposition~3.3, Theorem~3.4
and p.~22]{atg}. Each wire now costs at most its original value.

For a sum of $b$
tensors with the same output sites we use the largest uniform
bound plus $\sigma\log_2 b$ if a tree of length $\sigma$ spans
those sites. Indeed, in a fixed image the binary diagonal value
$\delta$ is at most the length of the mapped tree. The sum is a
restriction of a direct sum. Additivity of $2^{H/\delta}$ for
direct sums \cite[pp.~8--9, before (3.2)]{atg} gives the claim if $\delta>0$.
When all sites coincide the computation is local. A zero tensor
can simply be omitted. This argument does not assume that the
planar half perimeter controls every image.

\lead{Application to the six sites.}
A bit can reach all six sites from the center at cost six.
Alternatively, join each horizontal endpoint to both nearest
corners and connect the upper corners. The cheaper tree gives
$\sigma=\min(6,4\sqrt{2-2c}+2c)$. We will use it both for the
two routes and for sums of many copies of the same diagram.

\lead{Counting the shared indices.}
Relabel the entries of the sum $X$ by their digits and fill unused
positions with zero to form $Z$. This preserves the Frobenius
norm. A factor on $ij$ uses four digits, including both at $v_0$.
A factor on $il$ uses $i_0$ at $v_0$, $l_0$ at $-v_0$ and both
upper positions. The other factor uses the remaining digits.
Grouping digits at one position places no restriction on the
entries of a factor.

Place the two first-route factors at $(-x,0),(x,0)$ and the two
second-route factors at $(0,y),(0,-y)$, with $0\le x,y\le1$.
Summing the lengths in Figure 4 with their bit counts gives
\begin{equation}\label{eq:costpair}
\begin{aligned}
 C_A &=4L_0(1-x)+4L_1\sqrt{1-2cx+x^2}+2x\log_2 U_0,\\
 C_B &=4L_0\sqrt{1+y^2}+4L_1\sqrt{1-2sy+y^2}+2y\log_2 W,\\
 \Lambda&=8L-\max(C_A,C_B)-\sigma .
\end{aligned}
\end{equation}
For the first route, $4L_0$ bits travel $1-x$ and $4L_1$ travel
$\sqrt{1-2cx+x^2}$. The central line carries the summation
index. Adding the two routes costs at most $\sigma$ more.
Thus $8L-\Lambda$ bounds the cost of $Z$ before any integer
correction, even with real factors.

\lead{Choosing the angle.}
At $x=y=0$ the costs both equal $8L$. Divide their respective
derivatives there by $2\log_2 d$. The results are at most
\[
    \alpha-2u-2(1-u)c+o(1),\qquad
    \omega-2(1-u)s+o(1).
\]
The horizontal sites contribute $-2u$ to the first derivative and
zero to the second. This explains the subtraction in the test.
We can choose $c,s>0$ on the unit circle to make both leading
terms negative precisely when the vector $((\alpha-2u)_+,\omega)$
lies inside the circle of radius $2(1-u)$. This is the positive
gap selected for this reader. Small fixed $x,y>0$ now save a fixed
fraction of $L$ in both costs. We next turn this saving into a
bound on prediction error. Page~\pageref{sec:margin} gives the constants.

\stephead{From geometric costs to shared labels}
We will compare two ways of placing the same indices. Both the
real and the integer proof use the following weaker form of a
uniform bound. Given a finite
set $S$ of at least two points and an ordinary spectral point $f$
there, write $D_A(2)$ for a shared binary label on $A$ and put
\[
 t_f=\max_{A\subseteq S,\ |A|\ge2}
       \frac{\log_2 f(D_A(2))}{\Delta(A)} .
\]
A \emph{terminal bound} $c_0$ on $X$ means
$\log_2 f(X)\le t_f c_0$ for all such $f$. A uniform bound implies
this bound \cite[pp.~18, 22]{atg}. A shared label on $A$ of
size $b$ has terminal bound $\Delta(A)\log_2 b$.

\sourcelemma{move}{II}{Moving and copying indices on fixed terminals}
Use the two constructions of \cite[Section~7.1, pp.~23--26]{atg}.
Fix a finite terminal set containing all positions used, including
intermediate ones. With a fixed number of indices carrying $O(k)$
bits, fix $\epsilon>0$ before $k\to\infty$. Each operation may
return extra independent diagonal labels of $O_\epsilon(k)$ bits
on the ideal input. Its \emph{adjusted bound} is the terminal
bound minus the sum of the planar values of those labels.
\begin{itemize}
\item Given preparations of the same ideal tensor at two joint
placements of its indices, with bounds $c_1,c_2$, their joint
midpoints admit adjusted bound $(c_1+c_2)/2+\epsilon k$.
This uses the law assigning mass $1/2$ to each placement.
\item If the local basis index at each point of a nonempty $D$
specifies the same $\ell$-bit label on the ideal support, copying
it to $y$ raises the adjusted bound by at most
$\ell[\Delta(D\cup\{y\})-\Delta(D)]+\epsilon k$.
\end{itemize}
\lead{Error estimate used here.}
In \cite[p.~24]{atg} each midpoint branch uses one preparation
once. With accuracy fixed there are $O(k)$ blocks of fixed size.
Summing at most exponentially many products of their integral
maps gives row sums of absolute values at most $2^{O_\epsilon(k)}$.
For copying, \cite[pp.~25--26]{atg} gives a zero-one map even on
inconsistent readings, after summing the interpolation terms.
Its input has $O_\epsilon(k)$ bits, so the same row bound holds.
These row bounds preserve superexponential accuracy. Integrality
preserves congruences. Keep all returned labels to the last step.

\topic{Real readers}{Bounding the real coefficients on selected cells}\label{sec:realpack}
For every packing $\mathcal M$ we claim
\begin{equation}\label{eq:realmass}
 \sum_{a\in\mathcal M}|Z_a|
 \ \le\ \sqrt{8\mathrm e Q}\,\norm Z_F\,
                2^{-(\Lambda+6)/(2\sigma)}.
\end{equation}
We turn the absolute values into an inner product with a tensor
of signs. The geometric lower bound requires every possible
triple of labels in each transversal to specify \emph{exactly}
one entry. At present each triple specifies at most one.

\phantomsection\label{sec:completion}
\pdfbookmark[3]{Why each sector determines the boundary word}{sectorlemma}
\stephead{A completion lemma for the six sectors}
\lead{Lemma.}
After doubling each alphabet, the selected entries can be embedded
as one block of a signed array $Y$. The signs on the selected
entries may be prescribed. In each of the six open sectors cut out
by $v_r\cdot g=0$, the labels at the three sites with positive
projection on $g$ determine exactly one support word for every
possible input triple.

\lead{Proof.}
Put $q_0=m_0^2$, $q_1=q_2=m_1$ and double both alphabets in each
pair. For a selected entry $(a,b)$ keep its plus labels $a_r$
and move its minus labels to $b'_r=b_r+q_r$. Begin with the
diagonal entries $(z,z)$ for every triple $z$ in the larger
box. For this entry use the eight points in
$\prod_{r=0}^2\{a_r,b'_r\}$. At each, switch each minus label
to the other value in its pair.

The boxes for distinct selected entries are disjoint. A point
in two boxes would have one coordinate from either the lower
or the upper half in each pair. Those halves specify a common
transversal, contradicting the packing property. On each box
the switch on the minus labels is a permutation in every coordinate.
Any transversal therefore still runs over the whole box once.
Outside the boxes the diagonal is unchanged. The support projects
bijectively onto each of the eight transversals. In the block where
all plus labels are small and all minus labels large, only the
selected entries occur. Assigning their signs cannot affect this
bijection.

\lead{Which six of the eight choices occur?}
Rotate $g=(-\cos\theta,-\sin\theta)$ from the left toward the bottom
and let $\beta=\arctan(c/s)\in(0,\pi/2)$. The three projections
are $\cos\theta$, $c\cos\theta-s\sin\theta$ and
$c\cos\theta+s\sin\theta$. Use a plus site for a positive
projection and its opposite for a negative one. The following
angles are taken modulo $2\pi$.
\begin{center}
\begin{tabular}{@{}ccc@{}}
\toprule
\phantomsection\label{sec:angles}Angle interval & Sites in order $0,1,2$ & Incoming labels\\
\midrule
$(-\beta,\beta)$ & $+,+,+$ & $(i_0,j_0),i_1,j_1$\\
$(\beta,\pi/2)$ & $+,-,+$ & $(i_0,j_0),k_1,j_1$\\
$(\pi/2,\pi-\beta)$ & $-,-,+$ & $(k_0,l_0),k_1,j_1$\\
$(\pi-\beta,\pi+\beta)$ & $-,-,-$ & $(k_0,l_0),k_1,l_1$\\
$(\pi+\beta,3\pi/2)$ & $-,+,-$ & $(k_0,l_0),i_1,l_1$\\
$(3\pi/2,2\pi-\beta)$ & $+,+,-$ & $(i_0,j_0),i_1,l_1$\\
\bottomrule
\end{tabular}
\end{center}
The labels indicate the enlarged alphabets in the corresponding
positions. The other two choices have the first sign opposite to
the two equal signs. They cannot occur since $v_1+v_2=2cv_0$.
We needed them for box disjointness. The six rows prove the
claimed sector property. Boundary directions have measure zero.
\proofdone

Give the selected entries the signs of the corresponding $Z_a$, choosing
either sign at zero. Give the rest sign one. Call the resulting
tensor $Y$ and extend $Z$ by zero to the indicated block, calling
the extension $Z'$. Then
\[
 Q'=8Q,\quad \norm Y_F^2=Q',\quad
 w'=2\log_2 Q'=8L+6,\qquad
 \ip{Y}{Z'}=\sum_{a\in\mathcal M}|Z_a|.
\]
Padding with zeros leaves the bound for $Z'$ unchanged.
We adapt Zhan's proof for linear codes \cite[Appendix~A]{zhan}.
Here the signs are arbitrary. We use the unique completion on
each transversal in place of linearity.

\sourcelemma{flux}{III}{Boundary flux for a signed array}
Fix a nonempty finite set of planar points and finitely many
lines through the origin. In each open sector designate a fixed
set $I_g$ of input indices, where $g$ is a unit direction in that
sector. At scale $B_*\to\infty$ let index $j$ be at one of the
fixed points $z_j$, with arbitrary positive integer dimension
$d_j$ and $r_j=\log_2 d_j$, $\sum_j r_j=O(B_*)$.
For a nonzero array with entries $0,\pm1$, assume that in every
sector its support projects bijectively onto all input words.
If a real approximating array has maximum entry error
$2^{-\omega(B_*)}$ and uniform bound $M_*\ge0$, then
\[
 M_*\ \ge\ \int_0^{2\pi}\sum_{j\in I_g} r_j\,z_j\cdot g\,
        \frac{d\theta}{2}-o(B_*),\qquad g=(\cos\theta,\sin\theta).
\]
This is the real-error case of \cite[Lemma~7.1, p.~23]{atg},
with its precision condition from Theorem~6.1. Theorem~5.8
there supplies a modular spectral plane. Here $2^{-\omega(B_*)}$ means decay faster than
$2^{-cB_*}$ for every fixed $c>0$.

\stephead{Reduction to shared labels for the six sectors}
We spell out the planar case used here, following the proof in
\cite[pp.~25--26]{atg}. The underlying high-precision theorem
\cite[Theorems~5.8 and 6.1]{atg} is our external input. In
dimension two, a product of shared labels on fixed terminals
with $O(B_*)$ bits and total planar value $w$ requires terminal
bound at least $w-o(B_*)$ even with entry errors
$2^{-\omega(B_*)}$. We use only its real-error clause.

Our three lines are normal to the pair directions $v_0,v_1,v_2$.
Group indices with the same position and input choices in all
sectors. Pad by dimension one if necessary to fix their number.
Write $a$ for the log base two of the support size. In each
sector $\sum_{j\in I_g}r_j=a$ by bijectivity. Assign to it the point
\[
  u(g)=C\sum_{\nu=0}^2\operatorname{sign}(v_\nu\cdot g)v_\nu .
\]
For directions off the three lines it uniquely maximizes projection
among the six such points $P_0$. Choose $C$ large enough that
$u(g)\cdot g>\max_j\|z_j\|$ in all sectors. This is possible
because the $v_\nu$ span the plane and the continuous function
$\sum_\nu|v_\nu\cdot g|$ has positive minimum on the circle.

Fix a dilation $R_0>0$ and an accuracy allowance $\xi>0$.
Duplicate each index $j$ once at each point $R_0u+z_j$,
$u\in P_0$. One preparation at $2R_0u$ sends the whole support
label to every point and inserts the sign at one point. Its
terminal bound is $2R_0\Delta(P_0)a$. A second preparation at
$2z_j$ makes the copies locally from the approximation.
For any spectral point $f$ on the enlarged set, the pair terms
defining $t_f$ bound the distance between the images of $2z_i$
and $2z_j$ by $2t_f\|z_i-z_j\|$. Uniformity of the original
bound therefore gives log value at most $2t_f M_*$.
This gives the terminal bound $2M_*$. We use no extension of a
terminal bound to arbitrary new positions. At the midpoints,
\hyperref[src:move]{Lemma II} gives adjusted bound
$R_0\Delta(P_0)a+M_*+\xi B_*$.

For leg $j$ the label is now readable on $A_j=R_0P_0+z_j$.
Copy it to the points of $D_j=\{(R_0+1)u(g):j\in I_g\}$.
Incremental costs telescope as the set of readers grows. Write
$F_*$ for the integral in Lemma III. The total geometric increase is
\[
 \sum_j r_j\big[\Delta(A_j\cup D_j)-\Delta(A_j)\big]
       =a\Delta(P_0)-F_*+o_{R_0\to\infty}(1)B_* .
\]
To see this, fix a generic $g$. The strict maximizing point
$u=u(g)$ wins by a margin that grows linearly with $R_0$.
The increase in the largest projection therefore tends to
$\ind_{j\in I_g}(u-z_j)\cdot g$. It is bounded by
$\max_{u\in P_0}\|u\|+\|z_j\|$. Integrate with $d\theta/2$
and use $\sum r_j=O(B_*)$. There are finitely many grouped legs,
so the small factor is independent of their alphabet sizes.

Each outer point can now decode the support word. Correct its
sign once, and sum out the unused indices. Every word has one
preimage. This gives a shared label of value
$(R_0+1)\Delta(P_0)a$ together with all returned diagonals.
The number of operations is fixed. By Lemma II, and since
the erasures sum only exponentially many entries, the error is
still $2^{-\omega(B_*)}$. Apply the high-precision theorem on the
fixed set containing the endpoints and intermediate positions.
The auxiliary values cancel. The resulting inequality is
\[
 F_*\le M_*+O(\xi) B_*+o_{R_0\to\infty}(1)B_*+o(B_*) .
\]
First take the limit superior of $(F_*-M_*)/B_*$ as $B_*$ grows
with all positions and allowances fixed. Then send $\xi$ to zero
and $R_0$ to infinity. This proves the required case.\proofdone

\lead{How the hypotheses will be met.}
The completed array $Y$ supplies bijectivity but no useful
error bound. Linking copies of it preserves bijectivity. Averaging signed
permutations will then give the required precision. In the last
step we move the boundary indices to a fixed grid before applying
the lemma.

\stephead{1. Arrange copies that can be evaluated in several orders.}
Place a copy of $Y$ at each $u\in\{0,\ldots,n_0-1\}^3$ for a
positive integer $n_0$. Draw this copy (a tile) with center
$z_u=2\sum_r u_r v_r/n_0$ and six index positions (ports)
$z_u\pm v_r/n_0$. Join the plus port of pair $r$ to the minus
port at $u+e_r$ if the neighbor exists. These positions coincide.
The unjoined ports form the boundary. Other crossings in the
drawing do not identify indices.

For $v_r\cdot g\ne0$ for all $r$, use the higher port along $g$
in each pair as input. These are precisely the six choices in the
lemma on page~\pageref{sec:completion}. Each interior input comes from a higher
center. Visiting tiles in decreasing order (a \emph{sweep})
determines all six labels at each tile. The incoming boundary
labels are free. Independent permutations and sign changes on
the labels of individual ports preserve this argument. Conversely every nonzero contraction term restricts to such
boundary inputs. There is exactly one term per incoming word,
so its sign cannot cancel. Thus the full boundary array, including
any signed relabeling, meets the support hypothesis of Lemma III.

Use $t=n_0^2$ parallel copies. Set $B_*=tn_0^2$ and
$V=tn_0^3=n_0B_*$. In pair $r$, each of $B_*$ lines has two endpoints
displaced by $2v_r$. The integral of their higher projection is two.
Multiplying by the bit counts and adding gives flux $B_*w'$.
The external bit count is also $B_*w'$. All three pairs have
been counted even if some sites coincide.

\stephead{2. Cancel cross terms by random changes of labels.}
If $Z'=0$ or $\ip{Y}{Z'}=0$ the result holds. Otherwise project
$Y$ onto the line through $Z'$ and write
\[
 Y=D+E,\qquad D=\frac{\ip{Y}{Z'}}{\norm{Z'}_F^2}Z',
 \qquad p=\frac{\norm D_F^2}{Q'}\in(0,1].
\]
Put $a=w'-(8L-\Lambda)=\Lambda+6$. The uniform bound for $D$
is $w'-a$. Bringing all indices to the center gives $w'$ for $E$.
Choose either $D$ or $E$ at every tile when expanding the product.
At each port apply a uniform random signed permutation, the same
for both terms. Use independent choices across ports, even at
opposite ends of a wire.

Fix one sweep direction. For any two local arrays $F,G$ viewed
as matrices in that sweep, their transforms satisfy
\begin{equation}\label{eq:twirl}
  \E\big(\widetilde F^\top\widetilde G\big)
                 =\frac{\ip F G}{Q'}I .
\end{equation}
The output permutations cancel. For distinct inputs, the random
signs at a port where they differ make the expected off-diagonal
entry zero. The permutations make all diagonal expectations equal.
Their sum is the trace. This remains valid when other indices
pass through unchanged.

Write $A_j,C_j$ for the operators of two expansion terms at
sweep step $j$, including identities on idle wires. The inner
product of the two boundary contractions is
\[
    \operatorname{tr}(A_1^\top\cdots A_V^\top C_V\cdots C_1).
\]
All reordering of wires is deterministic and identical for
the two terms. Conditional on the first $V-1$ steps, the last
pair still has its original distribution because both ends of
a wire were randomized independently. Equation~\eqref{eq:twirl}
replaces $A_V^\top C_V$ by $pI$ for two $D$'s, by $(1-p)I$
for two $E$'s, and by zero for a mismatch since $\ip D E=0$.
Repeat backwards. Distinct terms therefore have zero expected
inner product. The trace of the input identity is $(Q')^{B_*}$.
A term with $j$ copies of $D$ has expected squared norm
\[
               2^{B_*w'/2}p^j(1-p)^{V-j}.
\]
Keep terms with $|j/V-p|\le\epsilon$ for fixed $\epsilon>0$.
The binomial tail bound gives expected squared norm at most
$2^{B_*w'/2+1}\exp(-2\epsilon^2 V)$ for the discarded sum.
Some realization has maximum entry error at most the square root
of this bound, $2^{-\omega(B_*)}$ as $V/B_*=n_0\to\infty$. At
$p=1$ the error vanishes.
Only this error calculation used a particular order. The ideal
tensor still has the required uniqueness in every sector.

\stephead{3. Count local choices and apply the boundary bound.}
Fix the realization just obtained. It determines one signed
ideal array and one approximation. Their entrywise error is a
property of the arrays, independent of how we read the ports.
In particular we will apply Lemma III to this pair directly.

At position $u$ and for $0\le m\le t$, form an array $A_{u,m}$
on the six ports, grouping the $t$ parallel indices at each port.
For each $m$-element subset of the $t$ tiles, take $D$ there and
$E$ elsewhere, with the fixed changes of labels. Sum these tensor
products over the subsets. Write $\mathcal C$ for the count
vectors $\mathbf m=(m_u)_u$ satisfying
$|\sum_u m_u/V-p|\le\epsilon$. The retained array is exactly
\[
    \sum_{\mathbf m\in\mathcal C}
       \operatorname{contract}\left(\bigotimes_u A_{u,m_u}\right).
\]
Indeed, expanding at fixed counts chooses the subsets independently
at each position. Every retained word occurs once, and words of
different total counts cannot coincide as choices.

\lead{The cost of the two sums.}
Move each boundary port to a point within $\rho$ on a fixed
finite grid covering the bounded region of the drawing, as in
\cite[Appendix~A, p.~12]{zhan}. Group by grid point and input
status in each of the six sectors. This is a bijective reindexing.
It preserves the entrywise error and the ideal input bijections,
even at coincident points. Use a fixed tree of length $\ell_\rho$
on the grid.

Start with any distance-nonincreasing image of the output grid.
By \hyperref[src:cost]{Lemma I} extend it in a complete geodesic
spectral extension to all ports, centers and tree vertices.
Consider first a summand of $A_{u,m}$. Products add the bounds,
changes of labels are local, and lengths scale by $1/n_0$.
Thus the summand costs at most $(tw'-ma)/n_0$. The tree joining
these six ports has image length at most $\sigma/n_0$.
Applying the sum rule of Lemma I at these ports gives the bound
\[
 U_{u,m}=\frac{tw'-ma+\sigma\log_2\binom{t}{m}}{n_0}.
\]
For fixed $\mathbf m$, the contractions are local at coincident
ends. Sending the $B_*w'$ boundary bits to the grid adds at
most $\rho B_*w'$. Only the count vector remains to be summed
over, once on the grid tree. Consequently the uniform bound is
\[
 M_*=\max_{\mathbf m\in\mathcal C}\sum_u U_{u,m_u}
              +\rho B_*w'+\ell_\rho\log_2|\mathcal C| .
\]
Every term on the right is independent of the chosen image.
In particular there is no second charge for the subsets at
individual ports. Since $|\mathcal C|\le(t+1)^{n_0^3}$, the last
term is $o(B_*)$ at fixed $\rho$. For $z=\sum_u m_u/V$, use
$\log_2\binom{t}{m}\le t h_2(m/t)$ and concavity of binary
entropy $h_2$ to bound the first sum by
$B_*[w'-za+\sigma h_2(z)]$.

\clearpage
\phantomsection\label{sec:fluxcheck}
\stephead{Proposition. The exact input to the boundary estimate}
Fix the six alphabets, $0<p\le1$, a tolerance $\epsilon>0$
and a grid spacing small enough to move every endpoint by at
most $\rho>0$. After the signed changes in Step 2 there is a
sequence of pairs $(B,B')$ satisfying the hypotheses of
\cite[Lemma~7.1]{atg} on that grid, with uniform bound $M_*$ for $B'$
and flux at least $(1-\pi\rho)B_*w'$ for $B$. In particular
these pairs require only the real-error clause of
\cite[Theorem~6.1]{atg}.

\lead{Proof. What is fixed?}
The scale is $B_*=n_0^4$. Take a finite grid covering the bounded
drawing and group ports by grid point and by which sectors use
them as inputs. Include dimension-one legs for missing groups.
The set of points, the legs and the three dividing lines are now
fixed even as $n_0$ grows. Grouping uses a product alphabet of
integer size. The sum of the logarithms of its sizes is exactly
$B_*w'$. A leg can have a different input status from another
leg at the same point. The lemma asks for constancy on each
sector. The original input sets stay fixed after rounding.

\lead{Which array is signed?}
$B$ is the full contraction of relabeled copies of $Y$.
For each of the six rows on page~\pageref{sec:angles},
the sweep in Step 1 is a bijection from boundary input words
to configurations on the wires. Two different input words
differ on a boundary leg. Each configuration has coefficient
$+1$ or $-1$. Hence $B$ is nonzero, takes values in $\{0,\pm1\}$,
and has precisely the required six bijections. The flux before
rounding was $B_*w'$. Each projection changes by at most $\rho$,
and the direction measure has mass $\pi$. This proves the stated
flux bound, including the effect of grouping.

\lead{Which array has the cost bound?}
$B'$ is the sum over retained counts in Step 3. The uniform
estimate $M_*$ holds for every allowed image of the grid.
The very same changes of labels give, for the pair selected
in Step 2,
\[
 \log_2\|B-B'\|_\infty\le B_* w'/4+1/2
                         -\epsilon^2 n_0 B_*/\ln 2.
\]
The right side divided by $B_*$ tends to $-\infty$. A zero
error satisfies the condition directly. The norm here is over
entries in a common basis, so no further random choice or union
bound over the sectors is needed. The modular plane used by the
lemma comes from \cite[Theorem~5.8]{atg}. This verifies the
hypotheses.\proofdone

\lead{Apply the boundary estimate.}
Use \hyperref[src:flux]{Lemma III} on this pair to get
\[
 B_*w'-\pi\rho B_*w'-o(B_*)\le
 B_*\!\!\max_{\substack{0\le z\le1\\|z-p|\le\epsilon}}\!
 (w'-za+\sigma h_2(z))+\rho B_*w'+o(B_*).
\]
Divide by $B_*$, first letting $n_0\to\infty$ at fixed
alphabet, $\epsilon$ and $\rho$, then letting $\rho,\epsilon\to0$.
The resulting inequality is
\[
                 p a\le \sigma h_2(p).
\]
Since $h_2(p)\le p\log_2(\mathrm e/p)$, we obtain
$p\le\mathrm e\,2^{-a/\sigma}$. Substitution of $p$ proves
\eqref{eq:realmass}.\proofdone

Only the eight choices of one label from each pair entered the
proof. We used no linear structure of the selected set.
\topic{Integer readers}{Counting odd coefficients}\label{sec:parity}
Let $Z$ be the integral sum before corrections. Its factors may
be real. Let $\mathcal B$ be the set of entries where $Z$ is odd,
$b=|\mathcal B|$ and $a=|\mathcal B\cap\mathcal M|$ for a packing $\mathcal M$.
For every integer $h\ge3$, put $\lambda=\max(1,2c)/(1+2c)$ and
$D_h=8\pi\lambda L/[3(h-1/2)]$. We will prove
\begin{equation}\label{eq:intmass}
 \frac aQ\le
  2\left(\frac bQ\right)^{(2h+1)/(2h+2)}
   2^{-(\Lambda-D_h)/(12\lambda(h+1))}.
\end{equation}
If $a=0$ the claim is immediate. Otherwise we select odd entries
that can be identified from six different triples of labels.
Their number gives a lower bound on the geometric cost. Comparing
it with an upper bound using $b$ will prove~\eqref{eq:intmass}.

\lead{Six positions from which to identify an entry.}
Scale the sum of the three segments to form the polygon
\[
 K_0=\lambda\left([-v_0,v_0]+[-v_1,v_1]+[-v_2,v_2]\right).
\]
Its six vertices $\mathcal V$ have the form $\lambda\sum_r\sigma_r v_r$.
To maximize projection along $g$, choose the signs of $v_r\cdot g$
when these are nonzero. A full turn crosses six ties. The largest
projection is the sum of the three segment contributions, so
the half-perimeter is $6\lambda$. Each vertex requests the
labels at $\sigma_r v_r$. Each such triple identifies at most
one selected entry. Together the six triples use all labels.

The shrinkage is possible because $v_1+v_2=2cv_0$. For each $i$,
the sum of the two other absolute projections is at least
$\min(2c,1/(2c))|v_i\cdot g|$ by the triangle inequality. Thus
\begin{equation}\label{eq:dominate}
     H_0(g):=\lambda\sum_r|v_r\cdot g|\ \ge\ \max_i |v_i\cdot g| .
\end{equation}
This keeps every original site in the polygon and reduces the
cost of moving a copy past a change in the maximizing signs.

\stephead{1. Select entries that pass all six tests uniquely.}
There is a subset $\mathcal D\subseteq\mathcal B\cap\mathcal M$ of
size $r\ge a^2/(4b)$ such that a word of $\mathcal B$ whose six
requests all occur in $\mathcal D$ belongs to $\mathcal D$.
Call entries of $\mathcal B\cap\mathcal M$ marks. Keep each
independently with probability $p=a/(2b)$.
Any omitted mark fails every test by injectivity. An unmarked word
passing all tests must use at least two distinct retained marks,
since one mark would fix all six labels. For each test its supplying
mark, if any, is unique. The probability is at most $p^2$.
Delete one supplying mark per false match. Deletions cannot create
new matches and the expected remainder is at least
$pa-p^2b=a^2/(4b)$. Fix a successful selection.

\stephead{2. Compare two ways to place the same indices.}
\lead{Application to the odd entries.}
At fixed $d,h$ choose $S$ to include $2z,2hv,hv+z,(h+1)v$
for every site $z$ and vertex $v$, and all intermediate locations.
There are 36 marked indices, each with bit count linear in $k$.
Take $k$ copies of the indicator of $\mathcal B$. Put a copy
of each of its six label sequences at every vertex of $\mathcal V$.
Call this array $B$. For the sequence from $z\in\{\pm v_0,\pm
v_1,\pm v_2\}$ at vertex $v$, compare two positions.
\begin{itemize}
\item At $2hv$, share one index specifying the $k$ entries in
$\mathcal B$ and recover their labels locally. This gives $B$
at cost $12\lambda hk\log_2 b$.
\item At $2z$, form $Z^{\otimes k}$ and copy each label to
the six corresponding indices. By~\eqref{eq:costpair} this costs
at most $2k(8L-\Lambda)$.
The array equals $B+2G$ for an integral $G$.
\end{itemize}
The first endpoint bound is the terminal bound for an index
of size $b^k$ on a polygon of half perimeter $12\lambda h$.
The second follows by doubling the uniform diagram bound of
\hyperref[src:cost]{Lemma I}. The midpoint placement in
\hyperref[src:move]{Lemma II} is $hv+z$. Its adjusted bound is
\[
                k(6\lambda h\log_2 b+8L-\Lambda)+\epsilon k.
\]

\lead{Why the two arrays need only agree modulo two.}
Fix the block parameters of Lemma II. Each midpoint branch
uses one preparation once. The branch chooses the endpoint from
the numerical bounds, independently of the spectral point $f$.
Its exterior multiplication and contraction give an integral
linear map $L_j$ on the entire coordinate space
\cite[pp.~24, 26]{atg}. If both endpoints supplied $B$, the sum
would be $B\otimes C_0$ for returned diagonals $C_0$. With the
second preparation used on branches in $J$, the actual array is
\[
       X_0=B\otimes C_0+2\sum_{j\in J}L_jG .
\]
Integrality is needed for the sum of the two routes before taking
tensor powers. The route factors themselves may be real.

This comparison survives every subsequent copy. Write $B_i$ for
the ideal data after $i$ copies, $B_0=B$, and $C_i$ for the
diagonals returned at copy $i$. The complete copying map acts
on the data and leaves earlier diagonals alone. Its matrix is
integral on the full coordinate space, including inconsistent
readings. Applying it to the two terms at the previous step
therefore proves by induction that
\[
       X_i=B_i\otimes C_0\otimes\cdots\otimes C_i+2E_i
             \quad\text{for an integral array } E_i .
\]
No factorization of $X_i$ is asserted. To bound its terminal
cost we add the values of \emph{all} returned diagonals to the
adjusted bound. We will cancel them only after decoding.

\stephead{3. Bound the cost of enlarging the polygon.}
At the midpoint the string for $z$ is readable on the ideal input
at all sites of $h\mathcal V+z$. Copy it to every $(h+1)v$
whose request includes $z$. Every new reading is consistent
on the ideal input by the copying rule of
\cite[Section 7.1, p.~25]{atg}. Include each new position when
copying again. The successive
increases in half the perimeter then add to the total change.

For $z=\pm v_i$ and unit $g$ put $u=z\cdot g$ and
$F=\sum_{j\ne i}|v_j\cdot g|$. The old support function is
$hH_0(g)+u$. At each new point the sign selecting $z$ is fixed.
Its projection is at most $(h+1)\lambda(u+F)$. By
\eqref{eq:dominate} the increase is bounded by
\[
       \begin{cases}
        H_0(g)-u,&u\ge0,\\
        [\lambda F-(2h\lambda+\lambda-1)|u|]_+,&u<0
       \end{cases}
\]
where the second line is the positive part of the difference.

Integrate against $d\theta/2$. The first line contributes
$3\lambda-1$ by antipodal symmetry and the semiperimeter formula.
For the second, $F\le2$. Since $\lambda\ge1/2$ by definition,
$2h\lambda+\lambda-1\ge2\lambda(h-1/2)$. Write $t$ for the angular distance to the nearer end of the
negative semicircle. The integrand vanishes unless
$|u|=\sin t<1/(h-1/2)\le1/2$ since $h\ge3$. Thus $t\le\pi/6$ and
$\sin t\ge3t/\pi$. Together the two halves contribute at most
\[
       \int_0^{\pi/6}2\lambda[1-3(h-1/2)t/\pi]_+\,dt
             =\frac{\pi\lambda}{3(h-1/2)}.
\]
For $8kL$ bits the total is at most $k[(24\lambda-8)L+D_h]$
plus overhead.

\lead{Order of limits.}
At fixed $d,h$ the number $s_0$ of copying steps is bounded
independently of $k$. Including the midpoint, the total allowance
is at most $(1+s_0)\epsilon k$. Fix $\epsilon>0$. First
send $k$ to infinity, then let the extra cost per copy tend to
zero. Only after this comparison do we fix $h$ and let the
alphabet grow.

\stephead{4. Use the common label to bound the number of entries.}
At each $(h+1)v$ decode the requested triple in every coordinate
to its unique label in $\mathcal D$, sending unrecognized triples
to zero. Sum over the original indices and keep the auxiliary
diagonals. By Step 1 every surviving word in the ideal array
belongs to $\mathcal D$. Thus all six decoded labels agree.
Each sequence of $k$ labels has exactly one preimage in the
ideal array. In particular, reduction
modulo two cannot cancel any intended label by even multiplicity.

\sourcelemma{parity}{IV}{Parity comparison on the whole plane}
Let $Y$ be a product of independent diagonal labels of sizes
$a_i$ on nonempty finite planar sets $D_i$. If an integral array
$A$ of the same shape satisfies $A\equiv Y\pmod 2$ entrywise,
then
\[
    \sup_{\text{ordinary systems on the plane}} H(A)
        \ \ge\ \sum_i\Delta(D_i)\log_2 a_i .
\]
Indeed, in \cite[Theorem~8.1, p.~27]{atg} use the modular plane
of Theorem~5.8, radix two, zero fractional bits, one modular bit
and zero real error. Then both error parameters are zero and the
remaining weight is one. The entropy correction is zero.

\lead{Passing from the terminals to the plane.}
Normalize the restriction of an ordinary flat value to $S$ by
its binary diagonal value $\Delta(S)$. By the flat diagonal
formula in \hyperref[src:cost]{Lemma I}, $t_f=1/\Delta(S)$.
Every terminal bound above therefore holds in the original
units on the entire plane.

The decoded ideal output is one label of size $r^k$ on the
vertices of $(h+1)K_0$ times all auxiliary diagonals. The actual
output is integral and congruent to it by the branch, copying
and decoding arguments. Apply \hyperref[src:parity]{Lemma IV}
to these two outputs. The auxiliary labels have the same total
value in this lower bound and in the unadjusted upper bound.
Cancel that value now. Divide by $k$, take the limits in Step 3
and obtain
\[
     6\lambda(h+1)\log_2 r\le
             6\lambda h\log_2 b+24\lambda L-\Lambda+D_h .
\]
Here $6\log_2 Q=24L$. Subtract $6\lambda(h+1)\log_2 Q$ and use $a^2\le4br$
to obtain~\eqref{eq:intmass}.\proofdone

\lead{Why the integer proof uses parity.}
An entry that is correct after an even correction may be arbitrarily
large before the correction. An inner product with the uncorrected
array could therefore be arbitrarily large. Its parity is fixed.
The selection in Step 1 ensures that all six positions identify
the same entry. A general permutation need not have this property
before selection.

The geometric bound for $Z$ allows real factors. The \emph{sum}
has integer entries by assumption. Every subsequent operation that
uses parity acts on these entries. In particular the complete
copying map in \cite[Section 7.1]{atg} is a zero-one matrix,
although its individual interpolation terms need not be integral.

\clearpage
\topic{Finite estimates}{From selected cells to the full error bound}\label{sec:finitefront}
The selection step kept a known fraction of a nonnegative weight.
Use absolute values for the real model and odd entries for the
integer model. Keep the positions of Section~\ref{sec:sixsites},
choose $R\ge1$ and an integer $h\ge3$, and put $\mu=Q/N\le16$.
Define
\begin{equation}\label{eq:smallconstants}
 \epsilon_{\rm real}=2\sqrt{8\mathrm e}\,2^{-(\Lambda+6)/(2\sigma)},
 \qquad
 \epsilon_{\rm int}=4\,2^{-(\Lambda-D_h)/(12\lambda(h+1))}.
\end{equation}
Use the appropriate $\epsilon$ for each reader. Each may have its
own digits, geometry and $h$. Put $z=\max_{\rm readers}\mu\epsilon$.
Then
\begin{equation}\label{eq:finitesix}
 \boxed{\quad g_P+g_{SP}\le 1+\delta,\qquad
 \delta=\min\{1,\ 4/R^2+2(15+4R)z\}.\quad}
\end{equation}
The estimates apply to different fits of the two readers at
\emph{any} one permutation. The costs depend only on the widths.

\lead{Proof.}
In the real case take fits arbitrarily near the infimum. Optimize
each along its real line, which preserves feasibility. Projection
cannot increase the error and gives $\norm A_F\le\sqrt N$ since the
target has that norm. Give each assigned cell weight $2|A_{ij,kl}|$
in the order of its own reader. By~\eqref{eq:realmass} any packing
has weight at most $\epsilon_{\rm real}Q$, using $N\le Q$.

In the integer case a minimum exists since squared errors are
nonnegative integers. Its total squared error for either reader is
at most $N$ by comparison with zero. At most $N$ entries outside
the target can be odd. At most $N$ more lie on the target. Hence
$b\le2N$ before correction as well, since $q\ge1$. Give a cell weight
one when its target entry is odd and zero otherwise.
By~\eqref{eq:intmass} every packing has weight at most
$\epsilon_{\rm int}Q$.

Apply the selection lemma twice. The total assigned weight is at
most $2(15+4R)zN$. On each assigned cell the two losses
sum to at least one minus its weight, by Section~\ref{sec:reader}.
On the at most $4N/R^2$ unassigned cells use zero. Divide by $N$,
take infima and use $g_P+g_{SP}\le2$. This proves~\eqref{eq:finitesix}.

\lead{Optimizing the cutoff.}
Take $R=\max(1,z^{-1/3})$. This gives
\[
 \delta\le\min(1,12z^{2/3}+30z)\le20z^{2/3}.
\]
For the second inequality split at $z^{1/3}=1/4$.
\stephead{A bound for widths close to the boundary}\phantomsection\label{sec:margin}
Take $d\ge2$ and use the \emph{actual} width exponents
$\alpha_i=\log_d U_{0,i}$, $\omega_i=\log_d W_i$. Write $\psi_i$
for their gap functions and put
\[
 \kappa_*=\max_{0\le u\le1}\min\{\psi_1(u),\psi_2(1-u)\}.
\]
This number is positive exactly when the two acceptable intervals
are disjoint. If so, $\kappa_*\le1$ because one fraction is at least
$1/2$. For an absolute constant $C$ we may take
\[
 \delta\le C
 \begin{cases}
    d^{-\kappa_*^2/144} &\text{for two real readers},\\
    d^{-\kappa_*^4/150000}&\text{if either reader uses integers}.
 \end{cases}
\]
Thus even a shrinking gap suffices if $\kappa_*^2\log d\to\infty$
in the first case or $\kappa_*^4\log d\to\infty$ in the second.

\lead{Proof.}
Choose a maximizing split, and work with one reader at its fraction
$u$. Write $D=\log_2d$. Adding $\kappa_*/2$ to each component of
$((\alpha-2u)_+,\omega)$ increases its length by at most
$\kappa_*/\sqrt2$. Scale the resulting vector up to length $2(1-u)$
and write it as $2(1-u)(c,s)$. Both components have increased
by at least $\kappa_*/2$. Use $x=y=\kappa_*/4$ in~\eqref{eq:costpair}.

First replace $L_0,L_1$ by $uD,(1-u)D$. For each route, the
inequality $\sqrt{1+t}\le1+t/2$ gives a saving from the center of
at least $2D(x\kappa_*/2-x^2)=D\kappa_*^2/8$. Rounding the logarithms
back up adds at most one bit to each. In the first saving both
coefficients are nonnegative since $c\ge x$. In the second only
$4(1-\sqrt{1+y^2})$ can be negative since $s\ge y$, and this costs
at most $2y^2\le1$. Hence $\Lambda\ge D\kappa_*^2/8-7$.

For real predictions use $\sigma\le6$ and
$\Lambda+6\ge D\kappa_*^2/8-1$ in~\eqref{eq:smallconstants}.
For integers take $h=\lceil512/\kappa_*^2\rceil$.
Then $D_h<16L/h\le D\kappa_*^2/16$ since $L\le(D+2)/2$.
Also $12\lambda(h+1)\le12\cdot514/\kappa_*^2$.
Use $\lambda\ge1/2$ and $\sigma\ge1$ to absorb the constant
terms. The bound $\delta\le20z^{2/3}$ and $\mu\le16$ give the
stated exponents, rounding $148032$ up to $150000$.
For each conflicting pair of fixed types, the split chosen in
the proof outline keeps a positive gap for all large $d$ even
with the allowed $o(1)$ slack. Take the worst bound over the
finite list. This proves part 1 of Theorem~\ref{th:pair}.\proofdone

\topic{A numerical exponent pair}{An explicit error bound at $(3/2,7/10)$}
\label{sec:certificate}
Take $U_0\le d^{3/2}$ and $W\le d^{7/10}$ for both tasks.
At the equal split $m_0=m_1=\lceil\sqrt d\rceil$. Use
\[
 (c,s)=(7/12,\sqrt{95}/12),\qquad x=1/10,\quad y=2/25,\quad h=500.
\]
Here $\sigma<5$ and $\lambda=7/13$. With $\log_2 d\le2L$,
equation~\eqref{eq:costpair} yields
\[
 \frac{C_A}{4L}<1.05+.9452,\qquad
 \frac{C_B}{4L}<1.0032+.9362+.056.
\]
To check the radicals, use $s>.8122$ and square the indicated
upper bounds. Both costs divided by $4L$ are below $2-1/220$.
Thus $\Lambda\ge L/55-5$. Since $\pi<22/7$, $D_h<L/110$,
so $\Lambda-D_h\ge L/110-5$ and $12\lambda(h+1)<3240$.
In~\eqref{eq:smallconstants} this gives
$\epsilon_{\rm real}\le10d^{-1/1100}$ and
$\epsilon_{\rm int}\le5d^{-1/712800}$. Thus, for equal groups and
full information,
\begin{equation}\label{eq:point}
 \frac{(1-100d^{-\eta})_+}{2}\le E^*=\Gamma\le\frac12,\quad
 \eta=\begin{cases}
      1/1650&\text{real},\\
      1/1069200&\text{integer}.
 \end{cases}
\end{equation}
For the constant, $\mu\le(65/64)^4<1.1$ at $d\ge4096$ and
$20\cdot 11^{2/3}<100$. At smaller $d$ the lower bound is zero.
In particular $\log_2 d\ge8/\eta$ suffices for loss at least $1/4$.
These thresholds are enormous. The calculation proves a limit
and gives no useful numerical forecast at ordinary dimensions.

\topic{Exact fitting}{A layout attaining the boundary exponents}
\label{sec:frontupper}
Fix a split $u$ and the tasks in $S(u)$. We first describe
the cost of a layout that exchanges two strings of bits. We then
fit such layouts together for arbitrary $d$. Interchanging the
names of the two address indices and the two orders if needed,
assume $0\le u\le1/2$.

\lead{Local checks and crossings.}
On a rectangular block, exchange equal-length low strings $v,w$.
The input and output labels within the block are
\[
       i=(I,v),\quad j=(J,w),\qquad k=(I,w),\quad l=(J,v).
\]
The first cut is $ij\mid kl$. All four equality tests cross it.
For the normal task the second cut is $il\mid jk$. It can check
$v,w$ separately on the two sides. Only $I,J$ cross it. For the
reversed task the second cut is $jl\mid ik$, so the local checks
are $I,J$ and the crossings are $v,w$.

\sourcelemma{crossing}{V}{Integral shifted crossing}
For $-2<\xi<2$, \cite[Theorem~4.1, p.~16]{euclidean} with
both scale parameters equal to one supplies alphabet sizes
$d_X,d_Y=2^{n+o(n)}$. The indicator of the two equalities
$X_+=X_-$ and $Y_+=Y_-$ is an exact sum of two tensors.
On the respective cuts
\[
  X_+Y_+\mid X_-Y_- \qquad\text{and}\qquad X_+Y_-\mid X_-Y_+
\]
their ranks are at most $2^{n\sqrt{2+\xi}+o(n)}$ and
$2^{n\sqrt{2-\xi}+o(n)}$. Both matrix factorizations can be
chosen over the integers.

\phantomsection\label{sec:crosscost}\lead{Cost for one reader.}
Write $t=u$ for a normal reader and $t=1-u$ for a reversed one.
Suppose the product of the local alphabet sizes is at most
$d^{2t+o(1)}$ and each crossing alphabet has size at most
$d^{1-t+o(1)}$. For $\omega\ge2(1-t)$ enumerate the two crossing
values on the second route and perform both local checks for free.
If $\omega=0$ and $t<1$, feasibility forces $\alpha\ge2$.
Then the first route can list every cell.

In the remaining case $0<\omega<2(1-t)$, put
$\xi=2-\omega^2/(1-t)^2$. Use Lemma V on $(i,k,j,l)$ for the
normal order and $(i,l,j,k)$ for the reverse order, in the order
$(X_+,X_-,Y_+,Y_-)$, keeping only the crossing components.
Choose the first $n$ for which both supplied alphabets cover the
larger crossing alphabet. For any fixed $\varepsilon>0$,
$n=\lceil(1-t+\varepsilon)\log_2 d\rceil$ suffices for all large
$d$, since both supplied log sizes are $n+o(n)$. Thus the first
suitable $n$ is at most $(1-t+o(1))\log_2d$. Restrict the equality wires to
the required values. This is the two-cut construction of
\cite[Theorem~14.3]{feng} applied to the crossing components.

The second width is at most $d^{\omega+o(1)}$ including local checks.
On the first cut enumerate both local values as well. The resulting
first exponent is bounded by
\[
      2t+\sqrt{4(1-t)^2-\omega^2}+o(1)\le\alpha+o(1),
\]
where the inequality is exactly $\psi_{\alpha,\omega}(t)\le0$.
All factors remain integral.

\lead{Fitting every dimension.}
Partition each axis according to the binary expansion of $d$,
using the same intervals on corresponding input and output axes.
On a block with side lengths $2^a,2^b$, put $D=\log_2 d$ and
exchange the last
\[
               p=\min\{a,b,\lfloor uD\rfloor\}
\]
bits. This is a permutation of the block. For a reversed task
the crossings have $p\le uD$ bits each. The local checks use
$a+b-2p\le2(1-u)D+2$ bits. Indeed when the smaller side limits
$p$, the count is $|a-b|\le D$. Thus the preceding argument
always works for this order. For a normal task with
$p=\lfloor uD\rfloor$, the local count is $2p$ and each crossing
uses at most $(1-u)D+1$ bits.

\lead{Thin blocks.}
It remains to serve a normal task when $p<\lfloor uD\rfloor$.
Write $v=p/D<u$. The block has at most $d^{1+v}$ cells,
and its two crossings together use at most $(1-v)D$ bits.
Listing cells works if $\alpha\ge1+v$, and listing crossing
values works if $\omega\ge1-v$. If both tests fail then
\[
 \begin{aligned}
  (\alpha-2u)_+^2+\omega^2
    &<(1+v-2u)^2+(1-v)^2\\
    &=2(1-u)^2+2(u-v)^2\le4(1-u)^2 .
 \end{aligned}
\]
Here $0\le v<u\le1/2$. This contradicts membership in $S(u)$. In particular, if
$\omega\ge2(1-u)$ with $u\le1/2$, then $\omega\ge1\ge1-v$ and
the second route alone suffices even on these blocks.

Extend each factor by zero outside its own index intervals.
Each of the $O((1+\log d)^2)$ blocks lies on both cuts as a
product of index restrictions, so adding them preserves the
claimed exponents. There are finitely many distinct sets of
types $S(u)$. Choose one split per set and take the largest required
widths per type over these splits, padding with zero channels.
This single choice works for all task weights and sign messages.
If every type has $\alpha+\omega<2$, membership always implies
$\omega\ge2(1-t)$, so the construction needed no imported lemma.
It proves part 2 and completes Theorem~\ref{th:pair}.\proofdone

\phantomsection\label{sec:manygeometry}
\stephead{Completing the proof for several requests}
We return to the general form on page~\pageref{sec:fieldrequests}. Only
two steps on page~\pageref{sec:manyproof} used the restriction
$\alpha_i+\omega_i<2$. Here is how the geometric bounds replace
them. The division of the address bits and the test for a collection
of tasks are unchanged.

\lead{One reader.}
Use the same marks, with $r_i$ now given by the full width test.
Choose $\epsilon$ below every positive $r_i$ and use
$t_i=(1-r_i+\epsilon)m$ for these types. Mark the types with
$r_i=0$ everywhere. These impose no constraint. For the other
types put $u=r_i-\epsilon$. Then $\psi_i(u)>0$ and both degrees
on the unmarked cells are at most $d^u$. Apply the digit selection
of Section~\ref{sec:digits} to \emph{that whole set} with $R=1$.
It requires only the two degree bounds and a bijection for this
reader. Both hold, since ordering all address bits as the two input
words is itself a bijection.

In the notation of~\eqref{eq:smallconstants}, the weight on these
cells is at most $19\mu\epsilon_{\rm real}N$ or
$19\mu\epsilon_{\rm int}N$. Indeed the proof of~\eqref{eq:finitesix}
bounded each packing separately after projecting the real fit
or counting all odd entries of an integer fit. On an unmarked cell
the \emph{single} reader's squared loss is at least one minus that
cell's weight. Elsewhere it is nonnegative. Thus
\[
      g_i(\pi)\le p_i+19\mu\epsilon_{\rm rule}
                =p_i+O(d^{-\nu_i})
\]
for some $\nu_i>0$. For the last equality use the one-reader
calculation on page~\pageref{sec:margin} with any fixed
$0<\kappa<\min(1,\psi_i(u))$ in place of $\kappa_*$. The actual
exponents still give a gap at least $\kappa$ for large $d$.
This is the only estimate on a prediction that the argument
with marks needs.

\lead{Fitting a feasible subset.}
Use the same rounded division of the bits. For a served task put
$t=1-z(A_i)$. Regroup its bits within each of $i,j,k,l$ into
those checked locally and those crossing to the opposite side.
The local checks together involve $2tm+o(m)$ bits. Each crossing
has $(1-t)m+o(m)$ bits. These are exactly the hypotheses of the
one-reader construction on page~\pageref{sec:crosscost}.
Its integer factors fit the budget since $t\ge r_i$.
The regrouping acts separately on each leg and each task can
use its own factors on the same layout. Taking a maximum over
feasible subsets again suffices.\proofdone

\clearpage
\stephead{A test at the actual widths, even for a growing list}\phantomsection\label{sec:actualwidths}
We can replace the fixed list of exponent pairs by arbitrarily
many actual budgets. The price is a small uncertainty near the
boundary. Write $\alpha_i=\log_d U_{0,i}$ and $\omega_i=\log_d W_i$,
and fix $0<\rho\le1$. As usual let $t_i=u$ for normal tasks and
$t_i=1-u$ for reversed tasks. Use the two sets
\[
 S^\pm(u)=\{i:\psi_i(t_i)\le\pm\rho\}
       \ \cup\ \{i:t_i=1\text{ or }\max(U_{0,i},W_i)\ge d^2\}.
\]
Write $\mathcal W^\pm$ for the corresponding maximum covered weights.
For all $d\ge d_0(\rho)$ and all finite lists, with an absolute $C$,
\[
 \mathcal W^-(w)\le\max_\pi\sum_i w_i g_i(\pi)
       \le (1+C d^{-\rho^4/150000})\mathcal W^+(w).
\]
When all predictions are real use $\rho^2/144$ instead.
Both sides can be evaluated by sorting endpoints. A wide gap
between the answers signals where this test is inconclusive.

\lead{Proof.}
The enlarged intervals of two conflicting tasks are disjoint,
so $\kappa_*>\rho$ on page~\pageref{sec:margin}. Use the pair
bound and the random threshold from part 3 of the theorem.
For the lower bound, a width of $d^2$ can enumerate all cells on
either route at any layout. At $t_i=1$ the endpoint layout
performs just the required exchange and one second-route term
suffices. For every other retained task both exponents are below
two and $\psi_i(t_i)\le-\rho$.

Set $\gamma=\rho/8$. Round each exponent $a$ down to
\[
               a'=\gamma\max(0,\lfloor a/\gamma\rfloor-1).
\]
There are only finitely many rounded pairs, and the increase in
$\psi$ is at most $2\sqrt2\,\gamma<\rho$, by the triangle inequality.
Every positive rounded exponent leaves at least $\gamma$ slack,
absorbing the subpower factor uniformly over this finite list.
The rounded second exponent must be positive since a zero would
force $\psi\ge0$ for first exponent below two. If the rounded first
exponent is zero the construction uses only the second route.
For $u=0,1$ keep the exact endpoint among the finitely many
representatives. Thus for all large $d$, one layout fits the whole
retained list at its actual widths. The required dimension depends
only on $\rho$.\proofdone

\topic{Comparison with earlier tests}{The role of the common permutation}
\label{sec:comparison}
For a fixed pairing, $d=2^n$ and bounded fractional-to-modular
bit ratio, Feng \cite[Theorem~14.3]{feng} gives relative error
tending to one if $\alpha^2+\omega^2<4$. At $(1,1)$ this holds,
yet here both tasks can be exact by choosing a common layout.
Pei \cite[Theorem~2]{peicross} studies products of
probability tables, and \cite[Theorem~1 and Hypothesis~2]{peiobs}
treats repeated copies with intermediate observations under a
crossing condition. Houlberg \cite{houlberg} treats products of
bipartite states with transversal cuts. These comparisons fix the target. A bound for one arrangement
would let the tasks avoid it by changing their layout.

\lead{Where the circular arc comes from.}
For a prescribed graph tensor, Zhu, Ren and Liu
\cite[Theorems~2.2 and~7.3]{zhu} give the two-cut tradeoff for
exact and fixed-error fitting. On our bit exchange, the weights
crossing just the first cut total $2u$, and the two opposite wires
weigh $1-u$ each. Their formula gives precisely the circle in
our single-reader test. Pei \cite{cancellation} also studies the
cost of restricting cancellation at a fixed crossing.
We impose no norm limit on the two summands. The issue here is
that an arbitrary permutation need not split into equality wires.
Each task can choose its own coefficients and the permutation can
be selected from a training message. We need a bound across both
orders that survives this choice.

\lead{The order of evaluation in the real proof.}
Zhan \cite[Theorem~1.1, Lemma~2.1 and Appendix~A]{zhan} treats
a four-party linear erasure-code tensor and derives an overlap
bound using a sweep with independent signed changes of basis.
Wang \cite[Lemma~3 and Theorem~2]{wang} treats coherent sums for
half-rate linear maximum-distance-separable codes. Both use the
boundary method of \cite{atg}. Reversibility in two directions for
four legs also occurs in dual-unitary circuits \cite{dual}.
The averaging in~\eqref{eq:twirl} adapts the signed sweep. We use a
different projection step because the assigned cells need not be
linear, closed under translations or specified before the fit.

\lead{The step that needs both tasks.}
The degree bound uses both orders of the \emph{same} permutation.
After that, we can select cells separately for each task. In the
real case the enlarged array preserves arbitrary signs in one
block. Only the eight ways of choosing one label from each pair
need to identify the cells. In the integer case we work directly
with the odd entries. Their magnitudes can be arbitrarily large.
The construction combines digit exchange with the earlier
shifted crossing \cite{euclidean}. For $\omega<1$ the lower bound
explains why the first width needs the additional factor $d$ at
the level of exponents.

\topic{A small-width alternative}{A direct comparison in a single column}\label{sec:altblock}
A finite estimate can be useful even when it gives a smaller
asymptotic region. For any $d$ a further bound is
\[
                   g_P+g_{SP}\le1+\frac{W^2+2U_0}{d}.
\]
It can be combined by taking the minimum with
\eqref{eq:direct} and~\eqref{eq:finitesix}. If $W\ge d$ it is
automatic. Suppose $W<d$.

\lead{Real fits.}
At fixed $l$ apply the block argument of Section~\ref{sec:many}.
Each reader can mark at most $W$ first-input rows, and its gain
in units of squared norm is at most the marked count plus $U_0$. For the two
orientations, a choice of one row of the first reader and one row
of the second specifies an input pair $(i,j)$. At most one column
of this block requests that pair. The two sets of marked columns
therefore have at most $W^2$ common members. Their combined size,
counted with multiplicity, is at most $d+W^2$. Add $2U_0$ and
sum over $l$ to obtain the bound.

\lead{Integer fits.}
Fix $l$ and compress the $j$ index by a generic $t$ by $d$ matrix.
On $ij\mid k$ the rank is at most $U_0+tW$, also modulo two by
the minor argument of~\eqref{eq:ranklift}. Among columns correct
modulo two, let $n_i$ count those requesting first input $i$.
They have rank $\sum_i\min(t,n_i)$ after compression, because
their $j$ labels at each $i$ are distinct. Use indeterminates for
the entries of the compression over the prime field.

Choose $t$ equal to the $(W+1)$st largest count. If it is zero,
the top $W$ rows already cover the correct columns. Otherwise
these rows contribute $tW$ to the rank, leaving at most $U_0$
correct columns outside. Each incorrect column costs at least one
unit. Apply the same intersection count and normalization as for
the real fits.\proofdone

\topic{From geometry to learning}{One estimate for every training budget}
\label{sec:twoprofiles}
The geometric proof is complete. We translate it into a statement
about messages. Write $g_P+g_{SP}\le1+\delta$, with $0\le\delta\le1$.
In the real model $h(t)=\max_P(g_P+t g_{SP})$. By serving the
first group and using $g_P\le1$ we obtain
\[
              1\le h(t)\le (1-t)+t(1+\delta)=1+t\delta .
\]
Thus the whole curve tends uniformly to one in the strict
region. For widths that fit both tables exactly it is $1+t$.

\lead{After training.}
Let $a\ge b$ be the two sums of squared conditional means in
Section~\ref{sec:profileintro}. Define
$C(t)=\max\E[a+tb]$ over query trees and encoders at the given
budgets. The quantity $C(0)$ rewards only the better-known group
at each message. The quantity $C(1)$ rewards both groups fully.
By completing the square as in~\eqref{eq:identity}, a message
earns $a h(b/a)$ before the factor $\eta_K/n$, with zero at $a=0$.
The two orientations can be exchanged. Therefore
\[
 0\le (1-E^*)-\frac{\eta_K}{n}C(0)
 \le\frac{\eta_K}{n}\delta\min\{J,C(0)\}.
\]
Indeed, the best expected utility lies between $C(0)$ and
$C(\delta)$, and $b\le\min(J,a)$. This estimate is uniform
over all query, memory and input budgets.

\lead{One measurement at fixed real widths.}
The full curve may be expensive to compute. If only the balanced
value $h(1)=1+\delta_*$ is known, the real model still gives
\begin{equation}\tag{B}\label{eq:onepoint}
\begin{aligned}
 \frac{\eta_K}{n}\max\{C(0),\tfrac{1+\delta_*}{2} C(1)\}
 &\le 1-E^*\\
 &\le \frac{\eta_K}{n}
  \big[(1-\delta_*)C(0)+\delta_*C(1)\big].
\end{aligned}
\end{equation}
For $a\ge b$, serving one request gives $a h(b/a)\ge a$.
Averaging the values of a layout maximizing $h(1)$ and its
reverse gives $a h(b/a)\ge(a+b)(1+\delta_*)/2$.
Convexity gives $a h(b/a)\le a+\delta_* b$. These three inequalities
hold separately for every message. Take expectations and maxima,
using $a+\delta_* b=(1-\delta_*)a+\delta_*(a+b)$ for the upper
bound. The two lower terms may use different training procedures.
The bounds agree for $\delta_*=0$ or $1$ and whenever
$C(0)=C(1)$. This is an estimate at fixed widths. It requires
no polynomial feasibility tests once $h(1)$ is given.\proofdone

\lead{Integer predictions.}
The first comparison with $C(0)$ still holds if each squared
posterior mean $z$ is replaced by $(2\sqrt z-1)_+$. This follows
from the integer gain bound and construction proved in
Sections~\ref{sec:transferlaw}--\ref{sec:finite}. The exact
curve formula uses real rescaling and need not follow from
that integer bound.

%% file: prices.tex
\partpage{Fair sharing}{One layout for many tasks}\label{sec:pricefields}
\textbf{10A--G.} Equation~\eqref{eq:allocation} bounds average gain. Here
we determine which gains can coexist. We use ${L_{\rm pre}}$ for prefix
length, $r_{\rm lin}$ for rank in 10C and $t_0$ for tail length in 10G.

In the three-task example on page~\pageref{sec:threeintro}, a
random draw could decide which two tasks to serve. We want a single
table that works just as well, with no coin toss at prediction time.
We will use different parts of the table to serve different pairs.

\lead{The field model in brief.}
A layout permutes addresses into table cells. For $d=2^m$, each
task reads $m$ of the $2m$ bits as its first input index and the
rest as its second. Group bits into fields $j$ of limiting size
$\lambda_j$ in units of $m$. Write $A_i$ for task $i$'s first fields.
A row uses $z_j$ units from field $j$, with
$0\le z_j\le\lambda_j$ and $\sum_j z_j=1$. These splits form
$\mathcal Z$. Task $i$ passes if $z(A_i)\le 1-r_i$, with the width
threshold $r_i$ from page~\pageref{sec:fieldrequests}. Let $S(z)$
collect the passing tasks. Exact answers on a fraction $x_i$ of
cells and zeros elsewhere save $x_i$ units of loss.

\lead{Which choices are allowed?}
We choose one deterministic layout before evaluating the losses.
We apply $\rho$ to the vector of expected task losses. A lottery
over layouts before averaging would convexify the attainable set
by assumption. The point here is to realize the tradeoff inside
a single permutation. Fix $s$ tasks and put
\[
 \mathcal F=\{I:I\subseteq S(z)\text{ for some } z\in\mathcal Z\},
 \quad \mathcal P=\conv\{\ind_I:I\in\mathcal F\},\qquad
 \mathcal W_D(w)=\max_{I\in\mathcal F}\sum_{i\in I} w_i .
\]
Thus $\mathcal P$ records service probabilities of lotteries. It is
downward closed in the positive orthant since tasks can be dropped
independently. For $w\ge0$, $\mathcal W_D$ is the value in~\eqref{eq:allocation}.

\phantomsection\label{price:A}
\pricebookmark{10A. One deterministic layout}
\lead{Corollary 10A (one deterministic permutation).}
At channel counts $\mathbf c$ write $G_d(\mathbf c)=\bigcup_\pi\prod_{i=1}^s[0,g_i(\pi)]$, using
known signs and full information. For any integers ${L_{\rm pre}}={L_{\rm pre}}(m)\to\infty$
with ${L_{\rm pre}}=o(m)$, one width vector $\mathbf c^+$ per $m$ works for every $x$.
It preserves the exponents, allowing extra channels. Combining
bit enumerations costs a factor at most $2^{2{L_{\rm pre}}}$, while the
general construction allows $d^{o(1)}$. For all large $m$,
\[
 \boxed{\quad
 \{(x-(s+1)2^{-{L_{\rm pre}}}\ind)_+:x\in \mathcal P\}\subseteq G_d(\mathbf c^+),\quad G_d(\mathbf c)\subseteq (1+O(d^{-\nu}))\mathcal P .\quad}
\]
The outer inclusion holds for all admissible widths. Both
inclusions are elementary if $\alpha_i+\omega_i<2$ throughout.
Beyond this range use (G). The outer bound assumes I--III for real
outputs or I, II, IV for integer outputs, and the inner one
uses Lemma V. Positive parts act coordinatewise.

\lead{Proof of the outer bound.}
The support estimate~\eqref{eq:allocation} gives
$w^\top g\le(1+O(d^{-\nu}))\mathcal W_D(w)$ for $w\ge0$ and $g\in G_d(\mathbf c)$,
uniformly in $w$. If a nonnegative point lies outside the dilated
polytope, separate it strictly. Replacing the normal by its
positive part can only raise its value at the point and leaves
its maximum on the polytope unchanged, by downward closure.
This contradicts the support estimate.

\lead{Why the other direction needs a construction.}
Adding $(1/2,1/2)$ to the choices $(1,0)$ and $(0,1)$ preserves
every weighted maximum but lets both tasks reach half service.
To obtain such mixtures we must fit several layouts inside one
permutation and restrict both product types to parts of the table.

\clearpage
\phantomsection\label{sec:rowtags}
\pdfbookmark[2]{How to combine several layouts}{rowtags}
\stephead{Proof of the inner bound: reserve a row prefix}

Reserve the same ${L_{\rm pre}}$ address bits in the first ${L_{\rm pre}}$ row positions
of every layout, in a fixed order. Each of the $2^{L_{\rm pre}}$ prefixes
identifies a strip of cells and the addresses it must contain.

\lead{Step 1. Make the layouts agree on those positions.}
For every $I\in\mathcal F$ take a feasible $z$ and a rounded
division of bits as in the proof of~\eqref{eq:allocation}. Move each
reserved bit in the column into the row by exchanging it with an
unreserved row bit. At most ${L_{\rm pre}}$ exchanges are required. Permute row
positions to put the reserved bits first. Each crossing count changes
by at most ${L_{\rm pre}}=o(m)$. For a task $i$ the crossing count
is therefore still $mz(A_i)+o(m)$.
The construction on page~\pageref{sec:manyproof}, or the one on
page~\pageref{sec:manygeometry} outside the rank range, applies with
the same exponents. This includes tasks on their boundary. Take
componentwise maxima of the resulting widths over the finite list.

\lead{Step 2. Use different layouts in different strips.}
For each prefix choose one of the new permutations and restrict
it to that strip. These restrictions form a bijection since their
domains and images partition the two tables in matching pairs.
For a served task, restrict each product in its exact reader by
multiplying the factor $B_{kl}$ or $D_{jk}$ by the indicator that
row $k$ has the chosen prefix. For a task outside the selected set,
use zero in that strip. Add the restricted readers. This multiplies
each width by at most $2^{L_{\rm pre}}=d^{o(1)}$. All coefficients of the
resulting prediction tensor are integral even for a reader with
modular corrections, since the exact constructions use integers.
The gain equals the fraction of strips serving the task. Each omitted
cell costs one in expected squared error before normalization.

\lead{Step 3. Match the desired proportions.}
By Carath\'eodory's theorem write $x$ as a mixture of at most
$s+1$ incidence vectors. For mass $a$ assign $\lfloor 2^{L_{\rm pre}} a\rfloor$
prefixes and leave unused strips unserved. Every task loses at
most $(s+1)2^{-{L_{\rm pre}}}$. All mixtures use the same width bounds.\proofdone

This implements time sharing inside a single address permutation.
In spectrum allocation one can split a band~\cite{timeshare}.
Here the bijection, both product cuts and the integer output rule
must all survive the split.

\lead{An example with four strips.}
With two incompatible requests, put the first layout on prefixes
$00,01,10$ and the second on $11$. Task one returns three quarters
of its entries exactly and zero elsewhere. Task two returns the
remaining quarter in its own order. The predictions at a fixed
address are deterministic.
\begin{center}\small
\begin{tikzpicture}[x=1cm,y=.39cm]
\foreach \y/\pre/\who/\clr in {3/00/1/sea,2/01/1/sea,1/10/1/sea,0/11/2/rust}{
 \fill[\clr!10] (0,\y) rectangle (6,\y+1);
 \draw[white] (0,\y) rectangle (6,\y+1);
 \node[anchor=east] at (0,\y+.5) {\texttt{\pre}};
 \node[text=\clr] at (3,\y+.5) {Serve task \who};
}
\node[align=left,anchor=west] at (6.3,2) {One table, four strips.\\The first two row bits\\select the layout.};
\end{tikzpicture}
\end{center}
\lead{The finite cost of a prefix.}
Suppose each initial layout uses at most $W_i^\circ$ terms by
enumerating crossing bits on the cut $il\mid jk$. Inside one strip,
a reserved bit moved to $k$ is fixed. If it comes from $i$, the
factor $C_{il}$ tests it against the fixed value and $D_{jk}$ checks
the row prefix. If it comes from $j$, the check is local to $D$.
Only the displaced bit can add a free crossing per exchange.
Thus ${L_{\rm pre}}$ exchanges and $2^{L_{\rm pre}}$ strips cost at most $2^{2{L_{\rm pre}}} W_i^\circ$
terms. This count applies to bit enumeration. For the family on
page~\pageref{sec:allproper}, 10G removes the overhead entirely.
\clearpage
\phantomsection\label{sec:taskdual}
\pdfbookmark[2]{Worst-task risk and learned signs}{taskdual}
\stephead{What the worst task pays}

Let $\rho$ be continuous and nondecreasing in each loss on
$[0,1]^s$. In the known-sign model each task alone fits, so
$I_\rho^*=\rho(0)$. Under the hypotheses and at the widths of 10A,
\[
 \lim E_\rho^*=\min_{x\in \mathcal P}\rho(\ind-x),\qquad
 \lim\Gamma_\rho=\min_{x\in \mathcal P}\rho(\ind-x)-\rho(0).
\]
Indeed a reader can always use zero, so losses above one need
never be used. Each inclusion in 10A moves a point by at most
the corresponding allowance in sup norm. Uniform continuity
then proves both claims. For a monotone 1-Lipschitz aggregate
the two one-sided errors are at most these allowances themselves.

\phantomsection\label{price:B}
\pricebookmark{10B. The worst loss}
\lead{Corollary 10B (worst loss).}
Let $\Delta_s$ be the probability simplex. With full information,
$\rho(v)=\max_i v_i$ and the constructed widths of 10A,
\[
 \boxed{\quad\lim E^*=\lim\Gamma
   =1-\min_{w\in\Delta_s} \mathcal W_D(w)=1-1/\chi_f .\quad}
\]
Here $\chi_f$ is the minimum total mass of nonnegative weights
on $\mathcal F$ covering each task to mass at least one. This is
the fractional coloring program~\cite{frac} for the hypergraph
whose edges are the minimal infeasible groups. For any admissible
widths the outer bound alone gives $\liminf E^*\ge 1-1/\chi_f$.

\lead{Proof.}
The best minimum service is $\max_{x\in \mathcal P}\min_{w\in\Delta_s}w^\top x$.
Interchanging max and min by finite linear programming duality
gives $\min_w \mathcal W_D(w)$. Dividing a covering by its mass gives a
mixture, and dividing a mixture by its minimum positive service
when all tasks are served gives a covering. Singletons fit, so
the optimum service is positive. In the example on
page~\pageref{sec:allproper}, equal weights on the $n$ ways to
omit one task give worst loss $1/n$ in the limit.\proofdone

\lead{After a fixed training experiment.}
Hold the experiment fixed for both shared and private readers.
For each finite-alphabet message $U$ choose a layout before the
mask. For signed posterior mean $\mu_i$ set $a_i=\eta_K \mu_i^2$ for
real readers and $a_i=\eta_K(2|\mu_i|-1)_+$ for integer readers.
At the same widths their worst losses satisfy
\[
 L_{\rm sh}=1-\min_{w\in\Delta_s}\E \mathcal W_D((w_i a_i(U))_i)+o(1),
 \qquad L_{\rm pr}=1-\min_i\E a_i(U).
\]
The argument in Appendix~\ref{sec:transferlaw} (Theorem~\ref{th:jointlaw}) bounds conditional gain by
$a_i g_i(\pi)$. An integer reader need not attain this in general.
On served strips zero or the more probable sign attains $a_i$.
A real reader uses $\mu_i$. Thus 10A approximates the gain region
by the probability-weighted sum of $\operatorname{diag}(a(u))\mathcal P$
with uniform errors. Apply minimax. Private readers serve every
strip. The difference $L_{\rm sh}-L_{\rm pr}$ measures sharing
\emph{at this experiment}. For $\Gamma$ one must also optimize
training, allowing each private task its own experiment.

\lead{Pricing a general convex loss.}
If $\rho$ on $\R^s$ is convex, monotone and 1-Lipschitz in sup
norm, define $\rho^*(w)=\sup_v(w^\top v-\rho(v))$. Then
\[
 \min_{x\in \mathcal P}\rho(\ind-x)=
 \max_{w\ge0,\ \sum w_i\le1}\{w^\top\ind-\mathcal W_D(w)-\rho^*(w)\}.
\]
The right side lower bounds the left by the definition of $\rho^*$.
At a minimizer a supporting slope of $\rho$ also minimizes its
linear objective there, by the convex sum rule with the indicator
of $\ind-\mathcal P$. The slope is nonnegative with sum at most one, and
gives equality. Only the final pricing formula needs convexity.

\clearpage
\phantomsection\label{sec:conflictprice}
\pdfbookmark[2]{Short certificates and their sharp size}{conflictprice}
\stephead{How few tasks can certify the whole conflict?}

Maaz~\cite{maaz} explains how a dual certificate can rule out
an asymptotic tensor restriction. Here we ask how few tasks can
witness the failure of a common address split. Proposition 10C
uses linear programming duality and Carath\'eodory's theorem to
preserve the exact margin of failure.

Use any capacities $\lambda_j\ge0$ with $\sum_j\lambda_j\ge1$,
including the actual field sizes divided by $m$.
Fix a nonempty group $I$ and put $f=|D|$, $c_i=1-r_i$.
Let $r_{\rm lin}$ be the rank of $v\mapsto(v(A_i))_{i\in I}$ on
$\operatorname{span}(\mathcal Z-\mathcal Z)$. Thus fields of
zero capacity contribute no directions.
For a probability vector $p\in\Delta_I$ set
$a_j(p)=\sum_{i\in I:j\in A_i}p_i$.
A large price on field $j$ means many of the weighted tasks would
prefer to keep it out of the row.

\phantomsection\label{price:C}
\pricebookmark{10C. Small conflict certificates}
\lead{Proposition 10C (exact margin).}
For $\gamma_I=\min_{z\in\mathcal Z}\max_{i\in I}(z(A_i)-c_i)$,
\[
 \gamma_I=\max_{\substack{p\in\Delta_I,\ 0\le t\le1\\
                     |\operatorname{supp}p|\le r_{\rm lin}+1}}
 \left[t-\sum_j\lambda_j(t-a_j(p))_+-\sum_i p_i c_i\right].
\]
Thus infeasibility means a strictly positive certificate. Some
subset of at most $r_{\rm lin}+1\le f$ tasks has the very same margin.

\lead{Proof.}
Replace the inner maximum by a probability mixture and interchange
by linear programming duality. At a saddle point $(z^*,p)$ the
support uses only constraints tight at the maximum. Their linear
parts on the translation space of $\mathcal Z$ span at most $r_{\rm lin}$ dimensions.
Carath\'eodory preserves their average there using $r_{\rm lin}+1$ terms.
All active excesses agree at $z^*$, so this preserves the entire
affine payoff on $\mathcal Z$. To minimize $\sum_j a_j z_j$ fill
unit mass in order of increasing price, up to each capacity
$\lambda_j$. For any $t$ the cost is at least
$t-\sum_j\lambda_j(t-a_j)_+$, with equality at the last price used.
That price lies in $[0,1]$ because each $a_j$ is a probability.
Restricting to the support keeps the dual value and cannot raise
the primal. This also gives the usual Helly bound~\cite{helly}
with an explicit witness.\proofdone

\lead{Sharpness.}
Take $f=2k$, $k\ge3$ odd, $\lambda_j=1/k$. Use all cyclic shifts of
$\{0,\ldots,k-2,k\}$ with threshold $1/2-\epsilon$. Their matrix
$A$ is invertible. Indeed its polynomial $\sum_{j=0}^{k-2}x^j+x^k$
at a nontrivial $2k$th root equals $1-x^{-1}$ if $x^k=1$ and
$(x+x^{-1})/(1-x)$ otherwise. The latter could vanish only at
$\pm i$, excluded by odd $k$. At one the value is $k$. Averaging
gives margin $\epsilon$, attained at $z=\ind/f$. To omit row $i$
add $\epsilon A^{-1}(f e_i-\ind)$ to $z$. The sum stays one and
the box holds for small $\epsilon>0$. Every other row now fits.
These thresholds use $\alpha=0,\ \omega=1-2\epsilon$.

\lead{A certificate one can check by hand.}
On page~\pageref{sec:allproper}, take $p_i=1/n$. The common field
has price one and every private field has price $1/n$. The private
fields have total capacity $n/(n-1)>1$, so $t=1/n$ certifies
$\gamma_I\ge1/n-\beta$. Put $1/n$ in each private field to meet
this bound. No subset of $n-1$ tasks even certifies positivity.

The quantities $p$ and $w$ answer different questions. The former
prices constraints to rule out a simultaneous exact fit. The latter
prices delivered gains to optimize the tradeoff among imperfect fits.

\clearpage
\phantomsection\label{sec:shortmarks}
\pdfbookmark[2]{A finite bound independent of repeated requests}{shortmarks}
\stephead{A finite error term that counts fields instead of tasks}

On page~\pageref{sec:manyproof} the discarded fraction was bounded
by $3^s2^{-u}$ after grouping cells by a list of $s$ marks. This can
be much too large if the same address split occurs at many budgets.
For $K_0$ distinct masks $A_i$, put
\[
 B_f(K_0)=\sum_{q=1}^{\min(f,K_0)}\binom{K_0}{q}2^q .
\]
\phantomsection\label{price:D}
\pricebookmark{10D. Counting witnesses}
\lead{Proposition 10D (short lists of marks).}
In that finite upper bound, for any integer $L\ge1$ replace
$\Phi(t+u)$ by $\Phi(t+u+m/L)$ and $3^s$ by
$B_f(K_0)(L+1)^f$. Alternatively keep the original thresholds and
replace $3^s$ by $B_f(s)$. All allowances add to each threshold.
In particular, if $p_i$ is the marked fraction for reader $i$,
the rounded test gives
\[
 \sum_i w_i p_i\le\Phi(t+u+m/L)
 + B_f(K_0)(L+1)^f 2^{-u}\sum_i w_i\qquad (w\ge0).
\]

\lead{Proof.}
For a given cell keep only its marked tasks. Round $t_i$ up to
multiples of $m/L$, and for each mask keep a marked task of
smallest rounded threshold, breaking ties by index. A mark still
passes at its rounded threshold. Call the cell bad if this reduced
list cannot fit the real bit allocation with slack $u$. Divide the bit counts, capacities and relaxed thresholds
by $m$. This gives exactly the box and unit sum of 10C, with
capacities $h_j/m$. Thus at most $f$ masks witness failure.
The argument uses no limit.

Fix a witnessing list of masks, rounded thresholds and left or
right sides. Look at \emph{all} cells satisfying these degree tests.
No task identities are needed: the two word degrees are unchanged
by reordering bits within a word. If the set has fraction at least
$2^{-u}$, the entropy lemma on page~\pageref{sec:entropysplit}
gives one allocation meeting all its thresholds with slack $u$,
a contradiction. There are at most $B_f(K_0)(L+1)^f$ such lists.
Outside their union all marked tasks fit with slack $u+m/L$.
Average the marked weights and use the unchanged single-reader
errors $e_i$. Without rounding simply count lists of at most $f$
task identities with their sides.\proofdone

\lead{How to choose the bound.}
For fixed $f$, $K_0\le2^f$. Taking $L=m$ loses one bit and
$u=(f+1)\log_2(m+1)$ makes the discarded fraction at most
$B_f(2^f)/(m+1)$, independently of the number of budgets. For
power decay take $u$ a small fixed fraction of $m$. The individual
errors and the relaxation of the thresholds still matter. This
does not give a uniform positive separation from every boundary.

\lead{Example.}
With four fields the unrounded count grows at most as a constant
times $s^4$, even when all $s$ budgets are different. With only
one mask, use the exact unrounded test on the smallest marked
threshold instead. The number of required tests can still depend
on the thresholds, because the smallest marked one can vary across
cells. Quantizing before counting is what removes that dependence.

\clearpage
\phantomsection\label{sec:fieldwork}
\pdfbookmark[2]{The cost of computing the best service}{fieldwork}
\stephead{Checking a group versus finding the best group}

With rational capacities and thresholds a given group is a linear
feasibility problem. Testing groups of size at most $f$ therefore
suffices to compute the least positive margin on
page~\pageref{sec:manyproof}, by 10C. To compute $\mathcal W_D(w)$, intersect
the unit-sum plane with $f-1$ independent tight constraints from
$s$ tasks and $2f$ box faces, retaining points in the box. Test
the covered weight at each. A winning group's compact polytope
has a vertex, so at most $\binom{s+2f}{f-1}$ trials suffice. The
same list supplies the columns for 10B. Each trial has polynomial
bit cost for rational inputs. General maximum feasible subsystems
and their irreducible conflicts are classical~\cite{iis,maxfs}.

\phantomsection\label{price:E}
\pricebookmark{10E. The cost of finding a group}
\lead{Proposition 10E (balanced masks are still hard).}
Deciding if $\mathcal W_D(\ind)$ reaches a given integer is NP-complete and
W[1]-hard in $f$, even with equal field sizes and $\alpha_i=0$.

\lead{Proof.}
Membership follows from a rational vertex. Adapt the clique
construction in Section~5 of the original preprint~\cite{maxfs}.
The general reduction uses unrestricted hyperplanes. Here every
test must select half the fields and use only coefficients zero
and one.
For a simple graph on vertices $1,\ldots,N$ and $2\le k\le N$, use $k+1$
pairs of fields, all of size $\lambda=1/(k+1)$. Let $A$ take the
first of each pair and $A_J$ swap the choices in $J\subseteq[k]$.
Then $z(A_J)=z(A)+\sum_{i\in J}x_i$, where $x_i$ is second minus
first mass. Encode vertex $v$ by $a_v=(v+(2N+1)v^2)/Q$, choosing
$Q=8k(k+1)(N+(2N+1)N^2)$. Pair sums determine unordered pairs:
reduce the numerator modulo $2N+1$ to get the sum, then recover
the sum of squares.

Test $z(A)=1/2$, $z(A_{\{i\}})=1/2+a_v$ for each position and
vertex, and $z(A_{\{i,j\}})=1/2+a_v+a_u$ for each position pair
and edge $vu$. An equality at $t$ gives two requests, the mask at
$t$ and its complement at $1-t$. One request always passes. Both pass exactly at equality.
For each threshold $t\in(0,1)$ take $\omega=2t$. The baseline is
one point per test, hence $1+kN+\binom{k}{2}|E|$ for edge set $E$.
Ask for that baseline plus $1+k+\binom{k}{2}$ bonuses. Distinct
codes and distinct edge sums allow at most one bonus per position
and one per position pair, in addition to the anchor bonus.
To reach that count the anchor forces $z(A)=1/2$, so each
position must choose a vertex through $x_i=a_v$. Every pair of
chosen vertices must then form an edge, since its sum identifies
the pair. The graph has no loops, so the vertices are distinct.
Conversely, given a clique set $x_i$ to its chosen code,
$x_{k+1}=-\sum_{i\le k}x_i$ and the two masses to
$(\lambda\mp x_i)/2$. Since $0<a_v\le\lambda/(8k)$, all boxes hold. The differences
sum to zero, giving the anchor. This gives
the claimed reduction with $f=2k+2$ and polynomial input length.
Every request has $\alpha_i+\omega_i<2$, so the limiting
allocation result here needs no external geometry.
The hardness concerns the allocation value, without asserting
a finite-$d$ complexity lower bound for the tensor fit.\proofdone

\lead{Approximation and the worst task.}
There are $K_0\le2^f$ different masks. For the minimum-service
problem keep just the smallest threshold per mask. Every time that
request is met the others can be met too. Thus 10B is exactly
computable in time depending only on $f$ times a polynomial in
input size. For arbitrary weights, group by mask and replace each
group's cumulative covered weight, as its crossing decreases, by
its value rounded down to multiples of the group weight divided
by $L=\lceil K_0/\epsilon\rceil$. Drop zero groups. These step
functions use at most $K_0 L$ threshold jumps and never overstate
a gain. The total error is at most $\sum_i w_i/L\le\epsilon \mathcal W_D(w)$,
since one entire group always fits. Vertex enumeration on the jumps
therefore gives a $(1-\epsilon)$ approximation with only polynomial
dependence on the input size for fixed $f,\epsilon>0$.

\clearpage
\phantomsection\label{sec:finiteprices}
\pdfbookmark[2]{What the widths buy at finite size}{finitemenu}
\stephead{A budget check at the actual channel counts}

Fix $m$ and the integer field sizes on page~\pageref{sec:manyproof}.
For threshold vector $v$ let $\mathcal P_{\mathbb Z}(v)$ be the convex hull
of the incidence vectors of sets served by one integer allocation
of bits, including subsets. Write $\mathcal P_{\mathbb R}(v)$ for its real
allocation analogue. Both include zero. Put
$\operatorname{fair}(Q)=\max_{x\in Q}\min_i x_i$. These are finite linear programs
once the feasible sets are listed. The following bounds need
neither an asymptotic hypothesis nor an external tensor inequality.

\phantomsection\label{price:F}
\pricebookmark{10F. Loss at fixed channel counts}
\lead{Proposition 10F (loss at fixed channel counts).}
Use the finite upper bound on page~\pageref{sec:manyproof}, with
its $e_i,t_i,u$ and second widths $W_i\ge1$. Choose integers
$0\le {L_{\rm pre}}\le m$ and $L\ge1$. For $N_{\rm row}=2^{L_{\rm pre}}$ strips and $K_0$ distinct
masks let
\[
\begin{aligned}
 \tau_i&=(\log_2 W_i-2{L_{\rm pre}})/2,\quad v_i=t_i+u+m/L,\\
 \delta&=\max_i e_i+B_f(K_0)(L+1)^f2^{-u},\\
 \epsilon&=\frac{\min\{s+1,\ 2+4K_0\lceil\log_2(K_0 N_{\rm row}+1)\rceil\}}{N_{\rm row}}.
\end{aligned}
\]
A negative $\tau_i$ leaves that task unserved in this construction.
With known signs and full inputs, for the worst task and either output rule,
\[
 \boxed{\quad 1-\operatorname{fair}(\mathcal P_{\mathbb R}(v))-\delta
       \le E^*=\Gamma\le 1-\operatorname{fair}(\mathcal P_{\mathbb Z}(\tau))+\epsilon .\quad}
\]
Clip to $[0,1]$. For $K_0\le2$ one can use $\epsilon=1/N_{\rm row}$.
The lower bound is vacuous if even one $U_iW_i\ge d^2$.
The constructed upper bound remains valid in that case.

\lead{Proof.}
Each private reader can choose its own layout and fit exactly.
The two sides use different relaxations. The lower bound lets
a designer split a bit fractionally. The upper bound builds a
permutation of whole bits and pays for its row prefixes.
For the lower bound evaluate 10D at minimizing task weights
in the dual of $\operatorname{fair}(\mathcal P_{\mathbb R}(v))$ from 10B. A weighted mean of
gains is at least their minimum. For the other bound take a
maximizing mixture of integer allocations. Serve every eligible
task on each allocation. The two crossing words initially
have at most $2\tau_i$ bits in total. By 10A at most ${L_{\rm pre}}$ extra
bits remain free on each strip. Summing over strips uses
at most $N_{\rm row} 2^{2\tau_i+{L_{\rm pre}}}=W_i$ second-route terms on any
served task. No first-route term is needed. Thus we only need
to round the masses to $N_{\rm row}$ strips, keeping all service frequencies
within $\epsilon$. The $s+1$ bound follows from 10A's rounding.
For each mask, order the allocations by increasing crossing count.
Every budget for that mask now tests a prefix of this same order.

\clearpage
\stephead{Rounding without paying for every task}

This is a problem about discrepancies of ordered lists
\cite{manyorder}. The number of allocations in the starting
mixture can be large. A first step makes the error depend on
the number of strips instead. For one or two orders, apply
Knuth's two-way rounding~\cite{twoorder} to the fractional parts
of the scaled masses. Every prefix rounds to a floor or ceiling
and the integer total is unchanged. Division by $N_{\rm row}$ proves the
last assertion. Here is an elementary bound for any number of
orders.

\lead{First reduce the number of fractions.}
Multiply the probabilities by $N_{\rm row}$ and fix their integer parts.
The remaining fractions sum to an integer at most $N_{\rm row}$. In each
of the $K_0$ orders, group consecutive fractions until the group
sum reaches one, then start a fresh group. Omit any final
incomplete group. In the unit cube preserve the sum of every
completed group and the total. Move to a vertex. The number of
fractional entries is now at most $K_0 N_{\rm row}+1$, since any larger
set of columns would be dependent on the preserved rows.
A prefix contains whole groups and at most one partial group.
Its sum changes by less than two, since the partial group has
fixed total less than two. The omitted
remainder has fixed mass less than one.

\lead{Then halve the number repeatedly.}
If $n$ entries are still fractional, group just those entries,
in each order, into blocks of $4K_0$ consecutive entries. Keep
the completed block sums and total as before. At a vertex at
most $\lfloor n/4\rfloor+1$ entries remain fractional. This is at
most $n/2$ for $n\ge2$, and one fraction alone is impossible.
Every prefix changes by at most $4K_0$ in this step. After at
most $\lceil\log_2(K_0 N_{\rm row}+1)\rceil$ steps, add the fixed integer
parts back. The strip counts are nonnegative and sum to $N_{\rm row}$.
Summing the prefix errors proves 10F.\proofdone

\lead{What to optimize.}
Increasing ${L_{\rm pre}}$ improves the rounding accuracy but reduces every
available crossing budget. Try all $m+1$ values and keep the
smallest upper bound. Also test a single allocation directly,
which needs no rounding. On the lower side one can substitute
the unrounded count from 10D. The two bounds can be far apart. For instance, if
$U_iW_i\ge d^2$ then the rank term in $e_i$ is at least
$2R_i S_i/d$. Together with $2d/(R_i S_i)$ this gives
$e_i\ge4$, making the lower bound vacuous.

\lead{A finite example.}
Take two opposite orders, $m=128$, $U_i=1$, $W_i=2^{40}$.
Use $t_i=44$, $R_i=2^{100}$, $S_i=2^{48}$ and $u=18$.
The unrounded test uses $B_2(2)=8$ and threshold $62$.
The two crossing counts sum to $128$, so at most one order
passes. Each can pass alone, giving minimum service $1/2$.
The total allowance is
$2^{-15}+2^{-19}+2^{-160}+2^{-16}+8\cdot 2^{-18}<0.000079$.
For ${L_{\rm pre}}=12$ the integer threshold is $8$ and half the strips
can serve each order exactly, with no rounding loss. Hence
$0.499921<E^*\le 1/2$.

For fixed $K_0$ the rounding error is $O((1+{L_{\rm pre}})2^{-{L_{\rm pre}}})$ even
if the number of tasks grows. The extra cost of finding a good
initial mixture remains. No claim of efficient enumeration of all
bit allocations is required for the rounding argument.

\clearpage
\phantomsection\label{sec:switchslots}
\pdfbookmark[2]{Sharing the loss at the original width}{slots}
\stephead{Balancing the tasks without adding any channels}

The prefix construction pays extra channels to identify a strip.
Here the row tells us which task to omit and stores that task's
tail. Task $n$ can then use the vacated slot in the column.
The two factors can find the slot using bits they already check.
For the $n$ tasks on page~\pageref{sec:allproper}, put
$t_0=m/(n-1)^2$, $t=(n-2)t_0$ and $Q=2^t$. The original product
width is $W=Q^2$. Each private field splits into a prefix $p_i$
of $t$ bits and a tail $v_i$ of $t_0$ bits. Call the common field $a$.

\phantomsection\label{price:G}
\pricebookmark{10G. Balancing at the original width}
\lead{Proposition 10G (one table at the original width).}
For $n\ge3$ there is a permutation and a reader for each task
using at most $W$ products, no patterns and binary coefficients,
with mean loss $1/n$ and worst loss at most
\[
       \frac{\lceil Q^n/n\rceil}{Q^n}.
\]
The bound is for this construction at finite $m$. It proves that
the optimal worst loss tends to $1/n$ at these widths.
In fact the entire limiting region in 10A holds at the original
widths for this family.

\lead{A switch that both factors can read.}
Choose a map $f:[Q]\to[n-1]$. Fix the omission rule in advance.
For each tuple $p$ of prefixes
omit either $o=f(p_n)$ or $o=n$. Use
\[
  k=(p_1,\ldots,p_n,v_o),\qquad
  l=(a,z_1,\ldots,z_{n-1}),
  \qquad z_j=\begin{cases}v_n&j=o,\\v_j&j\ne o.\end{cases}
\]
Indeed $nt+t_0=m$ and $|a|+(n-1)t_0=m$. From $k$ we know
$p$, hence $o$, so the mapping
is invertible. Each served task $i<n$ finds its tail in slot $i$.
Task $n$, when served, finds its tail in slot $f(p_n)$.

For task $i$, index products by two $t$-bit guesses, for $p_i$
and for the ordered list of the other $n-2$ slots. The factor
seeing the first input word $(a,p_i,v_i)$ and $l$ checks $a$,
the first guess, its own tail in its indicated slot and the other
slots against the second guess. The factor seeing the other private
fields and $k$ rejects $i=o$. It checks their prefixes and the
guessed prefix against $k$, checks $v_o$ there, and checks the
remaining tails against the second guess in slot order. For $i=n$, the first factor reads the slot from $p_n$ and
the second reads it from $k$. The shared guess forces agreement. Exactly one product survives at a correct served entry.
None survives elsewhere.

\lead{Balancing.}
Write $R=\lceil Q/n\rceil$. We have $(n-1)R\le Q$ whenever
$Q\ge(n-1)^2$. The only smaller possibilities are $t_0=1$ and
$3\le n\le7$, where the inequality holds by substitution.
Give each $j<n$ at least $R$ values of $p_n$ under $f$. It can
therefore be omitted on any number up to $R Q^{n-1}$ of its
prefix tuples. These pools are disjoint and each can accommodate
$\lceil Q^n/n\rceil$. Assign omissions as evenly as possible,
giving the remaining tuples to $n$. Each omission costs exactly
one unit on that fraction of cells. The mean lower bound on
page~\pageref{sec:allproper} also bounds the worst loss below.

Finally, given any omission map $o:[Q]\to[n]$, take $f(p_n)=o(p_n)$
when $o(p_n)<n$ and $f(p_n)=1$ otherwise. Omit $n$ in the latter case. Rounding any omission distribution
to counts summing to $Q$ costs at most $1/Q$ per task. Every feasible
set omits at least one task, so downward closure proves the last
claim.\proofdone

For $n=3$, $m=4$, use binary prefixes as on
page~\pageref{sec:threeintro}. If $p_1=p_2=0$, omit task 3.
Otherwise omit task $1+p_3$. The readers miss $3,3,2$ of the eight
equal strips.
All three use just four products. At $n=4$, $t_0=1$, a balanced
choice of omissions gives each task loss $1/4$ using 16
products. The script \texttt{anc/verify\_fields.py} checks this
second example by factoring the served entries into rectangles.

%% file: finite_proofs.tex
\topic{Exact finite swaps}{Exact recovery with two equal digits}\label{sec:finitewalsh}
The question here is how two orders can share a permutation at specified
integer widths. Related work studies the relative rank allowed for one
swap \cite{pei}, costs on secant loci \cite{swap}, cancellation
\cite{cancellation} and asymptotic exponents on prescribed cuts \cite{zhu}.
We will use a small swap as a component inside a common layout.

\lead{Coordinates for all the finite proofs.}
Exchange the two output labels $k,l$ everywhere, including on the
targets. This is right multiplication by $S_d$. It renames the
permutation $P S_d$ as $P$ and leaves the two targets $P,S_d P$.
It preserves ordinary matrix rank and Frobenius distances. After this
change a reader returns $A+B$ where
\[
 \operatorname{rank}A\le U_0,\qquad
 \operatorname{rank}\mathcal R B\le W,\qquad
 (\mathcal R B)_{ik,jl}=B_{ij,kl}.
\]
Indeed $\mathcal R$ sends a Kronecker product $C\otimes D$ to the outer
product of the two lists of entries. Undo the common output exchange
to obtain the readers of Section~\ref{sec:toy}.

\lead{Diagonalizing a digit exchange.}
Put $q=2^s$ and identify the digits with $\mathbb F_2^s$. Use binary
addition and the dot product modulo two in the exponents. The Bell
basis and the signed shifts are
\[
 v_{ab}=q^{-1/2}\sum_x(-1)^{b\cdot x}e_x\otimes e_{x+a},
 \qquad M_{uv}e_x=(-1)^{v\cdot x}e_{x+u}.
\]
The basis is orthonormal by disjoint differences $a$ and character
orthogonality in $x$. Changing summation variables gives
\[
 S_q v_{ab}=(-1)^{a\cdot b}v_{ab},\qquad
 (M_{uv}\otimes M_{uv})v_{ab}=(-1)^{v\cdot a+u\cdot b}v_{ab}.
\]
Consequently a Walsh polynomial (a sum of binary characters) with $w$
nonzero coefficients gives a product table of width $w$. Conversely,
a diagonal table in this basis has realigned rank equal to its Walsh
support size. The $M_{uv}$ are pairwise orthogonal in the Frobenius
inner product, so each nonzero coefficient contributes one independent
direction after realignment. If this polynomial misses the swap sign
on $r$ entries, one rank-one projector per missed entry corrects it.

\lead{Lifting to two readers.}
For $d=q^2$ order the coordinates as the two high digits followed by
the two low digits. Take $P=I_{q^2}\otimes S_q$. Then
$S_d P=S_q\otimes I_{q^2}$. In either case the ordinary rank bill is
$q^2r$, whereas each product merely carries an identity on each
untouched digit. Regrouping the coordinates is only notation here.

\clearpage
\topic{Two short polynomials}{Counting patterns and products}\label{sec:finitepolys}
We need the swap sign on only six or eight bits. The following
construction uses low-degree interpolation on Hamming layers.
Alman and Williams use related polynomial methods to study matrix
rigidity \cite{almanfinite}. Here we count two different resources, the
number of exceptional diagonal entries and the number of characters.

Write $m=2s$, $z=(a,b)$ and $f(z)=a\cdot b$ over $\mathbb F_2$.
Its polar form $\beta(z,z')=f(z+z')+f(z)+f(z')$ is nondegenerate.
Choose a basis $b_1,\ldots,b_m$ with $\beta(b_i,b_j)=1$ for $i\ne j$.
Such a basis exists because the matrix with zeros on the diagonal
and ones elsewhere is alternating and invertible for even $m$.
Indeed a kernel vector must be constant and then zero. Any two
nondegenerate alternating forms of this dimension are equivalent:
choose a pair with pairing one and iterate on its orthogonal complement.

In coordinates $z=\sum_i x_i b_i$, with $h=\sum_i x_i$ the ordinary
Hamming weight, write
\[
 f(z)=\sum_i x_i f(b_i)+\binom h2\pmod 2.
\]
The linear part contributes a single character. Multiplying by it
and changing binary coordinates preserve support size. To fit
$(-1)^{\binom h2}$, put $u=m-2h$ and $v=(-1)^h$ and use
\[
 p_6(h)=\frac{-1-u+v}{2},\qquad
 p_8(h)=\frac{-1-u-(u^2-m)/2+v(u+1)}4 .
\]
\begin{center}\small
\begin{tabular}{@{}lrrrrrrrrr@{}}
\toprule
$h$&0&1&2&3&4&5&6&7&8\\
\midrule
Target&1&1&$-1$&$-1$&1&1&$-1$&$-1$&1\\
$p_6$&$-3$&$-3$&$-1$&$-1$&1&1&3&&\\
$p_8$&$-7$&$-7$&$-1$&$-1$&1&1&$-1$&$-1$&$-7$\\
\bottomrule
\end{tabular}
\end{center}
The exceptional layers $0,1,m$ contain $m+2$ entries in total.
Now $u=\sum_i(-1)^{x_i}$ and $(u^2-m)/2$ is the sum over distinct
unordered pairs. Thus $p_6$ uses $1+6+1=8$ characters, and $p_8$
uses $1+8+28+8+1=46$. The previous lifting gives budgets
$(512,8)$ at $d=64$ and $(2560,46)$ at $d=256$. Both are within
the stated caps. This proves the two exact rows of
\hyperref[sec:finitegeometry]{Section 3A}.\proofdone

\clearpage
\topic{The middle dimension}{The nonlinear layout at 128 labels}\label{sec:finitewitness}
Use the convention of Appendix~\ref{sec:finitewalsh}. Let $Q$ be
the permutation of pairs of low digits on page~\pageref{sec:finite128}.
It fixes a pair if either digit is zero or both are in $\{1,2,3\}$,
and swaps the rest. In grouped coordinates
\[
 P=I_{64}\otimes Q,\qquad S_dP=S_8\otimes H,\qquad H=S_{16}Q .
\]
The layout is nonlinear over the binary field. It fixes both axes
pointwise, so an affine map agreeing there would be the identity.

\lead{The exact reader.}
Let $\Omega=\sum_{i=0}^7 e_i\otimes e_i$ and
$J_{ij}=e_i e_j^\top-e_j e_i^\top$. Expanding entries gives
\[
 G=-\sum_{0\le i<j<8}J_{ij}\otimes J_{ij}=S_8-\Omega\Omega^\top .
\]
Use $G\otimes I_{256}$ as the product table. Each of its 28 terms
lifts the two high factors by identities on the low digits.
The permutation $H$ has 18 disjoint transpositions, one for each
exceptional unordered pair. Its positive and negative eigenspaces have
dimensions 238 and 18. On them the ordinary correction has respective
blocks $\Omega\Omega^\top$ and $\Omega\Omega^\top-2S_8$. The second
has eigenvalue six along $\Omega$ and eigenvalues $\pm2$ on the
orthogonal complement. The ordinary rank is $238+18\cdot64=1390$.

\lead{The approximate reader.}
Use the integer table \texttt{factors32.txt} specified on the next page.
Its first 256 rows form $L$, the rest form $R$. Columns start at zero.
Write $[L_i]$ for a column reshaped in row-major order to $16$ by $16$.
With $t=2^{32}$ define integer matrices
\[
 A=\sum_{i=0}^{21}L_i R_i^\top,\qquad
 A'=A+L_{51}R_{51}^\top,\qquad
 B=\sum_{i=22}^{50}[L_i]\otimes[R_i].
\]
Use $B/t^2$ on every block and $A'/t^2$ on the first 40 high pairs
in row-major order, $A/t^2$ elsewhere. This costs 29 products and
at most $40\cdot23+24\cdot22=1448$ patterns. In $B$, row 216 and
column 209 have respective digit differences $13\oplus8$ and
$13\oplus1$. The entry is nonzero, so this product sum cannot be
diagonal in the Bell basis.

The distinction matters. In these coordinates every Bell-diagonal
table preserves the subspaces of fixed binary difference, even if its
individual product factors were chosen in some other basis.

\clearpage
\topic{Checking the certificate}{Exact arithmetic and the cost of refitting}\label{sec:finiteverify}
The certificate and its checks are in the local source directory
\par\smallskip
{\small\ttfamily anc/verification/d128\_joint\_layout/border/}\par
The table has 512 rows of 52 signed integers. The two independent
evaluations below use unbounded integers. For $Z=A,A'$ compute
\[
 s(Z)=\sum_{i,j,k,l=0}^{15}
 \left(t^2\ind_{Q(k,l)=(i,j)}-Z_{ij,kl}
       -\sum_{c=22}^{50} L_{16i+k,c}R_{16j+l,c}\right)^2 .
\]
\begin{center}\small
\begin{tabular}{@{}lr@{}}
\toprule
Block & Squared numerator\\
\midrule
$s(A)$ & 3664006851906910017113606252340444991\\
$s(A')$ & 3232082725917450556858120403794682997\\
\bottomrule
\end{tabular}
\end{center}
The scalar check in \texttt{verify\_border.py} loops over all four
indices. The separate \texttt{verify\_joint.py} reconstructs $Q$ by adding
the outer products of the 18 exceptional difference vectors to $S_{16}$,
then forms the Kronecker products directly. As the other reader is exact,
\[
  E^*=\Gamma\le\frac{24s(A)+40s(A')}{2\cdot128^2\cdot t^4}
                  <\frac1{50\,000}.
\]
This is a computer-assisted existence proof. The search alternated
least-squares fits for the two sets of factors. Only the integer table
and the indicated sums are needed for the bound.\proofdone

\lead{What if only the patterns and layout change?}
Fix both product tables $B_1,B_2$ above. Subtract the two fits after
multiplying the second on the left by $S_d$. The common target cancels
and the ordinary corrections have combined rank at most 2896. Thus
the sum of the two residual norms is at least the distance of
$B_1-S_d B_2$ to rank 2896, the Euclidean norm of its singular-value
tail \cite{eckart}. Since $S_8G=I-\Omega\Omega^\top$, this difference
splits into 63 copies of $B/t^2-S_{16}$ and one of $B/t^2+7S_{16}$.

For the direct sum $Z$, the second script checks rounded singular bases
$U,V$ and diagonal $\Sigma$. Both Gram matrices differ from identity
in Frobenius norm by less than $\delta=10^{-5}$,
$\|ZV-U\Sigma\|_F<10^{-3}$, and the diagonal tail exceeds $0.603$.
All tests clear denominators. Multiplication by either basis scales
distances to a rank class by factors in $[1-\delta,1+\delta]$, using
its inverse for the lower bound. The tail of $Z$ therefore exceeds
$((1-\delta)0.603-0.001)/(1+\delta)>0.60$. The loss exceeds
$0.60^2/(4d^2)>1/183\,000$ only under this fixed-product restriction.

\clearpage
\topic{Restricted lower bound}{Why the binary diagonal construction has a floor}\label{sec:finiteseparation}
Let $d=128$. In the common output convention above, restrict $P$ to
\[
 (x,y)\mapsto(x+h(a),y+h(a)),\qquad a=x+y,\quad h(a)=La+c
\]
over $\mathbb F_2^7$. Each product sum must be Bell-diagonal. The
ordinary corrections are unrestricted within their rank budgets.
We prove $E^*_{\rm restricted}\ge11/16384$.

\lead{Step 1. Find 64 hard slices.}
In the basis $v_{ab}$ the two signs are $(-1)^{b\cdot h(a)}$ and
$(-1)^{b\cdot(a+h(a))}$. Since $L+(I+L)=I$, at least one of the
two matrices has rank at least four. Independent binary basis changes
in $a,b$ reduce its bilinear part to a sum of paired coordinates.
Keep four pairs and fix the other six bits in all 64 ways. On each
slice the target is a nondegenerate quadratic sign on eight bits,
possibly multiplied by a signed character. The product sum has at
most 29 Walsh terms by Appendix~\ref{sec:finitewalsh}.
Before slicing, best ordinary rank approximation to the diagonal
difference can simply remove its 1448 largest absolute entries
\cite{eckart}. Denote the number removed on one slice by $s$.

\lead{Step 2. Reduce 29 terms to five.}
The orthonormal Walsh transform on $k$ bits has entries
$2^{-k/2}(-1)^{x\cdot y}$. It sends a nondegenerate quadratic sign
to another such sign. In paired coordinates this follows by summing
over one member of each pair. An invertible linear change makes
the inverse transpose change on the transform, and a character
translates it.

Transform the eight-bit slice and pad the product support to a set
of 29 positions. For a uniform nontrivial character the mean square
of its sum on this set is $29(256-29)/255>25$, by orthogonality with
the trivial character removed. Every sum is odd. Some absolute sum
is therefore at least seven, giving an affine half with at most
$(29-7)/2=11$ positions.

Identify the normal functional of this half with a vector via the
nondegenerate polar form of the transformed sign. Choose a partner
pairing to one and use its functional to halve the set again. The
smaller half contains at most five positions. Its direction is a
nondegenerate six-space, being the orthogonal complement for that
form of the plane spanned by the two normals.

\clearpage
\stephead{Step 3. Count the unavoidable errors on six bits}
Restrict to the selected affine six-space and apply its orthonormal
Walsh transform. These operations cannot increase squared error.
The target is again a quadratic sign. The five positions give a
polynomial with at most five characters. Each of the $s$ removed
entries became a character under the first transform. Restricting a
character to an affine space gives a signed character, so the last
transform sends the removals to at most $s$ arbitrary entries.

We claim that a sum of at most five characters with arbitrary real
coefficients can be within \emph{strictly} $1/2$ of this sign at
no more than 40 of the 64 points.

\lead{Dependent frequencies.}
If the frequency set has affine span of dimension at most three,
multiply both functions by one character to move that span through
zero, and extend to a three-dimensional linear space. The zero
polynomial needs no argument. The polynomial is constant on each
of eight fibers of size eight. Write $s_i$ for the target sums on
these fibers. Each $s_i$ is divisible by four, since on three bits
each monomial of degree at most two is one an even number of times.
The unnormalized Walsh coefficients of the target have magnitude
eight. On the quotient they are the transform of the eight sums,
so Parseval gives $\sum_i s_i^2=64$. Thus
$\sum_i |s_i|\le\sum_i s_i^2/4=16$. Even the best constant sign
per fiber agrees on at most $(64+16)/2=40$ points.

\lead{Five affinely independent frequencies.}
If one coefficient has magnitude at most $1/2$, removing its term
preserves the correct sign wherever the original error was strictly
below $1/2$. Apply the previous sign count to the four remaining
terms. Otherwise multiply all five characters by one independent
uniform sign. This leaves the absolute value of the sum unchanged.
The five resulting signs are jointly uniform, since adjoining a
leading one to each frequency gives five linearly independent
vectors. Absorb the coefficient signs into them.

For the original error test to succeed the sum must lie within
$1/2$ of either $1$ or $-1$. In either open interval of length one,
the subsets of positive signs form an antichain. A strict inclusion
increases the sum by more than one. Each antichain has size at most
$\binom52=10$, since a uniformly ordered maximal chain meets it at
most once and visits any given subset with probability at least
$1/10$. The success fraction is at most $20/32$.

\lead{Sum over slices.}
At least 24 points incur absolute error at least $1/2$ before the
$s$ removals. The original slice costs at least $(24-s)_+/4$.
Summing gives squared residual at least $(64\cdot24-1448)/4=22$
for one reader. Division by $2\cdot128^2$ proves the claim.\proofdone

\clearpage
\topic{Exact fits and limits}{Testing cancellation at a specified order}\label{sec:finitejets}
For a target $T$ write $\mathcal S_{r,w}=\{A+B:\operatorname{rank}A
\le r,\ \operatorname{rank}\mathcal R B\le w\}$. We use ordinary
Euclidean closure over the reals. Consider a polynomial list of
matrices $C=(C_0,\ldots,C_m)$. Let $L_m(C)$ have block $C_{i-j}$
at $0\le j\le i\le m$ and zero above the diagonal. Put
\[
 \mu_m(C)=\operatorname{rank}L_m(C)-\operatorname{rank}L_{m-1}(C),
 \qquad L_{-1}\text{ empty}.
\]
Drop the final coefficient in the second term. Such rank increments
also appear in local Smith form calculations \cite{localsmith}.

\lead{Criterion.}
$T\in\overline{\mathcal S_{r,w}}$ if and only if for some finite
$m\ge0$ there exist $H_0,\ldots,H_{m-1},X$ satisfying
\[
\begin{aligned}
 \mu_m(H_0,\ldots,H_{m-1},X)&\le r,\\
 \mu_m(-\mathcal R H_0,\ldots,-\mathcal R H_{m-1},
                            \mathcal R(T-X))&\le w.
\end{aligned}
\]
At order zero this is exact recovery. At positive order the two
lists must have opposite leading coefficients in common coordinates.
The test gives a path with route norms $O(t^{-m})$ and squared
error $O(t^2)$ as $t$ decreases to zero. No cutoff on $m$ is asserted.

\lead{Proof of sufficiency.}
Over $D_m=\R[t]/(t^{m+1})$, multiplication by the polynomial matrix
$C(t)$ on coefficient lists has matrix $L_m$. Its image $M$ satisfies
$\dim_{\R} tM=\operatorname{rank} L_{m-1}$. Thus $\mu_m=\dim_{\R} M/tM$.
Lifts of a basis of this quotient generate $M$ by repeated substitution,
since $t^{m+1}=0$. They give a factorization with inner dimension
$\mu_m$. Conversely, a width-$k$ factorization places $M$ inside
an image generated by $k$ vectors. For any such finite module
$\dim M/tM=\dim\ker(t|_M)$ by rank-nullity. This cannot increase
on passing to a submodule, so $\mu_m\le k$.

Factor the two lists in $D_m$ and lift each factor to a polynomial
of degree at most $m$. Undo the realignment on the second product.
Their sum equals $t^m T$ modulo $t^{m+1}$. Divide both products by
$t^m$ for $t>0$. Their ranks on the respective cuts stay within
budget and the sum differs from $T$ by $O(t)$.

\clearpage
\stephead{Why a convergent sequence yields a finite order}
Suppose $A_n+B_n\to T$ within the budgets. A bounded subsequence of
either route gives a bounded subsequence of the other, and a common
convergent subsequence gives a finite solution by closedness of each
rank constraint. Otherwise set $s_n=1/\|A_n\|_F$ and take a subsequence
with $s_n A_n\to H$. The real semialgebraic set of triples
\[
 s>0,\quad \|C\|_F=1,\quad \operatorname{rank}C\le r,\qquad
 \operatorname{rank}\mathcal R(sZ-C)\le w
\]
has $(0,H,T)$ in its closure, by taking $Z=A_n+B_n$ and $C=s_n A_n$.
By analytic curve selection \cite{nashfinite}, choose an analytic arc
through this limit in the set for small positive $t$. Write
$s(t)=t^m u(t)$ with $u(0)\ne0$.

The analytic tables $C/u$ and $(sZ-C)/u$ sum to $t^m Z(t)$.
They factor through the prescribed widths on their respective cuts
over the ring of convergent real power series in one variable.
Indeed a nonzero entry of least vanishing order divides every entry.
Use it as pivot and repeat on the remaining block. More nonzero
pivots than the width would violate the rank constraint for small
positive $t$. Truncating these factorizations at order $m$ gives
the lists in the criterion.\proofdone

\lead{Which target must pass?}
The test for $Q$ at $(22,29)$ suffices for zero infimum at 128 by
repeating the local path 64 times. For the fixed layout $P$ the
necessary and sufficient test uses the full $(1448,29)$ on $P$,
since the other reader is already exact. For a free layout, both
targets must pass at the same permutation. There are finitely many
permutations, so any sequence approaching zero admits a subsequence
with fixed layout. The two pole orders may differ.

\lead{An example where a limit is essential.}
Let $W_j$ be the sum of the $j$ elementary binary tensors with a single
index one. At widths $(1,1)$ the difference
$t^{-1}((e_0+t e_1)^{\otimes4}-e_0^{\otimes4})$ approaches $W_4$
with squared error $6t^2+4t^4+t^6$. Yet $W_4=a_{12}b_{34}+c_{13}d_{24}$
is impossible. Both cuts of $W_4$ have rank two, so
$\operatorname{rank}c\operatorname{rank}d\le3$ and likewise for $a,b$.
Neither term vanishes. One matrix in each term has rank one.
Their pairs share a leg, whose two vectors are independent because
$W_4$ has rank two there. Dual contraction thus gives two independent
slices each factoring off one leg. But in the span of $W_3$ and
$e_0^{\otimes3}$ any nonzero $W_3$ coefficient gives rank two on every
single-leg cut, a contradiction.

\clearpage
\topic{Limits on cancellation}{Which directions would a divergent fit need?}\label{sec:finitepoles}
For order one let $P_c,P_r$ project onto the column and row spaces
of $H_0$ on the ordinary cut. Eliminating the two copies of the
invertible part of $H_0$ in $L_1$ and subtracting the rank of $L_0$
gives the familiar tangent cone test \cite{lowrankfinite}
\[
 \mu_1(H_0,X)=\operatorname{rank}H_0+
     \operatorname{rank}\big((I-P_c)X(I-P_r)\big).
\]
The other cut uses the same $H_0$ with opposite sign and realignment.
Here is a quantitative constraint for the first two orders.

\lead{Energy on each cut.}
Take $(T,n,c)=(Q,256,1)$ or $(P,16384,64)$. All $n$ ordinary singular
values are one. The largest $b$ squared singular values of
$\mathcal R T$ sum to at most $c(b+38)$. To see this, the 204
exchanged ordered pairs in $Q$ give a partial permutation on
off-diagonal indices of $\mathcal R Q$. The disjoint diagonal block
is a symmetric $16$ by $16$ matrix with 52 ones. It vanishes on the
two-dimensional sum-zero space on labels $1,2,3$ and acts as identity
on the 11-dimensional sum-zero space on $4,\ldots,15$. On the three
group indicators its matrix and characteristic polynomial are
\[
 \begin{pmatrix}1&3&12\\1&3&0\\1&0&1\end{pmatrix},
 \qquad z^3-5z^2-8z+36 .
\]
The signs at the endpoints put the three roots in $(-3,-2),(2,3)$
and $(5,6)$. Thus the total excess of squared singular values above
one is $52-11-3=38$. The lifted high identities realign to one
outer product of norm eight, giving the factor 64.

\lead{The finite coefficients must also cancel.}
At order $m$ the finite terms $X,Y=T-X$ have ordinary rank at most
$(m+1)r$ for $X$ and realigned rank at most $(m+1)w$ for $Y$, by
expanding the degree-$m$ coefficient of each product. Singular-value
truncation bounds $\ip{T}{X}$ by $\sqrt{(m+1)r}\,\|X\|_F$ and
$\ip{T}{Y}$ by $\sqrt{c((m+1)w+38)}\,\|Y\|_F$. Apply Cauchy--Schwarz
to their sum $n$ and expand $\|X+Y\|_F^2=n$ to obtain
\[
 \frac{-2\ip{X}{Y}}{\|X\|_F^2+\|Y\|_F^2}
 \ge 1-\frac{(m+1)r+c((m+1)w+38)}{n}.
\]
At the stated local and full widths the right side is positive
through order three, including order zero.

\clearpage
\stephead{Why commuting support projections cannot use all the pole widths}
Suppose $m=1$ or $2$. On the two cuts assume that the initial lists
through $H_{m-1}$ already have $\mu_{m-1}$ equal to $r$ and $w$,
respectively. For each cut let $U,V$ be the spans of the columns and
rows of these initial matrices, using realignment on the second cut.
Let $P_U,P_V$ be their orthogonal projections and define
\[
 \mathcal L(U,V)=\{Z:(I-P_U)Z(I-P_V)=0\}.
\]
Call the two spaces $L_1,L_2$ after returning to common coordinates.

\lead{Why $X\in L_1$ and $Y\in L_2$.}
Diagonalize the first polynomial matrix over $D_m$ by the least-order
pivot procedure above. Each nonzero term has the form
$t^d p(t)q(t)^\top$ for columns of invertible bases. Here $d$ denotes
a pivot order. The count $\mu_j$ equals the number of pivots of order
at most $j$, since each such pivot has image generated by one element
after truncation. The assumed equality at $m-1$ leaves no pivot of
order $m$. For each $d<m$, multiplying by the inverse right basis
recovers $t^d p(t)$, so all $p_i$ with $i<m-d$ belong to $U$.
The corresponding $q_i$ belong to $V$. In the degree-$m$ term
$i+j=m-d$, at least one of $i,j$ is less than $m-d$. This proves
the first inclusion. The same proof applies on the second cut.
The initial coefficients span at most $mr$ column and $mr$ row
directions on the first cut, and at most $mw$ of each on the second.

\lead{An energy deficit.}
Split $Z\in\mathcal L$ as $P_U Z+(I-P_U)ZP_V$. The two spaces thus
have rank caps $2mr,2mw$ on their respective cuts. Applying the energy
estimate to the unit directions of the projections of $T$ gives
\[
 \|\Pi_{L_1}T\|_F^2+\|\Pi_{L_2}T\|_F^2\le 2mr+c(2mw+38).
\]
\begin{center}\small
\begin{tabular}{@{}lrrr@{}}
\toprule
Target and widths & Required $n$ & Order 1 cap & Order 2 cap\\
\midrule
$Q$, $(22,29)$ & 256 & 140 & 242\\
$P$, $(1448,29)$ & 16384 & 9040 & 15648\\
\bottomrule
\end{tabular}
\end{center}
If the two projections commute, their sum has eigenvalues at least
one on $L_1+L_2$. This contradicts $T=X+Y$ in that sum.
In particular, coordinate masks commute. This exclusion leaves open
noncommuting projections, unused pole widths and higher orders.
\proofdone

%% file: stability.tex
\partpage{Stability and capacity}{Can a small change remove a conflict?}\label{sec:stable}
Take the multiplication table and its transpose. One task could
care a little more about the upper half of the table, the other
about the lower half. How much must their priorities change
before a common layout can serve both perfectly?

\topic{Two orders}{Turning two targets toward their own halves}
Keep the set of actions fixed. Identify a task with a unit vector
$q_i$ of real coefficients, in address order, and measure squared
Euclidean error. In the table experiment divide the coefficients
by $d$ as in Appendix~\ref{sec:route}. Each task may independently
replace $q_i$ by a unit $q'_i$ within angle $\theta_i\in[0,\pi/2]$.
Let $E^-_\rho(\theta)$ be the infimum of $E^*_\rho(q')$ over these
changes. This is a lower bound for \emph{every} permitted change.
Equality asks for the most favorable change. The action and the
new targets can be chosen together.

\lead{Theorem I.1 (two opposite orders).}
Take full information, known signs, real readers and
$d=2^m$. Assume the conflict in Theorem~\ref{th:pair}, part 1,
with $0\le\delta_d\le1$, and at least two second-route channels
per task. Let $\rho$ be the mean or the maximum and
$\theta_1=\theta_2=t$. Then
\[
 \boxed{\quad
 \sin^2\!\left((\arccos\sqrt{(1+\delta_d)/2}-t)_+\right)
 \ \le E^-_\rho(t)\le\
 \sin^2\!\left((\pi/4-t)_+\right) .\quad}
\]
Here $u_+=\max\{u,0\}$.
The same bounds hold for the infimum of $\Gamma_\rho(q')$ over
changes that still allow both tasks to fit perfectly in private.
The upper bound needs no geometric input. The lower one inherits
the real hypotheses of Theorem~\ref{th:pair}. The two bounds
converge uniformly to the same curve as $\delta_d\to0$.

\begin{center}
\begin{tikzpicture}[x=.129cm,y=4.3cm,font=\small]
\foreach \v/\t in {0/0,.25/0.25,.5/0.50}{
 \draw[line] (0,\v)--(54,\v);
 \node[left,slate] at (0,\v) {\t};}
\draw[sea,very thick,domain=0:45,samples=61] plot (\x,{sin(45-\x)^2});
\draw[sea,very thick] (45,0)--(54,0);
\foreach \u in {0,15,30,45}{
 \fill[sea] (\u,{sin(45-\u)^2}) circle (2pt);
 \node[below] at (\u,0) {$\u^\circ$};}
\draw[rust,dashed] (15,0)--(15,.25);
\node[right,ink] at (19,.36) {Best limiting error};
\node[right,slate] at (57,.28) {$15^\circ$ halves the loss.};
\node[right,slate] at (57,.14) {$45^\circ$ removes it.};
\end{tikzpicture}
\end{center}
\captionline{Target angle $t$}{At $t=0$ the tasks are unchanged.
Moving right enlarges the set of allowed
targets. The limit concerns the optimal loss. At finite widths it
need not imply exact recovery.}

\clearpage
\topic{Stable overlap}{What a capacity bound says about error}\label{sec:overlap}
A spectral point $\phi$ adds on direct sums, multiplies on tensor
products, is monotone under local linear maps and takes value one
on the unit \cite{specpoints,atg}. These rules preclude norm
continuity. For $\epsilon>0$ the normalized matrix proportional to
$\diag(1,\epsilon)$ is locally equivalent to the two-dimensional
diagonal. Its value is two. The limit has value one.

\lead{Proposition I.2 (overlap at a spectral budget).}
For $b\ge1$ put $C_{\phi,b}=\overline{\{X:\phi(X)\le b\}}$ in
fixed finite real dimensions. For a nonzero closed set $C$ stable
under all real scalings write
\[
 g_C(q)=\max_{u\in C,\ \norm u=1}|\ip q u|^2,\qquad
 \mathcal S_{\phi,b}(q)=g_{C_{\phi,b}}(q).
\]
For unit $q,q'$ we have
\[
 \inf_{X\in C}\norm{q-X}^2=1-g_C(q),\qquad
 |g_C(q)-g_C(q')|\le\sqrt{1-|\ip q{q'}|^2}.
\]
For compatible tensor factors,
$\mathcal S_{\phi,bc}(q\otimes q')\ge
\mathcal S_{\phi,b}(q)\mathcal S_{\phi,c}(q')$.
This stable functional measures approximation at a fixed price.
We do not impose the spectral point axioms on it.

\lead{Proof.}
The unit section is compact. Minimize over real multiples of each
$u$. The change of its squared overlap is bounded by the operator
norm of $qq^\top-q'q'^\top$, whose two possible nonzero eigenvalues
are $\pm\sqrt{1-|\ip q{q'}|^2}$. For the product, approximate both
maximizers by budget-feasible tensors. Local rescaling preserves
their prices. Multiply the approximants and take the limit.\proofdone

\lead{How to use the inequality.}
A reader contained in $C_{\phi,b}$ has loss at least
$1-\mathcal S_{\phi,b}$. For a matrix rank budget $k$ the overlap
is the sum of the first $k$ squared singular values by
\eqref{eq:gain}. The rank-one version is related to geometric
entanglement \cite{wei}. A price alone can miss the direction:
a reader restricted to one coordinate line has errors zero and one
on two different basis vectors, although every spectral point gives
both vectors the same price.

If every action offers each task a nonzero cone of outputs, taking
closures does not change its infimal losses. For the mean or maximum,
$E^*$ and $I^*$ each change by at most $\max_i\sin\theta_i$, by
taking infima in the two pointwise inequalities. Hence $\Gamma$
changes by at most twice this amount. A zero-only reader has
constant loss one and satisfies the same stability bound.

\clearpage
\topic{Angular duality}{How much is an extra unit of gain worth?}\label{sec:angledual}
Fix an action $a$ and let task $i$ have its own nonzero real output
cone $C_i(a)$, with all coupled decisions included in $a$. Write
$x_i(a)=g_{\overline{C_i(a)}}(q_i)$. Let $G$ be the closure of the
union of the boxes $[0,x(a)]$. Define
\[
 F_t(x)=\cos^2\!\big((\arccos\sqrt x-t)_+\big).
\]
The best new gain for a fixed action is $F_t(x)$. Indeed the
nearest line makes angle $\arccos\sqrt x$ with the target. The
triangle inequality gives one direction. Moving toward that line
on a great circle gives equality. This real projection bound
is related to the fidelity inequality in \cite[Theorem 1]{weber}.
Up to $x=\cos^2 t$, the function equals
$(\sqrt x\cos t+\sqrt{1-x}\sin t)^2$. It is concave there by
concavity of $\sqrt{x(1-x)}$, and continues at one with a flat
plateau. It is nondecreasing, including at the endpoints.

\lead{Theorem I.3 (geometric prices).}
For continuous coordinatewise nondecreasing $\rho$,
\[
 E^-_\rho(\theta)=\min_{x\in G}\rho\big((1-F_{\theta_i}(x_i))_i\big).
\]
Indeed the infima over actions and changes commute and the
changes are independent. Suppose now that $G$ is convex and
$W_G(p)=\sup_a p^\top x(a)$ for $p\ge0$. For $w$ in the probability
simplex and $\rho(v)=w^\top v$,
\[
 \boxed{1-E^-_w(\theta)=\inf_{p\ge0}
 \left\{W_G(p)+\sum_i
 \frac{w_i-p_i+\sqrt{(w_i-p_i)^2+4w_ip_i\sin^2\theta_i}}{2}
 \right\}.}
\]
For the worst loss also minimize the right side over $w$.

\lead{Proof.}
For $x$ in the unit cube, $\inf_{p\ge0}(W_G(p)-p^\top x)$
is zero on $G$ and $-\infty$ elsewhere by separation and downward
closure. Add this term to $\sum_iw_i F_{\theta_i}(x_i)$ and
interchange maximum and infimum by \cite{sion} (compact cube).
For one coordinate the maximum of $wF_t(x)-px$ equals the top
eigenvalue of $wvv^\top-pee^\top$ for $v=(\cos t,\sin t)$ and
$e=(1,0)$. Indeed a maximizing unit vector can be taken nonnegative,
with first coordinate $\sqrt x$. Beyond $\cos^2 t$ both the plateau
objective and the quadratic are maximized at that endpoint.
The quadratic formula gives the displayed price. For worst loss
apply minimax to the gains on $G$ against simplex weights.\proofdone

\clearpage
\topic{Deterministic schedules}{Why one permutation attains the curve}\label{sec:angproof}
\lead{Proof of Theorem I.1.}
For every layout the original gains satisfy
$x_1+x_2\le1+\delta_d$. By concavity, their mean after any
changes is at most $F_t((1+\delta_d)/2)$. The smaller gain
satisfies the same bound. For $x\ge1/2$ the slope of $F_t$ lies
between zero and one, by its formula. Thus the two error bounds
differ by at most $\delta_d/2$, uniformly in $t$.

Number indices from zero and write $i=(b,u)$, $j=(c,v)$ with
leading bits $b,c$. Send address $(i,j)$ to cell $(k,l)$ by
\[
 c=0:\quad(k,l)=(j,i),\qquad
 c=1:\quad(k,l)=((1,u),(b,v)).
\]
The two row halves are disjoint and each map is bijective there.
On the first half one column-row product returns $x_l y_k$,
masked to those rows. On the second, sum two products indexed
by $b'$. The column factor is $x_{(1,v)}\ind_{b=b'}$ and the row
factor is $y_{(b',u)}$ masked to the second half. This returns
$x_j y_i$. Each task returns zero on the other half.

Write its target as $(u_1+u_0)/\sqrt2$ with orthogonal unit parts
on served and omitted cells. Replace it by
$\cos h\,u_1+\sin h\,u_0$, $h=(\pi/4-t)_+$.
Scale the served output to $\cos h\,u_1$. The error is $\sin^2h$.
The new weights depend only on $j$, so a private layout absorbs
them into one factor. Hence the same witness attains the upper
bound with zero private loss.\proofdone

\lead{Corollary I.4 (many tasks).}
In the real model of 10A at its constructed widths, with $s$
fixed, the limiting answer in Theorem I.3 uses $G=\mathcal P$.
For common radius $t$,
\[
 \lim E^-_{\max}(t)=
 \sin^2\!\left((\arccos(1/\sqrt{\chi_f})-t)_+\right) .
\]
Indeed the best minimum gain is transformed by the same increasing
$F_t$, so 10B applies. More generally the two inclusions of 10A
give one-sided errors at most $\sqrt{\epsilon}$ for a monotone
$1$-Lipschitz aggregate in sup norm, where $\epsilon$ is the
corresponding coordinate error. To see this, put $x=\cos^2 a$,
$y=\cos^2 b$ for $a,b\in[0,\pi/2]$. Then
$|x-y|=\sin(a+b)\sin|a-b|\ge\sin^2|a-b|$.
Subtracting $t$ and clipping shortens the angular difference,
so $|F_t(x)-F_t(y)|\le\sqrt{|x-y|}$.\proofdone

\clearpage
\phantomsection\label{sec:pricesearch}
\pdfbookmark[2]{Bounds without listing the joint gain region}{stableprices}
\stephead{Bounds without listing the joint gain region}
\lead{Two different angles.}
For two conflicting orders at the widths of 10A the limiting region
is $x_1+x_2\le1$ in the positive quadrant. Put
$L=(\pi/2-\theta_1-\theta_2)_+$. The least mean error with weights
$w,1-w$ tends to
\[
 \frac{1-\sqrt{1-4w(1-w)\sin^2 L}}2 .
\]
Indeed on the upper edge the two angles $\arccos\sqrt{x_i}$
sum to $\pi/2$. If $L=0$ one can cover both. Otherwise one may
take residual angles $u,L-u$ with $0\le u\le L$, since excess
rotation on one side can be transferred to the other. Minimize
$w\sin^2 u+(1-w)\sin^2(L-u)$ by maximizing the real part of
$e^{-2\mathrm i u}(w+(1-w)e^{2\mathrm i L})$. Its modulus is
attainable since the sum lies in the sector of angle $2L\le\pi$.
The worst-task criterion equalizes residual angles, giving
$\sin^2(L/2)$. The same scalar square root occurs in binary
state discrimination \cite{helstrom}. Here the layout construction
justifies optimizing along the whole edge.

\lead{An upper bound on achievable gain.}
Suppose a procedure returns $U(p)\ge\sup_a p^\top x(a)$.
For any nonnegative $p$ substitute $U(p)$ for $W_G(p)$ in
Theorem I.3. Subtract the result from one to get a lower bound on
the loss, even for a nonconvex set. For the worst loss any simplex
weight $w$ works. Conversely one actual action gives an upper
bound by evaluating its angular losses. Equality of these two
numbers certifies optimality. This uses the pricing perspective
of \cite{maaz}. Convexity is needed for the general equality
with linear prices. For example the two maximal gain vectors
$(1,0),(0,1)$ force worst loss one at $t=0$. Their convex hull
gives $1/2$ with exactly the same prices.

\lead{Field tasks.}
With the notation of 10A, take
$U(p)=(1+\delta_d)\max_z\sum_{i\in S(z)}p_i$ from (A).
For opposite orders scan interval endpoints. For general fields one
can test subsets by linear feasibility. Both methods work directly
with requests. At the limit any collection of feasible groups gives
an inner bound by mixing their incidence vectors. At finite $d$
round a mixture on at most $s+1$ groups to strips as in 10A.
A separation step for $v\ge\mathcal W_D(p)$ needs just a group
of maximum total price. With a finite list of groups the resulting
price problem is a second-order cone program, since the radical
is the norm of $((w_i-p_i)\cos\theta_i,(w_i+p_i)\sin\theta_i)$. The group search can still be exponential.

\lead{What the private comparison requires.}
For a fixed target list, private losses are
$r_i=1-W_G(e_i)$, with $e_i$ the coordinate price. If
$L\le E^*\le U$ and $\ell\le I^*\le u$, then
\[
 (L-u)_+\le\Gamma\le U-\ell .
\]
For changed tasks one must use the baseline at the \emph{same}
targets. In the field example each original task fits privately,
so its new private loss is at most $\sin^2\theta_i$ by projection
onto the old line. Thus for the mean or maximum every permitted
change has $\Gamma(q')\ge(E^-_\rho-\rho((\sin^2\theta_i)_i))_+$.
When we require private exactness, Corollary I.4 still holds for
the infimal sharing cost at the same exponents. Reserve one strip
per task for its singleton before rounding. This costs at most
$s$ more strips. Rotate toward the served part as in I.1, keeping
a fully served target unchanged. A private reader sums the
prefix-restricted products in its own order. Each fixed prefix
splits into tests on its two indices, costing at most $2^{L_{\rm pre}}$
terms. Allow this subpolynomial width factor as in 10A.

\clearpage
\topic{Direct spectral prices}{When distances determine the price of a rank}\label{sec:geoblocks}
We next give a model in which neither a layout polytope nor a
group search is needed. A shared encoder sends a list of features
in each of several blocks. All tasks use the same features.
Each can choose its own linear coefficients. Moving the two
endpoints of a block farther apart raises the cost of each feature
beyond the first.

\lead{Model.}
Fix distinct planar sites $S$ with half perimeter $\Delta>0$.
At \emph{every} site give each block $h=1,\ldots,H$ a disjoint
orthogonal summand. Inside block $h$ only two sites vary, at
distance $d_h>0$. All other legs are fixed unit vectors.
The encoder tensor is the direct sum of the matrices $U_h$ with
these spectator legs. Write $r_h=\operatorname{rank}U_h$ and
$a_h=d_h/\Delta$. In an ordinary spectral system on the plane
let $H_S$ denote its cost in bits and set $\phi_S=2^{H_S/\Delta}$
on nonzero tensors, with value zero at zero.

\begin{center}
\begin{tikzpicture}[x=1cm,y=1cm,font=\small]
\foreach \dx/\len/\price in {0/1/{\sqrt r},6/{\sqrt 2}/{r^{1/\sqrt 2}}}{
 \draw[line,thick] (\dx,0) rectangle +(1,1);
 \foreach \x/\y in {0/0,0/1,1/0,1/1}{\fill[slate] (\dx+\x,\y) circle (1.7pt);}
 \ifdim\dx pt=0pt
 \draw[sea,ultra thick] (\dx,0)--(\dx,1);
 \else
 \draw[sea,ultra thick] (\dx,0)--(\dx+1,1);
 \fi
 \node[right] at (\dx+1.2,.75) {Distance $\len$};
 \node[right] at (\dx+1.2,.2) {Price $\price$};}
\end{tikzpicture}
\end{center}
\captionline{Same rank, different endpoints}{On a unit square
$\Delta=2$. A diagonal costs more than an edge for $r>1$.}

\lead{Theorem I.5 (a capacity certificate).}
At the stated sites the exact spectral budget test is
\[
 \boxed{\qquad \phi_S\left(\bigoplus_h U_h\right)
               =\sum_h r_h^{a_h}\le B_{\rm sp} .\qquad}
\]
Here the equality gives the price and the inequality imposes the
budget $B_{\rm sp}\ge0$. An encoder of rank $r_h$ offers an arbitrary $r_h$-plane
of column features in $\R^{n_h}$. Allow up to $n_h$ columns.
For unit task lists $Q_i=(Q_{ih})_h$,
$\sum_h\norm{Q_{ih}}_F^2=1$, private heads predict $U_h V_{ih}$.
Write $M_{ih}=Q_{ih}Q_{ih}^\top$ and
\[
 K_r(p)=\sum_h\sum_{j=1}^{r_h}
       \lambda_j^\downarrow\!\left(\sum_i p_i M_{ih}\right).
\]
For weighted mean loss and the feasible rank lists $\mathcal R$,
\[
 E_w^*=1-\max_{r\in\mathcal R}K_r(w),\qquad
 \Gamma_w=\sum_i w_i\max_{r\in\mathcal R}K_r(e_i)
                     -\max_{r\in\mathcal R}K_r(w).
\]

\lead{Proof.}
By changes of basis a nonzero block is equivalent under local
maps to one label of size $r_h$ shared by its two endpoints.
The flat diagonal law gives cost $d_h\log_2 r_h$. The full-site
binary diagonal costs $\Delta$, so direct-sum additivity gives
the price \cite[pp.~8--10, Theorem~4.2]{atg}. Zero blocks contribute
zero. For the projector $P_h$ onto the columns of $U_h$, the best
head returns $P_h Q_{ih}$. Maximizing the weighted captured trace
over $P_h$ takes the leading eigenspaces as in \eqref{eq:gain}.
Apply this once jointly and once per task.\proofdone

\clearpage
\topic{Worst task}{Why the rank decision must come first}\label{sec:rankprice}
\lead{Theorem I.6 (two tasks, any number of blocks).}
For two real tasks under Theorem I.5,
\[
 \boxed{\quad E^*_{\max}=1-\max_{r\in\mathcal R}
           \min_{0\le p\le1}K_r((p,1-p)).\quad}
\]
Subtract $1-\min_i\max_r K_r(e_i)$ to obtain $\Gamma_{\max}$.
The same calculation for any number of tasks with commuting
$M_{ih}$ within each block can instead be done by a linear program
for each rank list. The fixed-rank two-task argument extends
the familiar two-group projection calculation \cite{fairpca} to
separately prescribed block ranks.

\lead{Proof.}
Fix $r$. A tuple of projectors with gains $x,y$ contributes the
line $y+p(x-y)$. Its smaller gain is at most the minimum of the
upper envelope $K_r((p,1-p))$. At a minimizing interior price
the slopes of active lines bracket zero. Indeed the right
derivative is the greatest active slope and the left derivative
the least. Compare a maximizer at the current price to one at a
nearby price, then take a convergent subsequence by compactness.

In each block a maximizing plane contains all eigenvectors above
the cutoff and takes its remaining dimensions from the tied space.
These choices form a connected set: rotate between orthonormal
bases in that space, flipping a basis sign if necessary to make
the change of basis a proper rotation. Zero and full ranks give
singletons. The product of the maximizing sets is connected, so the
continuous slope $x-y$ attains zero. At $p=0$ choose a nonnegative
active slope and at $p=1$ a nonpositive one. In each case the
smaller gain attains the upper bound. Optimize over $r$ last.

For commuting real symmetric matrices use a common eigenbasis.
The gains depend only on projector diagonals. Every vector in
$[0,1]^{n_h}$ of sum $r_h$ occurs. To see this, vary two fractional
coordinates with fixed sum until one is integral. Repeat until a
coordinate projector works. Undo each step by a plane rotation:
the integral entry had zero off-diagonal row in that projector,
so both desired diagonal entries are obtained by interpolation.
The other diagonals stay fixed. Maximizing the minimum of the
resulting linear gains is a linear program.\proofdone

\lead{A strict gap.}
Use two blocks, each on an edge of a unit square with all four
sites tagged, so $a_1=a_2=1/2$. With budget two the maximal
rank pairs are $(4,0),(1,1),(0,4)$ for four-dimensional blocks.
Each task has $I_4/2$ in its own block and zero elsewhere.
The gain pairs are $(1,0),(1/4,1/4),(0,1)$. Both private errors
vanish. The deterministic worst error is $3/4$. Exchanging the
rank choice and the price gives $1/2$.

\clearpage
\topic{Finite accuracy}{Bounds for arbitrary tasks in the block model}\label{sec:ranknet}
\lead{Proposition I.7 (a finite interval).}
Take any number of real tasks in I.5, with arbitrary covariances.
For any coordinatewise increasing $1$-Lipschitz aggregate in sup
norm, one can compute intervals of length at most $\eta>0$ for
$E^*$ and $\Gamma$, given exact rank-budget comparisons and
exact arithmetic on the data. For example use algebraic data,
rational $a_h$ and an algebraic budget. Use an effectively
evaluable aggregate, allowing slack for rounding.

\lead{Proof and procedure.}
For each block and each positive rank $r$ round every entry of
an orthonormal $n\times r$ frame to a grid of spacing
$\epsilon/\sqrt{nr}$ in $[-1,1]$, including endpoints, with
$0<\epsilon<1$. Enumerate all such grid matrices of full column
rank and use their column projectors. Include the zero projector
for rank zero. A rounded frame differs by at most $\epsilon$ in
operator norm, hence retains its rank. For an original projector
$P$ and rounded projector $P'$,
$\|(I-P')P\|_{\rm op}\le\epsilon$, by using the same coefficients
in the rounded frame. This holds for every original plane.
Since orthogonal projection is the best fit, for any target $Q$
\[
 \norm{(I-P')Q}_F
 \le \norm{(I-P)Q}_F+\epsilon\norm Q_F .
\]
Thus the excess squared loss is at most
$(2\epsilon+\epsilon^2)\norm Q_F^2$. Summing over blocks keeps
the factor $2\epsilon+\epsilon^2$ by normalization.

For each option round each task's captured trace \emph{down} to
a multiple of $1/M$. Starting at zero, add one block at a time.
For each summed vector of rounded gains keep the cheapest price
and its choices. A more expensive partial solution at that same
vector cannot improve any continuation. There are at most
$(M+1)^s$ states per step for $s$ tasks. Discard over-budget
states. Let $U$ be the minimum aggregate loss from the final
rounded gains. Then
\[
 U-(2\epsilon+\epsilon^2+H/M)\le E^*\le U .
\]
The upper endpoint has a feasible witness. The lower endpoint
follows by rounding an optimal tuple. The private baseline comes
from I.5 at unit prices. Subtract it, clipping at zero, and choose
$\epsilon,M$ for the desired tolerance. For inexact aggregate or
eigenvalue evaluations enlarge the intervals by their certified
errors.\proofdone

\lead{Limits.}
The frame search can grow exponentially with block dimensions.
Even before this search, the spectral bill in I.5 relies on disjoint
summands at every site. If two identical rank-one tensors use
the same summands, their ordinary sum is still rank one and the
bill of two is wrong. The calculation concerns a prescribed spectral
budget on the encoder. It does not identify that budget with the
cost of implementing every network.

\clearpage
\topic{Other diagrams}{Testing an output without disjoint blocks}\label{sec:slicetest}
\lead{Proposition I.8 (a computable outer bound).}
Keep the planar sites and spectral normalization of I.5. Suppose
every output $X$ has $\phi_S(X)\le b$ with $b\ge1$, for example
$b=2^{C/\Delta}$ from the wire bound $C$ of
\hyperref[src:cost]{Lemma I}. Pick a pair of sites at distance
$\ell>0$. Take a product orthonormal basis on the other legs.
Write $Q_j$ for the matrix slices of a unit target in this basis.
Then for any unit output direction,
\[
 |\ip Q X|^2\le
 \sum_j\sum_{k\le\lfloor b^{\Delta/\ell}\rfloor}
                 \sigma_k(Q_j)^2,\qquad \norm X=1 .
\]
Indeed contraction with a product of basis vectors is local.
By the two-site calculation in I.5 every resulting slice of $X$
has rank at most the displayed cutoff. Allow independent fits
to all slices. Their total captured energy is the right side by
orthogonality and \eqref{eq:gain}. Taking the minimum over any
finite menu of pairs and bases preserves the bound. Each test is
stable by I.2, applied to the cone of independently fitted slices.
It is exact for a single free matrix with fixed unit spectator
vectors and a basis containing those vectors. A small bound in
one basis suffices. Many large bounds need not imply realizability.

\lead{A sharper test for the two routes.}
Fix a layout and use the real readers of Appendix~\ref{sec:jointfit}.
Choose any finite list of packings allowed in \eqref{eq:realmass}.
On the original tensor coordinates let row $j$ of $A$ indicate the
entries of packing $j$, pulling back the digit injections and
ignoring padded zeros. Set
\[
 b_j=\sqrt{8\mathrm e Q_j^{\rm count}}\,
 2^{-(\Lambda_j+6)/(2\sigma_j)},
\]
where $Q_j^{\rm count}$ is the transversal count, and
$\Lambda_j,\sigma_j$ use \eqref{eq:costpair}. Under the same real
hypotheses as \eqref{eq:realmass}, normalized directions obey
$A|X|\le b$. For any target $q$ of norm one the resulting bound is
\[
 |\ip q X|\le
 \max_{\substack{v\ge0,\ \norm v\le1\\Av\le b}} |q|^\top v
 =\inf_{\lambda\ge0}\left\{b^\top\lambda+
              \norm{(|q|-A^\top\lambda)_+}\right\}.
\]
The inequality takes $v=|X|$. Dualize $Av\le b$, apply minimax
on the compact positive unit ball \cite{sion}, and optimize $v$
by Cauchy--Schwarz. Overlapping tests can therefore share prices.
Square the bound to limit gain. For unknown layouts one must still
bound the weighted sum for \emph{every common layout}, for instance
by finite enumeration. These are certificates for a relaxation.
Exactness in I.5--I.7 used additional structure.\proofdone

\clearpage
\topic{Nonconvex choices}{How to bound a deterministic decision with prices}\label{sec:powerprices}
If the gain region is unknown, no convexity assumption is needed
for the following alternative. It uses a harder pricing problem.
The trade is explicit: the number of tasks controls the gap.
Power transformations have a long history in multiobjective
optimization \cite{lipower}. Here we need only norm comparisons.

\lead{Proposition I.9 (a hierarchy for worst loss and sharing cost).}
Take any nonempty action set and $s$ nonnegative finite losses
$R_i(a)$. Write $b=\max_i\inf_a R_i(a)$.
Use either $c=0$ or $c=b$, and define
\[
 D_k(c)=\sup_{p\in\Delta_s}\inf_a
        \sum_i p_i(R_i(a)-c)_+^k,\qquad k\ge1.
\]
For the same deterministic decision problem at every level,
\[
 \boxed{\quad D_k(c)^{1/k}\le E^*_{\max}-c
                  \le s^{1/k}D_k(c)^{1/k} .\quad}
\]
In particular $\Gamma_{\max}=\sup_{k\ge1}D_k(b)^{1/k}$.
The left side increases weakly with $k$, and the factor on the
right cannot be improved without additional assumptions.

\lead{Proof.}
A weighted average of the powers is at most the maximum power.
The uniform average is at least the maximum power divided by $s$.
Take infima and use
$\inf_a(\max_i R_i(a)-c)_+=E^*_{\max}-c$.
The weighted power mean inequality gives monotonicity through
both optimizations. For sharpness use the $s\ge2$ standard basis
vectors as loss vectors. Then $b=0$, $E^*_{\max}=1$ and
$D_k(0)=1/s$ for every $k$.\proofdone

\lead{Using the bound.}
For a finite menu, maximize $z$ over simplex prices with one
linear constraint $z\le\sum_i p_i(R_i(a)-c)_+^k$ per action.
A feasible price and a certified lower bound on the inner
minimum give the lower endpoint. An actual action gives a direct
upper endpoint. Alternatively a certified upper bound on $D_k$
gives the stated upper endpoint. Even an optimizer of the uniform
inner problem supplies a witness within the same factor of the
deterministic optimum. For relative factor $1+\epsilon$ it suffices
to take $k\ge\log s/\log(1+\epsilon)$ and $k\ge1$.

\lead{Scope.}
This argument uses the original risks. It applies to integer
outputs and shared training decisions as well. Linear spectral
prices alone do not solve the powered inner optimization.
The equality in the limit makes no complexity claim about that
step. For real cones one may also use the transformed losses
$1-F_{\theta_i}(x_i(a))$ to bound the best perturbed worst error,
taking $c=0$.

%% file: overlap.tex
\clearpage
\topic{Shared factors}{What happens when two features overlap?}\label{sec:sharedfactors}
There are two different questions. Can local linear maps recover
the block labels? Can a predictor separate the features without
amplifying error? Almost parallel labels can pass the first test
and be poorly conditioned in the second.

\lead{Theorem I.10 (prices with shared factors).}
Keep the planar spectral system of I.5 and write
$\delta_A=\Delta(A)/\Delta(S)$ for a subset of at least two sites.
Use the original normalization $\phi_S$ throughout. Consider a
tree describing a sum of tensors. A node on sites $A$ has children
on subsets $A_j\subseteq A$. Extend each child to $A$ by tensoring
with fixed nonzero vectors on the other sites. Embed it locally into
the parent. At every site of $A$ the extended child spaces must
form an algebraic direct sum, with arbitrary angles. Sites removed
before this split can carry the same factor for all its children.
The leaves are matrices on pairs. The root has sites $S$.

The exact price $b$ is obtained from the leaves upward:
\[
 b_{\rm leaf}=r^{\ell/\Delta(S)},\qquad
 \boxed{\quad b_A=\left(\sum_j b_j^{1/\delta_A}\right)^{\delta_A} .\quad}
\]
Here $r$ is the matrix rank and $\ell$ the endpoint distance.
An outer common product of spectator vectors can also be removed,
using the same normalization at the remaining root.

\lead{Proof.}
An injective local map has a left inverse on its image.
Monotonicity in both directions preserves the spectral value.
Thus oblique direct summands may be changed to coordinate blocks.
Adding or deleting a common nonzero spectator also preserves the
value. For the cost $H$ in bits, $2^{H/\Delta(A)}$ is additive
on direct sums on $A$ by the spectral-space rule and the flat
diagonal law \cite[pp.~8--10]{atg}. It equals
$\phi_S^{1/\delta_A}$ on these tensors. Apply the rule at each
split, starting with the two-site calculation of I.5.\proofdone

\lead{Example.}
Four sites form a unit square. Suppose only the two ends of one
edge distinguish two rank-one summands. The other sites carry
common factors. The price is $\sqrt{2}$ since the edge carries
one rank-two matrix. If every site distinguishes the two summands
the price is $2$, even for arbitrarily small positive angles between
each pair of labels. This discontinuity concerns the exact price.
The prediction norm must still be evaluated in the original
coordinates. Undoing an oblique embedding is generally not an
isometry.

\clearpage
\topic{Partial recovery}{Bounding a price when some labels coincide}\label{sec:collision}
\lead{Proposition I.11 (local elimination).}
Write an encoder as a sum of matrix blocks of the type in I.5,
with unrestricted overlap of their local spaces. Expand each
rank-$r_h$ matrix into $r_h$ products using independent lists at
both endpoints. Each product uses the block's fixed vectors at
the other sites. With $a_h=d_h/\Delta(S)$,
\[
 \phi_S(X)\le\sum_h r_h^{a_h}.
\]
For a lower bound, retain a selection of products, $k_h$ in block
$h$, and assign each discarded product to one site. At each site
list the retained endpoint vectors and one copy of the spectator
per retained spectator block. Suppose this list is independent
and its span intersects the span of the discarded vectors assigned
there only at zero. Then
\[
 \boxed{\qquad\sum_h k_h^{a_h}\ \le\ \phi_S(X).\qquad}
\]
These are finite linear algebra tests for fixed factors. One may
maximize the lower bound over the selections and assignments.

\lead{Proof.}
For the upper bound start with disjoint copies of every block
at every site and map the copies to the given vectors. For the
lower bound send each retained list to separate basis vectors and
annihilate its assigned span. The intersection condition makes
each map well defined. Every discarded product has a zero leg.
The image of the sum consists of disjoint rank-$k_h$ matrices
with spectator labels, so I.5 applies.\proofdone

\lead{One crowded endpoint.}
Suppose all matrices have an endpoint $v$ in common. At all other
sites the original lists are independent across and within blocks.
If the concatenated list at $v$ has rank $\sum_h r_h-t$, select a
basis there. Assign each omitted product to its endpoint other
than $v$. The test applies, and for $B_0=\sum_h r_h^{a_h}$,
\[
 B_0-t\le\phi_S(X)\le B_0 .
\]
Indeed removing one mode decreases $r^{a_h}$ by at most one.
With two sites the estimate is exact at its lower end: the other
endpoint is injective, so the matrix rank is precisely the rank
of the crowded list. If both endpoints collapse, two identical
terms with opposite signs can cancel. A positive lower bound from
their individual ranks alone is then impossible.

\lead{Using the price.}
An upper price within budget certifies an action. A lower price
above budget excludes it. Let the nonempty inner menu contain
the certified actions and the outer menu all actions still possible.
Minimization over each menu brackets the shared and private losses:
\[
 E_{\rm out}\le E^*\le E_{\rm in},\qquad
 (E_{\rm out}-I_{\rm in})_+\le\Gamma\le E_{\rm in}-I_{\rm out}.
\]
The brackets follow by inclusion. The width of the brackets depends
on how much the remaining actions can improve the two optima.

%% file: horizon.tex
\clearpage
\section[One training step]{Can individual tests tell us which features to buy?}\label{sec:horizon}

A lab can try every feature separately. It can afford to train
only one of two feature sets. Even if both sets have just two
columns, the same test results can point to opposite winners.

\lead{Experiment.}
As in Theorem 15 the learner sees information before choosing an
action. Here the information comes from tests of a fixed but hidden
unit target $q$. Each option supplies a known real matrix $A$ with
$0\preceq L=AA^\top\preceq I$. For every nonzero column $u$ the
lab knows $(u^\top q)^2$, or equivalently the best squared residual
$1-(u^\top q)^2/\|u\|^2$ from fitting that column alone.
The signs of the responses are hidden.

Take one unit gradient step from zero on
$\|A\theta-q\|^2/2$. The fitted vector is $Lq$.
We charge the squared loss $R=\|(I-L)q\|^2$.
The target is fixed before the lab randomizes. Regret means the
loss in excess of the better option for that target.

\lead{Proposition J.1 (what a single test misses).}
For one option, two targets passing the same tests can differ
in loss by at most $1/4$. For two equally priced options, the
sharp worst-case regret is $1/4$ for a deterministic decision
and $1/8$ in expectation for a randomized one. These are worst
cases over all allowed matrices and test records.

\lead{Proof.}
The tests give $m=q^\top(I-L)q=1-\sum_{u}(u^\top q)^2$.
Cauchy--Schwarz gives the lower bound below. Every eigenvalue
of $I-L$ lies in $[0,1]$, so squaring can only decrease it.
Thus
\[
 m^2\le R\le m,\qquad m-m^2\le 1/4 .
\]
The following pair of feature sets makes both endpoints possible
and reverses their order on the same record.

\clearpage
\topic{Two features}{A decision with two possible winners}\label{sec:horizonloss}
Take orthonormal vectors $x,y,z$. The two targets and two options are
\[
 q_s=(x+s z)/\sqrt2,\qquad
 A_t=\left[x/\sqrt2+y/2,\ z/\sqrt2+t y/2\right],
 \qquad s,t\in\{-1,1\}.
\]
The column Gram matrix has diagonal $3/4$ and off-diagonal $t/4$,
so its eigenvalues are $1$ and $1/2$. For either option,
$A_t^\top q_s=(1,s)^\top/2$. Every test reports $1/4$.
The residual is $q_s/2-(1+st)y/4$, giving
\[
\begin{array}{c|cc}
  & A_{-1}& A_{+1}\\ \hline
 q_{-1} &1/2&1/4\\
 q_{+1} &1/4&1/2
\end{array}
\]
A fixed decision loses $1/4$ on one row. Any randomized rule
selects one option with probability at least $1/2$, so its regret
on the row where that option loses is at least $1/8$.

\lead{Why equal probabilities need not work in general.}
Write $[l_i,u_i]$ for the two intervals proved on the previous
page. Choosing the smaller upper endpoint costs at most $1/4$.
For randomization put $a=(u_1-l_2)_+$ and $b=(u_2-l_1)_+$.
A zero value certifies an optimal choice. Otherwise choose the
first option with probability $b/(a+b)$, balancing the two
possible mistakes \cite{regret}. Expected regret is at most
\[
 \frac{ab}{a+b}\le\frac{a+b}{4}
 =\frac{(u_1-l_1)+(u_2-l_2)}4\le\frac18 .
\]
This completes the proof.\proofdone

\lead{For longer runs.}
After $T$ steps the loss is $q^\top(I-L)^{2T}q$ \cite{richtarik}.
Polynomial approximation and moment matching
\cite{sachdeva,wuyang} then enter. T7, Theorems 8--10, treats
the ambiguity in loss and sharing cost. T6, Theorems 55--57,
treats decisions across runs and stopping times. Those results
allow higher order tests. The table above needs only singletons.

%% file: discussion.tex
\phantomsection\label{sec:end}
\pdfbookmark[1]{Reproducing the finite checks}{verification}
\markboth{Verification}{Verification}
\section*{\color{ink}Reproducing the finite checks}
From the source archive, use Python 3.10 or later with assertions
enabled. Seven checks use only the standard library.
The other checks use NumPy. The field and stability
checks also use SciPy.
The file \texttt{anc/results.txt} gives commands and recorded output.
\begin{center}\small
\begin{tabularx}{\linewidth}{@{}lY@{}}
\toprule
Files & What they check\\
\midrule
\texttt{anc/check\_frontier.py} & Cell counts, digit selections and the two exponents.\\
\texttt{anc/check\_network.py} & Signed sums, integral copying and layout assembly.\\
\texttt{anc/check\_profile.py} & $2{,}419$ adaptive trees, interpolation, recovery
and $595$ three-group distances.\\
\texttt{anc/check\_shared.py} & Address allocations, signed matrix maps, biased
sign tests and the two exact training losses.\\
\texttt{anc/verify.py} & One-route real errors $3/8,4/9$ for $d=2,3$ and the numerical split example.\\
\texttt{anc/check\_d3.py} & Integer two-route error $2/9$ at $d=3$, one term per route, all $166$ layout orbits.\\
\texttt{anc/verify\_capacity.py} & Finite risk bounds using \texttt{anc/capacity.py}.\\
\texttt{anc/verify\_fields.py} & Conflicts, prices and finite schedules using \texttt{anc/field\_prices.py}.\\
\texttt{anc/check\_stability.py} & Angle and price formulas, shared projections, finite menus and overlap certificates.\\
\texttt{anc/check\_overlap.py} & Local rank tests and prices for common spectator factors.\\
\texttt{anc/check\_horizon.py} & One-step losses and exact randomized regret.\\
\texttt{anc/check\_law.py} & Distribution examples in the separate supplement.\\
\bottomrule
\end{tabularx}
\end{center}
\lead{How to read the results.}
At $d=3$ one test fits separate real rank-one predictions under
one layout. Another allows a second route and integer corrections.
Both normalize by the loss of predicting zero.

The restricted integer example on page~\pageref{sec:separation}
has different rules. We test all $512^2$ parity rectangles per
order per system and decode all $2^{15}$ words. We separately
check the tail recursion and the two-dimensional construction
on page~\pageref{sec:sharpbias}.

For the address allocation lemma we test $2{,}000$ small
distributions using exact integer powers of the entropy inequalities.
For the three requests on page~\pageref{sec:threeintro} we also
expand every product for all six served tables at $d=16$.

The recovery checks use exact fractions for adaptive trees. The
grid example covers $66{,}160$ tuples with positive counts.

These finite checks do not certify the asymptotic results.
The proof of Theorem~\ref{th:pair} uses the external geometric
results listed on page~\pageref{sec:imports} outside the direct
range of~\eqref{eq:matrixbudget}.

\lead{Acknowledgments.}
I thank Muhammad Maaz for his essay on dual certificates, which
inspired the question on page~\pageref{sec:conflictprice}. The
proof there works directly with the address constraints.
The construction of a single layout in Corollary 10A requires
a separate argument.

OpenAI Codex assisted with derivations, writing and checks.
Claude Opus reviewed selected arguments in an earlier draft.

%% file: references.tex
\clearpage
\phantomsection
\addcontentsline{toc}{section}{References}
\label{sec:refs}
\markboth{References}{References}
\begingroup
\makeatletter
\renewcommand\section{\@ifstar{\@gobble}{\@gobble}}
\makeatother

\endgroup

%% file: cases.tex
\partpage{One message for two tasks}{One message for an image and a question}\label{sec:signs}
A camera sends one number to an image predictor and a question
answerer. More memory lowers total loss. The cost of sharing
first rises and then falls.

Let $U,V$ be independent fair signs indicating brightness above
or below gray. Each feature contributes to the other pixel with
strength $c\in[0,1]$. The picture and the answer to the question
of whether the features agree are
\[
 Y_c=\tfrac14(U+cV,cU+V),\qquad Z=UV .
\]
The camera saves a number $M$ chosen deterministically from at
most $s$ possible values \cite{dib,universal}. The image predictor
uses the line $a+bM$, where $a,b$ are two-dimensional vectors.
The question predictor reports the probability of agreement.
Logarithmic loss is minimized by reporting the true conditional
probability given $M$. The two expected losses are
\begin{equation}\label{eq:signs}
 R_{\rm cam}=\min_{a,b}\E\norm{Y_c-a-bM}^2/\E\norm{Y_c}^2,
 \qquad R_{\rm ans}=H_2(Z\mid M).
\end{equation}
Here $H_2$ denotes conditional entropy in bits. With a constant
message the best picture is gray and the answer is a fair guess.
Both losses are one.

\phantomsection\label{sec:preview}
For $c=1/2$ and equal task weights the complete comparison is
\begin{center}
\begin{tabular}{@{}lrrrl@{}}
\toprule
Values & Separate $I^*$ & Shared $E^*$ & Gap $\Gamma$ & Optimal message\\
\midrule
One   & $1$    & $1$    & $0$    & A constant\\
Two   & $0.20$ & $0.50$ & $0.30$ & Agreement $UV$\\
Three & $0.05$ & $0.05$ & $0$    & The sum $U+V$\\
\bottomrule
\end{tabular}
\end{center}

\lead{Two possible message values.}
There are three ways to divide the four states into two pairs and
four ways to isolate one state. The names of the messages do not
matter, since a line can pass through any two conditional means.
Write
\[
 \alpha=\frac{(1+c)^2}{3(1+c^2)},\qquad
 \beta=\frac{(1-c)^2}{3(1+c^2)},\qquad
 h=\tfrac34\log_2 3-\tfrac12.
\]
\begin{center}
\begin{tabularx}{\linewidth}{@{}Yrrr@{}}
\toprule
What the message distinguishes & Count & Camera loss & Answer loss\\
\midrule
The sign of $U$ or of $V$ & 2 & $1/2$ & $1$\\
Agreement $UV$ & 1 & $1$ & $0$\\
One equal-sign state & 2 & $1-\alpha$ & $h$\\
One opposite-sign state & 2 & $1-\beta$ & $h$\\
\bottomrule
\end{tabularx}
\end{center}

The picture has energy $(1+c^2)/8$. Knowing $U$ predicts
$(U,cU)/4$ and saves half this energy, leaving the answer fair.
Knowing $UV$ solves the question but leaves the mean picture gray
by simultaneous sign reversal. If a message isolates picture $y$,
the other three average $-y/3$. The saved energy is
$(\norm y^2+3\norm{y/3}^2)/4=\norm y^2/3$, a fraction $\alpha$ or
$\beta$ of the total. The triple contributes $(3/4)h_2(1/3)=h$ bits.

\lead{How task weights change the best message.}
Let $w$ be the camera weight. The largest recoverable camera
fraction is $a_*=\max(1/2,\alpha)$ and the answer can be recovered
perfectly on its own. Since $\beta\le\alpha$, the last row never
improves on the third. Subtract the private optimum from the three
remaining weighted losses to obtain
\begin{equation}\label{eq:curve}
 \begin{aligned}
 I_w^*&=w(1-a_*),\\
 \Gamma_w&=\min\{w a_*,\ w(a_*-1/2)+1-w,\ w(a_*-\alpha)+(1-w)h\}.
 \end{aligned}
\end{equation}

\begin{center}
\begin{tikzpicture}[x=10.6cm,y=7.4cm,font=\small,>=Latex]
 \foreach \t/\lab in {0.2/.2,0.4/.4,0.6/.6}{
 \draw[line] (0,\t)--(1,\t); \node[left,slate] at (0,\t) {\lab};}
 \draw[ink] (0,.66)--(0,0)--(1.02,0);
 \foreach \t/\lab in {0/0,.25/.25,.5/.5,.75/.75,1/1}{
 \draw[ink] (\t,0)--(\t,-.01); \node[below,slate] at (\t,-.01) {\lab};}
 \pgfmathsetmacro{\sw}{.6887218755/(.6+.6887218755)}
 \draw[slate,densely dotted] (\sw,0)--(\sw,\sw);
 \draw[sea,very thick] (0,0)--(\sw,\sw)--(1,.4);
 \draw[ink,dashed,thick] (0,0)--(1,.4);
 \draw[rust,thick] (0,0)--(\sw,{.6*\sw})--(1,0);
 \fill[sea] (\sw,\sw) circle (2pt);
 \fill[rust] (\sw,{.6*\sw}) circle (2pt);
 \node[sea,anchor=west] at (.64,.55) {Shared $E_w^*$};
 \node[ink,anchor=west] at (.72,.245) {Private $I_w^*$};
 \node[rust,anchor=west] at (.35,.074) {Cost $\Gamma_w$};
 \draw[rust,->] (.441,.107)--(.484,.283);
 \node[slate] at (.50,-.115) {Camera weight $w$};
 \node[slate,rotate=90] at (-.113,.33) {Weighted loss};
\end{tikzpicture}
\end{center}
\captionline{Figure 5}{At $c=1/2$ the cost of sharing equals the vertical
gap between the shared and private losses. Its maximum occurs at
$w=h/(h+.6)\simeq .534$, where the two best messages tie.}

At $c=1/2$, $\alpha=.6$, $\beta=1/15$ and $h\simeq .689$.
Equal weights give $I^*=.2$. Sending agreement costs $.5$,
isolating an equal-sign state costs $(.4+h)/2\simeq .544$ and
sending one sign costs $.75$. Hence $\Gamma=.3$.
The optimizer switches from agreement to isolation when
$w=.4w+(1-w)h$. At this weight the two lines of expected loss
cross, and a different choice of message becomes optimal.

\topic{More symbols and shared randomness}{Three message values and randomized choices}\label{sec:thirdsymbol}
An affine camera prediction still lies on a line even if more symbols
are available. Its error cannot beat projection onto the principal
axis of the pixel covariance. The two eigenvectors are proportional
to $(1,1)$ and $(1,-1)$, with eigenvalues $(1+c)^2/16$ and
$(1-c)^2/16$. The message $U+V$ has just three values. It implements
the first projection and signals disagreement exactly when it is zero.
The camera loses the smaller covariance fraction
$(1-c)^2/[2(1+c^2)]$, and the answer loss is zero. Both private goals
are now attained by one encoder.

At $c=w=1/2$ the camera fraction $.10$ gives joint and private
loss $.05$, completing the table on page~\pageref{sec:preview}.
Only the line restriction still costs accuracy.

\lead{What a weighted average can miss.}
Return to two values and set $c=0$. Isolating one state gives
losses $(2/3,h)$. No deterministic message improves one task
without making the other worse. Yet choosing between the first
two rows of the table with probabilities $2/3,1/3$ gives
$(2/3,2/3)$, with a strictly smaller answer loss. At any positive
answer weight, at least one of those rows must therefore beat
the isolated state. At zero answer weight the first row wins.
A comparison using weighted averages alone can therefore miss
a deterministic decision that is optimal under a constraint on
each loss separately.

Suppose now that both predictors know which encoder a random draw
selected. For two message values at any $c$, consider the largest
of the two increases over the tasks' private losses. Among
deterministic choices, sending agreement minimizes this quantity.
It adds $a_*$ to the picture loss and zero to the answer loss.
Every other option adds at least $h>2/3\ge a_*$ to the answer loss.

The largest ratio of improvement in the picture to deterioration
in the answer is $\lambda=\max(1/2,\alpha/h)$, by the table.
If both mean increases are at most $t$, then $a_*-t\le\lambda t$.
Mixing agreement with a row attaining this ratio reaches equality
at $t=a_*/(1+\lambda)$, since that row's answer loss exceeds $t$.
This calculation treats the encoder choice as public and free.
A hidden choice would give a different experiment.

\partpage{Gaussian rendering}{One scene viewed from many cameras}\label{sec:apps}
One set of colored spots must reproduce all views. At image
position $u$ a projected Gaussian spot has opacity
$\alpha(u)=a\exp[-(u-\mu)^\top H(u-\mu)/2]$, with center $\mu$,
positive definite shape matrix $H$ and peak $0\le a\le1$.
For a line of sight through one pixel, write $k\prec j$ when
spot $k$ is closer than spot $j$. On a black background the
pixel value in each color channel is
\begin{equation}\label{eq:ray}
 X=\sum_j c_j\alpha_j\prod_{k\prec j}(1-\alpha_k).
\end{equation}
where $c_j$ is the color of spot $j$. The product accounts for
light blocked by foreground spots.

\par\noindent\begin{minipage}{\linewidth}
\begin{center}
\begin{tikzpicture}[x=1cm,y=1cm,font=\small,>=Latex]
 \fill[sea!9] (4,0) ellipse (.72 and 1.12);
 \fill[sea!18] (4,0) ellipse (.51 and .84);
 \fill[sea!32] (4,0) ellipse (.27 and .50);
 \draw[sea,thick] (4,0) ellipse (.72 and 1.12);
 \fill[rust!10] (8,0) ellipse (1 and .84);
 \fill[rust!22] (8,0) ellipse (.73 and .62);
 \fill[rust!32] (8,0) ellipse (.39 and .35);
 \draw[rust,thick] (8,0) ellipse (1 and .84);
 \draw[ink,thick] (-.3,-.34) rectangle (.3,.34);
 \draw[ink,thick] (.30,-.21)--(.63,-.38)--(.63,.38)--(.30,.21);
 \draw[ink,thick,->] (.63,0)--(11.65,0);
 \node[slate,below] at (.12,-.50) {Camera};
 \node[ink,above] at (4,1.14) {Front, $\alpha_1=.6$};
 \node[ink,above] at (8,1.14) {Back, $\alpha_2=.5$};
 \node[sea,below] at (4,-1.12) {Weight $.6$};
 \node[rust,below] at (8,-1.12) {Weight $.4\times .5=.2$};
 \node[slate,above] at (10.9,.05) {Depth};
\end{tikzpicture}
\end{center}
\captionline{Figure 6}{One line of sight crosses two white spots.
The front spot covers $60\%$ of the pixel. The second contributes
half of the remaining $40\%$. The pixel value is
$.6+.4\times .5=.8$. Adding the opacities would give $1.1$.}
\end{minipage}\par

\topic{Budgets and motion}{What the number of spots tells us about error}\label{sec:scene}
For target samples $S$ across views, times and pixels, compare a
rendered image $X_\pi$ and its received copy $\widehat X_\pi$.
Let $\norm D_w^2=\sum_s w_sD_s^2$ for nonnegative weights of sum
one. The best worst-case root mean square error (RMSE) is
\begin{equation}\label{eq:scene}
 \mathcal E_S^*(N,B,C,T)
 =\inf_{\pi\ \mathrm{feasible}}\max\{\norm{S-X_\pi}_w,
                               \norm{S-\widehat X_\pi}_w\}.
\end{equation}
A decision $\pi$ specifies representation, training, rendering
and transmission under limits on spots $N$, bits $B$, rendering
work $C$ and training work $T$. The private baseline optimizes
the two images separately. The rendering rule matters for both
the budget and the feasible images \cite{gs,dgs,ever}.

\lead{Full rank from one moving spot.}
Imagine a white spot moving at speed $\gamma>0$ along one scanline.
Read $m$ pixels at positions $i=0,\ldots,m-1$ at $m$ distinct times
$t_j$. Put one frame in each column. Then
\[
 X_{ij}=\exp[-(i-\gamma t_j)^2/2]
       =e^{-i^2/2}\,(e^{\gamma t_j})^i\,e^{-\gamma^2t_j^2/2}.
\]
The outside factors are nonzero row and column scalings.
With $z_j=e^{\gamma t_j}$ the remaining determinant is
$\prod_{j<k}(z_k-z_j)\ne0$. One spot therefore gives rank $m$.
Yet the columns converge to a common vector as $\gamma\to0$,
so even a rank-one approximation can then have small error.

\lead{A lower bound from the singular values.}
Let $\mathcal T_k(S)$ be the infimum of weighted RMSE over matrices
of rank at most $k$. If every legal source image $X$ lies within $b$
of some such matrix $L$, then
\[
 \mathcal T_k(S)\le \norm{S-L}_w\le\norm{S-X}_w+b.
\]
Consequently $(\mathcal T_k(S)-b)_+$ lower bounds~\eqref{eq:scene}.
For uniform weights on a matrix of size $p$ by $q$,
$\mathcal T_k^2=\sum_{i>k}\sigma_i(S)^2/(pq)$ by orthogonal projection.
Indeed for a fixed column space with projector $P$, the nearest
matrix is $PS$. With left singular vectors $u_i$, the captured
energy is $\sum_i\sigma_i^2\|Pu_i\|^2$. The weights lie in $[0,1]$
and sum to at most $k$. The first $k$ vectors attain the upper
bound from filling the largest values first.
Product weights can be absorbed into
row and column scalings. Arbitrary missing samples require a weighted
approximation problem.

Here is one way to justify $k$ and $b$. Index rays by $i$ and times
by $t$. Assume that every admissible opacity separates as
$\alpha_j(i,t)=g_j(i)h_j(t)\in[0,1]$, each color $c_j(t)$ lies in
$[0,1]$ and $\sum_j\alpha_j(i,t)\le\tau$ at every sample. Ignoring
occlusion gives $L_{it}=\sum_j g_j(i)h_j(t)c_j(t)$. Each summand is
an outer product, so the rank is at most $N$. At a single sample,
\[
 \begin{aligned}
 0\le L-X
 &\le \sum_j\alpha_j\left(1-\prod_{k\prec j}(1-\alpha_k)\right)\\
 &\le \sum_j\alpha_j\sum_{k\prec j}\alpha_k
 =\tfrac12\left[\left(\sum_j\alpha_j\right)^2-\sum_j\alpha_j^2\right]
 \le \tau^2/2 .
 \end{aligned}
\]
The second line uses $1-\prod(1-a_i)\le\sum a_i$ on $[0,1]$ and
counts each pair once, even if the order changes across rays.
Thus $k=N$ and $b=\tau^2/2$ suffice in weighted RMSE. Moving
spots may violate separability, and a rank-$N$ matrix need not
be renderable by $N$ spots.

\topic{Shared correction}{One correction for the original and received images}\label{sec:ga}
Fix an initial image $G$. Allow a rank-one correction with entries
of either sign. Two rows represent pixels and two columns represent
frames. The receiver keeps only the first frame. Set
\[
 S=\diag(.4,.3),\qquad G=\diag(.1,.9),\qquad A=\diag(1,0).
\]
The corrected image is $X=G+uv^\top$, where $u$ is a unit column
vector. The receiver sees $XA$. We use sums of squared errors
$f_0=\norm{S-X}_F^2$ and $f_1=\norm{S-XA}_F^2$ until the last step.

\lead{Fix a line first.}
Each column of the correction is a multiple of $u$. For the source
the desired columns are $.3 e_1$ and $-.6 e_2$. Their projections
onto $u$ give the best two coefficients $v^\top=u^\top(S-G)$.
The receiver also wants the first projection and cannot use the
second. Thus both losses are minimized for this fixed line by the same
choice of $v$. Put $t=(u^\top e_1)^2$, so $(u^\top e_2)^2=1-t$. Then
\[
 \begin{aligned}
 f_0&=.3^2(1-t)+.6^2t=.09+.27t,\\
 f_1&=.3^2(1-t)+.3^2=.18-.09t .
 \end{aligned}
\]
The unavoidable $.3^2$ in the second line comes from the frame the
receiver discards.

\par\noindent\begin{minipage}{\linewidth}
\begin{center}
\begin{tikzpicture}[x=8.7cm,y=9.8cm,font=\small]
 \draw[ink] (0,.39)--(0,.065)--(1.02,.065);
 \foreach \x/\lab in {0/0,.25/{1/4},1/1}{\node[below] at (\x,.065) {$\lab$};}
 \draw[line,dashed] (.25,.065)--(.25,.1575)--(0,.1575);
 \draw[sea,very thick] (0,.09)--(1,.36);
 \draw[rust,very thick,dashed] (0,.18)--(1,.09);
 \fill[ink] (.25,.1575) circle (2.1pt);
 \foreach \v/\lab in {.09/.09,.1575/.1575,.36/.36}{\node[left] at (0,\v) {\lab};}
 \node[above,sea] at (.68,.287) {Source};
 \node[above,rust] at (.79,.128) {Receiver};
 \node[slate,below] at (.5,.006) {Squared projection $t$};
\end{tikzpicture}
\end{center}
\captionline{Figure 7}{The two losses favor opposite ends of the
interval. The least possible larger loss occurs at their intersection.
The correction uses $u=(1/2,\sqrt{3}/2)^\top$, for example.}
\end{minipage}\par

The private losses are both $.09$. At $t=1/4$ the larger loss is
$.1575$, so $\Gamma=.0675$ in squared units. To use RMSE, divide each
loss by four and then take its square root \emph{before} subtracting.
The cost of sharing is $(\sqrt{.1575}-.3)/2$.

\lead{Choosing between equally good corrections.}
At weight $\lambda=1/4$ the coefficient of $t$ in
$\lambda f_0+(1-\lambda)f_1$ vanishes. Every line minimizes that
weighted loss. Only the balancing line minimizes the worse loss.
A numerical routine returning the first direction it finds at a tie
can therefore give a correct lower bound and a poor correction.

We give the argument behind the same calculation for a fixed
correction space. Let $X=G+UZV^\top$ with $U,V$ fixed matrices
with orthonormal columns, $\operatorname{rank}Z\le r$ and a fixed
linear receiver $A$ of compatible square size. With the same squared
losses define $d(\lambda)=\min_Z\{\lambda f_0+(1-\lambda)f_1\}$
for $0<\lambda\le1$, always imposing the rank bound. Then
\begin{equation}\label{eq:receiver}
 \min_{\operatorname{rank}Z\le r}\max(f_0,f_1)
       =\sup_{0<\lambda\le1}d(\lambda).
\end{equation}
The left side dominates the right for any feasible set. For the
reverse inequality the structure of this particular set is essential.

\stephead{Step 1. Reduce a weighted fit to a singular value problem.}
Write $D_0=S-G$, $D_1=S-GA$ and set
\[
 H=\lambda I+(1-\lambda)V^\top AA^\top V,\qquad
 L=U^\top\bigl(\lambda D_0+(1-\lambda)D_1A^\top\bigr)V .
\]
Expansion gives a constant independent of $Z$, plus
$\tr(ZHZ^\top)-2\ip{Z}{L}$. Since $H\succeq\lambda I$, completing
the square leaves
$\norm{ZH^{1/2}-LH^{-1/2}}_F^2-\norm{LH^{-1/2}}_F^2$.
Multiplication by $H^{1/2}$ preserves rank. Truncating the singular
values of $LH^{-1/2}$ thus produces all optima as the retained
directions vary over possible ties.

\stephead{Step 2. Resolve a tie with one correction.}
At a tie across the cutoff, the directions strictly above it are
fixed. In the tied right singular space we may choose any subspace
of the required dimension and project onto it. This follows from
the projection weights above, applied on the right. Every direction above
the cutoff must have weight one and every direction below it weight
zero. A zero cutoff gives the exact fit in the transformed problem.
For a positive tie, any two choices are connected by continuously
rotating one orthonormal basis into another, changing basis signs
if needed. The associated projections, and hence the corrections,
vary continuously. The slopes $f_0-f_1$ among minimizers therefore
fill an interval.

The function $d$ is the infimum of affine functions of $\lambda$,
so it is concave. At a positive interior $\lambda$ its right derivative
is the least active slope and its left derivative the greatest.
Indeed using a current minimizer at a nearby weight gives one side of
the difference quotient. Using a nearby minimizer at the current
weight gives the other. Along a convergent sequence of weights,
minimizers stay bounded because $\lambda f_0$ controls $\norm Z_F$
locally away from zero. A convergent subsequence limits to a current
minimizer. This proves both derivative assertions.

\stephead{Step 3. Check the maximizing weight, including endpoints.}
At an interior maximum the two derivatives enclose zero. By Step 2
some minimizer has $f_0=f_1=d(\lambda)$. At a maximum at one the
left derivative is nonnegative, so some minimizer has
$f_0\ge f_1$ and attains $d(1)$ for the worse loss.

For completeness, set $d(0)=\inf_Z f_1$. We have
$d(\lambda)\ge(1-\lambda)d(0)$, and any fixed near-minimizer of $f_1$
gives the converse limit at zero. If zero maximizes $d$, concavity
gives a nonpositive right derivative for every $0<\lambda<1$.
Choose a minimizing correction there with $f_0\le f_1$. Then
\[
 \max(f_0,f_1)=f_1\le d(\lambda)/(1-\lambda)\longrightarrow d(0).
\]
The feasible rank set is closed and $f_0$ grows without bound with
$\norm Z_F$. Thus the minimax value is attained. This proves
\eqref{eq:receiver} without randomizing the correction.\proofdone

Equation~\eqref{eq:receiver} allows the best correction in the
specified bases. If training can reach only some of these corrections,
this optimum is a lower bound on the loss after training.

\topic{Training after a split}{Choosing whether and where to split a spot}\label{sec:split}
Densification replaces a spot by two children
\cite{steep,acdg}. From a common trained state, either keep
the parent or initialize children at opposite offsets $u,-u$.
After $T$ further steps of the same optimizer let the respective
losses be $L_T^-$ and $F_T(u)$. The gain splits as
\begin{equation}\label{eq:splitting}
 \mathcal D_T(u)=
 \underbrace{L_T^- -F_T(0)}_{\Delta_T\text{, effect of replacing the parent}}
 +\underbrace{F_T(0)-F_T(u)}_{\text{effect of opening the pair}}.
\end{equation}
Even when the children coincide, equation~\eqref{eq:ray} shows
that the opacity can change. The trainable parameters and optimizer
state may change too. The first term can outweigh the second.

\lead{Curvature after training.}
Suppose swapping the children leaves the continuation invariant,
so $F_T(u)=F_T(-u)$. Assume four continuous derivatives near zero.
In coordinates scaled by the split metric let $M=\nabla^2F_T(0)$.
If $K_4$ bounds the absolute fourth directional derivatives on the
ball of radius $\rho$, then
\[
 \left|\max_{\norm v=1}\mathcal D_T(\rho v)
          -\left(\Delta_T-\tfrac12\rho^2\lambda_{\min}(M)\right)\right|
 \le K_4\rho^4/24 .
\]
Indeed the odd derivatives at zero vanish by symmetry. Taylor's
formula on each line leaves the quadratic term
$\rho^2 v^\top Mv/2$ and a remainder at most $K_4\rho^4/24$.
The smallest value of the quadratic form on the unit sphere is
$\lambda_{\min}(M)$. Evaluating there gives one side, and the
uniform remainder gives the other.

The derivative includes training. If $z(u)$ is the final parameter
vector and $F_T(u)=L(z(u))$, twice differentiating along $v$ gives
\[
 v^\top Mv=(Dz\,v)^\top\nabla^2L\,(Dz\,v)
             +\ip{\nabla L}{D^2z[v,v]},
\]
with derivatives taken at zero or its image. The first term tracks
the linear change in the parameters. The second can change the
preferred direction while training is still in progress.

\lead{Two times and one training step.}
We can see the effect of the second derivative in a two-frame scene.
Consider a white pair behind a foreground layer that transmits $.6$
of the light and contributes a trainable gray value $w$. At two
sample times let the child opacities and predicted intensities be
\[
 a=\tfrac12(1,e^{-7/5}),\quad b_i=a_i e^{-z_i^2/2},\qquad
 Y_i(w,z)=w+.6(2b_i-b_i^2),\qquad i=1,2 .
\]
The two offsets have opposite signs and thus equal opacities on
the sampled ray. Formula~\eqref{eq:ray} gives $b_i+(1-b_i)b_i$.
Here $z_i$ is the half-separation at sample $i$. Axis 1 opens the
pair at the first time only, and axis 2 at the second. These are
coordinates in a two-sample motion model.

Choose $r=(.16,.225)$, target $y=Y(.3,0)-r$ and loss
$L(w,z)=\norm{Y(w,z)-y}^2/2$. Starting from $(.3,u)$, update $w$
and $z$ \emph{simultaneously} by one gradient step of size
$\eta=1/4$. Put
\[
 c_i=-.6a_i(1-a_i),\quad h_i=1-2\eta r_ic_i,\quad
 r'_i=r_i-\eta\sum_j r_j .
\]
Since $b_i=a_i(1-u_i^2/2)+O(u_i^4)$, the initial residual is
$r_i+c_i u_i^2+O(u_i^4)$. The derivative of $Y_i$ with respect to
$w$ is one and that with respect to $z_i$ is $2c_i u_i+O(u_i^3)$.
The update therefore satisfies
\[
 \begin{aligned}
 w^+&=.3-\eta\sum_j(r_j+c_j u_j^2)+O(\norm u^4),\\
 z_i^+&=h_i u_i+O(\norm u^3),\\
 Y_i(w^+,z^+)-y_i
 &=r'_i+c_i h_i^2u_i^2-\eta\sum_j c_j u_j^2+O(\norm u^4).
 \end{aligned}
\]
The last sum reaches \emph{both} times through the shared value $w$.
Squaring the residuals and collecting the coefficient of $u_i^2$
gives the diagonal curvatures below. The middle row keeps only the
linear part of the parameter update when differentiating.
\begin{center}
\small
\begin{tabular}{@{}lrrc@{}}
\toprule
Curvature along axis $i$ & Axis 1 & Axis 2 & Smaller\\
\midrule
Before training, $2c_i r_i$ & $-.048000$ & $-.029186$ & 1\\
Linear update only, $2c_i r'_i h_i^2$ & $-.019587$ & $-.016945$ & 1\\
Full, $2c_i(r'_i h_i^2-\eta\sum_jr'_j)$ & $-.005149$ & $-.010703$ & 2\\
\bottomrule
\end{tabular}
\end{center}
At radius $.1$ we can evaluate the step itself. The final losses
for coincident children, axis 1 and axis 2 are $.010320$, $.010295$
and $.010267$, respectively. Now keep the parent with
$Y_i^-(w)=w+.72a_i$ and update only $w$ from $.3$ by the same rule.
Writing $p_i=.3+.72a_i-y_i$, the loss is
$\tfrac12\sum_i(p_i-\eta\sum_jp_j)^2=.006503$ to six decimals.
Among the two splits, axis 2 gives the lower loss. Keeping the
parent beats both. The calculation assumes the stated rays and
a fixed visibility order. At a change of order the derivatives
may fail to exist, and we must compare the losses directly.

\topic{Several training steps}{Predicting the effect of further training}\label{sec:forecast}
To compare splits without training each one, fix a batch and
the loss $L(z)=\norm{r(z)}^2/2$ for training and evaluation.
Approximate the residual at $z_0$ by $b+J(z-z_0)$, with $b,J$
estimates of the initial residual and its Jacobian. One gradient
step of size $\eta\ge0$ for this linear model multiplies the
residual by $A=I-\eta JJ^\top$ \cite{ntk,linearized}.

\lead{Keeping the leading directions.}
After $T$ updates the linear residual is $A^T b$, where $T$ denotes
a power and $\top$ denotes transpose. Let $\sigma_i$ be the decreasing
singular values of $J$, $u_i$ corresponding left singular vectors,
$a_i=u_i^\top b$ and $b_\perp=b-\sum_{i\le k}a_i u_i$. Update only
the first $k$ modes and hold the others fixed. The predicted loss is
\[
 \widehat L_k=\tfrac12\norm{b_\perp}^2+
         \tfrac12\sum_{i\le k}(1-\eta\sigma_i^2)^{2T}a_i^2.
\]
If $\eta\norm J_{\rm op}^2\le2$, every mode is nonexpanding.
For $0\le x\le2$, $0\le1-(1-x)^{2T}\le\min(1,2Tx)$ by convexity
of the even power about $x=0$. Summing over omitted modes bounds
the overestimate of the linear loss by
\[
 B_k=\tfrac12\norm{b_\perp}^2\min(1,2T\eta\sigma_{k+1}^2),
\]
using zero for an absent next singular value. A large singular value
matters only if the current residual has energy in its direction.

\lead{Controlling a changing Jacobian.}
Let the initial errors be bounded by $\norm{r(z_0)-b}\le e_r$ and
$\norm{Dr(z_0)-J}_{\rm op}\le e_J$. Put $R=\norm b+e_r$.
Assume $T\ge1$ and $r$ continuously differentiable near the closed
ball of radius $\eta TMR$ about $z_0$. On this ball assume
$\norm{Dr}_{\rm op}\le M$ and that $Dr$ is $\beta$-Lipschitz in
operator norm. In addition to the linear stability condition above,
require
\[
                 \eta\big[M^2+\beta(1+\eta M^2)R\big]\le2.
\]
With $z_T$ denoting the actual trained parameters, the interval is
\begin{equation}\label{eq:forecast}
 \begin{aligned}
 \widehat L_k-B_k-D_T&\le L(z_T)\le\widehat L_k+D_T,\\
 D_T&=R\left[e_r+\eta T R(2M+e_J)e_J+
           \beta\eta^2 M^2 R^2 T(T-\tfrac12)\right].
 \end{aligned}
\end{equation}

\stephead{Step 1. The actual updates stay in the ball.}
Write $r_t=r(z_t)$ and $J_t=Dr(z_t)$. If $\norm{r_t}\le R$, the
step $-\eta J_t^\top r_t$ has length at most $\eta MR$. Inductively
the entire next segment stays in the ball for $t<T$. On the segment
$\norm r\le(1+\eta M^2)R$, by integrating $Dr$. Subtracting
$Dr(z)^\top r(z)$ at two points shows that the gradient of $L$ has
Lipschitz constant at most $L_g=M^2+\beta(1+\eta M^2)R$ there.
Integration along the step gives
\[
 L(z_{t+1})\le L(z_t)-\eta(1-\eta L_g/2)\norm{\nabla L(z_t)}^2
 \le L(z_t).
\]
Thus $\norm{r_{t+1}}\le R$, completing the induction from $t=0$.

\room{22\baselineskip}
\stephead{Step 2. Compare one true step with one linear step.}
Integrating the Jacobian along the update and using its Lipschitz
bound gives
\[
 r_{t+1}=(I-\eta J_tJ_t^\top)r_t+\xi_t,\qquad
 \norm{\xi_t}\le\tfrac12\beta\eta^2 M^2R^2.
\]
Insert $J_0J_0^\top$ between $J_tJ_t^\top$ and $JJ^\top$.
The difference of two such products is bounded in operator norm
by the sum of the two matrix norms times the norm of their difference.
Since $\norm{z_t-z_0}\le t\eta MR$, we obtain
\[
 \norm{J_tJ_t^\top-JJ^\top}_{\rm op}
 \le 2M\beta t\eta MR+(2M+e_J)e_J.
\]

\stephead{Step 3. Sum the discrepancies.}
The operator $A$ has norm at most one. The discrepancy
$\norm{r_{t+1}-A^{t+1}b}$ is therefore at most the preceding
discrepancy plus $\eta R$ times the last bound and $\norm{\xi_t}$.
Starting with $e_r$, sum over $0\le t<T$. The terms involving $\beta$
have factor $\sum_{t=0}^{T-1}(2t+1/2)=T(T-1/2)$. Both final
residuals have norm at most $R$. The difference of the half squared
norms is at most $R$ times their distance. This gives $D_T$ in
\eqref{eq:forecast}. The one-sided error $B_k$ then gives the stated
interval.\proofdone

\lead{Comparing the choices.}
Compute a separate interval for the parent and for each proposed
split. If the split's upper loss is below the parent's lower loss,
the split improves the result after $T$ steps. Overlapping
intervals leave the comparison open. The derivative bounds must
hold throughout the ball. Evaluating derivatives at the starting
point alone cannot establish them. A different batch, optimizer
or depth order requires a new argument.

These intervals compare specified training procedures. They can
supply an upper bound on the best loss in~\eqref{eq:scene} when
the procedure meets its budgets and the evaluation losses agree.
A lower bound for one procedure alone cannot rule out a better
scene. The same distinction matters when we decide which parts
of a video to retain for several questions.

\partpage{Video questions}{Choosing frames for several questions}\label{sec:masks}
A question about a change of location may need two frames in
order. Divide a clip into $m$ adjacent pairs. A summary costs
one slot. Keeping both frames with their times costs two.
A mask $S$ retains $k$ pairs separately, using $m+k$ slots of
fixed token capacity. Selection can use a preview and, when
available, the question \cite{med,adaptive}. Count the preview
if the predictor also sees it.

\par\noindent\begin{minipage}{\linewidth}
\begin{center}
\begin{tikzpicture}[x=1cm,y=1cm, font=\small,>=Latex]
 \draw[slate,->] (0,1.27)--(11.35,1.27);
 \node[slate,anchor=west] at (11.35,1.27) {Time};
 \foreach \i in {0,...,3}{
  \pgfmathtruncatemacro{\n}{\i+1}
  \node[slate] at (1.35+2.85*\i,.89) {Pair \n};
  \foreach \j in {0,1}{
   \pgfmathtruncatemacro{\q}{2*\i+\j+1}
   \draw[line,fill=white,rounded corners=2pt]
    (.13+2.85*\i+1.28*\j,.04) rectangle (1.29+2.85*\i+1.28*\j,.59);
   \node[ink] at (.71+2.85*\i+1.28*\j,.315) {$f_{\q}$};}}
 \foreach \i in {0,2}{
   \foreach \j in {0,1}{
    \pgfmathtruncatemacro{\q}{2*\i+\j+1}
    \draw[sea,->] (.71+2.85*\i+1.28*\j,-.02)--++(0,-.43);
    \draw[sea,fill=wash,rounded corners=2pt]
     (.13+2.85*\i+1.28*\j,-1.1) rectangle (1.29+2.85*\i+1.28*\j,-.51);
    \node[sea] at (.71+2.85*\i+1.28*\j,-.805) {$f_{\q}$};}}
 \foreach \i in {1,3}{
   \foreach \j in {0,1}{
    \draw[slate,->] (.71+2.85*\i+1.28*\j,-.02)--(1.35+2.85*\i,-.45);}
   \draw[slate,fill=slate!7,rounded corners=2pt]
    (.35+2.85*\i,-1.1) rectangle (2.35+2.85*\i,-.51);
   \node[slate] at (1.35+2.85*\i,-.805) {Summary};}
\end{tikzpicture}
\end{center}
\captionline{Figure 8}{An eight-frame clip with mask $S=\{1,3\}$.
The reader sees two separate frames for each of pairs 1 and 3,
plus one summary for each of pairs 2 and 4. All masks of this size
cost six slots.}
\end{minipage}\par

\topic{The same error from two causes}{Missing information and a shared choice}\label{sec:videoexample}
Fix the model, a preview and a question. Let $F(S)\in[0,1]$ be
the expected reward, such as the probability of a correct answer,
when the model sees mask $S$. The table gives two constructed
examples for Figure~8. The entry $13$ denotes $\{1,3\}$.

\begin{center}
\begin{tabular}{@{}lcccccc@{}}
\toprule
Mask & $12$ & $13$ & $14$ & $23$ & $24$ & $34$\\
\midrule
Question A & 0 & \textbf{1} & 0 & 0 & \textbf{1} & 0\\
Question B & \textbf{1} & 0 & 0 & 0 & 0 & \textbf{1}\\
\bottomrule
\end{tabular}
\end{center}

\lead{Only individual scores are available.}
Each pair has mean reward $1/3$ whether split or merged, for
either question. These means and the overall mean cannot identify
the question. Any choice based solely on them fails on one row.
Randomizing equally between $13$ and $12$ limits the larger
expected loss to $1/2$, optimal since the winning masks are
disjoint.

\lead{The frames must be saved before the question arrives.}
Give the selector both reward tables but require a single mask.
Each row alone attains zero loss for $1-F$. With weights $w,1-w$,
the three possible joint losses are $1-w,w,1$. Hence
$I_w^*=0$ and $E_w^*=\Gamma_w=\min(w,1-w)$.
At equal weights both problems cost $1/2$. In the first, seeing the full reward table for the current
question removes this loss. In the second, we must also be free
to delay selection until the question is known.

\topic{Individual scores}{The value of exchanging two frame pairs}\label{sec:videoadd}
For $0<k<m$, define averages by giving equal weight to all
$M=\binom mk$ allowed masks. A system need not select its frames
uniformly. Let $z_S\in\{0,1\}^m$ indicate which pairs are kept
separately, put $\mu=\E F(S)$ and define
\[
 c=\frac{k(m-k)}{m(m-1)},\qquad
 g=c^{-1}\E[(z_S-k\ind/m)F(S)].
\]
A common shift of all scores changes every $k$-element sum by the
same amount. The definition fixes this ambiguity by $\sum_i g_i=0$.

\lead{Comparing two choices at equal cost.}
The probability of $i\in S$ and $j\notin S$ for $i\ne j$ is $c$.
The reverse event also has probability $c$. All other masks cancel
in $g_i-g_j$. If $R$ is a uniform $(k-1)$-set avoiding both indices,
\[
 g_i-g_j=\E_R[F(R\cup\{i\})-F(R\cup\{j\})].
\]
The difference is the average benefit of replacing $j$ by $i$
without using extra slots. It can be estimated by changing the
frames and measuring reward, even without labels for key moments.

\lead{What individual scores leave out.}
Arrange the rows $(z_S-k\ind/m)^\top$ in a matrix $Z$. The diagonal
entries of $Z^\top Z/M$ equal $k/m-(k/m)^2$. The off-diagonal ones
equal $k(k-1)/(m(m-1))-(k/m)^2$. Thus
\[
 Z^\top Z=Mc(I-\ind\ind^\top/m),\qquad
 F(S)=\mu+z_S^\top g+r(S).
\]
Indeed $Z^\top F=Mcg=Z^\top Zg$. Also $Z^\top\ind=0$ and the mean
of $z_S^\top g$ is zero. Consequently $r$ is orthogonal to every
constant and every additive score on the mask set. This is the
least-squares decomposition of the reward into a mean, individual
effects and what only combinations can explain.

\topic{Interactions}{How much a ranking can lose}\label{sec:slice}
Let $\widehat S$ contain the $k$ largest entries of a centered
score vector $s$. Assume $\norm{s-g}\le\eps$ and write
$\rho^2=M^{-1}\sum_S r(S)^2$. The \emph{regret} is the reward
lost by choosing $\widehat S$ instead of the best mask. Another
mask can win only if interactions or score errors overcome its
disadvantage in the ranking.

Order the scores as $s_{(1)}\ge\cdots\ge s_{(m)}$. A competing mask
that makes $h$ exchanges must drop $h$ selected indices and add $h$
unselected ones. Even the most favorable exchange of this size loses
at least
\[
 b_h=\sum_{i=1}^h(s_{(k+1-i)}-s_{(k+i)})
\]
in predicted score. Put $\Delta=z_S-z_{\widehat S}$ and
$v=e_S-e_{\widehat S}$, where $e_S$ is a coordinate vector in the
space of reward tables. For $S\ne\widehat S$,
\[
 F(S)-F(\widehat S)
 =\underbrace{\ip{\Delta}{s}}_{\le-b_h}
 +\underbrace{\ip{\Delta}{g-s}}_{\le\sqrt{2h}\,\eps}+\ip v r.
\]
The first bound is the ordering argument. The second follows because
$\Delta$ has $2h$ entries of magnitude one. For the third we use the
orthogonality just proved. The projection onto the columns of $Z$ is
$P=ZZ^\top/(Mc)$, since $Z^\top Z$ acts as $Mc I$ on centered scores.
Consequently $\norm{Pv}^2=\norm{Z^\top v}^2/(Mc)=2h/(Mc)$.
The contrast $v$ has squared length two and mean zero. Thus
\[
 \ip v r=\ip{(I-P)v}r
 \le \sqrt{2-2h/(Mc)}\,\sqrt M\rho .
\]
Since we may also keep the original choice,
\begin{equation}\label{eq:mask}
 \max_S F(S)-F(\widehat S)\le
 \max_{1\le h\le\min(k,m-k)}
 \left[\sqrt{2h}\,\eps+\sqrt{2M-2h/c}\,\rho-b_h\right]_+ .
\end{equation}
If the right side is zero, the ranking is optimal. A positive
value need not be attained. In the example $M=6$, $c=1/3$,
$g=0$ and $\rho^2=2/9$. For $h=2$ the coefficient of $\rho$
vanishes. Exchanging both pairs preserves the reward, although
exchanging just one can change it from zero to one.

\lead{Combining several questions.}
Functions of $z_S$ on the set of fixed-size masks can be organized by
polynomial degree \cite{slice}. Let $P_j$ project onto polynomials of
degree at most $j$ orthogonal to those of degree at most $j-1$ on
this set. For $j=0$ use just constants. For question tables $F_i$
put
\[
 G_j(i,\ell)=\frac1M\ip{P_j F_i}{P_j F_\ell},\qquad
 \frac1M\Big\|P_j\sum_i w_i F_i\Big\|^2=w^\top G_jw .
\]
The equality follows by expanding the square. The diagonal of this
Gram matrix measures the separate energies. The off-diagonal entries
show whether the effects reinforce or cancel under a common choice.

In our example masks have size two, so the product of two distinct
indicators singles out one mask. Quadratics span the entire table.
Both rows have zero additive component. Their centered energies are
$1/3-(1/3)^2=2/9$ and their cross term is $0-(1/3)^2=-1/9$ because
their winners are disjoint. Thus
\[
 G_2=\frac19\begin{pmatrix}2&-1\\-1&2\end{pmatrix},
 \qquad w^\top G_2 w=1/18\quad\text{at }w=(1/2,1/2).
\]
If both rows describe question A, the diagonal entries stay
unchanged, the combined value rises to $2/9$ and the sharing
cost falls to zero. The off-diagonal entries distinguish the
two cases. A change in the model's parameters can change all of
these rewards even for the same frames.

\topic{Training and evidence}{Four sources of error in a learned answer}\label{sec:training}
For a finite answer alphabet and log loss in bits, let $\Theta$
specify the task. A learner compresses its training record $D$
(including randomness) into $U=f(D)$. Given video $V$, question
$Q$, state $U$ and fresh randomness, it selects evidence $Z$.
This includes every visible mask, time, label and preview. A mask
can itself reveal the answer. The reader sees $(U,Q,Z)$ and
reports probabilities $p_\pi$ under a joint training and selection
rule $\pi$. Budgets $K,B,C,T$ bound visual tokens, stored bits,
prediction work and training work. A token count alone gives no
bit bound on real vectors.

Assume that $Y$ is conditionally independent of $D$ given
$(\Theta,V,Q)$ and that the fresh selection randomness is independent
of the data. Our reference predictor sees $(\Theta,V,Q)$ and
reports the true conditional probabilities. Write $E_\pi$ for
the model's expected log loss
minus this reference. With $\operatorname{KL}_2(p\Vert q)$ denoting
the mean of $\log_2(p/q)$ under $p$, one has
\begin{equation}\label{eq:training}
 \begin{aligned}
 E_\pi={}& I_2(Y;\Theta\mid D,V,Q)
        + I_2(Y;V\mid D,Q,Z)\\
      &+ I_2(Y;D\mid U,Q,Z)
        +\E\,\operatorname{KL}_2(p_{Y\mid U,Q,Z}\Vert p_\pi).
 \end{aligned}
\end{equation}

\lead{Derivation.}
First replace the hidden task in the reference predictor by the full
training record. Its cost is the difference between $H_2(Y\mid D,V,Q)$
and $H_2(Y\mid\Theta,V,Q)$ by the first independence assumption.
Next replace the full video by the transcript. Knowing $D,V,Q$
already determines $U$ and the law used for selecting $Z$. With
these variables given, learning $Z$ tells us nothing more about $Y$.
Thus the second term is
\[
 H_2(Y\mid D,Q,Z)-H_2(Y\mid D,V,Q).
\]
Then replace $D$ by $U$. Because $U=f(D)$, the third term is
$H_2(Y\mid U,Q,Z)-H_2(Y\mid D,Q,Z)$. These differences telescope.
Finally add the extra loss of reporting $p_\pi$ in place of the true
conditional law. This is the expected KL term, possibly infinite
when an answer with positive probability is ruled out.

The four terms measure uncertainty about the task, missing video
evidence, discarded training information and error in the reported
probabilities. Each is nonnegative. Minimizing them separately
may require incompatible choices. For any two costs $D,F$
and a shared choice $a$, the inequality
$\inf_a(D(a)+F(a))\ge\inf_a D(a)+\inf_a F(a)$ can be strict.

\lead{An example with all four sources of error.}
Take four independent fair bits $\Theta,V_1,V_2,Q$.
The two video events are $V=(V_1,V_2)$. The training record consists
of two noisy copies $D_1,D_2$ of $\Theta$ with independent errors,
also independent of the four bits. They are correct with probabilities
$3/4$ and $4/5$, respectively. Keep only $U=D_1$.
When $Q=1$ select $V_1$ and when $Q=0$ select $V_2$. Send $Z=0$
if the selected bit equals $U$ and $Z=1$ otherwise. Knowing $U$
lets the reader recover exactly one of the two events.

Let the answer and the reader's prediction follow the two rules
\[
 \Pr(Y=1\mid \Theta,V,Q)=\frac{1+3\Theta+2V_1+V_2+Q}{10},
 \qquad p_\pi(1\mid U,Q,Z)=\frac{1+U+Z+Q}{5}.
\]
For example, $U=0,Q=1,Z=1$ reveals $V_1=1$. The remaining
probabilities of $\Theta=1$ and $V_2=1$ are $1/4$ and $1/2$.
The correct prediction is $.525$, while the reader reports $.6$.
The reader thus makes a correctable error even with its given evidence.

\begin{center}\small
\begin{tabularx}{\linewidth}{@{}Y r@{}}
\toprule
Where the extra log loss enters & Mean loss in bits\\
\midrule
Infer the task from noisy labels & $0.038325$\\
See only one video event & $0.020345$\\
Retain only the first training label & $0.015506$\\
Report a probability different from the posterior & $0.073225$\\
\midrule
Total excess over the reference & $0.147401$\\
\bottomrule
\end{tabularx}
\end{center}
These numbers come from summing over the $2^7$ possible values of
$(\Theta,V_1,V_2,Q,D_1,D_2,Y)$, with rounding after averaging.
Replacing the reader by the true posterior would save the last row
of costs. Recovering the second event would require a different
selection rule or more evidence.

\topic{A training example}{When an extra bit of memory helps}\label{sec:orientation}
A binary event has a different interpretation in each of $d$
blocks. An independent fair bit $\Theta_j$ fixes the interpretation
in block $j$. A training label reveals it at unit cost. At test
time the question identifies $j$. The answer equals a fresh fair
feature bit if $\Theta_j=0$ and its opposite otherwise. Without
the feature the answer remains a fair guess. With the feature
we need only infer $\Theta_j$. Knowing both gives zero loss.

Fix a public preview rule $I$ before reading labels. It uses the
question and context to decide whether to deliver the feature,
giving no other clue to its value. The question and context together
are independent of the orientations, fresh features and training
randomness. The fair features are independent of training and the
orientations. Let $\mu_j(I)$
be the probability of a question about block $j$ \emph{and} delivery
of its feature. The masses need not sum to one. Assume finitely many
rules, all feasible within $K,C$ including lookup, and a fixed
preparation cost $P$ before label queries. Only labels reveal the
$d$ orientation bits. For $T\ge P$ and integer $B$ put
$b=\min(d,B,\lfloor T-P\rfloor)$. With the masses sorted in descending
order for each rule, the best excess loss is
\begin{equation}\label{eq:orient}
 E^*=1-\max_I\sum_{j=1}^b\mu_{(j)}(I).
\end{equation}

To verify this, start with the loss of one bit for guessing. On a
covered block $j$ the best reduction is $I_2(\Theta_j;U)$. Uncovered
questions allow no reduction. Independence and subadditivity of
conditional entropy imply
\[
 \sum_j I_2(\Theta_j;U)\le I_2(\Theta;U)\le b.
\]
The last bound uses all three limits. There are $d$ signs, at most
$B$ bits of storage and at most $\lfloor T-P\rfloor$ binary responses.
Even adaptive query indices are determined by earlier responses
and independent randomness. Conditioning on that randomness makes
the transcript bound explicit. Each individual reduction is at most
one. The weighted total is largest if the $b$ heaviest covered blocks
each get a full bit. Querying and storing those bits attains this
value, which proves~\eqref{eq:orient}.\proofdone

For masses $(.5,.3,.2)$ and two label queries, increasing storage
from one to two bits lowers the optimum from $.5$ to $.2$ bits.
A third query with the same two bits cannot lower it further.

An exhaustive check groups sign patterns by message and uses
the conditional answer frequencies. The $3\cdot2^2=12$ two-query
trees have four leaves. With one or two bits their encoder counts
are $2^4$ and $4^4$. Knowing all three signs gives $4^8$ two-bit
encoders. These $12(2^4+4^4)+4^8=68{,}800$ choices reproduce the
losses above, including adaptive second queries.

%% file: distribution.tex
\partpage{Distribution constraints}{The cost of prescribing a distribution}\label{sec:law}
A joint embedding predictive architecture (JEPA) predicts a
representation of missing content from the visible part of an input.
LeJEPA \cite{jepa} encourages a Gaussian representation by testing
the average sine and cosine of each projected coordinate at 17
frequencies. Even population averages along every line can miss
a discrepancy that matters to a task.

A standard Gaussian vector in three dimensions
has a random radius $R$ and an independent uniform direction.
All sine averages vanish by symmetry. Given $R$, the cosine
average depends on the magnitude of the frequency alone.

The LeJEPA grid has eight positive frequencies,
their negatives and zero.
Match the eight cosine averages, total
probability and $\E R^2=3$. A positive integration formula
\cite[Corollary 2]{cubature} matches these ten numbers with a
distribution on at most ten radii. Uniform directions then give
identity covariance and matching averages along every line.

For instance, let $f$ be distance to the union of those spheres
capped at $1/2$. Its mean is zero there and $a>0$ under the Gaussian.
Before seeing the code, choose a rule with losses $(0,1)$, $(1,0)$
or $(f,f)$. With equal weights the private loss is zero in both
cases. Requiring an exact Gaussian instead of allowing either law
increases the cost of sharing from zero to $a$. This construction
tests what those statistics certify about a task.

This is the qualitative case of T5, Theorem 4. Its Corollary 5
uses specific radii to certify $1/8$. Here we need only $a>0$.
How do the optima change when we prescribe the law of $Z$?
Earlier work prescribes a distribution \cite{outputlaw,perception}
or limits information in a joint distribution \cite{ictransport}.
Here we recompute both the shared and separate optima.

\result{th:law}{Theorem}{How much a distribution constraint can raise the loss}
Let $\mathcal D_1\subseteq\mathcal D_0$ be nonempty compact sets of
distributions on a finite metric space. For a fixed input distribution
allow any randomized encoder whose output law belongs to the chosen
set. For each fixed reader, task $j$ has a cost
$c_j(u,z)$ with finite expectation, changing by at most the distance moved in $z$
(the 1-Lipschitz condition). Readers may be optimized over fixed sets. Use a maximum
or weighted mean. Write $\Delta$ for the restricted value minus the
original and set
\[
 t=\max_{\mu\in\mathcal D_0}\min_{\nu\in\mathcal D_1}W_1(\mu,\nu),
\]
where $W_1$ is the least expected distance over all couplings. Then
\[
 0\le\Delta E^*,\Delta I^*\le t,\qquad
 -\min(t,\Gamma_0)\le\Delta\Gamma\le t .
\]
Both signs of $\Delta\Gamma$ can attain magnitude $t$. If
$\mathcal D_1$ is convex, $t$ is the largest possible increase
in $E^*$ over these costs.

\lead{Proof.}
A coupling is a joint distribution with the two prescribed
marginals. Given the old code, sample a new one from an optimal
coupling, keeping the reader. Each task's loss rises by at most
$t$. This works for joint and separate choices. Restriction cannot
lower either optimum. Subtract and use $\Gamma_1\ge0$.

For sharpness use the duality argument of Li and Lin
\cite[Theorems 2.7 and 3.1]{lilin}. Fix a maximizing $\mu$.
Finite transport duality gives $W_1(\mu,\nu)=\max_f(\nu-\mu)f$
over 1-Lipschitz functions fixed at zero at one point. Indeed,
moving excess mass directly costs no more than using intermediate
points. The dual constraints are $f(y)-f(x)\le d(x,y)$.
Compact convex minimax interchanges $\min_\nu$ and $\max_f$.
Use the resulting $f$, shifted to be nonnegative, for every task.
The original value is at most $\mu f$ and the restricted value
is $\mu f+t$.

\lead{Two examples attaining the bounds.}
Use two equally weighted tasks or take their maximum loss.
Let $0<t\le1/2$ and give distinct symbols distance one.
\begin{itemize}
\item Four symbols have losses $(0,0),(1,1),(0,1),(1,0)$.
Start with all distributions. Then allow mixtures of the last
three point masses and the distribution placing $1-t,t$ on the
first two symbols. The private losses stay zero. The last
distribution costs $t$ for both tasks. Every allowed mixture
has average loss at least $t$, so the joint optimum rises by $t$.
\item Two symbols have losses $(0,1),(1,0)$. Restrict the
probability of the first from $[0,1]$ to $[t,1-t]$. The shared
optimum stays at $1/2$. Both private optima rise by $t$.
\end{itemize}
In the first case we need move at most a fraction $t$ of the
first symbol's mass to the second. Starting entirely at the first
symbol forces that much mass to move in both examples.\proofdone

\lead{Computing the optima.}
For finite inputs, fixed readers and distribution constraints
given by linear inequalities, optimize the joint probabilities of
input and code. The row sums are fixed and the column sums must
meet the constraints. Every loss is linear in these probabilities.
To minimize the worst loss, minimize a variable that bounds each
loss from above. Solve separately for each task to obtain $I^*$.
If there are finitely many readers, repeat for each one.

\topic{Noisy decisions}{Decisions based on noisy observations}\label{sec:lawsetup}
A small change in a code can cross a decision threshold. We now
use information to bound how much the decision can change.
When a reader is close to the information limit, certain
conditional means must be near values associated with its decision.

Let $U$ have distribution $P$ on a standard Borel space. Each of
$m$ tasks has finitely many decisions, with losses
$\ell_j(U,a_j)\in[0,1]$. They can depend on the same variables.
Use $\ell=m^{-1}\sum_j\ell_j$. A random label can be averaged
out given $U$ if it is then independent of the observations.
For a reader $h$ of $X$ write $r=\E\ell(U,h(X))$.

\lead{A test for the required information.}
Measure information in nats (natural logarithms). Choose $\eta>0$ and a bounded
function $\phi$ such that every decision vector $a$ satisfies
\[
  c_a=\int e^{\phi(u)-m\eta\ell(u,a)}\,dP(u)\le1,\qquad
  dQ_a=c_a^{-1}e^{\phi-m\eta\ell(\cdot,a)}\,dP .
\]
This test is standard in rate-distortion theory \cite{rddual}.
Set $A=\E\phi(U)/m$. The choice $\phi=0$ always works but may
give only a trivial bound.

\lead{Two conditions on the observations.}
Choose bounded quantities $F=(F_1,\ldots,F_m)$ measured on $U$.
For each decision vector $a$, the distribution $Q_a$ gives greater
weight to inputs that are cheap for that decision, relative to
the common factor $e^\phi$. Write $q_a=\E_{Q_a}F$. For some
$\kappa>0$ assume
\[
 \log\E_{Q_a} e^{v^\top(F-q_a)}\le\kappa\norm v^2/2
   \quad(v\in\R^m),\qquad
 |q_{a,j}-q_{a',j}|\ge g>0\quad(a_j\ne a'_j).
\]
The first inequality limits how much any combination of the
quantities can fluctuate. Coordinates in $[-1,1]$ give $\kappa=m$
by the scalar bounded-range inequality, or $\kappa=1$ if independent
under each $Q_a$. The second separates the means associated with
distinct decisions for task $j$.

Let $M_j(x)=\E[F_j(U)\mid X=x]$. In a common standard Borel
space let $X_t$, $0\le t\le1$, run from $X$ to another observation
$Y$, with both endpoint laws specified jointly with $U$.
Require all $X_t$ to have the same distribution. Choose versions
of $M_j$ for which $M_j(X_t)$ is absolutely continuous along
almost every path, with
\[
 \E\!\left[\left|\tfrac{d}{dt}M_j(X_t)\right|\mid X_t\right]\le v(t)
 \quad\text{a.e.},\qquad V=\int_0^1v(t)\,dt<\infty .
\]
The dependence on $U$ may change. Even $Y$ independent of $U$
is allowed. The reader sees only the relevant endpoint.

\result{th:motion}{Theorem}{Transferring a decision to another observation}
For $i_X=I(U;X)/m<\infty$, set $\delta=i_X-A+\eta r$. Then
\[
 \frac1m\sum_j\E|M_j(X)-q_{h(X),j}|^2\le2\kappa\delta .
\]
There exists a reader of $Y$ with mean loss at most $r+K\delta$, where
\[
 K=2\kappa\left(4/g^2+24V/g^3\right).
\]
In particular, if $i_X\le C_X$ and $I(U;Y)/m\le C_Y$, every original reader satisfies
\[
 r\ \ge\ \frac{A-C_X}{\eta}
       +\frac{(C_X-C_Y)_+}{\eta(1+\eta K)} .
\]

\lead{Proof.}
Let $D$ denote KL divergence in nats. Expanding it for the
conditional distribution of $U$ given $X$ and using $\log c_a\le0$
gives
\[
 \E D(P_{U\mid X}\Vert Q_{h(X)})=
 m\delta+\E\log c_{h(X)}\le m\delta .
\]
For each conditional distribution $H$, weight $Q_a$ by
$\exp(v^\top(F-q_a))$ and normalize. Nonnegativity of divergence
from this new distribution gives
$D(H\Vert Q_a)\ge v^\top(\E_H F-q_a)-\kappa\norm v^2/2$.
Taking $v=(\E_H F-q_a)/\kappa$ and averaging proves the first
bound \cite{transport}.

\lead{How to transfer the decisions.}
For task $j$ and possible answer $b$, collect its reference means
in $S_b=\{q_{a,j}:a_j=b\}$. Define
\[
 f_b(x)=\left(1-\left(\frac{2\,\mathrm{dist}(x,S_b)}g\right)^3\right)_+,
 \qquad D(x)=\mathrm{dist}\big(x,\textstyle\bigcup_b S_b\big).
\]
Since different sets are at least $g$ apart, at most one weight
is positive. Evaluate these weights at $M_j(Y)$ to obtain answer
probabilities. Assign any remaining probability to a fixed answer.
Set $B=h_j(X)$ and $e_j=\E|M_j(X)-q_{h(X),j}|^2$. At the start,
\[
 \E[1-f_B(M_j(X))]\le 4 e_j/g^2
\]
since $\min(1,z^3)\le z^2$ for $z\ge0$. Along the path the absolute derivative of the selected weight is bounded almost everywhere by
\[
 (24/g^3)\,D(M_j(X_t))^2\,\left|\tfrac{d}{dt} M_j(X_t)\right|.
\]
A positive weight uses the nearest set. Its distance changes by
at most the change in the argument. On its zero set an absolutely
continuous function has derivative zero almost everywhere. This
bound holds for all answers, so we can remove the random initial
answer from the bound before conditioning.

All $X_t$ have the same distribution. Hence
$\E D(M_j(X_t))^2\le e_j$. Integrating bounds the probability
of changing the original answer by $(4/g^2+24V/g^3)e_j$.
Each change costs at most one. Average and use the first bound.
Choosing the answer of least conditional loss at $Y$ removes
randomization. The entropy test applied at $Y$ gives
$C_Y\ge A-\eta(r+K\delta)$. Combining with $\delta\ge0$
and $i_X\le C_X$ gives the claim.\proofdone

\lead{Testing a budget.}
Suppose every encoder within a budget $c$ satisfies the two
information bounds and the same bound on $K$. If the resulting
lower bound on $r$ exceeds $p$, no such encoder can achieve loss
at most $p$ on every task. If $Y$ is independent of $U$, its best
mean loss $r_\perp$ gives the stronger test
\[
 i_X\ \ge\ A-\eta r+(r_\perp-r)_+/K .
\]
For independent standard Gaussian vectors $X,N$ one can take
$X_t=X\cos(t\theta)+N\sin(t\theta)$ \cite{rotation}. Its velocity
is independent of position and has covariance $\theta^2 I$. If
$M_j$ is smooth with gradient norm at most $L$, then
$V=|\theta|L\sqrt{2/\pi}$ works.

The distribution along the path matters. If observations occupy
two disconnected regions, a decision can be constant within
each region and change between them. A derivative measured only
where observations occur would miss that change.

\topic{Subtracting private optima}{Separating the cost of sharing from the total increase}\label{sec:private}
A restriction can raise $E^*$ and $I^*$ together. To bound
$\Delta\Gamma$ from below, we must control how far the private
baseline can move. We do this when the cost is the information
required to meet a target accuracy.

Let $U=(U_1,\ldots,U_m)$ take values in finite sets. Allow all
randomized encoders into a standard Borel space with output laws
in $\mathcal D_1\subseteq\mathcal D_0$. A fixed channel turns $Z$
into an observation. Task $j$ succeeds if a reader meets its
expected loss threshold for $U_j$. The readers have no common
budget. Assign each success loss $I(U;Z)/m$ and each failure a
constant greater than $H(U)/m$. Use the maximum and assume
all tasks can succeed together in the restricted class.

\result{th:private}{Proposition}{Dependence and unequal private costs}
In the restricted class, let $c_j$ be the infimum of $I(U;Z)$ for success on task $j$ alone. Put
\[
 b=\max_j c_j-\frac1m\sum_j c_j,\qquad
 T=\sum_j H(U_j)-H(U).
\]
Writing $E_i^*,I_i^*$ for the two optima in class $i$, one has
\[
 E_1^*-m I_1^*\ge -b-T/m,\qquad
 \Delta\Gamma\ge
 (1-1/m)\Delta E^*-\frac{E_0^*-m I_0^*+b+T/m}{m}.
\]
In particular, if the tasks are independent, the restricted private costs coincide and $E_0^*=m I_0^*$, then
\[
 (1-1/m)\Delta E^*\le\Delta\Gamma\le\Delta E^*.
\]

\lead{Proof.}
Take a representation that meets every task's threshold.
For task $j$, draw a new representation using just $U_j$ and
the original conditional distribution of $Z$ given $U_j$. This
preserves both the distribution of $Z$ and its joint distribution
with $U_j$, so task $j$ still succeeds. The new information cost
before division by $m$ is $I(U_j;Z)$, hence at least $c_j$.
Conditional subadditivity of entropy now gives \cite{corex}
\[
 I(U;Z)\ge\sum_j I(U_j;Z)-T\ge\sum_j c_j-T .
\]
Divide by $m$, take the infimum and use $m I_1^*=\max_j c_j$. Subtraction gives the lower bound. The upper bound follows from $\Delta I^*\ge0$.\proofdone

\lead{Both corrections can be necessary.}
For lossless recovery with an identity reader, $m$ copies of
one fair bit give $b=0$ and equality in the first bound with
$T=(m-1)\log2$. Independent sources of unequal entropy give
equality with $T=0$ and $b>0$ if the full tuple can be stored.
The proof uses fresh randomness when drawing $Z$ from $U_j$.
A deterministic encoder need not permit that step.

\topic{A noisy circle}{A uniform distribution on a noisy circle}\label{sec:circle}
Two points on opposite sides of a circle are easy to distinguish
under small noise. Requiring a uniform distribution forces an
encoder to use points near the boundary between the two answers.
We quantify the extra information this costs.

Take $m$ independent fair signs $U_j$. A randomized encoder
produces $Z$ on $m$ circles of circumference one. The reader sees
$X=Z+N$ modulo one with independent noises of density
\[
 h_a(x)=a^{-1}\cos^2(\pi x/(2a))\,\ind_{\{|x|\le a\}},
 \qquad 0<a<1/4 ,
\]
on $[-1/2,1/2)$. Task $j$ must recover sign $j$ from $X$ with
error probability at most $p\in(0,1/2)$. Each successful task
costs $I(U;Z)/m$ and each failure costs one. Use the maximum.
Any measurable readers can be used together. Initially any code
distribution is allowed. We then require independent uniform
coordinates. The reader has no shared random key.

Put $C(x)=\log2+x\log x+(1-x)\log(1-x)$, $g=2(1-2p)$,
\[
 K_a=2\left(\frac4{g^2}+\frac{24\pi}{\sqrt{12}\,a g^3}\right),\quad
 e=a(1-4/\pi^2),\qquad q=\frac{p-e}{1-2e}.
\]
Assume $e<p$, and put $l=(1/2-p)/K_a$, $u=C(q)-C(p)$.

\result{th:circle}{Theorem}{Linear growth of both costs at small noise}
The unrestricted values are $E_0^*=C(p)$ and $I_0^*=C(p)/m$. Under the uniform law,
\[
 l\le\Delta E^*\le u,\qquad
 0\le\Delta I^*\le u/m,\qquad
 (1-1/m)\Delta E^*\le\Delta\Gamma\le\Delta E^* .
\]
Thus $\Delta E^*=\Theta_p(a)$ uniformly in $m$ for small $a$. Also $\Delta\Gamma=\Theta_p(a)$ uniformly for $m\ge2$ and small $a$.

\lead{Proof.}
Use the fraction of incorrect signs as the loss in the information
test. Set $\eta=\log((1-p)/p)$ and $\phi=m\log(2(1-p))$.
For an answer vector $b$, the distribution $Q_b$ flips its signs
independently with probability $p$. Thus $c_b=1$ for every $b$
and $A-\eta p=C(p)$. The test gives $I(U;X)\ge mC(p)$ when all
tasks succeed. Observing a noisy version cannot add information,
so $I(U;Z)\ge mC(p)$. Applied to one sign this gives
$I(U;Z)\ge C(p)$ for the private task.

To attain these bounds, flip each required sign independently
with probability $p$. Encode its two values at opposite points
of its circle. Noise of size less than $1/4$ cannot confuse these
points. Unused coordinates may be constant. The information cost
per task is at most $\log 2<1$, so any successful solution is
preferable to paying the loss for failure.

\lead{Why the uniform law forces an extra cost.}
Use $F_j=U_j$ in Theorem~\ref{th:motion}. Under $Q_a$ the signs
are independent, so $\kappa=1$ and the separation is $g$.
Since $Z$ is uniform and independent of the noise, their sum $X$
on the torus is uniform even conditional on the noise. Thus the
noise law given $X$ is unchanged. The conditional mean
$M_j$ averages $\E[U_j\mid Z=z]$ against the product noise
density. Its gradient has norm at most $\pi/a$, independently
of dimension. Indeed the logarithmic derivative $h_a'/h_a$ has
mean zero and second moment
\[
 \int_{-a}^a\frac{h_a'(x)^2}{h_a(x)}\,dx=\pi^2/a^2 .
\]
Both the density and its derivative vanish at the endpoints.
Differentiating in any unit direction gives an average against
a weighted sum of independent logarithmic derivatives. Its
second moment is $\pi^2/a^2$, so Cauchy--Schwarz gives the bound.

Take $D$ uniform on $[-1/2,1/2)^m$, independent of all data.
The path $X_t=X+tD$ modulo one stays uniform. At every time $D$
is independent of $X_t$. Since each coordinate of $D$ has variance
$1/12$, the conditional expected absolute derivative of
$M_j(X_t)$ is at most $\norm{\nabla M_j(X_t)}/\sqrt{12}$.
The endpoint is independent of $U$, giving $r_\perp=1/2$.
The test in Section~\ref{sec:lawsetup} and $I(U;Z)\ge I(U;X)$ now give the lower
bound $C(p)+l$ for every encoder that serves all tasks.

\lead{An encoder with the prescribed law.}
Flip each sign independently with probability $q$, then sample
uniformly from the semicircle corresponding to the new sign.
The coordinates are independent and uniform. A displacement
$x$ crosses the boundary of the semicircle with probability
$2|x|$. Averaging gives $2\E|N_j|=e$. The overall probability
of error is $q+(1-2q)e=p$.

Before the noise is added, the reader can recover the flipped
sign. Its position within the semicircle conveys no further
information. Thus the cost is $C(q)$ nats per sign. For one task
encode only its sign and fill the remaining coordinates with
independent uniform draws. This proves both upper bounds.

All private costs agree by symmetry. Since $E_0^*=m I_0^*$,
Proposition~\ref{th:private} gives the sharing bounds.
Finally $l/a$ tends to a positive constant and $u/a$ tends to
$(1-2p)(1-4/\pi^2)\log((1-p)/p)>0$. For $m\ge2$ use
$1-1/m\ge1/2$.\proofdone

\lead{Magnitude of the effect.}
For $p=0.1$ and $a=0.05$, the bounds on $\Delta E^*$ are about
$0.001855$ and $0.059435$ nats per sign. With just one task the
sharing cost is zero. With two tasks at least half the common
increase is due to sharing. The result assumes a randomized
encoder and a required accuracy. A penalty that merely encourages
uniformity would define a different optimization problem.

%% file: matching.tex
\topic{When centers merge}{The same prediction rule at two noise levels}\label{sec:merged}
Two decisions may have nearly the same conditional loss. A
change of decision can then be harmless. The factor $g^{-3}$ in
Theorem~\ref{th:motion} grows large when the reference means
are close, and the theorem requires $g>0$. For Gaussian noise
we can follow the losses directly, even when the means coincide.

Keep the tasks, reference distributions $Q_a$, reader $h$ and
information difference $\delta$ of Theorem~\ref{th:motion}.
We drop its assumptions about $F$, separation and paths.
Let $B$ bound the number of possible answers per task. Let the
representation $Z\in\R^d$ have finite first moment. For standard
Gaussian vectors $G,N$ independent of each other, the data and
the representation, set
\[
 X=\frac{Z+\sigma G}{\sqrt{1+\sigma^2}},\quad
 Y=X\cos\theta+N\sin\theta,\quad
 \cos\theta=\sqrt{\frac{1+\sigma^2}{1+\lambda^2\sigma^2}},
\]
where $\sigma>0$, $\lambda>1$ and $0<\theta<\pi/2$. Thus $Y$
is a noisier version of $X$. After normalization the two noise
levels correspond to $\sigma$ and $\lambda\sigma$. Let
$\gamma_d=\mathcal N(0,I_d)$ and set
\[
 S_{jb}=\{\E_{Q_a}\ell_j(U,b):a\text{ any word}\},\quad
 n=\max_{j,b}|S_{jb}|,\quad
 e=\min\left(1,\frac{W_1(\mathcal L(Z),\gamma_d)}{\sigma\sqrt{2\pi}}\right).
\]
Here $\mathcal L(Z)$ denotes the distribution of $Z$. The
quantity $e$ measures the effect of its departure from a Gaussian
at noise scale $\sigma$. For every $Q_a$ use $\kappa=m/4$ in
the exponential bound of Section~\ref{sec:lawsetup} applied to
$(\ell_j(U,b_j))_j$ for every choice of answers. The scalar
product with $v$ ranges over an interval of length at most
$\sqrt m\norm v$, which gives this bound. A smaller valid value
can be used, in particular $1/4$ under independence for every $Q_a$.

\result{th:merged}{Theorem}{The extra loss from adding Gaussian noise}
With $V=\theta/(\pi\sigma)\le\sqrt{\lambda^2-1}/\pi$,
\[
 \E\ell(U,h(Y))\le r+2e+
 \big[12 B n^2 V(2\kappa\delta+4e)\big]^{1/3}.
\]
The tasks may depend on one another. The bound weakens when a
single task has many distinct reference losses.

\lead{Proof.}
Given $Z$, draw $\bar Z\sim\gamma_d$ from an optimal coupling.
Given the two codes, couple $X,\bar X$ independently of $U$
so they agree with the largest possible probability. Two normal
densities with the same covariance cross on a bisecting hyperplane.
The probability of disagreement is their total variation distance
$2\Phi(\norm{Z-\bar Z}/(2\sigma))-1$, where $\Phi$ is the standard
normal distribution function. Bounding its density by $1/\sqrt{2\pi}$
and averaging gives $\Pr(X\ne\bar X)\le e$. Use the same independent
$N$ for $Y,\bar Y$.

\lead{Tracking conditional losses.}
For an answer $b$, let $M_{jb}(x)=\E[\ell_j(U,b)\mid X=x]$
and $q_{jb}(x)=\E_{Q_{h(x)}}\ell_j(U,b)$. At each $x$, choose for
each task an answer maximizing their absolute difference. Apply
the divergence calculation of Theorem~\ref{th:motion} at this
$x$ to the vector of costs for the chosen answers. It gives
\[
 m^{-1}\sum_j\E\max_b |M_{jb}(X)-q_{jb}(X)|^2\le 2\kappa\delta .
\]
To transfer this bound to $\bar X$, first express the expectation
for task $j$ as the supremum, over measurable $b(X)$ and
$|f(X)|\le1$, of the expectation of
\[
  2f(X)(\ell_j(U,b(X))-q_{j,b(X)}(X))-f(X)^2 .
\]
Condition on $X$ and maximize the scalar quadratic in $f$. Its
maximizer is the conditional difference in costs. Since the
displayed expression always lies in $[-3,1]$, replacing $X$ by
$\bar X$ increases the bound by at most $4e$. Write $\bar M$ for
the resulting conditional means, keeping $q$ fixed.

To track changes in $\bar M$ when reference values coincide,
take $S=S_{jb}$ and define $H(x)=\int_0^x\mathrm{dist}(z,S)^2\,dz$.
Divide any interval of length $l$ according to its nearest point
in $S$. There are at most $n$ pieces. On a piece of length $a$
the integral is smallest if that point is the midpoint, giving
$a^3/12$. Summing and applying convexity gives
\[
 |x-y|^3\le 12n^2 |H(x)-H(y)|.
\]
Given $\bar X=x$, the distribution of $\bar Z$ is that of
$(x+\sigma G)/\sqrt{1+\sigma^2}$. Thus $\bar M_{jb}$ averages
the conditional loss given $\bar Z$ over this Gaussian. Differentiating
its density in a unit direction $v$ multiplies the integrand by
$v^\top G/\sigma$. The loss is in $[0,1]$, so the gradient norm
is at most $\E(G_1)_+/\sigma=1/(\sigma\sqrt{2\pi})$.

Along $\bar X\cos t+N\sin t$, the velocity is standard normal
and independent of position \cite{rotation}. Integrate the
derivative of $H\circ\bar M_{jb}$ from zero to $\theta$.
The position has the same law at every time. Since
$\E|G_1|=\sqrt{2/\pi}$, the expected absolute change in $H$
is at most $V\E\mathrm{dist}(\bar M_{jb}(\bar X),S)^2$.

Given $\bar X$, the added noise makes $\bar Y$ independent of
$U$. The two observations have the same distribution. Substituting
$\bar Y$ for $\bar X$ in the original loss therefore shows that
the increase for task $j$ in this Gaussian comparison is
\[
 \E[\bar M_{jb}(\bar X)-\bar M_{jb}(\bar Y)]\quad\text{with } b=h_j(\bar Y).
\]
The cube of the absolute difference is bounded by the sum of
the cubed differences over the $B$ possible answers. Average over
tasks and use Jensen's inequality, the interval bound and the
estimate for $\bar M$. Returning from $\bar X,\bar Y$ to $X,Y$
adds at most $2e$ because the losses lie in $[0,1]$.\proofdone

\lead{Computing a lower bound.}
Suppose we know upper bounds $C_X,C_Y$ on the information per task
in the two observations. For a candidate loss $r\in[0,1]$, write
$s=C_X-A+\eta r$. We need $s\ge0$ and
\[
 A-\eta\left(r+2e+[12Bn^2 V(2\kappa s+4e)]^{1/3}\right)\le C_Y .
\]
The entropy test also holds for $h(Y)$ and $\delta\le s$.
With common upper bounds on $e,n,\kappa$, the test becomes easier
as $r$ increases. Its smallest feasible value bounds the optimum
from below. If $e=0$ and $C_X>C_Y$, the candidate $s=0$ fails.
Any explicit encoder and reader give an upper bound. Apply the
same argument to each task alone. Given intervals $[L_E,U_E]$ and
$[L_I,U_I]$ for $E^*$ and $I^*$ we obtain
$\max(0,L_E-U_I)\le\Gamma\le U_E-L_I$.
The interval can be wide. A loss independent of the input may
ignore the representation entirely.

\topic{Approximate Gaussian matching}{From a distribution test to a bound on loss}\label{sec:match}
The spheres in Section~\ref{sec:law} passed every test on a fixed frequency grid.
Suppose instead that we average over a continuous range of
frequencies. For a probability distribution $\mu$ let
$\widehat\mu(\xi)=\int e^{i\xi^\top z}\,d\mu(z)$. Its real and
imaginary parts are the cosine and sine averages in our example.
We measure the discrepancy at the population level by
\[
 D(\mu)^2=\E|\widehat\mu(T\Theta)-e^{-T^2/2}|^2
\]
with a standard normal frequency $T$ independent of a uniform
unit direction $\Theta$. This integrates the projected tests in
LeJEPA \cite{jepa} over all frequencies and directions. It is a
kernel discrepancy of the type studied by Vayer and Gribonval
\cite{vayer}. The logarithmic dependence below is related to
Gaussian deconvolution \cite{dedecker}.

\result{th:modulus}{Theorem}{The cost of an exact Gaussian distribution}
Allow any randomized encoder whose output has mean zero, identity
covariance and $D(\mu)\le\epsilon$. Now require its distribution
to be exactly $\gamma_d$. For the 1-Lipschitz costs in
Theorem~\ref{th:law} on $\R^d$, assume integrability at zero.
Let $t=\sup_\mu W_1(\mu,\gamma_d)$ over the initially allowed
distributions. At each fixed $d$, as $\epsilon\downarrow0$,
\[
 t=\Theta_d((\log(1/\epsilon))^{-1/2}),\quad
 0\le\Delta E^*,\Delta I^*\le t,\quad
 -\min(t,\Gamma_0)\le\Delta\Gamma\le t .
\]
The order for $\Delta E^*$ and both signs of $\Delta\Gamma$
are sharp in the worst case. Two tasks with bounded losses suffice,
using equal weights or the maximum.

The rate is slow. For example, halving the scale
$1/\sqrt{\log(1/\epsilon)}$ requires replacing $\epsilon$ by
$\epsilon^4$. This describes the worst possible task in a fixed
dimension. A particular task can have zero additional loss.

\lead{Proof.}
As in Theorem~\ref{th:law}, we can replace the old code by a
sample from a coupling while leaving the prediction rule unchanged.
It remains to control the distance $t$ between distributions.
We first smooth them to suppress frequencies that the test rarely
samples. Let $v_d$ be the volume of the unit ball and $a_d$ the
area of the unit sphere. We claim that for $R\ge1$,
\[
 t\le \frac{2\pi d+2d+2\pi^2d^2/R^2}{R}
 +\left(\frac{v_d a_d\sqrt{\pi/2}}{(2\pi)^d}\right)^{1/2}
 R^{d+1/2}e^{R^2/4}\epsilon .
\]
For the smoothing, take $f(\xi)=\prod_j\cos(\pi\sqrt d\,\xi_j)$
on the cube $|\xi_j|\le1/(2\sqrt d)$, zero outside. Normalize the
squared modulus of its inverse Fourier transform to a density
$K$. Its Fourier transform is the normalized overlap of $f$ with
a translate of $f$. The cube has diameter one, so this overlap
vanishes for displacements longer than one. Symmetry centers $K$.
By Plancherel its second moment is
$\int\norm{\nabla f}^2/\int |f|^2=\pi^2d^2$.
No boundary term occurs since $f$ vanishes on every face.

Add independent noise with density $R^dK(R\,\cdot)$ to each
distribution. The total expected distance moved is at most
$2\pi d/R$ by the second moment bound. Let $p$ be the difference
between the smoothed densities. By Plancherel and polar coordinates,
\[
 \int |p|^2\le (2\pi)^{-d}
 \int_{\norm\xi\le R}|\widehat\mu(\xi)-\widehat\gamma_d(\xi)|^2\,d\xi
 \le \frac{a_d\sqrt{\pi/2}}{(2\pi)^d} R^{d-1}e^{R^2/2}\epsilon^2.
\]
The radial density in $D^2$ is $\sqrt{2/\pi}e^{-r^2/2}$.
Match the common part of the two smoothed densities at identical
points. Transport the remainder through zero. Within radius $R$,
Cauchy--Schwarz bounds $\int\norm x|p(x)|\,dx$ by
$R\sqrt{v_dR^d}\norm p_2$. Outside, the sum of the second moments
divided by $R$ suffices. This proves the claimed inequality.
With $R=\sqrt{\log(1/\epsilon)}$, its exponential factor times
$\epsilon$ is $\epsilon^{3/4}$, so the first term determines
the order at fixed dimension.

\lead{Why the logarithm is necessary.}
We construct two distributions with small discrepancies. Their
densities oscillate rapidly along the first axis. A second cosine
corrects the variance without removing those oscillations.
For large $L$ put $m_u=e^{-u^2/2}$, $b=L^2m_L/m_1$ and define
\[
 d\mu_\pm(z)=\left[1\pm\tfrac14\{\cos(Lz_1)-m_L
                   -b(\cos z_1-m_1)\}\right]d\gamma_d(z).
\]
Both densities are positive for large $L$. Each integrates to
one because the cosine terms have been centered. Symmetry gives
mean zero. The identity $\E[(G_1^2-1)\cos(uG_1)]=-u^2m_u$ and
the choice of $b$ give variance one. The other coordinates
remain independent standard normals.

\lead{Testing the oscillation.}
In the Fourier transform, multiplication by $\cos(Lz_1)$ gives
two shifted Gaussians. At $T\Theta$ the square of each is bounded
by $\exp(-(|T|-L)^2)$. Completing the square and integrating against
the normal density gives at most $2e^{-L^2/3}/\sqrt3$. The other
terms contribute $O((1+L^2)m_L)$ in root mean square.
Thus $L=\sqrt{12\log(1/\epsilon)}$ makes both discrepancies at
most $\epsilon$ for sufficiently small $\epsilon$.
Yet the 1-Lipschitz function
\[
 f_L(z)=(\cos(Lz_1)-m_L)/L
\]
has Gaussian mean zero and $\int f_L\,d\mu_\pm=\pm(1/8+o(1))/L$, since the cosine variance tends to $1/2$ and $b\to0$. In any coupling the expected distance is at least the absolute difference of these expectations.

For a positive change in the gap, allow three shared rules with
loss pairs $(0,1)$, $(1,0)$ and $(1/2-f_L,1/2-f_L)$. As in
Section~\ref{sec:law}, the rule is chosen before observing the
code. Both private optima are zero. Exact matching gives common
loss $1/2$, while $\mu_+$ saves order $1/L$.

For a negative change allow only $(1/2-f_L,1/2+f_L)$. The
common optimum stays at $1/2$. Each task alone can save order
$1/L$ by choosing the appropriate sign of the perturbation.
Requiring a Gaussian removes this advantage and reduces $\Gamma$.
These examples allow the tasks to vary with $\epsilon$.\proofdone

\lead{The observation scale.}
At fixed $d$, the worst total variation distance after adding
Gaussian noise of scale $\sigma$ tends to zero exactly when
$\sigma\sqrt{\log(1/\epsilon)}\to\infty$. Sufficiency follows
from the coupling in Section~\ref{sec:merged}. For necessity,
test the smoothed distributions with $\cos(Lz_1)$. Their
expectation differences from the smoothed Gaussian have magnitude
$(1/8+o(1))e^{-\sigma^2L^2/2}$, at most twice total variation.
A particular prediction task may be insensitive to this difference.

\lead{Dependence on dimension.}
The proof above fixes $d$. The companion study \emph{Tensor
Geometry of Distributional Realizability} (Theorems 1--4 and
Corollary 5) considers variable dimension. For losses in $[0,s]$
it identifies the worst increase in $E^*$ with the largest
transport distance using cost $\min(s,\norm{x-y})$. For the maximum or arithmetic mean over arbitrary finite menus,
the supremum of each signed change in $\Gamma$ equals that same
radius. The two signs can require different menus. Under the full test of Theorem~\ref{th:modulus} the
three changes there have order
\[
 \min\{s,d/\sqrt{d+\log(1/\epsilon)}\},
\]
with absolute comparison constants. That study also treats finite
samples and shows a gap of at least $1/8$ for the fixed grid with
all directions tested. The proofs here are independent of those
results.

\topic{Variance and task loss}{Preserving variance can still cost a task}\label{sec:variancecost}
Suppose the full population discrepancy satisfies $D\le d^{-7/2}$.
Even without whitening, every square-integrable code then has
\[
 \lambda_{\min}(\operatorname{Cov} Z)\ge 1-O(1/d).
\]
Yet even among white codes passing this test, imposing the exact
Gaussian law can change $E^*$ or either sign of $\Gamma$ by a
constant. The following argument needs only one fixed scalar task.

\lead{Testing a direction.}
Let $X=Z-Z'$ for an independent copy $Z'$ and let $g$ be
standard Gaussian in $\R^d$. For a unit vector $u$ put
$H=(u^\top g)^2-1$. Differentiating the Gaussian transform gives
\[
 -\E_g H |\widehat\mu(g/d)|^2
 =d^{-2}\E_X (u^\top X)^2 e^{-\norm X^2/(2d^2)}
 \le 2d^{-2}\operatorname{Var}(u^\top Z).
\]
For a Gaussian code the left side is
$2d^{-2}(1+2/d^2)^{-d/2-1}$. Replacing the code changes it by
at most $C\sqrt d\,D$. Indeed, the density of $\norm g/d$
relative to $|T|$ at $r$ is
$\sqrt{\pi/2}\,d(1-d^{-2})^{-(d-1)/2}
 f_{\chi_d}(\sqrt{d^2-1}\,r)$ for $d\ge2$.
The chi density is uniformly bounded by evaluating at
$\sqrt{d-1}$ and using Stirling's formula. Now apply
Cauchy--Schwarz, $\E H^2=2$ and
$||a|^2-|b|^2|\le2|a-b|$ on the unit disk.
Thus the deficit is at most $O(d^{-1}+d^{5/2}D)$, enough here.

\lead{Testing a task.}
Keep coordinates $2,\ldots,d$ independent standard normals.
Independently give $Z_1$ a fair sign and let $Z_1^2$ take values
$3\pm\sqrt6$ with probabilities making its mean one.
The identity $Z_1^4=6Z_1^2-3$ gives the Gaussian moments through
degree seven. Taylor's formula therefore bounds the transform
difference by $C|T\Theta_1|^8$. Since
$\E\Theta_1^{16}=15!!/[d(d+2)\cdots(d+14)]$, we have
$D=O(d^{-4})$, within tolerance for large $d$.

For the four possible first coordinates $S$, set
$f(z)=\min(1,\operatorname{dist}(z_1,S))$.
Its relaxed minimum is zero and its Gaussian mean is a fixed
$c>0$. This gives $\Delta E^*=c$. Add the modes $(0,1),(1,0)$
to $(f/2,f/2)$ to get $\Delta\Gamma=c/2$.
Using only $(f,1),(1,f)$ gives $\Delta\Gamma=-c/2$ for the
mean and $-c$ for the maximum. These are statements about
the cost of a marginal constraint. They do not predict accuracy
for a particular trained classifier.

We have varied one restriction at a time. We now ask how well
measurements of this kind predict the effect of several
restrictions imposed together.

%% file: unified.tex
\partpage{Error and resource limits}{Choosing which resource to increase}\label{sec:unified}
A video system could store more frames or train a better predictor.
How should it choose? Results 23--25 share the arguments of T6,
results 1, 7 and 9. We give the proofs for two options here.
T6 treats many options whose worst cases must coexist.
\topic{Attribution}{Accounting for the error once}
Let $N$ list the resource limits. For $S\subseteq N$ write
$E(S),I(S),\Gamma(S)$ for~\eqref{eq:price} with just the limits
in $S$ imposed. Assume all feasible sets $\A_S$ are nonempty,
the optima are finite and adding a limit can only remove actions.
For a function $f$ of these sets, randomly order the limits
uniformly. If $S$ precedes $i$ in that order, define
\[
 \phi_i(f)=\E[f(S\cup\{i\})-f(S)] .
\]
This average over orders is the Shapley value~\cite{setgame,owen}.
Every term allows a fresh fit.

\result{th:account}{Proposition}{Separating the cost of sharing}
For any trained action $\hat a\in\A_N$,
\[
 \rho(R(\hat a))=I(\varnothing)+\sum_{i\in N}\phi_i(I)
       +\Gamma(N)+[\rho(R(\hat a))-E(N)] .
\]
Each term after the baseline is nonnegative.

\lead{Proof.}
Every private optimum is nondecreasing as restrictions accumulate.
The aggregator preserves this ordering. In each order the increments
sum to $I(N)-I(\varnothing)$. Average and use
$E(N)=I(N)+\Gamma(N)$. The last difference is nonnegative
by feasibility.\proofdone

One could instead divide the increase in $E$ among the limits.
That calculation already includes the change in sharing cost.
Neither calculation tells us the value of relaxing a limit
\emph{with all the other limits still in force}.

\topic{A linear experiment}{What do the measurements reveal?}
For a model with fixed features, arrange the target coefficients
in a matrix $Y$ with squared Frobenius norm $M>0$. Absorb task
weights into the rows. Suppose that, apart from a fixed baseline,
the prediction loss is $\norm{Y-Z}_F^2$. Limit $i$ requires
$U_i^\top Z=0$, where the columns of $U_i$ are orthonormal.
For instance, requiring two coefficients to agree removes their
difference. A budget option retains a set $S$ of these limits.

Let $P_i=U_iU_i^\top$, $L_S=\sum_{i\in S}P_i$, and let $P_S$
project onto the span of the columns in the retained blocks.
This span is the range of $L_S$, since
$x^\top L_Sx=\sum_i\norm{U_i^\top x}^2$ with $i\in S$.
The best feasible prediction is $(I-P_S)Y$. Its excess loss is
\[
 F(S)=\norm{P_S Y}_F^2 .
\]
If all the target coefficients were available, we could compute
each loss directly. Suppose instead we know the equations, $M$,
and only the following measurements through order $h\ge1$,
\[
 \ip{Y}{P_{i_1}P_{i_2}\cdots P_{i_m}Y}_F,\qquad 1\le m\le h .
\]
The indices may repeat and may come from different options.
Expanding powers gives every moment $\ip{Y}{L_S^mY}_F$ up
to that order. The fitted loss requires a further operation.
In an eigenbasis of $L_S$ it counts all the energy at positive
eigenvalues and ignores the energy at zero.

\lead{When refits give these numbers.}
For two unit normals $u,v$ with $g=u^\top v$ and $|g|<1$,
write $a=u^\top Y$, $b=v^\top Y$. Inverting the two by two
Gram matrix gives the loss
\[
 \frac{\norm a^2+\norm b^2-2g\ip ab}{1-g^2}.
\]
Single and pair losses therefore determine the second-order
measurement $g\ip ab$. Parallel normals give the singleton
loss directly. This argument is for one equation per limit.

\topic{The loss interval}{How much loss can be hidden?}
Assume that every positive eigenvalue of $L_S$ lies between
$1-c$ and $1+c$, with $0<c<1$. If one has a different positive
interval, rescale $L_S$ by the reciprocal of its midpoint.
The angles between the forbidden directions determine this
spectrum. We approximate the operation of discarding the zero
eigenvalues by a polynomial, as in spectral approximation
and moment matching~\cite{spectraldecay,wuyang}.

\result{th:cheb}{Theorem}{An interval from short measurements}
Let $T_h(\cos t)=\cos(ht)$ be the Chebyshev polynomial, and put
\[
 C=T_h(1/c),\quad p(x)=1-\frac{T_h((1-x)/c)}{C},\quad
 Q(S)=\ip{Y}{p(L_S)Y}_F .
\]
Then $C>1$, $Q(S)$ is known, and
\[
 \boxed{\ \frac{Q(S)}{1+1/C}\le F(S)
 \le \min\{M,Q(S)/(1-1/C)\}.\ }
\]
The largest possible width is $D_h=2M/(C+1)$. Even supplying
the losses of every refit with at most $h$ limits cannot improve
this uniform bound.

\lead{Proof.}
The cosine recurrence gives $T_h(\cosh t)=\cosh(ht)$, proving
$C>1$. The polynomial has degree $h$ and $p(0)=0$. At positive
eigenvalues the argument of $T_h$ is in $[-1,1]$. Thus $Q(S)$
counts the same energy as $F(S)$ with weights between $1-1/C$
and $1+1/C$. The interval follows. Its width increases until
$Q(S)=M(1-1/C)$, then decreases. Substitution gives $D_h$.

To attain this width we arrange $h+1$ equations in a path.
The two end equations carry all the observed signal. The sign
at one end can change without being detected by any experiment
that misses even one equation. We give the construction next.

\lead{Attaining the interval.}
Number the vertices $0,\ldots,h$. Let $J$ be the normalized
adjacency matrix of the path, with entry $1/\sqrt{d_i d_j}$
on each edge, where $d_i$ is the vertex degree. It has eigenvectors
$(\sqrt{d_i}\cos(\pi mi/h))_{i=0}^h$ with eigenvalues
$\cos(\pi m/h)$ for $0\le m\le h$, by cosine addition. Hence
$G=I-cJ$ is positive definite with unit diagonal. Use any columns
$u_i$ with this Gram matrix, arranged as a matrix $U$.
The positive eigenvalues of $UU^\top$ are those of $G$.

The matrix $T_h(J)$ reverses the path since both operations
multiply eigenvector $m$ by $(-1)^m$. Prescribe
$U^\top y_\pm=b_\pm=t(e_0\pm e_h)$. On the span of $U$ the
targets are $UG^{-1}b_\pm$, with losses $b_\pm^\top G^{-1}b_\pm$.
In the orthonormal basis $UG^{-1/2}$ their coordinates are
$G^{-1/2}b_\pm$, respectively symmetric and antisymmetric.
Therefore
\[
 Q_+=(1-1/C)F_+,\qquad Q_-=(1+1/C)F_- .
\]
A product of $m$ projections joins two observations by $m-1$
inner products of consecutive normals. For $m\le h$ it cannot
join the endpoints, so $Q_+=Q_-$. Every proper subset of
equations also has equal refit losses. Its connected components
are orthogonal, with observations unchanged up to a common
sign on each. Choose $t$ to make $F_+=M$. Then $F_-=M-D_h$.
Take $y_+$ in the span and add a perpendicular component to
$y_-$ to equalize the target norms.\proofdone

\lead{Three equations.}
For $h=2$, $M=1$ and $c=1/2$, one has $C=7$ and $t^2=3/8$.
The singleton losses are $3/8,0,3/8$. Either adjacent pair costs
$(3/8)/(1-1/8)=3/7$ and the endpoints cost $3/4$.
The full fits cost $1$ and $3/4$. We now make this missing
quarter decide which limit to lift.

\topic{Choosing an upgrade}{The cost of acting on partial information}
Compare options with common $M,c$ and a common irreducible
baseline. Regret is the excess loss over the best option
for the actual target. The target is fixed before we randomize.

\result{th:purchase}{Theorem}{A sharp guarantee for two options}
Choosing an option with least $Q$ costs at most $D_h$ in regret
for any finite list. With two options a randomized choice
guarantees expected regret at most $D_h/2$. Both constants are
sharp already for two options with the measurements above,
including all refits of size at most $h$.

\lead{Proof.}
The endpoints in Theorem~\ref{th:cheb} increase weakly with $Q$.
The interval for the smallest $Q$ contains both the chosen loss
and the best loss. For two intervals $[l_i,u_i]$ put
$a=(u_1-l_2)_+$, $b=(u_2-l_1)_+$. If one is zero we know
an optimal choice. Otherwise choose the first option with
probability $b/(a+b)$. Whichever choice is better, expected
regret is at most $ab/(a+b)\le(a+b)/4\le D_h/2$.
This is the two-action interval calculation~\cite{regret}.

For sharpness use the two targets just constructed. Reflect in
the hyperplane perpendicular to $y_+-y_-$, calling the reflection
$R$. Equal norms imply $Ry_+=y_-$. The reflection fixes the
first $h$ normals because their observations agree. Our two
options keep these common normals and either $u_h$ or $Ru_h$.
The losses are $(M,M-D_h)$ on one target and $(M-D_h,M)$
on the other.

The two possible final observations change sign together.
Both final normals have the same inner products with the common
ones. Neither is closer than $h$ edges to vertex zero, even
in the union. Thus the product and component arguments on the
preceding page apply to mixed experiments as well. The record
is identical. A deterministic choice fails on one target.
Any randomized choice fails with probability at least one half
on one target.\proofdone

\topic{Sharing}{When the uncertainty is a cost of sharing}
For the two options just studied we can make the first equation
tie two tasks together and keep every other equation private.
This matters because dropping an equation that ties tasks
together might enlarge even the private feasible sets. We want
each task to be able to extend its own fit to a joint one.

\lead{Splitting the coordinates.}
Write $d=y_+-y_-$. Remove from $u_0$ its projection onto
the span of $u_1,\ldots,u_h,d$ and normalize the remainder
to a vector $w$. The remainder is nonzero since the $u_i$ are
independent and $d$ has a nonzero component outside their span.
Adjoin a new unit vector $e$ perpendicular to the entire system.
Let task B use the line through $(w+e)/\sqrt2$ and task A
use the orthogonal complement of that line.

All the private normals, including $Ru_h$, lie in task A and
annihilate $(w-e)/\sqrt2$. Indeed the reflection fixes both $w$
and $e$. The shared normal $u_0$ has nonzero inner product with
both $(w+e)/\sqrt2$ and $(w-e)/\sqrt2$. For any private fit on
A we can therefore solve the shared equation by adjusting B.
For any fit on B we can solve it by moving A along its free
direction. With the sum of the two squared losses, the private
baseline is exactly the loss without $u_0$.

For the three-equation example this baseline is $3/7$ on both
targets for either option. The two sharing costs are $4/7$
and $9/28$. Measuring the private baseline does not identify the
better option. Randomizing equally costs at most $1/8$ in
expected regret.

\lead{Scope.}
The error decomposition requires only nested choices. The
sharp numerical guarantee requires a fixed linear experiment
and the specified measurements. Changing the camera visibility
order or choosing new frames can change the features themselves.
In those settings the same guarantee requires a separate bound
on how much the optimal losses change for every option.

%% file: apprefs.tex
\clearpage
\phantomsection
\addcontentsline{toc}{section}{References}
\label{sec:refs}
\markboth{References}{References}
\begingroup
\makeatletter
\renewcommand\section{\@ifstar{\@gobble}{\@gobble}}
\makeatother

\endgroup